\PassOptionsToPackage{unicode}{hyperref}
\PassOptionsToPackage{hyphens}{url}
\PassOptionsToPackage{dvipsnames,svgnames,x11names}{xcolor}
\documentclass[
  10pt,
]{article}
\usepackage{xcolor}
\usepackage[letterpaper,hmargin=0.85in,vmargin=0.75in]{geometry}
\usepackage{amsmath,amssymb}
\usepackage{iftex}
\ifPDFTeX
  \usepackage[T1]{fontenc}
  \usepackage[utf8]{inputenc}
  \usepackage{textcomp} % provide euro and other symbols
\else % if luatex or xetex
  \usepackage{unicode-math} % this also loads fontspec
  \defaultfontfeatures{Scale=MatchLowercase}
  \defaultfontfeatures[\rmfamily]{Ligatures=TeX,Scale=1}
\fi
\usepackage{lmodern}
\ifPDFTeX\else
\fi
\IfFileExists{upquote.sty}{\usepackage{upquote}}{}
\IfFileExists{microtype.sty}{% use microtype if available
  \usepackage[]{microtype}
  \UseMicrotypeSet[protrusion]{basicmath} % disable protrusion for tt fonts
}{}
\usepackage{setspace}
\makeatletter
\@ifundefined{KOMAClassName}{% if non-KOMA class
  \IfFileExists{parskip.sty}{%
    \usepackage{parskip}
  }{% else
    \setlength{\parindent}{0pt}
    \setlength{\parskip}{6pt plus 2pt minus 1pt}}
}{% if KOMA class
  \KOMAoptions{parskip=half}}
\makeatother
\providecommand{\tightlist}{%
  \setlength{\itemsep}{0pt}\setlength{\parskip}{0pt}}
\usepackage{graphicx}
\usepackage{algorithm}
\usepackage{algpseudocode}
\definecolor{paperink}{HTML}{202629}
\definecolor{papermuted}{HTML}{586B68}
\definecolor{paperaccent}{HTML}{315E73}
\definecolor{paperpanel}{HTML}{EAF3F1}
\definecolor{paperband}{HTML}{EDF3F2}
\definecolor{paperrowrule}{HTML}{D6DFDD}
\definecolor{papertodo}{HTML}{C2551F}
\usepackage{longtable,booktabs,array,calc}
\usepackage{colortbl}
\makeatletter\@ifundefined{c@none}{}{}\makeatother
\newcommand{\tblheadfont}{\sffamily\bfseries\fontsize{6.2}{7.6}\selectfont\color{paperink}}
\newcommand{\tblgroupfont}{\sffamily\bfseries\fontsize{6.3}{7.8}\selectfont\color{paperaccent}}
\newcommand{\tblrowrule}{\noalign{\vskip 1.8pt{\color{paperrowrule}\hrule height 0.25pt}\vskip 1.8pt}}
\newcommand{\tblsubrow}{\noalign{\vskip 0.5pt}}
\newcommand{\tblaftergroup}{\noalign{\nobreak\vskip 1.8pt}}
\newcommand{\tblgroupgap}{\noalign{\vskip 4.2pt}}
\AtBeginDocument{\color{paperink}}
\usepackage{placeins}
\makeatletter
\newcommand{\keeplist}{\@itempenalty=10000 }    % nor between the items of a short list (filter.lua)
\makeatother

\usepackage{newunicodechar}
\newunicodechar{₀}{\textsubscript{0}}
\newunicodechar{≈}{\ensuremath{\approx}}
\newunicodechar{≥}{\ensuremath{\geq}}
\newunicodechar{≤}{\ensuremath{\leq}}
\newunicodechar{→}{\ensuremath{\rightarrow}}
\newunicodechar{×}{\ensuremath{\times}}
\newunicodechar{−}{\ensuremath{-}}
\newunicodechar{Σ}{\ensuremath{\Sigma}}
\newunicodechar{✓}{\ensuremath{\checkmark}}

\usepackage{caption}
\usepackage{needspace}
\usepackage{tcolorbox}
\tcbuselibrary{skins}
\usepackage{etoolbox}
\newcommand{\displayskips}{\abovedisplayskip=6pt plus 2pt minus 3pt \belowdisplayskip=\abovedisplayskip
  \abovedisplayshortskip=1pt plus 2pt \belowdisplayshortskip=4pt plus 2pt minus 2pt}
\appto\normalsize{\displayskips}\appto\small{\displayskips}\appto\footnotesize{\displayskips}
\makeatletter
\newenvironment{paperreferences}{%
  \footnotesize\fontsize{7.6}{9.2}\selectfont\raggedright
  \interlinepenalty=10000
  \appto\@listi{\itemsep=2.5pt plus .5pt minus .3pt\parsep=0pt}%
}{}
\makeatother
\AtBeginDocument{\normalsize\setlength{\LTpre}{6pt}\setlength{\LTpost}{6pt}%
  \setlength{\aboverulesep}{1.5pt}\setlength{\belowrulesep}{2.5pt}}
\floatstyle{plaintop}\restylefloat{algorithm}
\BeforeBeginEnvironment{algorithmic}{\begin{tcolorbox}[enhanced,colback=paperpanel,colframe=paperpanel,boxrule=0pt,
  arc=2pt,left=7pt,right=7pt,top=5pt,bottom=5pt,before skip=2pt,after skip=0pt,
  borderline west={1.6pt}{0pt}{paperaccent}]\ttfamily\small}
\AfterEndEnvironment{algorithmic}{\end{tcolorbox}}
\DeclareCaptionFont{paper}{\normalfont\fontsize{8.6}{10.6}\selectfont}
\newsavebox{\figlegendbox}
\newenvironment{paperfigure}[2][]{\def\figart{#2}\begin{figure}[!tbp]%
  \if\relax\detokenize{#1}\relax\else\phantomsection\label{#1}\fi\begin{lrbox}{\figlegendbox}%
  \begin{minipage}{\linewidth}%
  \ifstrequal{#1}{fig-decoys-mutants}{\fontsize{8.3}{9.8}}{\fontsize{8.6}{10.6}}\selectfont}
 {\end{minipage}\end{lrbox}%
  {\centering\includegraphics[width=\linewidth,keepaspectratio,
    height=\dimexpr\textheight-\ht\figlegendbox-\dp\figlegendbox-12pt\relax]{\figart}\par}%
  \vspace{5pt}\noindent\usebox{\figlegendbox}\end{figure}}
\makeatletter
\ExplSyntaxOn
\AtBeginDocument{
  \newcommand{\LT@page}{\@outputpage\global\@colroom\@colht\global\advance\@colroom-\ht\LT@foot}
  \tl_if_in:NnF \LT@start {\global\@colroom\@colht} {\errmessage{longtable:~no~page~height~to~keep}}
  \tl_replace_once:Nnn \LT@start {\global\@colroom\@colht} {}
  \tl_if_in:NnF \LT@output {\@outputpage} {\errmessage{longtable:~no~page~break~to~patch}}
  \tl_replace_all:Nnn \LT@output {\@outputpage} {\LT@page}
}
\ExplSyntaxOff
\makeatother
\makeatletter
\newbox\LT@nohead
\ExplSyntaxOn \seq_if_exist:cF {g__tbl_LT@nohead_rows_seq} {\seq_new:c {g__tbl_LT@nohead_rows_seq}} \ExplSyntaxOff
\newcommand{\wholetable}{%
  \def\endhead{\ifvoid\LT@firsthead \expandafter\LT@end@hd@ft\expandafter\LT@firsthead
    \else \expandafter\LT@end@hd@ft\expandafter\LT@nohead \fi}%
  \protected\def\LT@tabularcr{\relax\iffalse{\fi\ifnum0=`}\fi
    \def\crcr{\LT@crcr\noalign{\nobreak}}\let\cr\crcr\LT@t@bularcr}}
\makeatother
\DeclareRobustCommand{\tabletarget}[1]{\phantomsection\label{#1}}

\newfontfamily\methodfont{cmunss.otf}[Path=fonts/,BoldFont=cmunsx.otf]
\newcommand{\OracleDiff}{\texorpdfstring{{\methodfont OracleDiff}}{OracleDiff}}

\makeatletter
\renewcommand{\maketitle}{}
\renewenvironment{abstract}{%
  \begin{tcolorbox}[colback=paperpanel,colframe=paperpanel,coltext=paperink,boxrule=0pt,
    arc=9pt,boxsep=0pt,left=16pt,right=16pt,top=14pt,bottom=14pt,before skip=0pt,after skip=14pt]
  {\centering\sffamily\fontsize{18.2}{20.5}\selectfont\bfseries\@title\par}
  \vspace{7pt}
  {\centering\fontsize{9}{11}\selectfont\@author\par}
  \vspace{9pt}
  \fontsize{10}{12}\selectfont
  {\sffamily\bfseries\fontsize{9.5}{12}\selectfont\abstractname\par}\nobreak
  \vspace{2pt}\noindent\ignorespaces
}{%
  \end{tcolorbox}
}
\newcommand{\paperteaser}[1]{{\centering\includegraphics[width=\linewidth]{#1}\par}\vspace{8pt}}
\renewcommand{\section}{\Needspace{8\baselineskip}\@startsection{section}{1}{0pt}%
  {-12pt plus -3pt minus -2pt}{4pt plus 1pt}%
  {\normalfont\sffamily\fontsize{12.5}{15}\selectfont\bfseries\raggedright}}
\renewcommand{\subsection}{\@startsection{subsection}{2}{0pt}%
  {-9pt plus -2pt minus -2pt}{3pt plus 1pt}%
  {\normalfont\sffamily\fontsize{10.5}{13}\selectfont\bfseries\raggedright}}
\makeatother
\usepackage{bookmark}
\IfFileExists{xurl.sty}{\usepackage{xurl}}{} % add URL line breaks if available
\makeatletter
\@ifundefined{xmpquote}{}{}
\makeatother
\hypersetup{
  pdftitle={Non-parametric diffusion models for proteins},
  pdfauthor={Wujie Wang*†, Junhao Xiong*, Liam Bai*, Rian Kormos, John Ingraham, Gevorg Grigoryan†Generate Biomedicines, Inc.*Equal contribution†Correspondencewwang@generatebiomedicines.comgevorg@generatebiomedicines.com},
  colorlinks=true,
  linkcolor={paperaccent},
  filecolor={Maroon},
  citecolor={Blue},
  urlcolor={paperaccent},
  pdfcreator={LaTeX via pandoc}}

\title{Non-parametric diffusion models for proteins}
\author{Wujie Wang*†, Junhao Xiong*, Liam Bai*, Rian Kormos, John
Ingraham, Gevorg Grigoryan†\\{}Generate Biomedicines,
Inc.\\[1.5pt]{}{\fontsize{7.5}{9.5}\selectfont{}*Equal
contribution}\\[-1.5pt]{}{\fontsize{7.5}{9.5}\selectfont{}†Correspondence}\\[-1pt]{}{\fontsize{7.2}{9.2}\selectfont{}\texttt{wwang@generatebiomedicines.com}}\\[-2pt]{}{\fontsize{7.2}{9.2}\selectfont{}\texttt{gevorg@generatebiomedicines.com}}}
\date{}

\begin{document}
\maketitle
\begin{abstract}
Most modern generative protein design methods rely on neural networks.
Can new proteins instead be generated directly from data? Diffusion
models offer a natural setting for non-parametric generation: recurring
local geometry in proteins can guide denoising across scales without
copying training structures. We introduce \OracleDiff{}, a family of
protein diffusion models that constructs an approximate denoiser from
known structures. At each step, \OracleDiff{} retrieves and averages
fragments across unrelated proteins to assemble new structures. Without
training, \OracleDiff{} generates designable, novel, and diverse
backbones competitive with trained models, while sampling a chain takes
seconds on a CPU. The same framework extends without retraining to motif
scaffolding, unseen topologies from sketches, and all-atom sequence and
side-chain design. Explicit retrieval also yields approximate
likelihoods and energies for ranking structures and sequences.
Generating directly from data also provides an interpretable probe of
protein space, showing where retrieval memorizes training structures and
where it~generalizes.
\end{abstract}

\setstretch{1.0}
\paperteaser{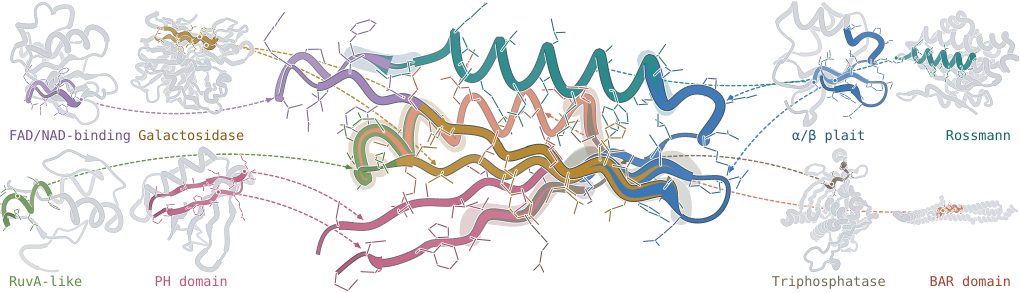}

\section{Introduction}\label{sec-introduction}

Modern computational protein design relies largely on neural networks
that encode structural regularities from protein databases
{[}\hyperref[ref-1]{1}, \hyperref[ref-2]{2}{]}. These models span
backbone diffusion and flow matching
{[}\hyperref[ref-3]{3}--\hyperref[ref-5]{5}{]}, inverse folding
{[}\hyperref[ref-6]{6}--\hyperref[ref-8]{8}{]}, all-atom co-design
{[}\hyperref[ref-9]{9}--\hyperref[ref-11]{11}{]}, structure prediction
{[}\hyperref[ref-12]{12}--\hyperref[ref-18]{18}{]}, and
hallucination-based optimization
{[}\hyperref[ref-19]{19}--\hyperref[ref-21]{21}{]}. A parallel
non-parametric tradition draws directly on known structures through
statistical potentials
{[}\hyperref[ref-22]{22}--\hyperref[ref-24]{24}{]}, fragment libraries
{[}\hyperref[ref-25]{25}--\hyperref[ref-27]{27}{]}, and tertiary motifs
{[}\hyperref[ref-28]{28}--\hyperref[ref-30]{30}{]}, but has depended on
energy optimization and heuristic search {[}\hyperref[ref-31]{31},
\hyperref[ref-32]{32}{]}. Probabilistic generative models have replaced
that search with direct sampling and Bayesian conditioning
{[}\hyperref[ref-3]{3}{]}, yet remain almost exclusively~neural.

Can new proteins be generated directly from data, without training a
neural model? Non-parametric generation offers two main advantages.
First, transparency: a non-parametric model directly tests which data,
representations, and similarity measures suffice for generalization,
reveals how densely known structures cover protein space, and sets a
clear baseline for what trained models add. Second, adaptability:
retrieval lets reference data, structural constraints, or design
objectives change at inference time without~retraining.

Although diffusion models typically rely on neural networks trained to
reverse a noising process
{[}\hyperref[ref-33]{33}--\hyperref[ref-35]{35}{]}, they are well suited
to non-parametric generation. Under the unknown true distribution, the
optimal denoiser is an unobtainable oracle; replacing that distribution
with a finite training set yields a closed-form empirical denoiser, a
Gaussian-kernel average over training examples with no learned
parameters {[}\hyperref[ref-36]{36}--\hyperref[ref-38]{38}{]}. As noise
decreases, however, this kernel narrows to one example, so the denoiser
copies training examples
{[}\hyperref[ref-39]{39}--\hyperref[ref-41]{41}{]}; trained models
generalize because they deviate from this empirical optimum
{[}\hyperref[ref-42]{42}--\hyperref[ref-44]{44}{]}. Restricting the
kernel to local regions prevents copying and yields novel samples. In
image diffusion, local kernel denoisers reproduce much of what trained
models generate {[}\hyperref[ref-45]{45}--\hyperref[ref-48]{48}{]}, yet
they have served primarily as analytical tools rather than standalone
generators for complex~datasets.

To turn a non-parametric denoiser from an analytical tool into a protein
generator, we exploit properties of protein structure through three
principles (Section~\hyperref[sec-oracle-diffusion]{2}): shrinking local
backbone segments as noise decreases so retrieval averages many examples
rather than copying one, stitching those overlapping segments and their
3D contacts into a consistent fold, and modeling the remaining global
shape separately. Building on these principles, we introduce
\OracleDiff{}, a family of protein diffusion models that constructs an
approximate denoiser directly from known structures
(Section~\hyperref[sec-denoising-choices]{3}). At each step,
\OracleDiff{} adapts multi-scale geometric tokens (contiguous windows,
pairwise contact edges, and multi-segment neighborhoods) to the noise
level and recombines recurring fragments across unrelated proteins
without training (Section~\hyperref[sec-motifs]{3.1}). \OracleDiff{}
isolates the remaining global shape along the smoothest modes of
correlated diffusion {[}\hyperref[ref-3]{3}{]} and supplies it by
pairing the same local denoiser with one of four modular chain models:
three non-parametric models and one small neural
network~(Section~\hyperref[sec-chain-models]{3.2}).

\OracleDiff{} generates designable, novel, and diverse backbones
competitive with trained models
(Section~\hyperref[sec-chain-models]{3.2}). It samples a chain in
seconds on a CPU and can run entirely in a web browser
(Appendix~\hyperref[app-implementation]{F}). Without retraining, motifs
condition retrieval via Bayes' rule, and topology sketches set the
global shape to reach unseen topologies
(Section~\hyperref[sec-applications]{4}). Because library residues carry
amino acid identities and side chains, the same framework extends to
all-atom design (Section~\hyperref[sec-joint]{5}). Explicit retrieval
also yields scale-decomposed likelihoods and energies for ranking
structures and sequences (Section~\hyperref[sec-likelihood]{6}).
Finally, this modular, training-free design enabled systematic
algorithmic search with coding agents alongside researchers
({[}\hyperref[ref-49]{49},
\hyperref[ref-50]{50}{]};~Appendix~\hyperref[app-agent-hillclimb]{D}).

\section{Local denoising and composability in protein
diffusion}\label{sec-oracle-diffusion}

A diffusion model generates a sample by starting from random noise and
taking many small denoising steps, repeatedly asking what clean data
point most likely produced the current noisy state and nudging it toward
that estimate. Formally, a forward noising process
\(\mathbf{x}_t = \alpha_t \mathbf{x}_0 + \sigma_t \boldsymbol{\epsilon}\)
with \(\boldsymbol{\epsilon} \sim \mathcal{N}(\mathbf{0}, \mathbf{I})\)
{[}\hyperref[ref-33]{33}, \hyperref[ref-34]{34}{]} convolves the true
data distribution \(p_{\mathrm{true}}\) with a Gaussian noise kernel to
give the noisy marginal~density,

\[p_t(\mathbf{x}_t) = \int \mathcal N\big(\mathbf{x}_t;\, \alpha_t \mathbf{x}_0,\, \sigma_t^2 \mathbf{I}\big)\, p_{\mathrm{true}}(\mathbf{x}_0)\, d\mathbf{x}_0 ,\]

and sampling reverses this process through the reverse SDE
{[}\hyperref[ref-35]{35},~\hyperref[ref-51]{51}{]},

\[d\mathbf{x}_t = \big[\mathbf{f}_t(\mathbf{x}_t) - g_t^2\, \nabla_{\mathbf{x}_t} \ln p_t(\mathbf{x}_t)\big]\, dt + g_t\, d\bar{\mathbf{w}} .\]

Because the forward process fixes the drift \(\mathbf{f}_t\) and
diffusion coefficient \(g_t\), the entire generative model reduces to a
single data-dependent function: the score
\(\nabla_{\mathbf{x}_t} \ln p_t(\mathbf{x}_t)\), or equivalently the
denoiser
\(\hat{\mathbf{x}}_0(\mathbf{x}_t) = \mathbb{E}[\mathbf{x}_0 \mid \mathbf{x}_t]\)
that predicts the clean sample from the noisy input
{[}\hyperref[ref-34]{34}, \hyperref[ref-35]{35}, \hyperref[ref-37]{37},
\hyperref[ref-52]{52}{]}. Standard diffusion models train a neural
network to approximate this function by denoising score matching
{[}\hyperref[ref-36]{36},~\hyperref[ref-53]{53}{]}.

\textbf{The empirical denoiser.} Rather than training a neural network,
we compute the denoiser directly from known structures. We represent
each protein backbone \(\mathbf{x}_0\) by its CA trace (one atom, or
three coordinates, per residue; reconstruction of N, C, and O atoms is
described in Appendix~\hyperref[app-sampling-setup]{C.1}). For backbone
generation, we use correlated diffusion {[}\hyperref[ref-3]{3}{]}, where
Gaussian noise moves neighboring residues together so even heavily
noised chains retain the size and compactness of a polymer rather than
dispersing into an unstructured cloud (the same empirical-denoiser
analysis applies to other forward
processes;~Appendix~\hyperref[app-empirical-denoiser]{A.1}),

\[\mathbf{x}_t = \alpha_t \mathbf{x}_0 + \sigma_t \mathbf{R} \mathbf{z}, \qquad \mathbf{z} \sim \mathcal N(\mathbf{0}, \mathbf{I}), \qquad \lambda = -2\ln(\sigma_t/\alpha_t).\]

Here \(\mathbf{R}\) correlates the white noise \(\mathbf{z}\) along the
chain (noise covariance
\(\boldsymbol{\Sigma} = \mathbf{R}\mathbf{R}^\top\)), and the log SNR
\(\lambda\) tracks the progression from high noise (low \(\lambda\), a
diffuse polymer trace) to low noise (high \(\lambda\), a nearly resolved
backbone). At any noise level, the optimal denoiser
\(\mathbb{E}[\mathbf{x}_0 \mid \mathbf{x}_t]\) averages all clean
proteins compatible with \(\mathbf{x}_t\), weighted by how likely each
is to have produced it. Replacing the unknown \(p_{\mathrm{true}}\) with
the empirical distribution
\(p_{\mathcal D}(\mathbf{x}_0) = \frac1N \sum_j \delta(\mathbf{x}_0 - \mathbf{y}_j)\)
over a finite training set
\(\mathcal D = \{\mathbf{y}_1, \dots, \mathbf{y}_N\}\) yields the
empirical denoiser in closed form~{[}\hyperref[ref-36]{36}{]}:

\[\mathbb{E}_{p_{\mathcal D}}[\mathbf{x}_0 \mid \mathbf{x}_t] = \sum_j w_j\, \mathbf{y}_j, \qquad w_j = \mathrm{softmax}_j\Big(-\tfrac12\, \big\|\mathbf{x}_t/\alpha_t - \mathbf{y}_j\big\|^2_{\boldsymbol{\Lambda}}\Big), \qquad \boldsymbol{\Lambda} = e^{\lambda}\boldsymbol{\Sigma}^{-1}.\]

In a fixed coordinate frame, closer matches receive higher softmax
weight, and the denoised prediction is their weighted average, a
Gaussian-kernel estimator with no learned parameters that minimizes the
training loss exactly {[}\hyperref[ref-41]{41}{]}. In 3D, each training
chain is further integrated over all rigid translations and rotations,
with squared deviations weighted by the inverse noise covariance
\(\boldsymbol{\Sigma}^{-1} = (\mathbf{R}\mathbf{R}^\top)^{-1}\) so that
noisier directions are forgiven more
(Appendix~\hyperref[app-empirical-denoiser]{A.1}). The log SNR sets the
kernel's precision \(e^{\lambda}\): at low \(\lambda\) (high noise),
many training chains remain compatible and average together, whereas as
\(\lambda\) increases (noise decreases), almost all softmax weight
collapses onto one nearest training chain, driving the effective number
of averaged chains \(N_{\mathrm{eff}} = 1/\sum_j w_j^2\) from \(N\) down
to 1 (Appendix~\hyperref[app-windows]{B.1}). Once
\(N_{\mathrm{eff}} \approx 1\), the denoiser simply copies a training
protein instead of generating a new one; this collapse is~memorization.

What if, instead of asking which complete training proteins could have
given rise to the noisy backbone, we ask the same question independently
for smaller local parts of the chain? Because local structural motifs
recur across otherwise unrelated proteins, each part can match many
training examples even when the full chain resembles none, so combining
local predictions can yield a denoiser capable of generating entirely
new~folds.

Turning this local-retrieval idea into a valid, novel protein generator
requires three properties. First, retrieval must act on local pieces
small enough to average across many library fragments rather than
copying a single training structure
(Fig.~\hyperref[fig-denoiser]{1}\begin{paperfigure}[fig-denoiser]{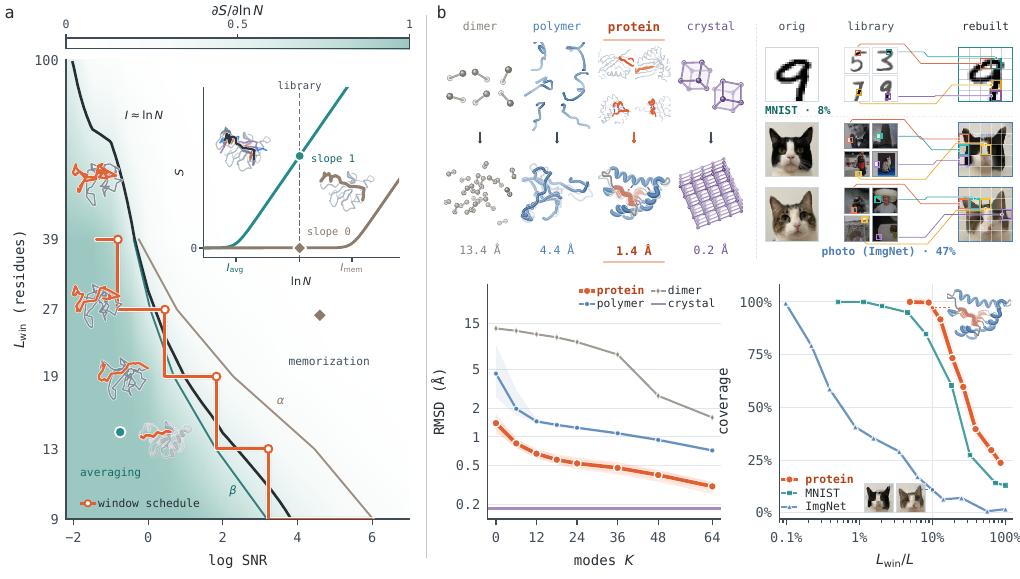}\textbf{Fig.
1. Shrinking fragment scale avoids memorization, and local composability
lets proteins assemble from fragments.} \textbf{a,} Local denoising
phase diagram over window length \(L_{\mathrm{win}}\) (100-residue
chains down to 9-residue windows) and log SNR \(\lambda\) on unseen CATH
S40 backbones (\(L = 100\); {[}\hyperref[ref-58]{58}{]}), shaded by
library-size sensitivity \(\partial S/\partial \ln N\) (top colorbar).
The dark contour marks the copying boundary
(\(\partial S/\partial \ln N = 0.5\)), separating averaging (teal) from
memorization (white); separate contours show that sparser
\(\beta\)-strands and loops (\(\beta\), teal) cross into copying at
lower log SNR than denser \(\alpha\)-helices (\(\alpha\), brown). Inset:
schematic entropy curves \(S \approx \max(0, \ln N - I)\) at shared
library size (dashed line) for an averaging point (teal circle, slope 1;
multiple retrieved fragments overlaid) and a memorizing point (brown
diamond, slope 0; one copied fragment). The stepped orange path marks
OracleDiff's window schedule (39 down to 9 residues;
Section~\hyperref[sec-motifs]{3.1}), flanked by noisy-to-clean backbones
highlighting each active window; it tracks the sparser \(\beta\)/loop
boundary as noise decreases. \textbf{b,} Local-to-global composability
via 3D pose-free reassembly (left) and cross-modality patch coverage
(right). Top left: pose-free reassembly (\(K = 0\)) from clean local
pieces for a dimer gas, a covariance-matched Gaussian polymer, a CATH
S40 protein (with four retrieved training pieces above) and a 3D crystal
repeat. Bottom left: reassembly CA RMSD versus supplied smoothest modes
\(K\) at \(L = 100\) (medians and interquartile bands over 48 unseen
topologies); 3D contacts cut pose-free error well below the matched
polymer, and a few smooth modes bring it below 1 Å. Top right: in-place
image reconstructions from library patches (four example patches above;
median normalized errors on MNIST and Tiny ImageNet below). Bottom
right: library coverage (pieces matched within 20\% of random-pair
distance in a \(10^6\)-piece library) versus piece share
\(L_{\mathrm{win}}/L\) (patch area fraction for images) for CATH S40,
MNIST and Tiny ImageNet; at \(L_{\mathrm{win}}/L = 10\%\) (marked for
the rebuilt protein and photograph), protein fragments recur reliably
across unseen folds (97\%) whereas natural-image patches rarely do
(11\%). Derivations, protocols and extended analyses appear in
Appendices~\hyperref[app-derivations]{A}, \hyperref[app-windows]{B.1}
and \hyperref[app-phase-composability]{B.3}
(Figs.~\hyperref[fig-rem-intuition]{A2}--\hyperref[fig-disjoint-consistency]{A6}
and
\hyperref[fig-cross-modality]{A9};~Table~\hyperref[tbl-assembly-spectrum]{A5}).\end{paperfigure}a).
Second, those local pieces must compose into a coherent fold through
dense library coverage and strong 3D coupling across overlapping pieces
(Fig.~\hyperref[fig-denoiser]{1}b). Third, whatever global arrangement
local pieces leave undetermined must reduce to a few coarse degrees of
freedom along the chain that can be modeled
separately~(Fig.~\hyperref[fig-denoiser]{1}b).

\textbf{Local denoising without memorization.} To test the first, we cut
all training proteins into overlapping contiguous windows of
\(L_{\mathrm{win}}\) residues, discard each fragment's parent fold,
sequence position, and rigid pose, and pool them into a library of \(N\)
fragments. Applying the empirical denoiser to a noisy held-out window at
log SNR \(\lambda\) yields softmax weights \(w_j\) over all \(N\)
fragments, whose posterior entropy \(S = -\sum_j w_j \ln w_j\) and
library-size sensitivity \(\partial S/\partial \ln N\) distinguish
averaging across many compatible fragments
(\(\partial S/\partial \ln N \approx 1\)) from copying a single nearest
neighbor (\(\partial S/\partial \ln N \approx 0\);
Fig.~\hyperref[fig-denoiser]{1}a). This crossover occurs where the
mutual information
\(I(L_{\mathrm{win}}, \lambda) = I(\mathbf{x}_0^{\mathrm{win}}; \mathbf{x}_\lambda^{\mathrm{win}})\)
between clean and noisy windows meets the library's log size \(\ln N\),
a result established by phase-transition theory for diffusion models and
the random energy model ({[}\hyperref[ref-40]{40},
\hyperref[ref-48]{48},
\hyperref[ref-54]{54}{]};~Appendix~\hyperref[app-windows]{B.1}).

Full 100-residue chains already cross into memorization at high noise.
Using shorter windows delays this transition in two ways: pooling
fragments across proteins expands \(N\) from thousands of chains to
millions of windows, and shorter windows carry less mutual information
\(I(L_{\mathrm{win}}, \lambda)\) at any given noise level, pushing the
boundary toward lower noise. Staying on the averaging side as reverse
diffusion moves from high to low noise therefore forces
\(L_{\mathrm{win}}\) to shrink; consistent with this theory,
OracleDiff's window schedule (39 down to 9 residues;
Section~\hyperref[sec-motifs]{3.1}), found independently by agent
search, tracks the boundary closely (Figs.~\hyperref[fig-denoiser]{1}a
and~\hyperref[fig-motifs]{2}d).

\textbf{Local-to-global composability.} Avoiding copying on isolated
windows does not by itself yield a coherent global structure: shrinking
any dataset to tiny enough pieces keeps the averaged pool large while
leaving the overall object unspecified. At a minimum, local pieces must
cover unseen structures while still spanning a substantial fraction of
the object (Fig.~\hyperref[fig-denoiser]{1}b, right). Nearly rigid
peptide-bond geometry, torsion preferences, hydrogen-bonded secondary
structure, and rigid-motion invariance constrain protein fragments to a
compact space shared across unrelated folds {[}\hyperref[ref-26]{26},
\hyperref[ref-29]{29}, \hyperref[ref-55]{55}{]}. Consequently, windows
spanning 10\% of a domain still find close matches in a
\(10^6\)-fragment library for nearly every held-out backbone, comparable
to handwritten-digit strokes (MNIST; {[}\hyperref[ref-56]{56}{]}),
whereas natural photographs (Tiny ImageNet; {[}\hyperref[ref-57]{57}{]})
vary freely in viewpoint, scale, lighting, and object identity and
require roughly 50-fold smaller patches for similar~coverage.

Coverage alone still leaves distant regions uncoupled unless local
pieces also constrain how they fit together in 3D. When overlapping
windows and non-local 3D contacts also stay in the averaging regime,
fragments from unrelated proteins remain compatible across shared
residues, letting iterative denoising reconcile local geometry along the
chain and across contacts into a coherent fold
(Section~\hyperref[sec-motifs]{3.1};
Appendices~\hyperref[app-token-merge]{A.4},
\hyperref[app-phase-composability]{B.3}). To test this directly, we
replace every overlapping window and pairwise 3D contact in a held-out
protein with its nearest library match from unrelated folds, discard all
global positions and orientations, and stitch the pieces back into one
chain (pose-free reassembly; Fig.~\hyperref[fig-denoiser]{1}b, left).
Matched-size physical controls bracket proteins between disorder and
rigid periodicity: a dimer gas lacks chain connectivity and scatters, a
covariance-matched Gaussian polymer preserves connectivity but lacks
recurring 3D packing and drifts, and a periodic crystal repeats
identical local units that fix the entire structure almost exactly.
Held-out proteins fall between these extremes: they remain diverse and
aperiodic, yet transferable 3D packing rules (\(\beta\)-strand pairing,
helix-helix packing, and core contacts) reassemble a fold with more than
3-fold lower CA RMSD than the matched polymer and lower error than
overlapping windows alone (Fig.~\hyperref[fig-denoiser]{1}b,
bottom~left).

\textbf{Residual global shape.} Even with 3D contacts, local pieces
leave small global ambiguities that grow with chain length and matter
early in sampling before distant segments come into contact. To quantify
how much global information remains, we decompose a backbone's 3D
coordinates along the sequence from coarse to fine, much like a Fourier
series: the \(K\) smoothest modes specify the chain's broad overall path
without helical turns or local strand geometry
(Appendix~\hyperref[app-correlated-modes]{A.2}). Supplying just a
handful of these modes during reassembly lowers the remaining error to
sub-angstrom accuracy (Fig.~\hyperref[fig-denoiser]{1}b, bottom left),
leaving only a few coarse global degrees of freedom to model alongside
local retrieval in~Section~\hyperref[sec-denoising-choices]{3}.

\section{Denoising from multi-scale geometric
tokens}\label{sec-denoising-choices}

Section~\hyperref[sec-oracle-diffusion]{2} points to three ingredients
for generating backbones by local retrieval: keeping local fragment
scale inside the averaging regime as noise drops, reconciling
overlapping windows and 3D contacts retrieved from unrelated proteins in
independent local frames, and supplying the residual coarse fold along
the smoothest modes. \OracleDiff{} combines a local denoiser
(Section~\hyperref[sec-motifs]{3.1}) with a chain-level model
(Section~\hyperref[sec-chain-models]{3.2}) to provide all~three.

\subsection*{3.1 Local tokens, global modes and consensus
merging}\label{sec-motifs}
\addcontentsline{toc}{subsection}{3.1 Local tokens, global modes and
consensus merging}

To turn the local composability of
Section~\hyperref[sec-oracle-diffusion]{2} into a generative denoiser,
\OracleDiff{} uses three kinds of geometric token, each capturing a
distinct scale of local protein
structure~(Fig.~\hyperref[fig-motifs]{2}\begin{paperfigure}[fig-motifs]{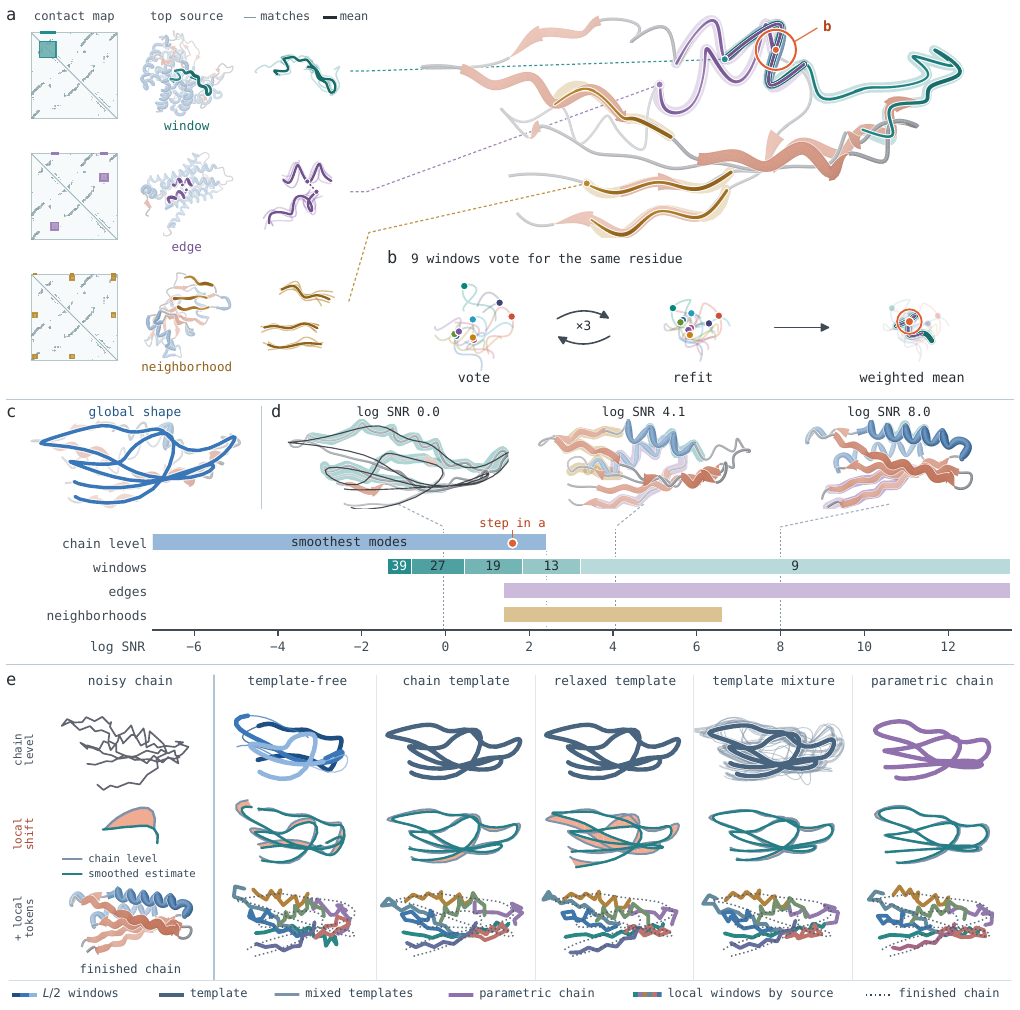}\textbf{Fig.
2. Multi-scale local tokens reconcile overlapping fragments in 3D while
smooth modes decouple global shape.} \textbf{a,} One denoising step at
\(L = 100\). A noisy backbone's contact map locates overlapping windows
(teal), pairwise 3D edges (purple) and multi-body neighborhoods (ochre).
Each window or edge scores library fragments under the noise likelihood
to produce softmax weights \(w_j\) and takes their weighted average;
neighborhoods instead query the consensus estimate with inverse-squared
RMSD weights. Mapped back onto the chain, local pieces are merged
through 3 rounds of confidence-weighted voting and rigid refitting
(right). \textbf{b,} Each color marks one of the 9 windows covering the
circled residue in a, with dots showing where each window places the
residue and faint traces showing the surrounding backbone. After 3
rounds of voting and rigid refitting, the position spread drops from 5.4
to 3.4 Å (teal-and-purple trace, weighted mean, matching the circled
overlay in a). \textbf{c,} Global shape parameterization: the \(K = 24\)
smoothest modes (blue) capture the chain's coarse 3D path (faint) while
stripping out helical turns and local strand geometry. \textbf{d,} Token
schedule over one \(L = 100\) run: active tokens shift from the chain
model to shorter windows (39 down to 9 residues) as noise falls, with
snapshots at three noise levels (thin line, chain template's smoothest
modes; dotted line, hand-over to local tokens; dashed tick, step of a).
\textbf{e,} Chain models compared on one noisy chain from d just before
the hand-over, contrasting how each model supplies global shape while
local windows stitch finer detail from many source proteins. Top: global
shape sources---half-chain (\(L/2\)) windows for template-free (thick
lines mark residues taking each window's modes), one training chain for
chain template and relaxed template, a weighted chain mixture for
template mixture, and the trained network's modes for parametric chain
(gray width shows template weight). Bottom: consecutive local windows
colored by each best fragment's source protein, with the local shift
(red) and finished chain (dotted). The full schedule appears in
Appendix~\hyperref[app-sampling-setup]{C.1}~(Fig.~\hyperref[fig-run]{A15}).\end{paperfigure}a).

\begin{itemize}
\tightlist
\item
  \textbf{Window}: a contiguous stretch of residues along the sequence,
  which captures local backbone geometry such as helices, strands,
  turns, and super-secondary transitions.
\item
  \textbf{Edge}: two short segments distant in sequence but close in
  space (a pairwise tertiary contact), which couples non-local contacts
  such as \(\beta\)-strand pairing, hydrogen-bond register, and
  helix-helix packing.
\item
  \textbf{Neighborhood}: a central segment together with all segments
  contacting it (a multi-segment tertiary motif;
  {[}\hyperref[ref-28]{28}, \hyperref[ref-29]{29}{]}), which enforces
  multi-body 3D packing environments (such as a packed core cluster or
  multi-strand sheet patch) that pairwise edges alone cannot specify.
\end{itemize}

\textbf{Multi-scale schedule.} Across a sampling run, these three local
tokens work alongside a global chain model in a staged schedule from
high to low noise (Fig.~\hyperref[fig-motifs]{2}c, d). Under correlated
diffusion {[}\hyperref[ref-3]{3}{]}, the backbone decomposes into
wave-like eigenmodes along the sequence (much like a Fourier series;
Fig.~\hyperref[fig-motifs]{2}c), with the \(K\) smoothest modes
capturing broad global shape while leaving the finer local geometry
unspecified. To supply this finer geometry, we independently denoise
each active window and edge by averaging matching library fragments,
weighted by the likelihood that each could have given rise to the
observed noisy geometry (Section~\hyperref[sec-oracle-diffusion]{2}). We
combine these predictions into a local estimate of the backbone, giving
greater weight to windows and edges whose retrieved fragments agree more
closely in 3D (inverse-variance weighting). Early in sampling, we blend
the chain model's predictions for the \(K\) smoothest modes into this
local estimate at a tunable strength \(s \in [0, 1]\). As noise
decreases, the combined local predictions become sufficiently
informative to resolve even the global shape of the backbone. We call
the noise level at which we begin relying on local tokens alone for
global shape the \emph{hand-over}. Over the course of sampling, we also
progressively shorten the active windows from 39 to 9 residues to remain
in the averaging regime (Fig.~\hyperref[fig-motifs]{2}d). Within each
denoising step, the consensus backbone formed after windows, edges, and
the chain model are combined also serves as the basis for neighborhood
matching, since noise in the original input can obscure the relative
arrangement of multiple contacting segments
(Fig.~\hyperref[fig-motifs]{2}a). Appendices~\hyperref[app-data]{C.3}
and \hyperref[app-search]{F.1} describe how each fragment library is
stored and~retrieved.

\textbf{Approximating the posterior from multi-scale tokens.} To build a
denoiser for the entire chain \(\mathbf{x}_0\) from local fragments, the
chain model \(q_{\mathrm{chain}}\) handles the \(K\) smoothest modes
(which separate orthogonally from local detail; below) while active
windows and edges combine into a chain-wide local posterior via a
product of experts~{[}\hyperref[ref-59]{59}{]}:

\[q_{\mathrm{loc}}(\mathbf{x}_0 \mid \mathbf{x}_t) \propto \prod_{p} q_p\big(\mathbf{x}_0[p] \mid \mathbf{x}_t[p]\big).\]

Here each active window or edge \(p\) denotes its subset of residues
(with coordinates \(\mathbf{x}_0[p]\)), and each local distribution
\(q_p\) comes from fragments retrieved under the noise likelihood of
Section~\hyperref[sec-oracle-diffusion]{2}. Keeping the chain model
\(q_{\mathrm{chain}}\) on the smoothest modes
(Section~\hyperref[sec-chain-models]{3.2}) avoids double-counting the
global fold with local tokens. The local product is approximate because
it omits dependencies outside active tokens and counts overlapping
residues in every covering token rather than dividing out
overlaps~(Appendix~\hyperref[app-token-merge]{A.4}).

\textbf{Consensus merging.} Because every active window and edge
retrieves fragments independently from different training proteins,
overlapping tokens initially disagree on where shared residues should
sit, and each retrieved fragment arrives in its own arbitrary coordinate
frame rather than the shared chain frame. To turn the product of experts
above into a single denoised backbone \(\mathbf{f}\) within one step, we
reconcile overlapping tokens through soft overlap, uncertainty
weighting, and rigid alignment. For each active token \(p\) and each
residue \(i \in p\) it covers, we summarize its retrieved fragments by
their weighted mean position \(\hat{\mathbf{x}}_p[i]\) and their
coordinate variance \(v_p[i]\) across retrieved matches, approximating
\(q_p\) as an independent isotropic Gaussian. Multiplying these
per-token Gaussians yields a combined Gaussian whose mean gives the
merged local coordinate \(\mathbf{f}[i]\) at each residue \(i\) as an
inverse-variance-weighted average over all active tokens covering \(i\)
(Fig.~\hyperref[fig-motifs]{2}a,~b):

\[\mathbf{f}[i] = \frac{\sum_{p \ni i} \hat{\mathbf{x}}_p[i] / v_p[i]}{\sum_{p \ni i} 1 / v_p[i]}.\]

Each covering token thus contributes in proportion to its confidence: a
token whose retrieved fragments agree closely with one another in 3D has
small variance \(v_p[i]\) and dominates the average, whereas an
uncertain token with scattered matches has large variance and carries
little weight. After computing this provisional backbone, we rigidly
superpose each token onto \(\mathbf{f}\) and repeat averaging and
alignment a few times so overlapping fragments settle into 3D agreement
without distorting local bonds (generalized Procrustes;
{[}\hyperref[ref-60]{60}{]}; Fig.~\hyperref[fig-motifs]{2}b). At low
noise, robust reweighting further down-weights outlier tokens whose
proposals conflict sharply with the local majority
(Appendix~\hyperref[app-sampling-setup]{C.1}). The chain model then
updates the smoothest modes (below), and neighborhoods query the
resulting consensus estimate to refine multi-body~packing.

\textbf{Global coherence.} Coherent chain structures emerge across steps
from two coupled effects: correlated diffusion supplies a polymer prior
along the chain, while iterative reverse-SDE denoising resolves
conflicts between independent local predictions. Within a single step,
independent tokens often disagree: a window along a \(\beta\)-strand and
an edge pairing it to a distant strand may pull shared residues in
slightly different directions. One reverse-SDE step moves the noisy
backbone partway toward their compromise. At the next step, both tokens
query this updated chain and retrieve fragments closer to agreement;
repeated over hundreds of steps, local adjustments propagate along the
sequence through overlapping windows and across 3D space through edges
and~neighborhoods.

Four mechanisms drive this relaxation to a consistent structure: the
smoothest modes and long windows break symmetry at high noise,
confidence (inverse-variance) weighting lets well-determined regions
anchor uncertain neighbors, Langevin noise shakes out locally frustrated
compromises, and decreasing noise shrinks active windows from 39 to 9
residues while retiring coarse factors. Cutting the step count or
switching to a deterministic ODE stalls this relaxation, degrading edge
consensus and local precision~(Appendix~\hyperref[app-steps]{F.3}).

\textbf{Separating global shape from local detail.} Larger local tokens
capture longer-range correlations, but library coverage drops sharply
with token size. Eventually coverage becomes too sparse for local
retrieval alone, so global arrangement must be modeled explicitly
(Appendix~\hyperref[app-scale-gap]{B.4}). An eigendecomposition of the
correlated noise covariance provides an orthogonal basis for this
remaining global structure. Because correlated noise couples adjacent
residues like a polymer chain, its leading eigenmodes are slow,
wave-like curves along the sequence. Projecting a chain of length \(L\)
onto its \(K\) smoothest modes acts as a low-pass filter that splits any
backbone into two orthogonal parts: a smooth 3D global curve holding
nearly all of the coordinate variance, and the remaining high-frequency
local geometry of helices, strands, and turns
(Fig.~\hyperref[fig-motifs]{2}c). Retaining \(K = 0.24L\) modes removes
local twist and bond geometry while still conveying coarse
secondary-structure layout through relative CA spacing along the curve
(Appendix~\hyperref[app-sampling-setup]{C.1}). Because correlated noise
is independent across modes, the noise likelihood of these \(K\)
smoothest modes separates cleanly from finer detail, decoupling global
shape from local bond geometry so that training chains of different
lengths can be resampled along their smooth curve to target length
\(L\), or a desired fold can be hand-sketched, without distorting local
structure (Appendices~\hyperref[app-correlated-modes]{A.2}
and~\hyperref[app-sampling-setup]{C.1}).

Holding local retrieval fixed, any global model can fill this slot: a
chain-level empirical denoiser over training chains, a tempered mixture
of training chains, a small neural network trained only on the smoothest
modes, half-chain (\(L/2\)) windows (long windows retrieving
\(L/2\)-residue fragments to guide each half of the chain), or a
user-specified topology sketch
(Sections~\hyperref[sec-chain-models]{3.2} and
\hyperref[sec-sketch]{4.2}). Before the hand-over, \OracleDiff{} blends
the merged local estimate \(\mathbf{f}\) toward the chain model's mode
estimate \(\mathbf{c}\) strictly within the \(K\) smoothest modes,
leaving every local helix, strand, and contact untouched. Letting the
columns of \(\mathbf{U}\) hold the \(K\) smoothest eigenmodes, the
smooth component of \(\mathbf{f}\) is \(\mathbf{U}^\top \mathbf{f}\),
and replacing a fraction \(s \in [0, 1]\) of it with \(\mathbf{c}\)
gives

\[\hat{\mathbf{x}}_0 = \mathbf{f} + s\,\mathbf{U}(\mathbf{c} - \mathbf{U}^\top \mathbf{f}).\]

Setting \(s = 0\) leaves global shape entirely to local tokens,
\(s = 1\) replaces the coarse path outright, and intermediate \(s\)
gently nudges the fold while letting local retrieval pull away. After
the hand-over, local tokens take complete control of the whole
backbone~(Appendix~\hyperref[app-sampling-setup]{C.1}).

When the chain-level empirical denoiser is used directly, it averages
over the library at high noise and then narrows onto a single dominant
training chain (\(N_{\mathrm{eff}} \to 1\)) before the hand-over
(Section~\hyperref[sec-oracle-diffusion]{2};
Appendix~\hyperref[app-critical]{B.5}); we call this emergent chain a
\emph{chain template}. Unlike a pre-selected homology template, it
emerges from the library posterior and guides only the coarse global
curve while local tokens build all secondary structure and contacts;
still, this narrowing is a form of coarse-level memorization, which
motivates relaxing, tempering, replacing, or removing chain templates in
Section~\hyperref[sec-chain-models]{3.2}.
Algorithm~\hyperref[alg-oracle-diffusion]{1} brings these steps together
in a shared sampling loop with four per-step subroutines and optional
post-processing (PostProcess).

\begin{algorithm}
\caption{\OracleDiff{} backbone sampling. Subroutines are defined in Algorithm~\hyperref[alg-denoise]{A1} and chain-model slots in Table~\hyperref[tbl-chain-slots]{A9} (Appendix~\hyperref[app-sampling-setup]{C.1}).}
\label{alg-oracle-diffusion}
\begin{algorithmic}[1]
\Require length $L$, chain model (with blend strength $s$), fragment libraries $\mathcal{L}$, noise schedule $\{\lambda_k\}$
\State $\mathbf{x}_t \gets \mathbf{R}\mathbf{z}$, \quad $\mathbf{z} \sim \mathcal{N}(\mathbf{0}, \mathbf{I})$ \Comment{correlated noise prior}
\For{$\lambda \in \{\lambda_k\}$ from low to high}
\State $\tilde{\mathbf{x}} \gets \mathbf{x}_t / \alpha_t$ \Comment{rescaled noisy chain}
\State $\mathbf{f} \gets$ \Call{LocalDenoise}{$\tilde{\mathbf{x}}, \lambda, \mathcal{L}$} \Comment{merged local estimate of windows and edges ($\varnothing$ if chain alone)}
\State $\hat{\mathbf{x}}_0 \gets$ \Call{ChainUpdate}{$\tilde{\mathbf{x}}, \mathbf{f}, \lambda, s$} \Comment{chain level alone or blended at strength $s$}
\State $\hat{\mathbf{x}}_0 \gets$ \Call{Refine}{$\hat{\mathbf{x}}_0, \tilde{\mathbf{x}}, \lambda, \mathcal{L}$} \Comment{neighborhoods, late modes, geometry}
\State $\mathbf{x}_t \gets$ \Call{ReverseSDE}{$\mathbf{x}_t, \hat{\mathbf{x}}_0, \lambda$} \Comment{Langevin reverse-SDE step}
\EndFor
\State \Return \Call{PostProcess}{$\mathbf{x}_t$} \Comment{optional selection or further passes}
\end{algorithmic}
\end{algorithm}

\subsection*{3.2 Chain-level denoising models}\label{sec-chain-models}
\addcontentsline{toc}{subsection}{3.2 Chain-level denoising models}

How far do local tokens go on their own, and what global prior is needed
when they fall short? Holding the non-parametric local denoiser fixed,
we compare four ways to supply global fold information through the chain
model \(q_{\mathrm{chain}}\) on the \(K\) smoothest modes
(Section~\hyperref[sec-motifs]{3.1}): no chain template at all, a
chain-level posterior that narrows to one emergent template, a tempered
mixture of training chains, and a small neural network trained only on
the smoothest modes
(Fig.~\hyperref[fig-motifs]{2}e;~Table~\hyperref[tbl-chain-models]{1}).

\textbf{Template-free.} The baseline approach relies on local tokens
alone, with no trained weights, no chain templates and no model of the
complete chain. On longer chains, however, local tokens leave the global
fold underconstrained (Fig.~\hyperref[fig-denoiser]{1}b), which can
allow topological knots (backbone self-entanglements rare in natural
proteins) to form (Fig.~\hyperref[fig-template-free-parts]{A22}b;
Appendix~\hyperref[app-selection]{E.2}). To address this without
introducing a chain template, we add two non-parametric mechanisms.
First, shortly before the hand-over, half-chain (\(L/2\)) windows
retrieve \(L/2\)-residue fragments from the library to guide the
smoothest modes on each half of the chain, providing longer-range shape
cues without anchoring to a single training chain
(Fig.~\hyperref[fig-motifs]{2}e;
Appendix~\hyperref[app-sampling-setup]{C.1}). Second, we test two
optional post-processing strategies to resolve remaining geometric and
topological defects (Appendix~\hyperref[app-template-free]{C.2}).
\emph{Template-free with refinement} retains every started chain and
runs single-chain re-denoising passes, accepting a pass whenever a
per-chain geometric, topological and library-sequence energy decreases.
\emph{Template-free with selection} instead filters batches during and
after sampling by physical properties and library evidence, keeping only
the top-scoring fraction of chains at greater sampling~cost.

\textbf{Relaxed template.} To supply a global fold in a single pass
without post-processing, we apply the Gaussian-kernel estimator directly
to training chains resampled to the target length \(L\)
(Section~\hyperref[sec-oracle-diffusion]{2}), matching only their \(K\)
smoothest modes. As noise decreases, this chain-level posterior narrows
onto a single dominant training chain, the emergent chain template
(Section~\hyperref[sec-motifs]{3.1};
Appendix~\hyperref[app-critical]{B.5}). Using that template at full
strength (\(s = 1\), the chain-template method) locks the coarse path to
the retrieved fold until the hand-over; instead, choosing an
intermediate blend strength \(s < 1\) relaxes this global constraint so
local retrieval can pull the backbone away into a novel
fold~(Fig.~\hyperref[fig-motifs]{2}e).

\textbf{Template mixture.} Even when relaxed, a single template still
anchors early sampling to one library fold. Rather than letting the
chain-level posterior collapse onto one training protein
(\(N_{\mathrm{eff}} \to 1\)), the template mixture flattens (tempers)
its softmax weights before the hand-over whenever needed to keep at
least \(N_{\min}\) effective training chains active
(\(N_{\mathrm{eff}} \ge N_{\min}\); cf.~smoothed empirical denoisers in
{[}\hyperref[ref-41]{41}{]}; Appendices~\hyperref[app-token-merge]{A.4}
and \hyperref[app-sampling-setup]{C.1}). The coarse mode estimate then
averages several training chains at once, placing the coarse shape
between known structures rather than on any single
one~(Fig.~\hyperref[fig-motifs]{2}e).

\textbf{Parametric chain.} To test how small a learned model suffices
when it models only the smoothest modes rather than full local geometry,
we train a 0.5-million-parameter neural network in under an hour on a
single GPU across chain lengths (Appendix~\hyperref[app-models]{C.4}).
Given the noisy chain, this network predicts the denoised smoothest
modes (their conditional mean
\(\mathbb{E}[\mathbf{U}^\top \mathbf{x}_0 \mid \mathbf{x}_t]\)), while
the local Gaussian-kernel estimator determines all remaining
geometry~(Fig.~\hyperref[fig-motifs]{2}e).

\begingroup\fontsize{7}{8.4}\selectfont\ttfamily\setlength{\tabcolsep}{3pt}\renewcommand{\arraystretch}{1.02}\wholetable
\begin{longtable}[]{@{}
  >{\raggedright\arraybackslash}p{(\linewidth - 8\tabcolsep) * \real{0.1039}}
  >{\raggedright\arraybackslash}p{(\linewidth - 8\tabcolsep) * \real{0.2963}}
  >{\raggedright\arraybackslash}p{(\linewidth - 8\tabcolsep) * \real{0.0966}}
  >{\raggedright\arraybackslash}p{(\linewidth - 8\tabcolsep) * \real{0.1868}}
  >{\raggedright\arraybackslash}p{(\linewidth - 8\tabcolsep) * \real{0.2963}}@{}}
\caption{\tabletarget{tbl-chain-models}Conceptual overview of
OracleDiff's four modular chain models, all paired with the same
training-free local denoiser (Section \hyperref[sec-motifs]{3.1};
detailed settings in Appendix \hyperref[app-setup]{C}).}\tabularnewline
\toprule\noalign{}
\begin{minipage}[b]{\linewidth}\raggedright
{\tblheadfont Chain model}
\end{minipage} & \begin{minipage}[b]{\linewidth}\raggedright
{\tblheadfont Global shape prior}
\end{minipage} & \begin{minipage}[b]{\linewidth}\raggedright
{\tblheadfont Trained weights}
\end{minipage} & \begin{minipage}[b]{\linewidth}\raggedright
{\tblheadfont Sampling passes}
\end{minipage} & \begin{minipage}[b]{\linewidth}\raggedright
{\tblheadfont Primary trade-off}
\end{minipage} \\
\midrule\noalign{}
\endfirsthead
\toprule\noalign{}
\begin{minipage}[b]{\linewidth}\raggedright
{\tblheadfont Chain model}
\end{minipage} & \begin{minipage}[b]{\linewidth}\raggedright
{\tblheadfont Global shape prior}
\end{minipage} & \begin{minipage}[b]{\linewidth}\raggedright
{\tblheadfont Trained weights}
\end{minipage} & \begin{minipage}[b]{\linewidth}\raggedright
{\tblheadfont Sampling passes}
\end{minipage} & \begin{minipage}[b]{\linewidth}\raggedright
{\tblheadfont Primary trade-off}
\end{minipage} \\
\midrule\noalign{}
\endhead
\bottomrule\noalign{}
\endlastfoot
Template-free & None (optional \(L/2\) windows) & None & 1 (or
refinement / selection) & Highest novelty and \(\beta\)-content; lower
one-pass designability at long \(L\) \\
\tblrowrule Relaxed template & Single emergent chain template
(\(s < 1\)) & None & 1 & High single-pass designability and novelty;
predominantly helical \\
\tblrowrule Template mixture & Tempered chain posterior
(\(N_{\mathrm{eff}} \ge N_{\min}\)) & None & 1 & Averages multiple
training chains; fewer new structures than relaxed template \\
\tblrowrule Parametric chain & Smooth-mode neural network & 0.5M
parameters & 1 (or selection) & Strong long-wavelength accuracy without
chain retrieval; more helical than template-free \\
\end{longtable}
\endgroup

\textbf{Benchmark protocol.} We benchmark all four chain models,
together with their variants (one-pass, refined and selected
template-free; the chain-template limit at \(s = 1\); and post-sampling
selection on the parametric chain), across five chain lengths
(\(L = 50, 100, 150, 200\) and \(250\)) against FrameFlow
{[}\hyperref[ref-5]{5}{]}, RFdiffusion {[}\hyperref[ref-4]{4}{]},
Proteina {[}\hyperref[ref-61]{61}{]} and 478 length-matched native CATH
S40 domains (representative \(L = 200\) folds in
Fig.~\hyperref[fig-compare]{3}\begin{paperfigure}[fig-compare]{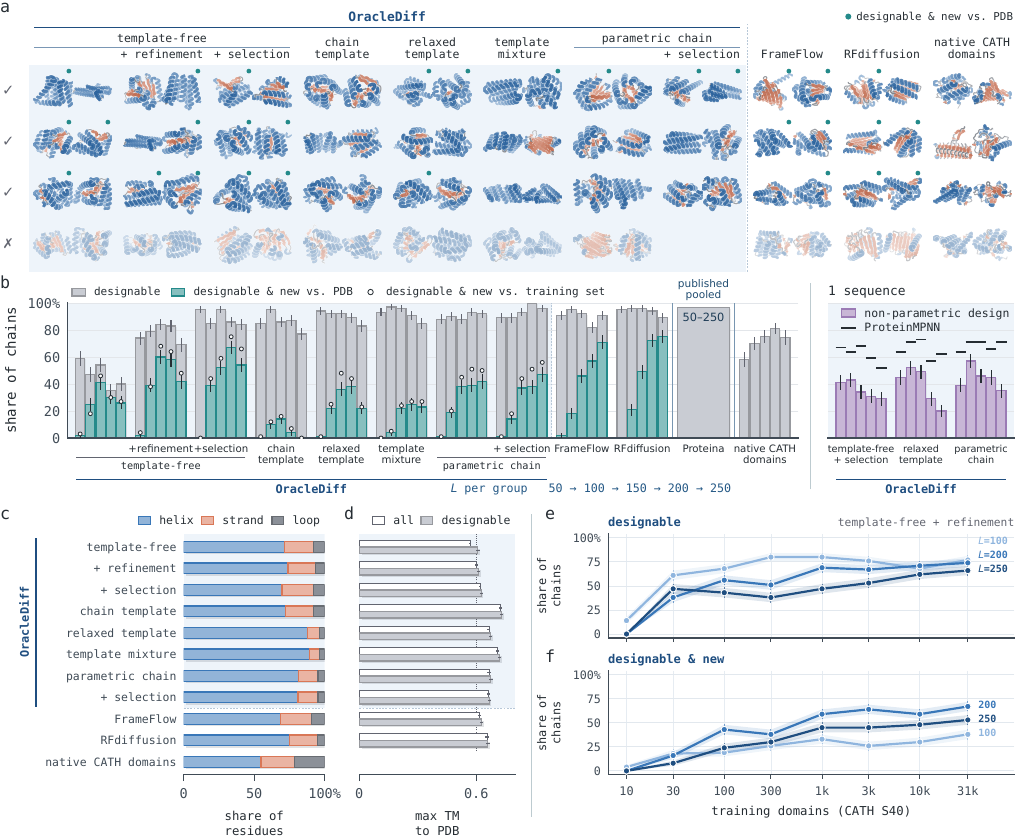}\textbf{Fig.
3. \OracleDiff{} chain models compared with FrameFlow, RFdiffusion,
Proteina and native CATH domains.} \textbf{a,} Representative
\(L = 200\) chains across models; checks and crosses mark designability,
and teal dots mark designable chains that are also new against the PDB
(max TM \(< 0.6\)). \textbf{b,} Designability and novelty across
\(L = 50, 100, 150, 200\) and \(250\) (100 chains per length; native
CATH S40 has 100 at \(L = 50\)--\(200\) and 78 at \(L = 250\)). Left:
designable (best of 8 CA-only ProteinMPNN sequences refolding within 2 Å
under ESMFold) and designable-and-new shares (teal, vs.~PDB; rings,
vs.~each \OracleDiff{} model's training set; native domains show
designable shares only); template-free with refinement and with
selection match FrameFlow on designable-and-new share with no trained
parameters. Proteina shows the published pooled designable share of
\(\mathcal{M}_{\mathrm{FS}}\) at \(\gamma = 0.45\)
{[}\hyperref[ref-61]{61}{]}. Right: single-sequence refolding shares
(within 2 Å) using OracleDiff's non-parametric sequence designer (bars;
Section~\hyperref[sec-joint]{5}) or ProteinMPNN's first sequence
(lines). \textbf{c,} Secondary-structure composition over 500 chains per
sampled model and 478 native domains. \textbf{d,} Mean max TM to the PDB
over all and designable chains (dotted line, 0.6 cutoff), showing that
looser global constraints yield more novel chains. \textbf{e, f,}
Library-size scaling of template-free with refinement across uniform
random subsets of 10 to 31,004 CATH S40 training domains (100 chains per
point at \(L = 100, 200\) and \(250\)): \textbf{e,} designable share
(best of 8) and \textbf{f,} designable-and-new share (max TM \(< 0.6\)
against all 31,004 training domains); performance saturates early at
\(L = 100\) but keeps rising through the full library at \(L = 200\) and
\(250\). Error bars, standard errors over chains (b, d--f). Metric
definitions, uncurated galleries, library-scaling details and full
tables appear in Appendices~\hyperref[app-metrics]{C.5} and
\hyperref[app-backbone-results]{E}
(Tables~\hyperref[tbl-benchmark]{A17},
\hyperref[tbl-compare-lengths]{A18}, \hyperref[tbl-compare-chains]{A19}
and~\hyperref[tbl-length-trends]{A20}).\end{paperfigure}a). A chain is
designable if any of 8 CA-only ProteinMPNN sequences
{[}\hyperref[ref-7]{7}{]} refolds under ESMFold
{[}\hyperref[ref-14]{14}{]} within 2 Å CA RMSD (scRMSD), and new if its
highest TM-score {[}\hyperref[ref-62]{62}{]} to the PDB is below 0.6; we
report the designable share (the fraction of generated chains that
refold under design) and the designable-and-new
share~(Appendix~\hyperref[app-metrics]{C.5}).

\textbf{Designability and novelty.} Starting with the template-free
variants, one-pass template-free already produces novel, diverse
backbones at short lengths, while its designability drops on longer
chains; adding refinement or selection lifts designability sharply so
that both achieve the highest shares of designable and new chains within
\OracleDiff{} (Fig.~\hyperref[fig-compare]{3}b, left). Pooled across the
five lengths, template-free with refinement makes 40\% of generated
backbones both designable and new against the PDB with no trained
weights, no chain templates and no discarded chains, compared with 39\%
for FrameFlow and 43\% for RFdiffusion, and shares measured against each
\OracleDiff{} model's own training set are at least as high (rings
in~Fig.~\hyperref[fig-compare]{3}b).

Adding an explicit chain model achieves higher single-pass designability
than one-pass template-free, with distinct novelty tradeoffs across the
three priors (Fig.~\hyperref[fig-compare]{3}b, left). The chain-template
limit (\(s = 1\)) gives high single-pass designability but copies known
folds so generated chains are rarely new, whereas the relaxed template
recovers novelty by letting local retrieval pull away. The template
mixture also yields more new chains than the chain-template method,
though fewer than the relaxed template. Finally, the parametric chain
improves over local tokens at long wavelengths without retrieving a
library chain (Appendix~\hyperref[app-scale-gap]{B.4}) and likewise
yields more new chains than the chain-template method, while
post-sampling selection using model-derived sequence and backbone
energies raises its designability further
(Appendix~\hyperref[app-selection]{E.2}). Proteina's published
designable share exceeds that of every \OracleDiff{} variant
(Fig.~\hyperref[fig-compare]{3}b); Proteina is a 200-million-parameter
transformer trained on 588,318 AlphaFold Database structures, whereas
OracleDiff's fragment libraries come from up to 31,004 CATH S40 domains.
Paired with the non-parametric sequence designer of
Section~\hyperref[sec-joint]{5}, \OracleDiff{} backbones also refold
from a single designed sequence without ProteinMPNN, though less often
than with ProteinMPNN's first sequence
(Fig.~\hyperref[fig-compare]{3}b,~right).

\textbf{Secondary structure, diversity and knots.} Comparing the
template-free baseline with the explicit chain models shows how global
constraints affect secondary structure, novelty, diversity and knots.
Template-free variants retain more \(\beta\)-strand content than the
relaxed template and template mixture, which are predominantly helical
with few strands, and the parametric chain is also more helical than the
template-free variants (Fig.~\hyperref[fig-compare]{3}c); in the
template mixture, this helical skew arises from mode-amplitude
contraction under averaging and can be traded back for strand content
and fold diversity by restoring per-mode amplitudes
(Appendix~\hyperref[app-sampling-setup]{C.1}). Looser global constraints
push both all chains and designable chains farther from the PDB
(Fig.~\hyperref[fig-compare]{3}d): one-pass template-free produces the
most novel chains and matches FrameFlow on pairwise TM-score among
designable chains, whereas refinement and selection raise its designable
share while reducing diversity. Topological knots occur mostly in
one-pass template-free on longer chains
(Fig.~\hyperref[fig-template-free-parts]{A22}b;
Appendix~\hyperref[app-selection]{E.2}); adding half-chain (\(L/2\))
windows cuts knots by about a third across lengths while improving
long-chain designability, refinement removes nearly all remaining knots
without discarding chains, and an explicit chain prior likewise
eliminates most~knots.

Designability alone does not measure how native-like a backbone is. All
sampled models except one-pass template-free exceed the native CATH
domains in pooled best-of-8 designable share
(Fig.~\hyperref[fig-compare]{3}b), because in silico refolding favors
idealized, easily designed backbones over natural proteins that carry
functional irregularities. Native domains deposited after the
ProteinMPNN and ESMFold training cutoffs refold at approximately the
same rate as the native CATH domains in
Fig.~\hyperref[fig-compare]{3}b~(Appendix~\hyperref[app-trained-models]{E.1}).

\textbf{Length dependence.} Performance relative to trained models
depends strongly on chain length (Fig.~\hyperref[fig-compare]{3}b). At
\(L = 50\), almost no model generates new structures because 50-residue
topologies are densely covered by the PDB. At \(L = 100\) and \(150\),
template-free with refinement exceeds both FrameFlow and RFdiffusion in
designable-and-new share, and at \(L = 200\) it still matches FrameFlow
while RFdiffusion pulls ahead. At \(L = 250\), however, template-free
with refinement falls behind both baselines (42\% versus 71\% for
FrameFlow and 75\% for RFdiffusion). Two effects drive this breakdown:
first, designability drops at \(L = 250\) (whereas FrameFlow,
RFdiffusion, and the parametric chain remain near 90\%); second, while
FrameFlow and RFdiffusion continue moving farther from the PDB as chains
lengthen, OracleDiff's novelty levels off past \(L = 150\) and its
template-free variants shift toward simpler, more helical
folds~(Appendix~\hyperref[app-trained-models]{E.1}).

\textbf{Library-size scaling.} Sparse library coverage of long-range
arrangements is the main bottleneck behind this length trend, as the
global arrangement required at longer lengths outgrows what a finite
library can cover (Fig.~\hyperref[fig-denoiser]{1}a, b). To test how
performance scales with library size, we sample with template-free with
refinement using uniform random subsets of 10 to 31,004 CATH S40 domains
(Fig.~\hyperref[fig-compare]{3}e, f). Designability at \(L = 100\)
saturates with a few hundred domains, whereas at \(L = 200\) and \(250\)
both the designable share and the designable-and-new share continue to
improve through the full library without copying training structures
(Appendix~\hyperref[app-fragment-libraries]{E.3}). Compact subsets still
perform well enough to enable fast CPU and in-browser sampling
(Appendices~\hyperref[app-speed]{F.2} and~\hyperref[app-browser]{F.4}).

\section{Controllable generation}\label{sec-applications}

Because \OracleDiff{} denoises by explicit retrieval across separated
local and global scales, it can adapt to conditioned design tasks
directly at inference time without retraining. We demonstrate two forms
of control. First, to scaffold a functional motif, \OracleDiff{}
reweights retrieved chain templates and library fragments by motif
likelihood via Bayes' rule, while the parametric chain can alternatively
condition its chain-level model through guidance or motif training
(Section~\hyperref[sec-motif-scaffolding]{4.1}). Second, a
user-specified topology sketch can directly supply the chain's global
shape, enabling the generation of unseen topologies, custom geometries,
and known folds reconstructed even after their entire fold family is
removed from the library~(Section~\hyperref[sec-sketch]{4.2}).

\subsection*{4.1 Motif scaffolding}\label{sec-motif-scaffolding}
\addcontentsline{toc}{subsection}{4.1 Motif scaffolding}

A functional motif is a small set of residues whose spatial arrangement
supports a function, and motif scaffolding builds a surrounding chain
that preserves this arrangement {[}\hyperref[ref-20]{20}{]}. In
\OracleDiff{}, the kernel estimator treats the target motif
\(\mathbf{m}\) as a second observation of the finished chain and
multiplies each training chain's noise-likelihood weight by its
motif~likelihood,

\[w_j(\mathbf{x}_t, \mathbf{m}) \;\propto\; \underbrace{p(\mathbf{x}_t \mid \mathbf{y}_j)}_{\text{noise likelihood}}\,\underbrace{p(\mathbf{m} \mid \mathbf{y}_j)}_{\text{motif likelihood}},\]

favoring chains compatible with both observations
(Fig.~\hyperref[fig-motif-scaffolding]{4}\begin{paperfigure}[fig-motif-scaffolding]{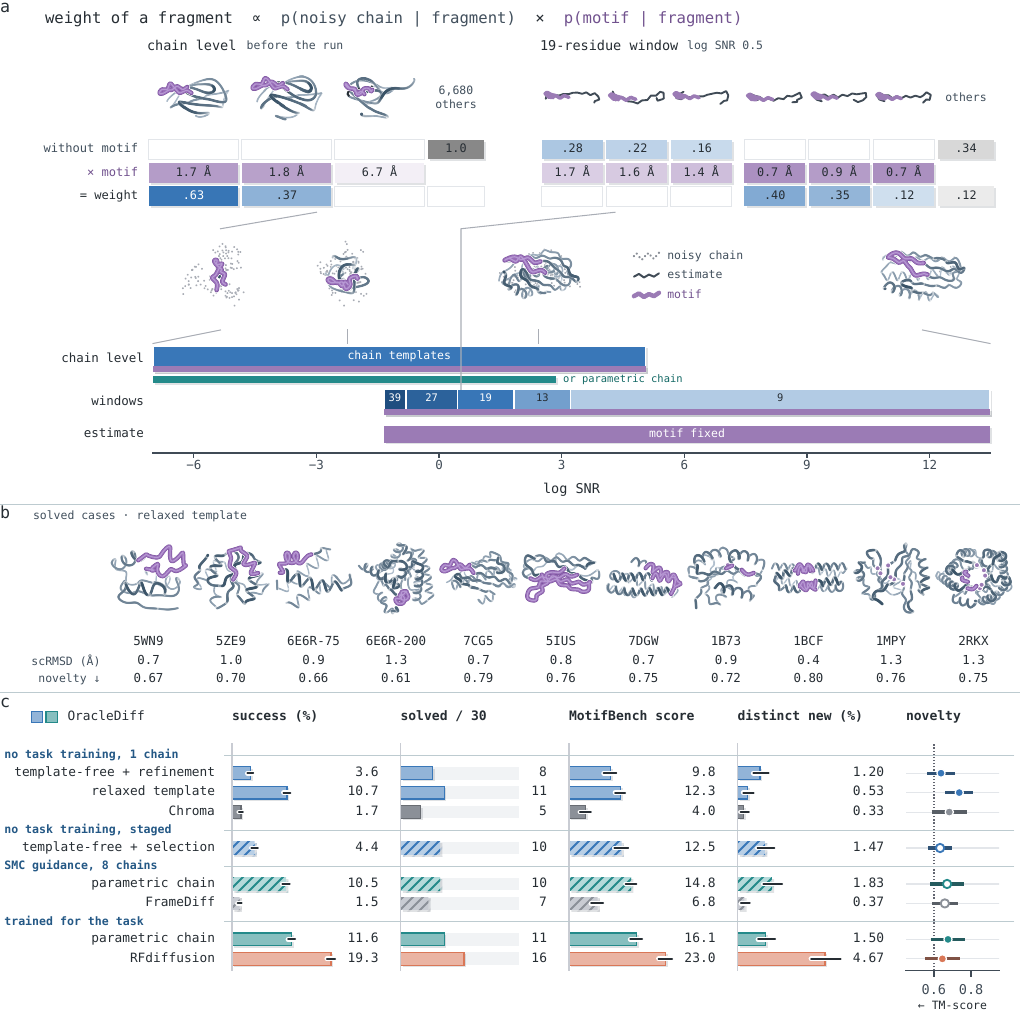}\textbf{Fig.
4. Reweighting library retrieval scaffolds motifs without motif-specific
training.} \textbf{a,} Bayes'-rule motif conditioning in one
relaxed-template run. Tables for chain templates before sampling and
window fragments during sampling show how multiplying unconditioned
weights by motif likelihood favors motif-compatible candidates, followed
by denoising snapshots and the conditioning schedule (purple, motif;
bars show where motif likelihood reweights candidates and where motif
coordinates are clamped). \textbf{b,} Median-novelty success per solved
MotifBench case for the relaxed template, with scRMSD and novelty (max
TM to our training set). \textbf{c,} Comparison across all 30 MotifBench
cases (one draw of 100 designs per case; success requires at least 1 of
8 ProteinMPNN sequences to refold under ESMFold within 2 Å mean CA
distance and 1 Å motif backbone RMSD). Columns show overall success
rate, solved cases, MotifBench score (combining solved cases and
structural diversity), distinct new successes (clustered successes with
max TM below 0.6 to our training set) and novelty (mean and 1 standard
deviation of max TM across successes; dotted, 0.6). Template-free with
refinement returns 1 chain per design; template-free with selection
(separate reference block) selects 1 of 16 chains by unconditional
energies and geometry. Hatched bars and hollow marks indicate
multi-chain methods (8 chains under SMC guidance, or template-free with
selection); whiskers show 95\% intervals over fresh designs. Algorithm,
metrics and protocol appear in Appendices~\hyperref[app-metrics]{C.5},
\hyperref[app-scaffold-algorithm]{G.2}
and~\hyperref[app-scaffold-protocol]{G.3}.\end{paperfigure}a). For the
empirical denoiser over training chains and the specified motif
likelihood, this reweighting gives the exact conditional score by Bayes'
rule (Appendix~\hyperref[app-scaffold-factor]{G.1}). Trained diffusion
models typically rely on sampling-time guidance (optionally with
sequential Monte Carlo, SMC; {[}\hyperref[ref-63]{63},
\hyperref[ref-64]{64}{]}) or motif-conditioned
training~{[}\hyperref[ref-4]{4}{]}.

\textbf{Motif conditioning.} Each chain model incorporates motif
conditioning according to how it represents global shape. In the relaxed
template, each chain template's weight is multiplied by the motif's
likelihood after superposing the motif onto the template at the motif's
position (Appendix~\hyperref[app-scaffold-algorithm]{G.2}). In the
template-free variants, no chain template is retrieved: the motif enters
solely through local tokens and half-chain windows, while refinement
(template-free with refinement) and selection (template-free with
selection) retain their unconditional energies without motif-specific
terms. In the parametric chain, the trained network outputs a single
estimate with no template weights, so we condition it either by guidance
with SMC via the twisted diffusion sampler {[}\hyperref[ref-64]{64}{]}
or by training it with the motif as an input. Once local tokens become
active, all chain models reweight each token's fragments by the motif
likelihood and replace the motif residues in the denoised estimate with
the target motif coordinates at every subsequent~step.

\textbf{Evaluation on MotifBench.} We benchmark \OracleDiff{} on
MotifBench {[}\hyperref[ref-65]{65}{]}, excluding each motif's source
protein and its sequence relatives from the library, and compare against
three baselines grouped by conditioning setup: single-trajectory
conditioning without motif training (Chroma; {[}\hyperref[ref-3]{3}{]}),
SMC guidance with multiple trajectories per design (FrameDiff with
twisted diffusion sampling; {[}\hyperref[ref-66]{66}{]}), and
motif-conditioned training (RFdiffusion;
{[}\hyperref[ref-4]{4}{]};~Appendix~\hyperref[app-scaffold-protocol]{G.3}).

Among methods not trained for motif scaffolding that sample one
trajectory per design, both the relaxed template and template-free with
refinement achieve higher MotifBench scores and solve more cases than
Chroma (Fig.~\hyperref[fig-motif-scaffolding]{4}b, c). Although
template-free with refinement has a lower overall success rate than the
relaxed template, removing chain templates pushes its successes further
from the training set and more than doubles distinct (structurally
clustered) new successes. Adding unconditional selection (template-free
with selection) raises MotifBench score, solved cases and distinct new
successes~further.

Moving to the parametric chain separates inference-time guidance from
motif-conditioned training (Fig.~\hyperref[fig-motif-scaffolding]{4}c).
Under twisted diffusion sampling, the guided parametric chain
outperforms FrameDiff and likewise moves successes further from training
chains than the relaxed template. Training the parametric chain directly
on motif conditioning raises success rate and MotifBench score further,
though it still trails
RFdiffusion~(Appendix~\hyperref[app-scaffold-results]{G.5}).

\subsection*{4.2 Topology sketches}\label{sec-sketch}
\addcontentsline{toc}{subsection}{4.2 Topology sketches}

Whereas the template-based and parametric chain models in
Section~\hyperref[sec-chain-models]{3.2} obtain global shape from
training chains or a network trained on them, \OracleDiff{} can also
take the chain level directly from a user-specified topology sketch.
Because the chain level carries only coarse global geometry, a desired
fold can be specified as an idealized CA trace to reach topologies
absent from the training set. Supplying this trace as the sole chain
template at full strength (\(s = 1\), the chain-template method) sets
only the chain's \(K\) smoothest modes, while the local tokens complete
the backbone as before
(Fig.~\hyperref[fig-sketch]{5}\begin{paperfigure}[fig-sketch]{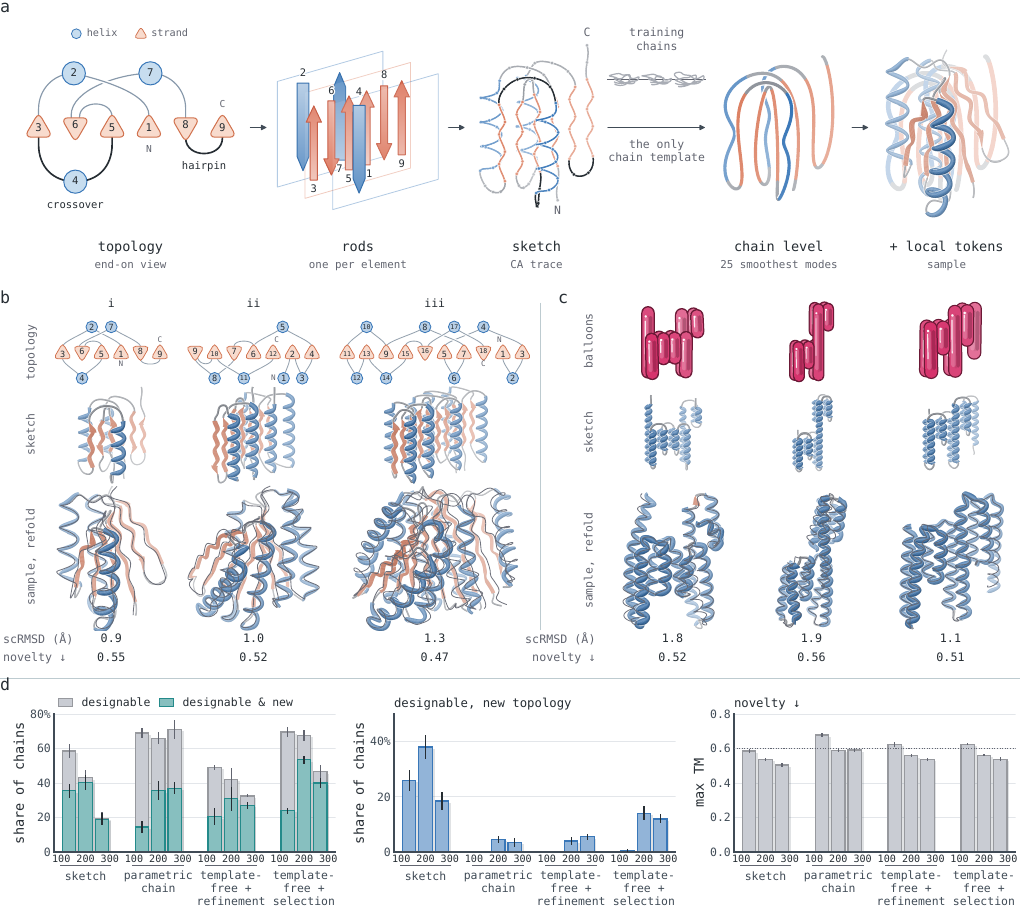}\textbf{Fig.
5. Sketch conditioning produces designable samples with new topologies.}
Designability here uses 1 CA-only ProteinMPNN sequence per chain
(ESMFold scRMSD \(< 2\) Å). \textbf{a,} Sketch construction (illustrated
on sketch i of b): strands (triangles showing direction) and helices
(circles) are placed in layers, built as rods and joined into an
idealized CA trace. \textbf{b,} Three novel \(\alpha/\beta\) sketches:
topology diagram, rod sketch and most novel designable sample.
\textbf{c,} Hand-drawn balloon outlines, their rod sketches and the
designable sample closest to each sketch. Samples in b and c show
refolds (gray), scRMSD and novelty (max TM to training chains).
\textbf{d,} Random sketches (100 per length, 2 chains each) compared
with unconditional parametric chain, template-free with refinement and
template-free with selection (200 chains per model and length) near
\(L = 100, 200\) and \(300\). Panels show designable and
designable-and-new shares (max TM \(< 0.6\); left), designable, new
chains with a new topology (graph edit distance \(> 0.25\); middle), and
mean max TM of designable chains (right; dotted, 0.6); sketch
conditioning yields more designable new topologies at every length at
lower overall designability. Error bars, standard error over sketches
and seeds. Metrics, protocols and extended analyses appear in
Appendices~\hyperref[app-models]{C.4}, \hyperref[app-metrics]{C.5} and
\hyperref[app-sketches]{H} (Fig.~\hyperref[fig-sketch-cutoffs]{A37};
Tables~\hyperref[tbl-sketch-random]{A24}
and~\hyperref[tbl-sketch-hand]{A25}).\end{paperfigure}a); we call the
resulting samples sketch-conditioned
(Appendix~\hyperref[app-sketches-chain-level]{H.1}).

\textbf{Unseen \(\alpha/\beta\) topologies.} To test sketch conditioning
systematically on unseen folds, we generate idealized sketches by
placing helices and strands as rods connected by short loops in layers,
with strands forming a sheet and helices packing on adjacent layers
(Fig.~\hyperref[fig-sketch]{5}a). As an illustration, we sample random
single-sheet \(\alpha/\beta\) topologies
{[}\hyperref[ref-67]{67}--\hyperref[ref-70]{70}{]} near \(L = 100, 200\)
and \(300\), varying strand and helix counts, strand order and
connectivity. We retain sketches whose topology is distinct from all
training chains (by graph edit distance; {[}\hyperref[ref-71]{71}{]}),
whose adjacent elements match library fragments, and that avoid
\(\beta\)-arches (direct loops between non-adjacent strands), which
reduce
designability~(Appendix~\hyperref[app-sketches-single-sheet]{H.2}).

Conditioned on these random sketches, \OracleDiff{} generates designable
backbones with new topologies across all three lengths
(Fig.~\hyperref[fig-sketch]{5}b, d). Nearly every sample follows its
sketch, and across lengths the designable samples are more novel against
the training set than those from the unconditional parametric chain and
template-free with refinement
(Appendix~\hyperref[app-sketches-single-sheet]{H.2}). Compared with
random sketches, unconditional template-free with selection matches or
exceeds sketch conditioning in designable, new samples near \(L = 200\)
and \(300\), yet the unconditional models still produce mostly known
topologies; sketch conditioning yields more designable samples with new
topologies at every length, though overall designability is lower than
the strongest unconditional models and drops near \(L = 300\)
(Fig.~\hyperref[fig-sketch]{5}d).

\textbf{Custom shapes and leave-fold-out reconstruction.} Topology
sketches can also specify arbitrary hand-drawn shapes or test whether
known folds can be reconstructed after being removed from the library.
Arranging the same secondary-structure rods into hand-drawn outlines of
a dog, a giraffe and an elephant yields designable samples
(Fig.~\hyperref[fig-sketch]{5}c). In leave-fold-out experiments, where
all training chains of a known fold and its close structural neighbors
are removed from the library, a sketch can also reconstruct that fold
from the remaining library fragments, though success depends strongly on
the fold (Appendix~\hyperref[app-sketches-fold-left-out]{H.4}). Helical
and \(\alpha/\beta\) folds reconstruct reliably because their local
packing motifs recur widely across unrelated folds, whereas excluding an
all-\(\beta\) immunoglobulin-like fold removes most two-sheet
\(\beta\)-sandwiches from the library and deprives the sampler of
sandwich-specific strand, loop and inter-sheet packing fragments.
Leave-fold-out reconstruction thus measures a fold's structural
innovation: how far it can be assembled by recombining existing local
motifs versus requiring fold-specific local~elements.

\section{Non-parametric joint models}\label{sec-joint}

Designing a complete protein requires a backbone \(\mathbf{x}\) together
with a sequence \(\mathbf{s}\) and side chains \(\boldsymbol{\chi}\),
whose joint distribution factorizes into the backbone distribution and
the conditional distribution of sequence and side~chains:

\[p(\mathbf{x}, \mathbf{s}, \boldsymbol{\chi}) = \underbrace{p(\mathbf{x})}_{\text{backbone}}\, \underbrace{p(\mathbf{s}, \boldsymbol{\chi} \mid \mathbf{x})}_{\text{sequence \& side chains}}.\]

A factorized method samples these two distributions sequentially
(generating a backbone first, then designing its sequence and side
chains; {[}\hyperref[ref-3]{3}{]}), whereas an all-atom method generates
all three together, in atomic coordinates {[}\hyperref[ref-9]{9},
\hyperref[ref-10]{10}{]} or partly in a latent space
{[}\hyperref[ref-11]{11}{]}. Because OracleDiff's fragments come from
real proteins and library residues carry their amino acid types and
side-chain conformations, the same library used to construct the
backbone models supports both non-parametric approaches
(Fig.~\hyperref[fig-joint]{6}\begin{paperfigure}[fig-joint]{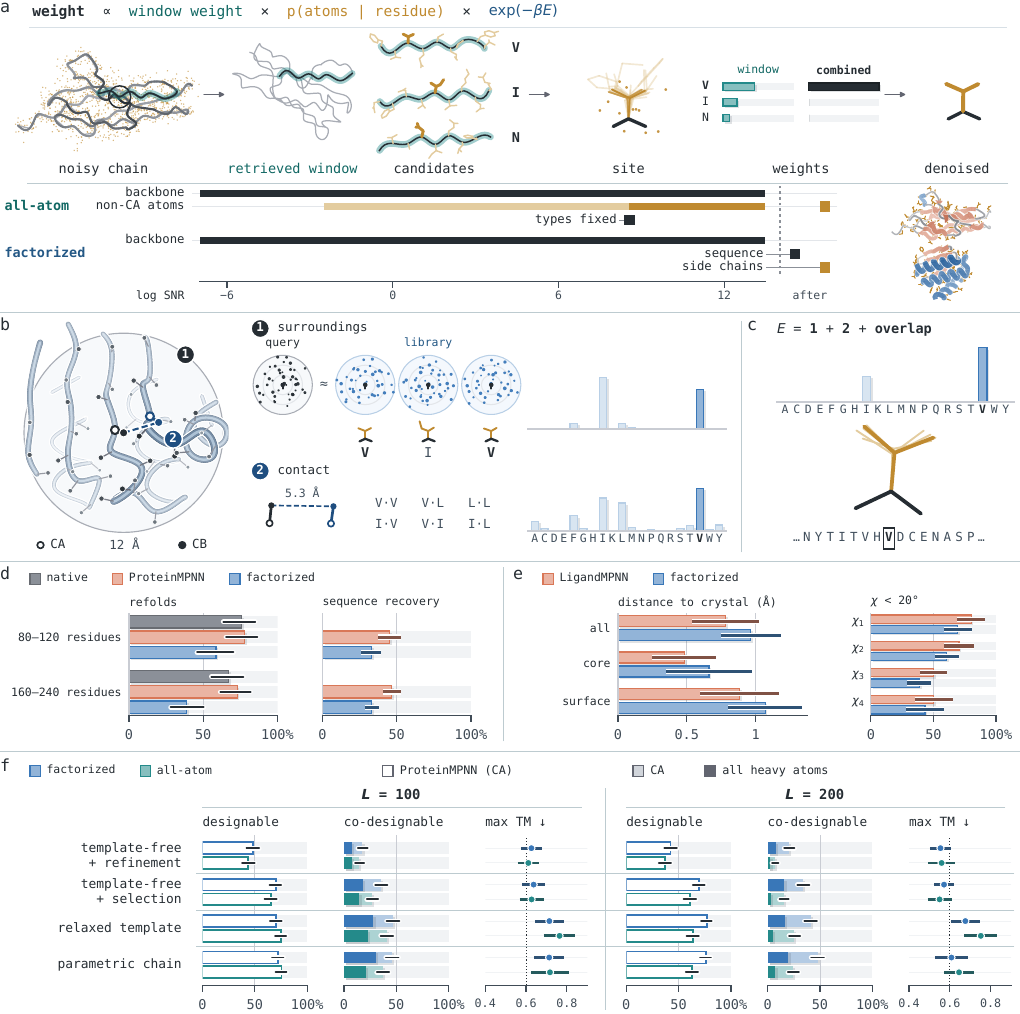}\textbf{Fig.
6. The same fragment library supports training-free sequence design,
side-chain packing, and joint all-atom generation.} \textbf{a,} Joint
all-atom versus factorized design. Top: one all-atom step at the circled
residue, where a retrieved window supplies candidate residues weighted
by window weight, non-CA likelihood and the sequence-energy prior
\(\exp(-\beta E_{\mathrm{seq}})\). Bottom: noise schedules along log
SNR. All-atom diffusion lags non-CA atoms behind the backbone (pale
before joint residue commitment at the dark tick, solid gold after)
before a low-temperature side-chain pass, whereas the factorized
approach finishes the backbone first. \textbf{b, c,} Factorized scoring
at one buried position of the design in a: counts of similar local
surroundings (1) and orientation-binned contacts (2) combine with a
steric overlap penalty into amino acid weights and candidate side chains
(bold, retained). \textbf{d,} Fixed-backbone sequence design on held-out
natives (80--120 and 160--240 residues): ESMFold refolding within 2 Å CA
RMSD (left) and native sequence recovery (right). \textbf{e,}
Fixed-backbone side-chain packing on 99 CASP targets with native
sequences: heavy-atom RMSD to crystal (left) and fraction of
\(\chi_1\)--\(\chi_4\) angles within 20° (right). \textbf{f,} Factorized
versus joint all-atom designs across four chain models at \(L = 100\)
and \(L = 200\) (256 chains per row). Columns show 1-sequence CA-only
ProteinMPNN backbone designability (hollow), co-designability of the
design's own sequence within 2 Å CA (light) and all-heavy-atom (dark)
RMSD, and novelty (mean max TM to the training set over co-designable
designs; dotted, 0.6); both approaches yield co-designable structures
across all four chain models, with the factorized approach leading at
\(L = 200\). Thin lines, 95\% intervals; bands, 1 standard deviation
across proteins (d, e) or co-designable designs (f). Details and full
values appear in Appendices~\hyperref[app-metrics]{C.5} and
\hyperref[app-joint]{I} (Tables~\hyperref[tbl-joint-values-natives]{A28}
and~\hyperref[tbl-joint-values-designs]{A29}).\end{paperfigure}a--c).
The factorized approach uses a simple statistical potential built from
library residue-type counts (cf.~{[}\hyperref[ref-23]{23},
\hyperref[ref-24]{24}{]}), though a diffusion model for
\(p(\mathbf{s}, \boldsymbol{\chi} \mid \mathbf{x})\) is also~possible.

\textbf{Factorized design.} For a fixed backbone, the tokens shift from
multi-residue fragments to single residues and the contacts between
them, because a site's local 3D neighborhood strongly constrains which
amino acids and side-chain conformations can pack there. To capture each
site's local environment, such as its burial and surrounding backbone
geometry, we summarize the residue with a geometric descriptor, retrieve
the nearest library residues in descriptor space without structural
superposition, and tally their amino acid types. For contacting pairs,
the relative geometry between the two sites indexes into a precomputed
library table of residue-type pair counts, capturing which amino acids
commonly pack together across that contact
(Fig.~\hyperref[fig-joint]{6}b). A product of experts combines these
local preferences with a steric overlap penalty (to prevent atomic
clashes) and a composition offset (a composition-dependent reference
state that keeps amino acid frequencies realistic;
Fig.~\hyperref[fig-joint]{6}c), and simulated annealing then samples
sequences and library side chains from the resulting energy
(Appendices~\hyperref[app-joint-energy]{I.1}
and~\hyperref[app-joint-sampling]{I.2}).

We evaluate fixed-backbone sequence design against ProteinMPNN
{[}\hyperref[ref-7]{7}{]} on native backbones in two length ranges
(80--120 and 160--240 residues) held out from ProteinMPNN's training set
(Fig.~\hyperref[fig-joint]{6}d). Across both length ranges, simple local
library counts recover roughly a third of native residues, well below
ProteinMPNN, yet still yield sequences that refold on more than half of
shorter backbones and over a third of longer ones. Although these
designed sequences refold less often than ProteinMPNN and native
sequences, especially on longer chains where non-local coupling matters
more, they show how much of sequence compatibility comes directly from
local structural environments and that refoldable designs do not require
high recovery of the native sequence. Ablations show that the
single-residue surroundings term is essential for backbone refolding,
while pairwise contacts, the steric overlap penalty and the composition
offset respectively improve generated-backbone refolding, all-atom
refolding and amino acid composition
(Appendix~\hyperref[app-joint-parts]{I.5}). For side-chain packing on
CASP crystal backbones
{[}\hyperref[ref-72]{72}--\hyperref[ref-74]{74}{]}, retrieving library
side chains under the same energy trails LigandMPNN
{[}\hyperref[ref-75]{75}{]}, yet still places buried core heavy atoms
close to the crystal structure without any trained
weights~(Fig.~\hyperref[fig-joint]{6}e).

\textbf{All-atom joint diffusion.} Rather than completing the backbone
first, the all-atom approach generates backbone, sequence and side
chains together through joint diffusion (Fig.~\hyperref[fig-joint]{6}a).
Because each retrieved backbone fragment already carries all its atoms,
every position automatically receives all-atom candidate library
residues at each step. Joint sampling faces two constraints: side chains
cannot pack before the local backbone takes shape, and short backbone
windows do not capture burial or long-range contacts on their own.
Accordingly, non-CA atoms follow a delayed noise schedule so they take
shape only after the local backbone starts to settle; increasing this
delay moves the process continuously toward the factorized limit, in
which the backbone is completed first. Replacing correlated diffusion
{[}\hyperref[ref-3]{3}{]} with independent isotropic noise across all
atoms allows the noise likelihood to factorize per atom so each residue
can be weighted
independently~(Appendix~\hyperref[app-joint-all-atom]{I.3}).

Sampling proceeds in three stages (Fig.~\hyperref[fig-joint]{6}a).
First, during joint diffusion, CA atoms follow the backbone denoiser
while non-CA atoms are denoised toward the same retrieved library
residues, reweighted by how well each candidate fits both the noisy
side-chain atoms and the factorized sequence energy. Second, once the
backbone and approximate side-chain densities have formed (dark tick in
Fig.~\hyperref[fig-joint]{6}a), annealed Gibbs sampling commits a
discrete amino acid identity at every position jointly from those
side-chain likelihoods, the factorized energy, and burial-class
composition matching. Third, the remaining diffusion steps and a short,
low-temperature side-chain pass with a backbone-dependent rotamer prior
finish the side-chain conformations on the settled~backbone.

\textbf{Evaluating all-atom designs.} We compare the factorized and
joint all-atom approaches across four chain-model settings
(template-free with refinement, template-free with selection, the
relaxed template and the parametric chain) at 100 and 200 residues
(Section~\hyperref[sec-chain-models]{3.2}), measuring whether each
design's own sequence refolds to the designed backbone and all-atom
structure (co-designability; Fig.~\hyperref[fig-joint]{6}f). Every
setting, including fully non-parametric combinations with no trained
weights and no chain templates, yields co-designable backbones and
all-atom structures, with different tradeoffs across chain length and
secondary structure. At 100 residues, all-atom diffusion narrows the gap
to the factorized approach on co-designability, matching or slightly
exceeding it on all-atom co-designability for template-free with
refinement; it also yields slightly higher ProteinMPNN backbone
designability and substantially more \(\beta\)-strand content on the
relaxed template and parametric chain
(Appendix~\hyperref[app-joint-protocol]{I.4}). Ablations confirm that
both the energy prior and the schedule lag are essential for
co-designability (Appendix~\hyperref[app-joint-parts]{I.5}). At 200
residues, the factorized approach holds a much wider lead in
co-designability across every chain model, suggesting substantial room
to improve the joint all-atom model on longer chains. Across both
lengths, template-free backbones lie furthest from the training set
while template-free with selection raises both backbone designability
and co-designability. Across every setting, however, ProteinMPNN
sequences still refold these backbones more often than either
non-parametric sequence~model.

\section{Interpretable likelihoods}\label{sec-likelihood}

Because a diffusion denoiser measures how accurately it can reconstruct
a structure after adding noise, its denoising error also defines an
approximate likelihood: structures compatible with the model are easy to
reconstruct across noise levels, whereas strained or unfamiliar ones
incur higher error. With \(\mathbf{x}_\lambda\) the sample noised to log
SNR \(\lambda = -2\ln(\sigma/\alpha)\), integrating the denoiser's error
in the noise metric up to a high cutoff \(\lambda_1\) approximates the
likelihood (giving the cross-entropy of the model marginal at
\(\lambda_1\), exact for the Bayes-optimal denoiser up to an
\(\mathbf{x}\)-independent constant;
{[}\hyperref[ref-76]{76}--\hyperref[ref-78]{78}{]};~Appendix~\hyperref[app-likelihood]{J.1}):

\[p(\mathbf{x}) \;\approx\; \frac{1}{Z}\exp\Big(-\tfrac12\int_{-\infty}^{\lambda_1} e^{\lambda}\; \mathbb{E}_{\mathbf{z}}\big\|\mathbf{x} - \hat{\mathbf{x}}_0(\mathbf{x}_\lambda)\big\|^2_{\boldsymbol{\Sigma}^{-1}}\, d\lambda\Big).\]

This log likelihood decomposes additively over coordinates and noise
scales {[}\hyperref[ref-79]{79}{]}. In \OracleDiff{}, evaluating a
single token's smoothed log density at a cutoff noise level
\(\lambda_1\) does not require integrating over \(\lambda\): each token
denoiser is an explicit Gaussian mixture over its library fragments, so
its log marginal density at fixed low noise is given in closed form by
the log normalizer of its retrieval weights, which we call token-level
library evidence \(e_k\) (Appendix~\hyperref[app-likelihood]{J.1}).
Combining this library evidence across overlapping token scales yields
an unnormalized backbone energy \(E_{\mathrm{bb}}\) (mirroring the
merged denoiser's product of experts), and pairing it with
Section~\hyperref[sec-joint]{5}'s library-count sequence energy
\(E_{\mathrm{seq}}\) provides scoring energies for both factors of
\(p(\mathbf{x}, \mathbf{s}) = p(\mathbf{x})\,p(\mathbf{s} \mid \mathbf{x})\)
(Appendix~\hyperref[app-joint-energy]{I.1}).

Because both energies are computed directly from retrieved library
fragments and residues (Figs.~\hyperref[fig-motifs]{2}a and
\hyperref[fig-joint]{6}b, c), scoring is inspectable and editable at
query time. Evaluating them on structural decoys and point mutations
separates the scales that carry signal: local residue environments
transfer across unrelated folds, whereas long-range backbone geometry
depends on same-fold matches. Since the reference library is an explicit
input rather than frozen weights, editing or swapping it adapts the same
energy without retraining. Contrasting libraries with and without
same-fold relatives isolates conserved catalytic sites, and swapping
soluble domains for transmembrane chains flips surface amino acid
preferences (additional analyses of conformational transitions and
partner interfaces appear
in~Appendix~\hyperref[app-conformational-paths]{J.5}).

\textbf{Structural decoy ranking.} First, we probe the joint energy by
ranking Rosetta-generated decoy backbones for a fixed sequence
({[}\hyperref[ref-80]{80}{]}; split of {[}\hyperref[ref-81]{81}{]}),
measuring Spearman rank correlation with decoy TM-score to the native
after excluding \(\ge 40\%\) sequence-identity relatives from the
library
(Fig.~\hyperref[fig-decoys-mutants]{7}\begin{paperfigure}[fig-decoys-mutants]{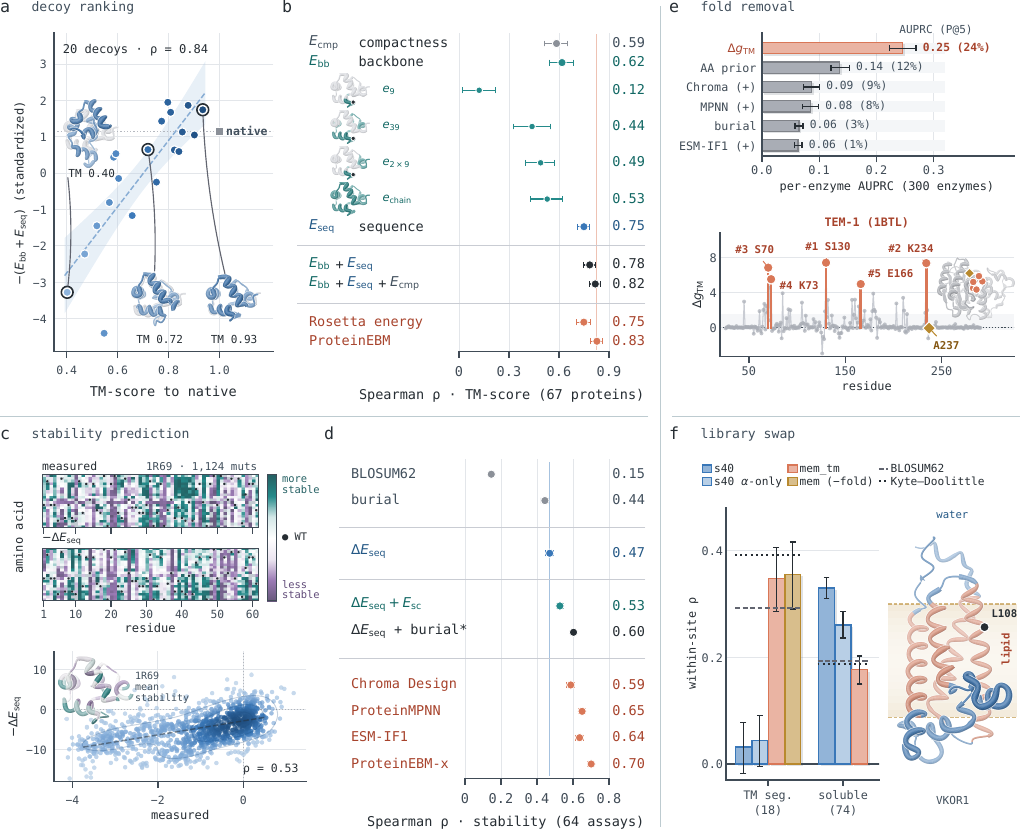}\textbf{Fig.
7. Library-derived energies rank structural decoys, predict mutational
stability and respond to query-time library edits.} Libraries exclude
\(\ge 40\%\) sequence-identity relatives throughout. \textbf{a,} 20
decoy backbones for one sequence plotted by TM-score to native (gray
square) versus standardized \(-(E_{\mathrm{bb}} + E_{\mathrm{seq}})\),
with three decoys (blue) superposed on the native (gray). \textbf{b,}
Mean Spearman rank correlation with decoy TM-score across 67 test
proteins for compactness (\(E_{\mathrm{cmp}}\)), backbone energy
(\(E_{\mathrm{bb}}\)), individual token scales (\(e_9, e_{39}\) windows;
\(e_{2\times 9}\) edges; \(e_{\mathrm{chain}}\) chain; examples at
left), sequence energy (\(E_{\mathrm{seq}}\)), their combinations, and
published Rosetta and ProteinEBM scores; structural signal grows with
token scale, and combining \(E_{\mathrm{bb}}\), \(E_{\mathrm{seq}}\) and
\(E_{\mathrm{cmp}}\) approaches Rosetta and ProteinEBM. \textbf{c,}
Measured stability (top) and predicted \(-\Delta E_{\mathrm{seq}}\)
(bottom) across 1,124 single substitutions in 1R69 (the protein of a),
ranked from destabilizing (purple) to stabilizing (teal; black dots,
wild type; gray, missing), with scatter plot and per-residue mean
stability mapped onto 1R69 below. \textbf{d,} Mean Spearman correlation
with measured stability across the 64 Tsuboyama stability assays in
ProteinGym. \OracleDiff{} energies---\(-\Delta E_{\mathrm{seq}}\), its
raw sum with default-weight side-chain contact energy
(\(-(\Delta E_{\mathrm{seq}} + \Delta E_{\mathrm{sc}})\), teal; reads
neighbor side-chain atoms) and its post-hoc equal-weight sum with burial
(\(-\Delta E_{\mathrm{seq}}\) + burial*, not applied to baselines)---are
compared with BLOSUM62 {[}\hyperref[ref-89]{89}{]}, burial, Chroma
Design (clean-backbone Potts model), ProteinMPNN, ESM-IF1 and published
ProteinEBM-x scores. \textbf{e,} Fold-specific conservation contrast
(\(\Delta g_{\mathrm{TM}} = g_{\mathrm{seqid}<40\%} - g_{\mathrm{TM}<0.5}\))
across 300 M-CSA enzymes. Top: per-enzyme AUPRC (top-5 precision in
parentheses; base rate 1.7\%) for \(\Delta g_{\mathrm{TM}}\)
(terracotta) versus the leave-one-out amino-acid prior, 10 Å burial and
same-sign (\(+\ln p\)) inverse-folding models. Bottom: upper-tail
example along TEM-1 \(\beta\)-lactamase (1BTL; 1 of 4 enzymes with 5 of
5 catalytic sites in the top 5, whereas 101 of 300 have 0), ranking all
5 side-chain catalytic residues \#1--\#5 while leaving the
backbone-amide oxyanion hole (A237, diamond) near zero, with 3D
active-site inset. \textbf{f,} Zero-retraining swap between soluble
(s40) and transmembrane (mem\_tm) libraries. Left: mean within-site
Spearman across 18 of 22 transmembrane-segment assays and 74 soluble
controls for s40, a size-matched \(\alpha\)-helical soluble control (s40
\(\alpha\)-only), mem\_tm and fold-removed mem (−fold), alongside
BLOSUM62 (dashed) and Kyte--Doolittle hydrophobicity (dotted); swapping
to the transmembrane library lifts accuracy inside transmembrane
segments while lowering it on soluble controls. Right: VKOR1 oriented
across the bilayer (transmembrane helices terracotta, loops blue,
lipid-facing L108 marked). Error bars show 95\% bootstrap intervals.
Definitions and protocols appear in
Appendices~\hyperref[app-likelihood]{J.1}--\hyperref[app-membrane-surgery]{J.4}.\end{paperfigure}a,
b). Here \(E_{\mathrm{bb}} = -\sum_k \omega_k e_k\) combines library
evidence across windows, edges and chains at fixed low noise levels
(with scale weights \(\omega_k\) fitted on validation decoys), and
\(E_{\mathrm{seq}}\) uses the two count-based terms of
Section~\hyperref[sec-joint]{5}. Structural signal grows with token
scale: 9-residue windows barely distinguish global folds on their own,
whereas 39-residue windows, contact edges and chain tokens rank decoys
progressively better (Fig.~\hyperref[fig-decoys-mutants]{7}b); combining
\(E_{\mathrm{bb}}\), \(E_{\mathrm{seq}}\) and compactness (radius of
gyration) yields rankings competitive with Rosetta
{[}\hyperref[ref-82]{82}{]} and ProteinEBM {[}\hyperref[ref-81]{81}{]}.
Because \(E_{\mathrm{seq}}\) is an unnormalized energy whose normalizing
constant varies from backbone to backbone, summing \(E_{\mathrm{bb}}\)
and \(E_{\mathrm{seq}}\) yields an approximate joint score rather than
an exact posterior \(p(\mathbf{x} \mid \mathbf{s})\). Just as long
tokens lock onto single training folds at low noise during generation
(Section~\hyperref[sec-oracle-diffusion]{2}), \(E_{\mathrm{bb}}\) draws
its strongest signal from long tokens and chains concentrated on a few
matching folds. Under fold removal (excluding library domains with
TM-score \(\ge 0.5\) or the same CATH topology as the query),
\(E_{\mathrm{bb}}\) drops sharply and no longer improves on
\(E_{\mathrm{seq}}\) plus compactness (protocol, fold-removal results
and out-of-distribution CASP15 analysis
in~Appendix~\hyperref[app-decoys-mutants]{J.2}).

\textbf{Mutational stability.} Holding the backbone fixed to score
single-point mutations instead isolates \(E_{\mathrm{seq}}\)
(Fig.~\hyperref[fig-decoys-mutants]{7}c, d). Across the 64
single-substitution stability assays of Tsuboyama et
al.~{[}\hyperref[ref-83]{83}{]} in ProteinGym
{[}\hyperref[ref-84]{84}{]}, we evaluate the change in
\(E_{\mathrm{seq}}\) between mutant and wild-type sequences by Spearman
rank correlation with measured stability, again excluding \(\ge 40\%\)
sequence-identity relatives. This energy change reflects relative
weighted counts of the mutant and wild-type amino acids in similar
structural environments and contact pairs. In contrast to
\(E_{\mathrm{bb}}\), because each site aggregates hundreds of local
environments across unrelated proteins rather than a single matching
fold, \(E_{\mathrm{seq}}\) alone ranks amino acid preferences within a
site nearly as accurately as ProteinMPNN {[}\hyperref[ref-7]{7}{]} and
ESM-IF1 {[}\hyperref[ref-8]{8}{]}, slightly above Chroma Design
{[}\hyperref[ref-3]{3}{]}, and retains that accuracy under fold removal,
though it ranks differences between sites less accurately. Adding
OracleDiff's side-chain clash and contact energy \(E_{\mathrm{sc}}\)
with its default side-chain packing weights raises stability correlation
without fitting; unlike the backbone-only baselines, \(E_{\mathrm{sc}}\)
reads neighbor side-chain coordinates
(Fig.~\hyperref[fig-decoys-mutants]{7}d). Alternatively, a post-hoc
equal-weight sum of \(\Delta E_{\mathrm{seq}}\) with an external
residue-burial feature (not applied to baselines) matches Chroma Design
and approaches ProteinMPNN and ESM-IF1 while remaining below
ProteinEBM-x. Protocol details, fold-removal controls, alternative
energy weights, crystal stability, antisymmetry, SKEMPI v2
{[}\hyperref[ref-85]{85}{]} binding and the full 217-assay ProteinGym
breakdown appear in~Appendix~\hyperref[app-sidechain-ddg]{J.3}.

\textbf{Catalytic-site enrichment.} Because generic packing preferences
survive when the query's fold is removed, comparing OracleDiff's
sequence energy with and without same-fold relatives in the library
separates functional conservation from core stability
(Fig.~\hyperref[fig-decoys-mutants]{7}e). Standard inverse-folding
models assign their highest wild-type likelihoods to tightly packed,
buried hydrophobic core residues; when ranking positions to locate
conserved sites, that generic core-packing signal can swamp functionally
conserved catalytic residues, which often sit in polar or partially
exposed active-site pockets. We evaluate OracleDiff's single-residue
surroundings term \(g\) (Section~\hyperref[sec-joint]{5};
Appendix~\hyperref[app-joint-energy]{I.1}) for each position's wild-type
amino acid twice: once with sequence relatives excluded (\(\ge 40\%\)
identity), and again after also excluding the top retrieved structural
relatives (TM-score \(\ge 0.5\), up to 450 alignments; full
CATH-topology removal behaves similarly). Generic core residues receive
similar support from unrelated folds in both passes, whereas catalytic
residues draw extra support specifically from remote structural
relatives sharing the same fold. Their difference,
\(\Delta g_{\mathrm{TM}} = g_{\mathrm{seqid}<40\%} - g_{\mathrm{TM}<0.5}\),
therefore subtracts out cross-fold core packing and isolates
fold-specific structural conservation. Across 300 non-redundant M-CSA
enzymes {[}\hyperref[ref-86]{86}{]}, ranking residues by
\(\Delta g_{\mathrm{TM}}\) enriches catalytic active sites in area under
the precision--recall curve (AUPRC) above a structure-free amino-acid
prior (ranking positions solely by each amino acid type's catalytic
frequency across the other enzymes) and above inverse-folding baselines
that rank each position by the model's log probability of its native
wild-type amino acid (\(+\ln p\)), though we do not compare against
multiple-sequence-alignment conservation baselines (post-hoc formulation
and controls in~Appendix~\hyperref[app-membrane-surgery]{J.4}).

\textbf{Environment library swap.} Replacing the reference library
adapts \OracleDiff{} to a different physical environment without
retraining (Fig.~\hyperref[fig-decoys-mutants]{7}f). Soluble proteins
bury hydrophobic residues and expose polar ones to water, whereas
transmembrane segments invert that preference on lipid-facing surfaces,
so a soluble library ranks transmembrane substitutions poorly. Swapping
the soluble domain library for non-redundant transmembrane chains from
PDBTM {[}\hyperref[ref-87]{87}{]} flips those surface preferences across
96 ProteinGym assays, raising within-site accuracy inside transmembrane
segments while accuracy on soluble controls drops. This separation holds
under size-matched \(\alpha\)-helical and fold-removal controls, showing
zero-retraining sensitivity to the library's physical environment,
although it does not outperform a structure-free hydrophobicity scale
(Kyte--Doolittle; {[}\hyperref[ref-88]{88}{]}) or the 20-amino-acid
log-frequency ratio between the two libraries inside transmembrane
segments~(Appendix~\hyperref[app-membrane-surgery]{J.4}).

\section{Related work}\label{sec-related-work}

Fragment-based protein design predates diffusion models, but used
discrete search rather than generative denoising. Fragment-assembly
methods such as Rosetta predicted and designed structures by
stochastically combining short fragments {[}\hyperref[ref-25]{25},
\hyperref[ref-27]{27}, \hyperref[ref-90]{90}{]}, while related work used
fragments as associative memories in folding energies
{[}\hyperref[ref-91]{91}{]}, recombined larger substructures
{[}\hyperref[ref-92]{92}{]}, guided backbones with layered topology
sketches {[}\hyperref[ref-68]{68}{]} and grafted functional motifs onto
known scaffolds {[}\hyperref[ref-93]{93}, \hyperref[ref-94]{94}{]}.
Compact local alphabets {[}\hyperref[ref-26]{26},
\hyperref[ref-55]{55}{]} and recurring tertiary motifs
{[}\hyperref[ref-28]{28}, \hyperref[ref-29]{29}{]} capture much of known
structural space. \OracleDiff{} adopts that tertiary-motif
representation and geometric search for its neighborhood tokens
(Section~\hyperref[sec-motifs]{3.1}), but replaces discrete fragment
insertion and refinement under a fitted energy function
{[}\hyperref[ref-80]{80}, \hyperref[ref-82]{82}{]} with a reverse SDE
under correlated diffusion {[}\hyperref[ref-3]{3}{]}: the noise level
sets kernel bandwidth and active token scale directly, yielding fast
sampling, direct conditioning and approximate likelihoods. For sequence
design, OracleDiff's factorized energy (Section~\hyperref[sec-joint]{5})
builds on statistical potentials {[}\hyperref[ref-23]{23}{]}, 3D
profiles {[}\hyperref[ref-24]{24}{]} and tertiary-motif design energies
{[}\hyperref[ref-30]{30}{]}, estimating counts via nearest-neighbor
retrieval in local-frame atomic descriptors and orientation-binned
contact tables rather than discrete environment classes or motif~search.

In contrast to fragment-based approaches, modern de novo protein design
relies primarily on trained deep generative models. Diffusion and
flow-matching architectures generate protein backbones in 3D via
\(\mathrm{SE}(3)\) residue frames {[}\hyperref[ref-4]{4},
\hyperref[ref-5]{5}, \hyperref[ref-66]{66}, \hyperref[ref-95]{95}{]},
correlated backbone coordinates {[}\hyperref[ref-3]{3}{]} or independent
residue coordinates {[}\hyperref[ref-61]{61}, \hyperref[ref-96]{96}{]},
while all-atom diffusion and flow-matching models generate backbones,
sequences and side chains jointly in explicit atomic coordinates or
partially latent spaces {[}\hyperref[ref-9]{9}--\hyperref[ref-11]{11},
\hyperref[ref-97]{97}--\hyperref[ref-99]{99}{]}. For fixed-backbone
sequence design, deep-learning inverse-folding models
{[}\hyperref[ref-6]{6}--\hyperref[ref-8]{8}, \hyperref[ref-75]{75},
\hyperref[ref-100]{100}{]} have largely replaced classical energy-based
design tools such as Rosetta, and deep-learning motif scaffolding has
progressed from backbone inpainting and conditioned diffusion to
atom-level active-site design {[}\hyperref[ref-4]{4},
\hyperref[ref-20]{20}, \hyperref[ref-101]{101}{]}. \OracleDiff{} tests
how much of this backbone, motif-scaffolding, and all-atom generation
can be achieved directly by non-parametric retrieval over
known~structures.

Outside proteins, closed-form denoisers have been used both to analyze
trained diffusion models and to build training-free generators.
Theoretical analyses explain how trained networks generalize beyond the
empirical denoiser {[}\hyperref[ref-39]{39}, \hyperref[ref-40]{40},
\hyperref[ref-42]{42}--\hyperref[ref-44]{44}, \hyperref[ref-102]{102},
\hyperref[ref-103]{103}{]}. Following this line of work, local
closed-form patch denoisers reproduce much of what image diffusion
networks (including early-training attention networks and diffusion
transformers) generate
{[}\hyperref[ref-45]{45}--\hyperref[ref-48]{48}{]}, and empirical
denoisers can also aid network training {[}\hyperref[ref-104]{104}{]};
in particular, information-restricted Bayesian denoisers generalize
while the observation carries less mutual information than the log
dataset size, placing optimal local denoising along a noise-dependent
critical scale {[}\hyperref[ref-48]{48}{]}. Related to classical
non-parametric patch synthesis and denoising {[}\hyperref[ref-105]{105},
\hyperref[ref-106]{106}{]} and kernel gradient flows
{[}\hyperref[ref-107]{107}{]}, recent training-free image and
small-molecule generators operate directly on data via smoothed or local
denoisers, kernel smoothers, kernel flows and linear systems in
stochastic interpolants ({[}\hyperref[ref-41]{41},
\hyperref[ref-108]{108}--\hyperref[ref-112]{112}{]}; see also
{[}\hyperref[ref-113]{113}{]}), whereas retrieval elsewhere typically
augments a trained generator
{[}\hyperref[ref-114]{114}--\hyperref[ref-116]{116}{]}. \OracleDiff{}
brings local closed-form denoising, compositional diffusion and
overlapping-estimate merging
{[}\hyperref[ref-117]{117}--\hyperref[ref-119]{119}{]} to 3D proteins.
Without a fixed pixel grid where the denoising loss decouples across
pixels, and with long-range structural constraints, 3D chains raise
additional challenges in rotation-invariant matching, 3D consensus
merging and global fold
coherence~(Section~\hyperref[sec-denoising-choices]{3}).

Within protein design, recent work instead pairs retrieval with a
trained generator or uses it as a control. Trained diffusion models
condition on retrieved structures as context for antibody sequence
design and binder design {[}\hyperref[ref-120]{120},
\hyperref[ref-121]{121}{]}. Xu et al.~{[}\hyperref[ref-122]{122}{]}
calibrate novelty metrics against backbones assembled from unmodified
retrieved domains, using assembly as a control rather than a
design~method.

\section{Discussion}\label{sec-discussion}

\OracleDiff{} shows that much of protein backbone generation requires no
learned parameters. Up to roughly 200 residues, training-free retrieval
over local fragments matches trained diffusion models such as FrameFlow
and RFdiffusion in designable-and-new share, and supports motif
scaffolding and novel-topology sketching without retraining
(Sections~\hyperref[sec-chain-models]{3.2} and
\hyperref[sec-applications]{4}). Explicit retrieval works this well
because protein structure is locally modular: unlike natural images,
whose patches vary freely in viewpoint, scale, lighting, and object
identity, folded proteins assemble from a compact, densely recurring
alphabet of local motifs linked by transferable 3D packing rules
(Section~\hyperref[sec-oracle-diffusion]{2}). Recombining known local
fragments therefore supplies much of the geometric constraint needed for
valid, novel~backbones.

These results also indicate where trained models still help most:
coordinating long-range global topology on longer chains (\(L \ge 250\))
and capturing non-local sequence coupling across the fold
(Sections~\hyperref[sec-chain-models]{3.2} and \hyperref[sec-joint]{5}).
Adding a 0.5-million-parameter network only on the smoothest modes
recovers long-wavelength backbone accuracy without chain templates; by
contrast, although the same fragment library yields co-designable
sequences and all-atom structures without training, non-parametric
sequence and all-atom design still trails trained models. Keeping the
structural database explicit rather than encoded in learned weights
brings practical advantages as well. Replacing neural-network forward
passes with indexed lookup keeps local denoising cheap, so sampling a
chain takes seconds on a CPU
(Appendix~\hyperref[app-implementation]{F}). Scale-separated retrieval
supports Bayes-rule motif conditioning and topology sketching without
retraining (Section~\hyperref[sec-applications]{4}), and swapping or
filtering the reference library adapts scoring directly to catalytic
conservation or membrane environments, with every decision traceable to
its source fragments~(Section~\hyperref[sec-likelihood]{6}).

Across generation, reconstruction, and scoring, generalization follows
the same criterion. When many library entries jointly explain a token,
retrieval generalizes; when few do, it memorizes or fails. Short
windows, edges, and single-residue environments recur densely across
unrelated folds, supporting novel backbone recombination, reliable
leave-fold-out reconstruction of modular helical and \(\alpha/\beta\)
folds, and fold-independent mutational scoring (\(E_{\mathrm{seq}}\)).
By contrast, whole chains, fold-specific \(\beta\)-sandwich motifs, and
long-scale backbone energies (\(E_{\mathrm{bb}}\)) rely on sparsely
covered arrangements and degrade sharply once close structural relatives
are removed (Sections~\hyperref[sec-oracle-diffusion]{2},
\hyperref[sec-sketch]{4.2}, and~\hyperref[sec-likelihood]{6}).

This coverage criterion creates a local-to-global tradeoff that sharpens
as chains lengthen. Short tokens match the library densely without
fixing global topology, whereas longer tokens constrain the fold at the
cost of sparse coverage. Even on short chains, low-noise tokens and
neighborhoods narrow to only a few fragments, trading broad averaging
per token for local precision; the chain stays novel because different
tokens draw from different proteins. In nearly scale-invariant natural
images, the patch scale before memorization keeps pace with the
correlation length needed for denoising {[}\hyperref[ref-48]{48}{]}.
Folded proteins, by contrast, couple residues distant in sequence
through tertiary contacts. On longer chains, the structural scale
required for global packing outgrows the scale at which finite-library
retrieval still averages rather than memorizes. As a result, chain
retrieval locks onto a single training fold earlier, while local
assembly drifts out of register across distant
elements~(Appendix~\hyperref[app-scale-gap]{B.4}).

Because OracleDiff's denoiser is explicit, modular, and fast, coding
agents could explore its algorithmic design space alongside researchers.
Working in parallel, agents tested interactions among token schedules,
chain models, post-sampling energies, and conditioning, coordinating
through a shared Git repository that recorded every hypothesis, code
change, run, and negative result, similarly to iterative agent-guided
protein engineering driven by experimental feedback
{[}\hyperref[ref-123]{123}{]}. This process yielded stronger samplers
and clarified where retrieval succeeds and where it
fails~(Appendix~\hyperref[app-agent-hillclimb]{D}).

Automated search remains limited by the objectives it optimizes.
Held-out seeds, paired benchmarks, and explicit constraints on novelty
and composition were essential to guard against regressions. More
fundamentally, the true protein manifold is unknown, so in silico
metrics can favor over-designed folds that structure predictors readily
recognize and penalize genuinely novel ones. Determining whether a
designed fold actually forms still requires experimental
characterization.

Several extensions follow directly from OracleDiff's framework,
including multi-chain interfaces for binder design, scaling to longer
proteins, structure prediction, and sequence modeling. Conditioning
retrieval on a target structure and adding inter-chain interfaces to the
library could extend \OracleDiff{} to binder design, drawing on
predicted domain--domain interfaces in AlphaFold Database chains and
proteome-scale predicted dimers beyond the PDB {[}\hyperref[ref-2]{2},
\hyperref[ref-124]{124}--\hyperref[ref-126]{126}{]}. Antibodies are a
well-suited first target: five of their six binding loops adopt
recurring canonical conformations {[}\hyperref[ref-127]{127},
\hyperref[ref-128]{128}{]}, the number of experimental antibody--antigen
structures continues to grow {[}\hyperref[ref-129]{129},
\hyperref[ref-130]{130}{]}, and common loop-mediated contact geometries
could be drawn from an expanding interface library. Scaling to longer,
multi-domain proteins will likely require intermediate-scale structural
units alongside stronger learned global and sequence models. Finally,
conditioning structural denoising on sequence suggests a retrieval-based
form of structure prediction reminiscent of classical fragment assembly
{[}\hyperref[ref-25]{25}{]}, and applying the same retrieval denoiser to
sequence tokens could extend this framework to non-parametric
sequence~modeling.

\section*{Acknowledgments}\label{acknowledgments}
\addcontentsline{toc}{section}{Acknowledgments}

We thank Jason Yi, Kaggen Ausma, Hetvi Desai, Jiahe Li and Aakriti Kumar
for support and scientific~discussions.

As part of a research collaboration, Anthropic provided Generate
Biomedicines with Claude usage credits through its Life Sciences
Verification Program. We also thank Modal for providing compute~credits.

\section*{Code and data availability}\label{code-and-data-availability}
\addcontentsline{toc}{section}{Code and data availability}

The code and the structure library are available at
https://github.com/generatebio-canele/oraclediff. HTMLdiffusion, the
in-browser version of the sampler and visualizer
(Appendix~\hyperref[app-browser]{F.4}), is hosted at
https://generatebio-canele.github.io/oraclediff/. The training data are
public CATH domains and PDB chains; their splits are given
in~Appendix~\hyperref[app-data]{C.3}.

\section*{Use of LLMs}\label{use-of-llms}
\addcontentsline{toc}{section}{Use of LLMs}

Claude Code assisted in algorithmic exploration, experimental code and
plotting under author-defined protocols
(Appendix~\hyperref[app-agent-hillclimb]{D}). Anthropic Claude, OpenAI
Codex and Google Gemini assisted in drafting and editing the manuscript
from author outlines and notes. The authors conceived the study, made
all scientific decisions, verified all code, figures, derivations and
citations, and take full responsibility for the~manuscript.

\FloatBarrier

\section*{References}\label{references}
\addcontentsline{toc}{section}{References}

\begin{paperreferences}

\begin{enumerate}
\def\labelenumi{\arabic{enumi}.}
\item
  \phantomsection\label{ref-1}Berman, H. M., Westbrook, J., Feng, Z., et
  al.~(2000). The Protein Data Bank. \emph{Nucleic Acids
  Research}~28,~235--242.
  \href{https://doi.org/10.1093/nar/28.1.235}{doi:10.1093/nar/28.1.235}
\item
  \phantomsection\label{ref-2}Varadi, M., Anyango, S., Deshpande, M., et
  al.~(2022). AlphaFold Protein Structure Database: massively expanding
  the structural coverage of protein-sequence space with high-accuracy
  models. \emph{Nucleic Acids Research}~50,~D439--D444.
  \href{https://doi.org/10.1093/nar/gkab1061}{doi:10.1093/nar/gkab1061}
\item
  \phantomsection\label{ref-3}Ingraham, J. B., Baranov, M., Costello,
  Z., et al.~(2023). Illuminating protein space with a programmable
  generative model. \emph{Nature}~623,~1070--1078.
  \href{https://doi.org/10.1038/s41586-023-06728-8}{doi:10.1038/s41586-023-06728-8}
\item
  \phantomsection\label{ref-4}Watson, J. L., Juergens, D., Bennett, N.
  R., et al.~(2023). De novo design of protein structure and function
  with RFdiffusion. \emph{Nature}~620,~1089--1100.
  \href{https://doi.org/10.1038/s41586-023-06415-8}{doi:10.1038/s41586-023-06415-8}
\item
  \phantomsection\label{ref-5}Yim, J., Campbell, A., Mathieu, E., et
  al.~(2024). Improved motif-scaffolding with SE(3) flow matching.
  \emph{Transactions on Machine Learning Research}.
  \href{https://arxiv.org/abs/2401.04082}{arXiv:2401.04082}
\item
  \phantomsection\label{ref-6}Ingraham, J., Garg, V., Barzilay, R. \&
  Jaakkola, T. (2019). Generative models for graph-based protein design.
  \emph{Advances in Neural Information Processing Systems (NeurIPS)} 32.
  \url{https://proceedings.neurips.cc/paper/2019/hash/f3a4ff4839c56a5f460c88cce3666a2b-Abstract.html}
\item
  \phantomsection\label{ref-7}Dauparas, J., Anishchenko, I., Bennett,
  N., et al.~(2022). Robust deep learning-based protein sequence design
  using ProteinMPNN. \emph{Science}~378,~49--56.
  \href{https://doi.org/10.1126/science.add2187}{doi:10.1126/science.add2187}
\item
  \phantomsection\label{ref-8}Hsu, C., Verkuil, R., Liu, J., et
  al.~(2022). Learning inverse folding from millions of predicted
  structures. \emph{International Conference on Machine Learning
  (ICML)}, 8946--8970.
  \url{https://proceedings.mlr.press/v162/hsu22a.html}
\item
  \phantomsection\label{ref-9}Chu, A. E., Kim, J., Cheng, L., El Nesr,
  G., Xu, M., Shuai, R. W. \& Huang, P.-S. (2024). An all-atom protein
  generative model. \emph{Proceedings of the National Academy of
  Sciences}~121,~e2311500121.
  \href{https://doi.org/10.1073/pnas.2311500121}{doi:10.1073/pnas.2311500121}
\item
  \phantomsection\label{ref-10}Qu, W., Guan, J., Ma, R., Zhai, K., Wu,
  W. \& Wang, H. (2025). P(all-atom) is unlocking new path for protein
  design. \emph{International Conference on Machine Learning (ICML)},
  50786--50816. \url{https://proceedings.mlr.press/v267/qu25c.html}
\item
  \phantomsection\label{ref-11}Geffner, T., Didi, K., Cao, Z., et
  al.~(2026). La-Proteina: atomistic protein generation via partially
  latent flow matching. \emph{International Conference on Learning
  Representations (ICLR)}.
  \href{https://arxiv.org/abs/2507.09466}{arXiv:2507.09466}
\item
  \phantomsection\label{ref-12}Jumper, J., Evans, R., Pritzel, A., et
  al.~(2021). Highly accurate protein structure prediction with
  AlphaFold. \emph{Nature}~596,~583--589.
  \href{https://doi.org/10.1038/s41586-021-03819-2}{doi:10.1038/s41586-021-03819-2}
\item
  \phantomsection\label{ref-13}Baek, M., DiMaio, F., Anishchenko, I., et
  al.~(2021). Accurate prediction of protein structures and interactions
  using a three-track neural network. \emph{Science}~373,~871--876.
  \href{https://doi.org/10.1126/science.abj8754}{doi:10.1126/science.abj8754}
\item
  \phantomsection\label{ref-14}Lin, Z., Akin, H., Rao, R., et
  al.~(2023). Evolutionary-scale prediction of atomic-level protein
  structure with a language model. \emph{Science}~379,~1123--1130.
  \href{https://doi.org/10.1126/science.ade2574}{doi:10.1126/science.ade2574}
\item
  \phantomsection\label{ref-15}Abramson, J., Adler, J., Dunger, J., et
  al.~(2024). Accurate structure prediction of biomolecular interactions
  with AlphaFold 3. \emph{Nature}~630,~493--500.
  \href{https://doi.org/10.1038/s41586-024-07487-w}{doi:10.1038/s41586-024-07487-w}
\item
  \phantomsection\label{ref-16}Krishna, R., Wang, J., Ahern, W., et
  al.~(2024). Generalized biomolecular modeling and design with
  RoseTTAFold All-Atom. \emph{Science}~384,~eadl2528.
  \href{https://doi.org/10.1126/science.adl2528}{doi:10.1126/science.adl2528}
\item
  \phantomsection\label{ref-17}Wohlwend, J., Corso, G., Passaro, S., et
  al.~(2024). Boltz-1: democratizing biomolecular interaction modeling.
  bioRxiv.
  \href{https://doi.org/10.1101/2024.11.19.624167}{doi:10.1101/2024.11.19.624167}
\item
  \phantomsection\label{ref-18}Passaro, S., Corso, G., Wohlwend, J., et
  al.~(2025). Boltz-2: towards accurate and efficient binding affinity
  prediction. bioRxiv.
  \href{https://doi.org/10.1101/2025.06.14.659707}{doi:10.1101/2025.06.14.659707}
\item
  \phantomsection\label{ref-19}Anishchenko, I., Pellock, S. J.,
  Chidyausiku, T. M., et al.~(2021). De novo protein design by deep
  network hallucination. \emph{Nature}~600,~547--552.
  \href{https://doi.org/10.1038/s41586-021-04184-w}{doi:10.1038/s41586-021-04184-w}
\item
  \phantomsection\label{ref-20}Wang, J., Lisanza, S., Juergens, D., et
  al.~(2022). Scaffolding protein functional sites using deep learning.
  \emph{Science}~377,~387--394.
  \href{https://doi.org/10.1126/science.abn2100}{doi:10.1126/science.abn2100}
\item
  \phantomsection\label{ref-21}Pacesa, M., Nickel, L., Schellhaas, C.,
  et al.~(2025). One-shot design of functional protein binders with
  BindCraft. \emph{Nature}~646,~483--492.
  \href{https://doi.org/10.1038/s41586-025-09429-6}{doi:10.1038/s41586-025-09429-6}
\item
  \phantomsection\label{ref-22}Miyazawa, S. \& Jernigan, R. L. (1985).
  Estimation of effective interresidue contact energies from protein
  crystal structures: quasi-chemical approximation.
  \emph{Macromolecules}~18,~534--552.
  \href{https://doi.org/10.1021/ma00145a039}{doi:10.1021/ma00145a039}
\item
  \phantomsection\label{ref-23}Sippl, M. J. (1990). Calculation of
  conformational ensembles from potentials of mean force. An approach to
  the knowledge-based prediction of local structures in globular
  proteins. \emph{Journal of Molecular Biology}~213,~859--883.
  \href{https://doi.org/10.1016/s0022-2836\%2805\%2980269-4}{doi:10.1016/s0022-2836(05)80269-4}
\item
  \phantomsection\label{ref-24}Bowie, J. U., Lüthy, R. \& Eisenberg, D.
  (1991). A method to identify protein sequences that fold into a known
  three-dimensional structure. \emph{Science}~253,~164--170.
  \href{https://doi.org/10.1126/science.1853201}{doi:10.1126/science.1853201}
\item
  \phantomsection\label{ref-25}Simons, K. T., Kooperberg, C., Huang, E.
  \& Baker, D. (1997). Assembly of protein tertiary structures from
  fragments with similar local sequences using simulated annealing and
  Bayesian scoring functions. \emph{Journal of Molecular
  Biology}~268,~209--225.
  \href{https://doi.org/10.1006/jmbi.1997.0959}{doi:10.1006/jmbi.1997.0959}
\item
  \phantomsection\label{ref-26}Kolodny, R., Koehl, P., Guibas, L. \&
  Levitt, M. (2002). Small libraries of protein fragments model native
  protein structures accurately. \emph{Journal of Molecular
  Biology}~323,~297--307.
  \href{https://doi.org/10.1016/s0022-2836\%2802\%2900942-7}{doi:10.1016/s0022-2836(02)00942-7}
\item
  \phantomsection\label{ref-27}Kuhlman, B., Dantas, G., Ireton, G. C.,
  Varani, G., Stoddard, B. L. \& Baker, D. (2003). Design of a novel
  globular protein fold with atomic-level accuracy.
  \emph{Science}~302,~1364--1368.
  \href{https://doi.org/10.1126/science.1089427}{doi:10.1126/science.1089427}
\item
  \phantomsection\label{ref-28}Zhou, J. \& Grigoryan, G. (2015). Rapid
  search for tertiary fragments reveals protein sequence--structure
  relationships. \emph{Protein Science}~24,~508--524.
  \href{https://doi.org/10.1002/pro.2610}{doi:10.1002/pro.2610}
\item
  \phantomsection\label{ref-29}Mackenzie, C. O., Zhou, J. \& Grigoryan,
  G. (2016). Tertiary alphabet for the observable protein structural
  universe. \emph{Proceedings of the National Academy of
  Sciences}~113,~E7438--E7447.
  \href{https://doi.org/10.1073/pnas.1607178113}{doi:10.1073/pnas.1607178113}
\item
  \phantomsection\label{ref-30}Zhou, J., Panaitiu, A. E. \& Grigoryan,
  G. (2020). A general-purpose protein design framework based on mining
  sequence--structure relationships in known protein structures.
  \emph{Proceedings of the National Academy of
  Sciences}~117,~1059--1068.
  \href{https://doi.org/10.1073/pnas.1908723117}{doi:10.1073/pnas.1908723117}
\item
  \phantomsection\label{ref-31}Huang, P.-S., Boyken, S. E. \& Baker, D.
  (2016). The coming of age of de novo protein design.
  \emph{Nature}~537,~320--327.
  \href{https://doi.org/10.1038/nature19946}{doi:10.1038/nature19946}
\item
  \phantomsection\label{ref-32}Kuhlman, B. \& Bradley, P. (2019).
  Advances in protein structure prediction and design. \emph{Nature
  Reviews Molecular Cell Biology}~20,~681--697.
  \href{https://doi.org/10.1038/s41580-019-0163-x}{doi:10.1038/s41580-019-0163-x}
\item
  \phantomsection\label{ref-33}Sohl-Dickstein, J., Weiss, E. A.,
  Maheswaranathan, N. \& Ganguli, S. (2015). Deep unsupervised learning
  using nonequilibrium thermodynamics. \emph{International Conference on
  Machine Learning (ICML)}, 2256--2265.
  \url{https://proceedings.mlr.press/v37/sohl-dickstein15.html}
\item
  \phantomsection\label{ref-34}Ho, J., Jain, A. \& Abbeel, P. (2020).
  Denoising diffusion probabilistic models. \emph{Advances in Neural
  Information Processing Systems (NeurIPS)}~33,~6840--6851.
  \href{https://arxiv.org/abs/2006.11239}{arXiv:2006.11239}
\item
  \phantomsection\label{ref-35}Song, Y., Sohl-Dickstein, J., Kingma, D.
  P., Kumar, A., Ermon, S. \& Poole, B. (2021). Score-based generative
  modeling through stochastic differential equations.
  \emph{International Conference on Learning Representations (ICLR)}.
  \href{https://arxiv.org/abs/2011.13456}{arXiv:2011.13456}
\item
  \phantomsection\label{ref-36}Vincent, P. (2011). A connection between
  score matching and denoising autoencoders. \emph{Neural
  Computation}~23,~1661--1674.
  \href{https://doi.org/10.1162/neco_a_00142}{doi:10.1162/neco\_a\_00142}
\item
  \phantomsection\label{ref-37}Karras, T., Aittala, M., Aila, T. \&
  Laine, S. (2022). Elucidating the design space of diffusion-based
  generative models. \emph{Advances in Neural Information Processing
  Systems (NeurIPS)}~35,~26565--26577.
  \href{https://doi.org/10.52202/068431-1926}{doi:10.52202/068431-1926}
\item
  \phantomsection\label{ref-38}Xu, Y., Tong, S. \& Jaakkola, T. (2023).
  Stable target field for reduced variance score estimation in diffusion
  models. \emph{International Conference on Learning Representations
  (ICLR)}. \href{https://arxiv.org/abs/2302.00670}{arXiv:2302.00670}
\item
  \phantomsection\label{ref-39}Pidstrigach, J. (2022). Score-based
  generative models detect manifolds. \emph{Advances in Neural
  Information Processing Systems (NeurIPS)}~35,~35852--35865.
  \href{https://doi.org/10.52202/068431-2598}{doi:10.52202/068431-2598}
\item
  \phantomsection\label{ref-40}Biroli, G., Bonnaire, T., De Bortoli, V.
  \& Mézard, M. (2024). Dynamical regimes of diffusion models.
  \emph{Nature Communications}~15,~9957.
  \href{https://doi.org/10.1038/s41467-024-54281-3}{doi:10.1038/s41467-024-54281-3}
\item
  \phantomsection\label{ref-41}Scarvelis, C., Sáez de Ocáriz Borde, H.
  \& Solomon, J. (2025). Closed-form diffusion models.
  \emph{Transactions on Machine Learning Research}.
  \href{https://arxiv.org/abs/2310.12395}{arXiv:2310.12395}
\item
  \phantomsection\label{ref-42}Yi, M., Sun, J. \& Li, Z. (2023). On the
  generalization of diffusion model.
  \href{https://arxiv.org/abs/2305.14712}{arXiv:2305.14712}
\item
  \phantomsection\label{ref-43}Yoon, T., Choi, J. Y., Kwon, S. \& Ryu,
  E. K. (2023). Diffusion probabilistic models generalize when they fail
  to memorize. \emph{ICML Workshop on Structured Probabilistic Inference
  \& Generative Modeling (SPIGM)}.
  \url{https://openreview.net/forum?id=shciCbSk9h}
\item
  \phantomsection\label{ref-44}Kadkhodaie, Z., Guth, F., Simoncelli, E.
  P. \& Mallat, S. (2024). Generalization in diffusion models arises
  from geometry-adaptive harmonic representations. \emph{International
  Conference on Learning Representations (ICLR)}.
  \href{https://arxiv.org/abs/2310.02557}{arXiv:2310.02557}
\item
  \phantomsection\label{ref-45}Kamb, M. \& Ganguli, S. (2025). An
  analytic theory of creativity in convolutional diffusion models.
  \emph{International Conference on Machine Learning (ICML)},
  28795--28831. \url{https://proceedings.mlr.press/v267/kamb25a.html}
\item
  \phantomsection\label{ref-46}Niedoba, M., Zwartsenberg, B., Murphy, K.
  P. \& Wood, F. (2025). Towards a mechanistic explanation of diffusion
  model generalization. \emph{International Conference on Machine
  Learning (ICML)}, 46389--46411.
  \url{https://proceedings.mlr.press/v267/niedoba25a.html}
\item
  \phantomsection\label{ref-47}Lukoianov, A., Yuan, C., Solomon, J. \&
  Sitzmann, V. (2025). Locality in image diffusion models emerges from
  data statistics. \emph{Advances in Neural Information Processing
  Systems (NeurIPS)}~38,~105420--105456.
  \href{https://doi.org/10.52202/085713-3180}{doi:10.52202/085713-3180}
\item
  \phantomsection\label{ref-48}Hunt, H. S., Kamb, M. \& Ganguli, S.
  (2026). An exact information theory of generalization phase
  transitions in Bayesian diffusion models. \emph{Advances in Neural
  Information Processing Systems (NeurIPS)} 39.
  \href{https://arxiv.org/abs/2607.08041}{arXiv:2607.08041}
\item
  \phantomsection\label{ref-49}Romera-Paredes, B., Barekatain, M.,
  Novikov, A., et al.~(2024). Mathematical discoveries from program
  search with large language models. \emph{Nature}~625,~468--475.
  \href{https://doi.org/10.1038/s41586-023-06924-6}{doi:10.1038/s41586-023-06924-6}
\item
  \phantomsection\label{ref-50}Novikov, A., Vũ, N., Eisenberger, M., et
  al.~(2025). AlphaEvolve: a coding agent for scientific and algorithmic
  discovery. \href{https://arxiv.org/abs/2506.13131}{arXiv:2506.13131}
\item
  \phantomsection\label{ref-51}Anderson, B. D. O. (1982). Reverse-time
  diffusion equation models. \emph{Stochastic Processes and their
  Applications}~12,~313--326.
  \href{https://doi.org/10.1016/0304-4149\%2882\%2990051-5}{doi:10.1016/0304-4149(82)90051-5}
\item
  \phantomsection\label{ref-52}Song, Y. \& Ermon, S. (2019). Generative
  modeling by estimating gradients of the data distribution.
  \emph{Advances in Neural Information Processing Systems
  (NeurIPS)}~32,~11895--11907.
  \href{https://arxiv.org/abs/1907.05600}{arXiv:1907.05600}
\item
  \phantomsection\label{ref-53}Hyvärinen, A. (2005). Estimation of
  non-normalized statistical models by score matching. \emph{Journal of
  Machine Learning Research}~6,~695--709.
  \url{https://jmlr.org/papers/v6/hyvarinen05a.html}
\item
  \phantomsection\label{ref-54}Derrida, B. (1981). Random-energy model:
  an exactly solvable model of disordered systems. \emph{Physical Review
  B}~24,~2613--2626.
  \href{https://doi.org/10.1103/physrevb.24.2613}{doi:10.1103/physrevb.24.2613}
\item
  \phantomsection\label{ref-55}de Brevern, A. G., Etchebest, C. \&
  Hazout, S. (2000). Bayesian probabilistic approach for predicting
  backbone structures in terms of protein blocks. \emph{Proteins:
  Structure, Function, and Genetics}~41,~271--287.
  \href{https://doi.org/10.1002/1097-0134\%2820001115\%2941:3\%3C271::AID-PROT10\%3E3.0.CO;2-Z}{doi:10.1002/1097-0134(20001115)41:3\textless271::AID-PROT10\textgreater3.0.CO;2-Z}
\item
  \phantomsection\label{ref-56}LeCun, Y., Bottou, L., Bengio, Y. \&
  Haffner, P. (1998). Gradient-based learning applied to document
  recognition. \emph{Proceedings of the IEEE}~86,~2278--2324.
  \href{https://doi.org/10.1109/5.726791}{doi:10.1109/5.726791}
\item
  \phantomsection\label{ref-57}Le, Y. \& Yang, X. (2015). Tiny ImageNet
  visual recognition challenge. \emph{CS 231N course report, Stanford
  University}.
  \url{http://cs231n.stanford.edu/reports/2015/pdfs/yle_project.pdf}
\item
  \phantomsection\label{ref-58}Sillitoe, I., Bordin, N., Dawson, N., et
  al.~(2021). CATH: increased structural coverage of functional space.
  \emph{Nucleic Acids Research}~49,~D266--D273.
  \href{https://doi.org/10.1093/nar/gkaa1079}{doi:10.1093/nar/gkaa1079}
\item
  \phantomsection\label{ref-59}Hinton, G. E. (2002). Training products
  of experts by minimizing contrastive divergence. \emph{Neural
  Computation}~14,~1771--1800.
  \href{https://doi.org/10.1162/089976602760128018}{doi:10.1162/089976602760128018}
\item
  \phantomsection\label{ref-60}Gower, J. C. (1975). Generalized
  Procrustes analysis. \emph{Psychometrika}~40,~33--51.
  \href{https://doi.org/10.1007/bf02291478}{doi:10.1007/bf02291478}
\item
  \phantomsection\label{ref-61}Geffner, T., Didi, K., Zhang, Z., et
  al.~(2025). Proteina: scaling flow-based protein structure generative
  models. \emph{International Conference on Learning Representations
  (ICLR)}. \href{https://arxiv.org/abs/2503.00710}{arXiv:2503.00710}
\item
  \phantomsection\label{ref-62}Zhang, Y. \& Skolnick, J. (2005).
  TM-align: a protein structure alignment algorithm based on the
  TM-score. \emph{Nucleic Acids Research}~33,~2302--2309.
  \href{https://doi.org/10.1093/nar/gki524}{doi:10.1093/nar/gki524}
\item
  \phantomsection\label{ref-63}Trippe, B. L., Yim, J., Tischer, D.,
  Baker, D., Broderick, T., Barzilay, R. \& Jaakkola, T. (2023).
  Diffusion probabilistic modeling of protein backbones in 3D for the
  motif-scaffolding problem. \emph{International Conference on Learning
  Representations (ICLR)}.
  \href{https://arxiv.org/abs/2206.04119}{arXiv:2206.04119}
\item
  \phantomsection\label{ref-64}Wu, L., Trippe, B. L., Naesseth, C. A.,
  Blei, D. M. \& Cunningham, J. P. (2023). Practical and asymptotically
  exact conditional sampling in diffusion models. \emph{Advances in
  Neural Information Processing Systems (NeurIPS)}~36,~31372--31403.
  \href{https://doi.org/10.52202/075280-1363}{doi:10.52202/075280-1363}
\item
  \phantomsection\label{ref-65}Zheng, Z., Zhang, B., Didi, K., et
  al.~(2025). MotifBench: a standardized protein design benchmark for
  motif-scaffolding problems.
  \href{https://arxiv.org/abs/2502.12479}{arXiv:2502.12479}
\item
  \phantomsection\label{ref-66}Yim, J., Trippe, B. L., De Bortoli, V.,
  Mathieu, E., Doucet, A., Barzilay, R. \& Jaakkola, T. (2023). SE(3)
  diffusion model with application to protein backbone generation.
  \emph{International Conference on Machine Learning (ICML)},
  40001--40039. \url{https://proceedings.mlr.press/v202/yim23a.html}
\item
  \phantomsection\label{ref-67}Taylor, W. R. (2002). A `periodic table'
  for protein structures. \emph{Nature}~416,~657--660.
  \href{https://doi.org/10.1038/416657a}{doi:10.1038/416657a}
\item
  \phantomsection\label{ref-68}Harteveld, Z., Bonet, J., Rosset, S.,
  Yang, C., Sesterhenn, F. \& Correia, B. E. (2022). A generic framework
  for hierarchical de novo protein design. \emph{Proceedings of the
  National Academy of Sciences}~119,~e2206111119.
  \href{https://doi.org/10.1073/pnas.2206111119}{doi:10.1073/pnas.2206111119}
\item
  \phantomsection\label{ref-69}Harteveld, Z., Van Hall-Beauvais, A.,
  Morozova, I., et al.~(2024). Exploring ``dark-matter'' protein folds
  using deep learning. \emph{Cell Systems}~15,~898--910.e5.
  \href{https://doi.org/10.1016/j.cels.2024.09.006}{doi:10.1016/j.cels.2024.09.006}
\item
  \phantomsection\label{ref-70}Minami, S., Kobayashi, N., Sugiki, T., et
  al.~(2023). Exploration of novel αβ-protein folds through de novo
  design. \emph{Nature Structural \& Molecular Biology}~30,~1132--1140.
  \href{https://doi.org/10.1038/s41594-023-01029-0}{doi:10.1038/s41594-023-01029-0}
\item
  \phantomsection\label{ref-71}Sanfeliu, A. \& Fu, K.-S. (1983). A
  distance measure between attributed relational graphs for pattern
  recognition. \emph{IEEE Transactions on Systems, Man, and Cybernetics}
  SMC-13, 353--362.
  \href{https://doi.org/10.1109/tsmc.1983.6313167}{doi:10.1109/tsmc.1983.6313167}
\item
  \phantomsection\label{ref-72}Kryshtafovych, A., Schwede, T., Topf, M.,
  Fidelis, K. \& Moult, J. (2019). Critical assessment of methods of
  protein structure prediction (CASP)---Round XIII. \emph{Proteins:
  Structure, Function, and Bioinformatics}~87,~1011--1020.
  \href{https://doi.org/10.1002/prot.25823}{doi:10.1002/prot.25823}
\item
  \phantomsection\label{ref-73}Kryshtafovych, A., Schwede, T., Topf, M.,
  Fidelis, K. \& Moult, J. (2021). Critical assessment of methods of
  protein structure prediction (CASP)---Round XIV. \emph{Proteins:
  Structure, Function, and Bioinformatics}~89,~1607--1617.
  \href{https://doi.org/10.1002/prot.26237}{doi:10.1002/prot.26237}
\item
  \phantomsection\label{ref-74}Kryshtafovych, A., Schwede, T., Topf, M.,
  Fidelis, K. \& Moult, J. (2023). Critical assessment of methods of
  protein structure prediction (CASP)---Round XV. \emph{Proteins:
  Structure, Function, and Bioinformatics}~91,~1539--1549.
  \href{https://doi.org/10.1002/prot.26617}{doi:10.1002/prot.26617}
\item
  \phantomsection\label{ref-75}Dauparas, J., Lee, G. R., Pecoraro, R.,
  An, L., Anishchenko, I., Glasscock, C. \& Baker, D. (2025). Atomic
  context-conditioned protein sequence design using LigandMPNN.
  \emph{Nature Methods}~22,~717--723.
  \href{https://doi.org/10.1038/s41592-025-02626-1}{doi:10.1038/s41592-025-02626-1}
\item
  \phantomsection\label{ref-76}Guo, D., Shamai, S. \& Verdú, S. (2005).
  Mutual information and minimum mean-square error in Gaussian channels.
  \emph{IEEE Transactions on Information Theory}~51,~1261--1282.
  \href{https://doi.org/10.1109/tit.2005.844072}{doi:10.1109/tit.2005.844072}
\item
  \phantomsection\label{ref-77}Kingma, D. P., Salimans, T., Poole, B. \&
  Ho, J. (2021). Variational diffusion models. \emph{Advances in Neural
  Information Processing Systems (NeurIPS)}~34,~21696--21707.
  \href{https://arxiv.org/abs/2107.00630}{arXiv:2107.00630}
\item
  \phantomsection\label{ref-78}Kong, X., Brekelmans, R. \& Ver Steeg, G.
  (2023). Information-theoretic diffusion. \emph{International
  Conference on Learning Representations (ICLR)}.
  \href{https://arxiv.org/abs/2302.03792}{arXiv:2302.03792}
\item
  \phantomsection\label{ref-79}Kong, X., Liu, O., Li, H., Yogatama, D.
  \& Ver Steeg, G. (2024). Interpretable diffusion via information
  decomposition. \emph{International Conference on Learning
  Representations (ICLR)}.
  \href{https://arxiv.org/abs/2310.07972}{arXiv:2310.07972}
\item
  \phantomsection\label{ref-80}Park, H., Bradley, P., Greisen, P., Jr.,
  et al.~(2016). Simultaneous optimization of biomolecular energy
  functions on features from small molecules and macromolecules.
  \emph{Journal of Chemical Theory and Computation}~12,~6201--6212.
  \href{https://doi.org/10.1021/acs.jctc.6b00819}{doi:10.1021/acs.jctc.6b00819}
\item
  \phantomsection\label{ref-81}Roney, J. P., Ou, C. \& Ovchinnikov, S.
  (2025). Protein diffusion models as statistical potentials. bioRxiv.
  \href{https://doi.org/10.64898/2025.12.09.693073}{doi:10.64898/2025.12.09.693073}
\item
  \phantomsection\label{ref-82}Alford, R. F., Leaver-Fay, A., Jeliazkov,
  J. R., et al.~(2017). The Rosetta all-atom energy function for
  macromolecular modeling and design. \emph{Journal of Chemical Theory
  and Computation}~13,~3031--3048.
  \href{https://doi.org/10.1021/acs.jctc.7b00125}{doi:10.1021/acs.jctc.7b00125}
\item
  \phantomsection\label{ref-83}Tsuboyama, K., Dauparas, J., Chen, J., et
  al.~(2023). Mega-scale experimental analysis of protein folding
  stability in biology and design. \emph{Nature}~620,~434--444.
  \href{https://doi.org/10.1038/s41586-023-06328-6}{doi:10.1038/s41586-023-06328-6}
\item
  \phantomsection\label{ref-84}Notin, P., Kollasch, A. W., Ritter, D.,
  et al.~(2023). ProteinGym: large-scale benchmarks for protein fitness
  prediction and design. \emph{Advances in Neural Information Processing
  Systems (NeurIPS)}~36,~64331--64379.
  \href{https://doi.org/10.52202/075280-2810}{doi:10.52202/075280-2810}
\item
  \phantomsection\label{ref-85}Jankauskaitė, J., Jiménez-García, B.,
  Dapkūnas, J., Fernández-Recio, J. \& Moal, I. H. (2019). SKEMPI 2.0:
  an updated benchmark of changes in protein--protein binding energy,
  kinetics and thermodynamics upon mutation.
  \emph{Bioinformatics}~35,~462--469.
  \href{https://doi.org/10.1093/bioinformatics/bty635}{doi:10.1093/bioinformatics/bty635}
\item
  \phantomsection\label{ref-86}Ribeiro, A. J. M., Holliday, G. L.,
  Furnham, N., Tyzack, J. D., Ferris, K. \& Thornton, J. M. (2018).
  Mechanism and Catalytic Site Atlas (M-CSA): a database of enzyme
  reaction mechanisms and active sites. \emph{Nucleic Acids
  Research}~46,~D618--D623.
  \href{https://doi.org/10.1093/nar/gkx1012}{doi:10.1093/nar/gkx1012}
\item
  \phantomsection\label{ref-87}Kozma, D., Simon, I. \& Tusnády, G. E.
  (2013). PDBTM: Protein Data Bank of transmembrane proteins after 8
  years. \emph{Nucleic Acids Research}~41,~D524--D529.
  \href{https://doi.org/10.1093/nar/gks1169}{doi:10.1093/nar/gks1169}
\item
  \phantomsection\label{ref-88}Kyte, J. \& Doolittle, R. F. (1982). A
  simple method for displaying the hydropathic character of a protein.
  \emph{Journal of Molecular Biology}~157,~105--132.
  \href{https://doi.org/10.1016/0022-2836\%2882\%2990515-0}{doi:10.1016/0022-2836(82)90515-0}
\item
  \phantomsection\label{ref-89}Henikoff, S. \& Henikoff, J. G. (1992).
  Amino acid substitution matrices from protein blocks.
  \emph{Proceedings of the National Academy of
  Sciences}~89,~10915--10919.
  \href{https://doi.org/10.1073/pnas.89.22.10915}{doi:10.1073/pnas.89.22.10915}
\item
  \phantomsection\label{ref-90}Koga, N., Tatsumi-Koga, R., Liu, G.,
  Xiao, R., Acton, T. B., Montelione, G. T. \& Baker, D. (2012).
  Principles for designing ideal protein structures.
  \emph{Nature}~491,~222--227.
  \href{https://doi.org/10.1038/nature11600}{doi:10.1038/nature11600}
\item
  \phantomsection\label{ref-91}Davtyan, A., Schafer, N. P., Zheng, W.,
  Clementi, C., Wolynes, P. G. \& Papoian, G. A. (2012). AWSEM-MD:
  protein structure prediction using coarse-grained physical potentials
  and bioinformatically based local structure biasing. \emph{Journal of
  Physical Chemistry B}~116,~8494--8503.
  \href{https://doi.org/10.1021/jp212541y}{doi:10.1021/jp212541y}
\item
  \phantomsection\label{ref-92}Jacobs, T. M., Williams, B., Williams,
  T., et al.~(2016). Design of structurally distinct proteins using
  strategies inspired by evolution. \emph{Science}~352,~687--690.
  \href{https://doi.org/10.1126/science.aad8036}{doi:10.1126/science.aad8036}
\item
  \phantomsection\label{ref-93}Azoitei, M. L., Correia, B. E., Ban,
  Y.-E. A., et al.~(2011). Computation-guided backbone grafting of a
  discontinuous motif onto a protein scaffold.
  \emph{Science}~334,~373--376.
  \href{https://doi.org/10.1126/science.1209368}{doi:10.1126/science.1209368}
\item
  \phantomsection\label{ref-94}Silva, D.-A., Correia, B. E. \& Procko,
  E. (2016). Motif-driven design of protein--protein interfaces.
  \emph{Methods in Molecular Biology}~1414,~285--304.
  \href{https://doi.org/10.1007/978-1-4939-3569-7_17}{doi:10.1007/978-1-4939-3569-7\_17}
\item
  \phantomsection\label{ref-95}Bose, A. J., Akhound-Sadegh, T., Huguet,
  G., et al.~(2024). SE(3)-stochastic flow matching for protein backbone
  generation. \emph{International Conference on Learning Representations
  (ICLR)}. \href{https://arxiv.org/abs/2310.02391}{arXiv:2310.02391}
\item
  \phantomsection\label{ref-96}Lin, Y., Lee, M., Zhang, Z. \&
  AlQuraishi, M. (2024). Out of many, one: designing and scaffolding
  proteins at the scale of the structural universe with Genie 2.
  \href{https://arxiv.org/abs/2405.15489}{arXiv:2405.15489}
\item
  \phantomsection\label{ref-97}Stärk, H., Faltings, F., Choi, M., et
  al.~(2025). BoltzGen: toward universal binder design. bioRxiv.
  \href{https://doi.org/10.1101/2025.11.20.689494}{doi:10.1101/2025.11.20.689494}
\item
  \phantomsection\label{ref-98}Butcher, J., Krishna, R., Mitra, R., et
  al.~(2026). Atomic functional site scaffolding in biopolymers with
  RFdiffusion3. \emph{Science}~394,~eaeh2982.
  \href{https://doi.org/10.1126/science.aeh2982}{doi:10.1126/science.aeh2982}
\item
  \phantomsection\label{ref-99}Corley, N., Didi, K., Kazman, M. W., et
  al.~(2026). Biomolecular design through latent reasoning with
  RFD4-Proteina. bioRxiv.
  \href{https://doi.org/10.64898/2026.11.12.766037}{doi:10.64898/2026.11.12.766037}
\item
  \phantomsection\label{ref-100}Widatalla, T., Shuai, R. W., Hie, B. L.
  \& Huang, P.-S. (2025). Sidechain conditioning and modeling for
  full-atom protein sequence design with FAMPNN. \emph{International
  Conference on Machine Learning (ICML)}, 66746--66771.
  \url{https://proceedings.mlr.press/v267/widatalla25a.html}
\item
  \phantomsection\label{ref-101}Ahern, W., Yim, J., Tischer, D., et
  al.~(2026). Atom-level enzyme active site scaffolding using
  RFdiffusion2. \emph{Nature Methods}~23,~96--105.
  \href{https://doi.org/10.1038/s41592-025-02975-x}{doi:10.1038/s41592-025-02975-x}
\item
  \phantomsection\label{ref-102}Gu, X., Du, C., Pang, T., Li, C., Lin,
  M. \& Wang, Y. (2025). On memorization in diffusion models.
  \emph{Transactions on Machine Learning Research}.
  \href{https://arxiv.org/abs/2310.02664}{arXiv:2310.02664}
\item
  \phantomsection\label{ref-103}Song, K., Kim, J., Chen, S., Du, Y.,
  Kakade, S. \& Sitzmann, V. (2025). Selective underfitting in diffusion
  models. \href{https://arxiv.org/abs/2510.01378}{arXiv:2510.01378}
\item
  \phantomsection\label{ref-104}Niedoba, M., Green, D., Naderiparizi,
  S., et al.~(2024). Nearest neighbour score estimators for diffusion
  generative models. \emph{International Conference on Machine Learning
  (ICML)}, 38117--38144.
  \url{https://proceedings.mlr.press/v235/niedoba24a.html}
\item
  \phantomsection\label{ref-105}Efros, A. A. \& Leung, T. K. (1999).
  Texture synthesis by non-parametric sampling. \emph{IEEE International
  Conference on Computer Vision (ICCV)}~2,~1033--1038.
  \href{https://doi.org/10.1109/iccv.1999.790383}{doi:10.1109/iccv.1999.790383}
\item
  \phantomsection\label{ref-106}Buades, A., Coll, B. \& Morel, J.-M.
  (2005). A non-local algorithm for image denoising. \emph{IEEE
  Conference on Computer Vision and Pattern Recognition
  (CVPR)}~2,~60--65.
  \href{https://doi.org/10.1109/cvpr.2005.38}{doi:10.1109/cvpr.2005.38}
\item
  \phantomsection\label{ref-107}Arbel, M., Korba, A., Salim, A. \&
  Gretton, A. (2019). Maximum mean discrepancy gradient flow.
  \emph{Advances in Neural Information Processing Systems (NeurIPS)} 32.
  \href{https://arxiv.org/abs/1906.04370}{arXiv:1906.04370}
\item
  \phantomsection\label{ref-108}Elijošius, R., Zills, F., Batatia, I.,
  Norwood, S. W., Kovács, D. P., Holm, C. \& Csányi, G. (2025). Zero
  shot molecular generation via similarity kernels. \emph{Nature
  Communications}~16,~5991.
  \href{https://doi.org/10.1038/s41467-025-60963-3}{doi:10.1038/s41467-025-60963-3}
\item
  \phantomsection\label{ref-109}Shang, X., Sun, P., Lin, J. \& Shen, Z.
  (2026). Fast and scalable analytical diffusion. \emph{International
  Conference on Machine Learning (ICML)}, 109988--110001.
  \url{https://proceedings.mlr.press/v306/shang26d.html}
\item
  \phantomsection\label{ref-110}Qiu, H., Kutulakos, K. N. \& Lindell, D.
  B. (2026). Efficient and training-free single-image diffusion models.
  \emph{IEEE/CVF Conference on Computer Vision and Pattern Recognition
  (CVPR)}, 35908--35918.
  \href{https://doi.org/10.1109/cvpr54509.2026.03374}{doi:10.1109/cvpr54509.2026.03374}
\item
  \phantomsection\label{ref-111}Raffo, L., Santoro, L. V. \& Panaretos,
  V. M. (2026). Generative flows via lifted Gaussian transport.
  \href{https://arxiv.org/abs/2612.06580}{arXiv:2612.06580}
\item
  \phantomsection\label{ref-112}Coeurdoux, F., Lempereur, E.,
  Cuvelle-Magar, N., Mallat, S. \& Vanden-Eijnden, E. (2026). Generative
  modeling via kernelized stochastic interpolants.
  \href{https://arxiv.org/abs/2602.20070}{arXiv:2602.20070}
\item
  \phantomsection\label{ref-113}Smola, D. M. (2026). Support-conditioned
  flow matching is kernel smoothing.
  \href{https://arxiv.org/abs/2605.13386}{arXiv:2605.13386}
\item
  \phantomsection\label{ref-114}Khandelwal, U., Levy, O., Jurafsky, D.,
  Zettlemoyer, L. \& Lewis, M. (2020). Generalization through
  memorization: nearest neighbor language models. \emph{International
  Conference on Learning Representations (ICLR)}.
  \href{https://arxiv.org/abs/1911.00172}{arXiv:1911.00172}
\item
  \phantomsection\label{ref-115}Borgeaud, S., Mensch, A., Hoffmann, J.,
  et al.~(2022). Improving language models by retrieving from trillions
  of tokens. \emph{International Conference on Machine Learning (ICML)},
  2206--2240. \url{https://proceedings.mlr.press/v162/borgeaud22a.html}
\item
  \phantomsection\label{ref-116}Blattmann, A., Rombach, R., Oktay, K.,
  Müller, J. \& Ommer, B. (2022). Retrieval-augmented diffusion models.
  \emph{Advances in Neural Information Processing Systems
  (NeurIPS)}~35,~15309--15324.
  \href{https://doi.org/10.52202/068431-1114}{doi:10.52202/068431-1114}
\item
  \phantomsection\label{ref-117}Liu, N., Li, S., Du, Y., Torralba, A. \&
  Tenenbaum, J. B. (2022). Compositional visual generation with
  composable diffusion models. \emph{European Conference on Computer
  Vision (ECCV)}, 423--439.
  \href{https://doi.org/10.1007/978-3-031-19790-1_26}{doi:10.1007/978-3-031-19790-1\_26}
\item
  \phantomsection\label{ref-118}Du, Y., Durkan, C., Strudel, R., et
  al.~(2023). Reduce, reuse, recycle: compositional generation with
  energy-based diffusion models and MCMC. \emph{International Conference
  on Machine Learning (ICML)}, 8489--8510.
  \url{https://proceedings.mlr.press/v202/du23a.html}
\item
  \phantomsection\label{ref-119}Bar-Tal, O., Yariv, L., Lipman, Y. \&
  Dekel, T. (2023). MultiDiffusion: fusing diffusion paths for
  controlled image generation. \emph{International Conference on Machine
  Learning (ICML)}, 1737--1752.
  \url{https://proceedings.mlr.press/v202/bar-tal23a.html}
\item
  \phantomsection\label{ref-120}Wang, Z., Ji, Y., Tian, J. \& Zheng, S.
  (2025). Retrieval augmented diffusion model for structure-informed
  antibody design and optimization. \emph{International Conference on
  Learning Representations (ICLR)}.
  \href{https://arxiv.org/abs/2410.15040}{arXiv:2410.15040}
\item
  \phantomsection\label{ref-121}Zhang, Z., Kong, X., Huang, W. \& Liu,
  Y. (2025). Latent retrieval augmented generation of cross-domain
  protein binders. \emph{Advances in Neural Information Processing
  Systems (NeurIPS)}~38,~83405--83433.
  \href{https://doi.org/10.52202/085713-2514}{doi:10.52202/085713-2514}
\item
  \phantomsection\label{ref-122}Xu, T., Zhang, Y., He, M., Shen, L.,
  Liu, Z., Ying, T. \& Tan, C. (2026). Is retrieval all you need?
  Assessment and emergence of novelty in protein structure generation.
  \href{https://arxiv.org/abs/2608.10598}{arXiv:2608.10598}
\item
  \phantomsection\label{ref-123}Bai, L., Kumar, A., Desai, H., et
  al.~(2026). Refactored intracellular domains enhance CAR expression
  and function. bioRxiv.
  \href{https://doi.org/10.64898/2026.10.28.762481}{doi:10.64898/2026.10.28.762481}
\item
  \phantomsection\label{ref-124}Lau, A. M., Bordin, N., Kandathil, S.
  M., et al.~(2024). Exploring structural diversity across the protein
  universe with The Encyclopedia of Domains.
  \emph{Science}~386,~eadq4946.
  \href{https://doi.org/10.1126/science.adq4946}{doi:10.1126/science.adq4946}
\item
  \phantomsection\label{ref-125}Didi, K., Zhang, Z., Zhou, G., et
  al.~(2026). Scaling atomistic protein binder design with generative
  pretraining and test-time compute. \emph{International Conference on
  Learning Representations (ICLR)}.
  \href{https://arxiv.org/abs/2603.27950}{arXiv:2603.27950}
\item
  \phantomsection\label{ref-126}Han, Y., Tsenkov, M. I., Venanzi, N. A.
  E., et al.~(2026). AlphaFold Database expands to proteome-scale
  quaternary structures. bioRxiv.
  \href{https://doi.org/10.64898/2026.03.27.714458}{doi:10.64898/2026.03.27.714458}
\item
  \phantomsection\label{ref-127}Chothia, C. \& Lesk, A. M. (1987).
  Canonical structures for the hypervariable regions of immunoglobulins.
  \emph{Journal of Molecular Biology}~196,~901--917.
  \href{https://doi.org/10.1016/0022-2836\%2887\%2990412-8}{doi:10.1016/0022-2836(87)90412-8}
\item
  \phantomsection\label{ref-128}North, B., Lehmann, A. \& Dunbrack, R.
  L., Jr.~(2011). A new clustering of antibody CDR loop conformations.
  \emph{Journal of Molecular Biology}~406,~228--256.
  \href{https://doi.org/10.1016/j.jmb.2010.10.030}{doi:10.1016/j.jmb.2010.10.030}
\item
  \phantomsection\label{ref-129}Dunbar, J., Krawczyk, K., Leem, J., et
  al.~(2014). SAbDab: the structural antibody database. \emph{Nucleic
  Acids Research}~42,~D1140--D1146.
  \href{https://doi.org/10.1093/nar/gkt1043}{doi:10.1093/nar/gkt1043}
\item
  \phantomsection\label{ref-130}Schneider, C., Raybould, M. I. J. \&
  Deane, C. M. (2022). SAbDab in the age of biotherapeutics: updates
  including SAbDab-nano, the nanobody structure tracker. \emph{Nucleic
  Acids Research}~50,~D1368--D1372.
  \href{https://doi.org/10.1093/nar/gkab1050}{doi:10.1093/nar/gkab1050}
\end{enumerate}

\end{paperreferences}

\clearpage

\section*{Appendix}\label{appendix}
\addcontentsline{toc}{section}{Appendix}

\setcounter{table}{0}\renewcommand{\thetable}{A\arabic{table}}\setcounter{algorithm}{0}\renewcommand{\thealgorithm}{A\arabic{algorithm}}\small

{\begingroup
\setlength{\parindent}{0pt}\setlength{\parskip}{0pt}
\vspace{2pt}
{\sffamily\bfseries\fontsize{7.8}{10}\selectfont\color{papermuted}CONTENTS\par}
\vspace{3pt}{\color{paperaccent}\hrule height 0.7pt}\vspace{6pt}
\noindent\hyperref[app-derivations]{\makebox[2.0em][l]{\sffamily\bfseries\fontsize{8.7}{11.2}\selectfont\color{paperaccent}A}{\sffamily\bfseries\fontsize{8.7}{11.2}\selectfont\color{paperink}Derivations}\hspace{4pt}{\color{paperrowrule}\leaders\hbox to 4.2pt{\hss.\hss}\hfill}\hspace{4pt}\makebox[1.8em][r]{\sffamily\bfseries\fontsize{8.5}{11.2}\selectfont\color{paperink}\pageref{app-derivations}}}\par\nobreak\vspace{1pt}
\noindent\hspace*{2.0em}\hyperref[app-empirical-denoiser]{\makebox[2.3em][l]{\sffamily\fontsize{7.9}{10.8}\selectfont\color{papermuted}A.1}{\fontsize{8.3}{10.8}\selectfont\color{paperink}Empirical denoiser, rigid invariance and why chains copy}\hspace{4pt}{\color{paperrowrule}\leaders\hbox to 4.2pt{\hss.\hss}\hfill}\hspace{4pt}\makebox[1.8em][r]{\sffamily\fontsize{7.9}{10.8}\selectfont\color{papermuted}\pageref{app-empirical-denoiser}}}\par\vspace{0.5pt}
\noindent\hspace*{2.0em}\hyperref[app-correlated-modes]{\makebox[2.3em][l]{\sffamily\fontsize{7.9}{10.8}\selectfont\color{papermuted}A.2}{\fontsize{8.3}{10.8}\selectfont\color{paperink}Correlated diffusion and mode spectra}\hspace{4pt}{\color{paperrowrule}\leaders\hbox to 4.2pt{\hss.\hss}\hfill}\hspace{4pt}\makebox[1.8em][r]{\sffamily\fontsize{7.9}{10.8}\selectfont\color{papermuted}\pageref{app-correlated-modes}}}\par\vspace{0.5pt}
\noindent\hspace*{2.0em}\hyperref[app-linear-denoiser]{\makebox[2.3em][l]{\sffamily\fontsize{7.9}{10.8}\selectfont\color{papermuted}A.3}{\fontsize{8.3}{10.8}\selectfont\color{paperink}The linear denoiser baseline}\hspace{4pt}{\color{paperrowrule}\leaders\hbox to 4.2pt{\hss.\hss}\hfill}\hspace{4pt}\makebox[1.8em][r]{\sffamily\fontsize{7.9}{10.8}\selectfont\color{papermuted}\pageref{app-linear-denoiser}}}\par\vspace{0.5pt}
\noindent\hspace*{2.0em}\hyperref[app-token-merge]{\makebox[2.3em][l]{\sffamily\fontsize{7.9}{10.8}\selectfont\color{papermuted}A.4}{\fontsize{8.3}{10.8}\selectfont\color{paperink}Token products, Gaussian merging and smoothed chain kernels}\hspace{4pt}{\color{paperrowrule}\leaders\hbox to 4.2pt{\hss.\hss}\hfill}\hspace{4pt}\makebox[1.8em][r]{\sffamily\fontsize{7.9}{10.8}\selectfont\color{papermuted}\pageref{app-token-merge}}}\par\vspace{0.5pt}
\noindent\hspace*{2.0em}\hyperref[app-tilt]{\makebox[2.3em][l]{\sffamily\fontsize{7.9}{10.8}\selectfont\color{papermuted}A.5}{\fontsize{8.3}{10.8}\selectfont\color{paperink}Energy-tilted sampling}\hspace{4pt}{\color{paperrowrule}\leaders\hbox to 4.2pt{\hss.\hss}\hfill}\hspace{4pt}\makebox[1.8em][r]{\sffamily\fontsize{7.9}{10.8}\selectfont\color{papermuted}\pageref{app-tilt}}}\par\vspace{0.5pt}
\vspace{3pt}
\noindent\hyperref[app-kernel-narrows]{\makebox[2.0em][l]{\sffamily\bfseries\fontsize{8.7}{11.2}\selectfont\color{paperaccent}B}{\sffamily\bfseries\fontsize{8.7}{11.2}\selectfont\color{paperink}Generalization and memorization analysis}\hspace{4pt}{\color{paperrowrule}\leaders\hbox to 4.2pt{\hss.\hss}\hfill}\hspace{4pt}\makebox[1.8em][r]{\sffamily\bfseries\fontsize{8.5}{11.2}\selectfont\color{paperink}\pageref{app-kernel-narrows}}}\par\nobreak\vspace{1pt}
\noindent\hspace*{2.0em}\hyperref[app-windows]{\makebox[2.3em][l]{\sffamily\fontsize{7.9}{10.8}\selectfont\color{papermuted}B.1}{\fontsize{8.3}{10.8}\selectfont\color{paperink}Local averaging-to-copying boundary and multi-scale schedule}\hspace{4pt}{\color{paperrowrule}\leaders\hbox to 4.2pt{\hss.\hss}\hfill}\hspace{4pt}\makebox[1.8em][r]{\sffamily\fontsize{7.9}{10.8}\selectfont\color{papermuted}\pageref{app-windows}}}\par\vspace{0.5pt}
\noindent\hspace*{2.0em}\hyperref[app-window-net]{\makebox[2.3em][l]{\sffamily\fontsize{7.9}{10.8}\selectfont\color{papermuted}B.2}{\fontsize{8.3}{10.8}\selectfont\color{paperink}Trained window network vs.~exact window posterior}\hspace{4pt}{\color{paperrowrule}\leaders\hbox to 4.2pt{\hss.\hss}\hfill}\hspace{4pt}\makebox[1.8em][r]{\sffamily\fontsize{7.9}{10.8}\selectfont\color{papermuted}\pageref{app-window-net}}}\par\vspace{0.5pt}
\noindent\hspace*{2.0em}\hyperref[app-phase-composability]{\makebox[2.3em][l]{\sffamily\fontsize{7.9}{10.8}\selectfont\color{papermuted}B.3}{\fontsize{8.3}{10.8}\selectfont\color{paperink}Local composability, cross-modality coverage and 3D merging}\hspace{4pt}{\color{paperrowrule}\leaders\hbox to 4.2pt{\hss.\hss}\hfill}\hspace{4pt}\makebox[1.8em][r]{\sffamily\fontsize{7.9}{10.8}\selectfont\color{papermuted}\pageref{app-phase-composability}}}\par\vspace{0.5pt}
\noindent\hspace*{2.0em}\hyperref[app-scale-gap]{\makebox[2.3em][l]{\sffamily\fontsize{7.9}{10.8}\selectfont\color{papermuted}B.4}{\fontsize{8.3}{10.8}\selectfont\color{paperink}Limits of locality and the local--global scale gap}\hspace{4pt}{\color{paperrowrule}\leaders\hbox to 4.2pt{\hss.\hss}\hfill}\hspace{4pt}\makebox[1.8em][r]{\sffamily\fontsize{7.9}{10.8}\selectfont\color{papermuted}\pageref{app-scale-gap}}}\par\vspace{0.5pt}
\noindent\hspace*{2.0em}\hyperref[app-critical]{\makebox[2.3em][l]{\sffamily\fontsize{7.9}{10.8}\selectfont\color{papermuted}B.5}{\fontsize{8.3}{10.8}\selectfont\color{paperink}Why chain-level retrieval cannot fill the global slot}\hspace{4pt}{\color{paperrowrule}\leaders\hbox to 4.2pt{\hss.\hss}\hfill}\hspace{4pt}\makebox[1.8em][r]{\sffamily\fontsize{7.9}{10.8}\selectfont\color{papermuted}\pageref{app-critical}}}\par\vspace{0.5pt}
\vspace{3pt}
\noindent\hyperref[app-setup]{\makebox[2.0em][l]{\sffamily\bfseries\fontsize{8.7}{11.2}\selectfont\color{paperaccent}C}{\sffamily\bfseries\fontsize{8.7}{11.2}\selectfont\color{paperink}Setup, data and models}\hspace{4pt}{\color{paperrowrule}\leaders\hbox to 4.2pt{\hss.\hss}\hfill}\hspace{4pt}\makebox[1.8em][r]{\sffamily\bfseries\fontsize{8.5}{11.2}\selectfont\color{paperink}\pageref{app-setup}}}\par\nobreak\vspace{1pt}
\noindent\hspace*{2.0em}\hyperref[app-sampling-setup]{\makebox[2.3em][l]{\sffamily\fontsize{7.9}{10.8}\selectfont\color{papermuted}C.1}{\fontsize{8.3}{10.8}\selectfont\color{paperink}Backbone sampling and schedule}\hspace{4pt}{\color{paperrowrule}\leaders\hbox to 4.2pt{\hss.\hss}\hfill}\hspace{4pt}\makebox[1.8em][r]{\sffamily\fontsize{7.9}{10.8}\selectfont\color{papermuted}\pageref{app-sampling-setup}}}\par\vspace{0.5pt}
\noindent\hspace*{2.0em}\hyperref[app-template-free]{\makebox[2.3em][l]{\sffamily\fontsize{7.9}{10.8}\selectfont\color{papermuted}C.2}{\fontsize{8.3}{10.8}\selectfont\color{paperink}Refinement and post-sampling selection}\hspace{4pt}{\color{paperrowrule}\leaders\hbox to 4.2pt{\hss.\hss}\hfill}\hspace{4pt}\makebox[1.8em][r]{\sffamily\fontsize{7.9}{10.8}\selectfont\color{papermuted}\pageref{app-template-free}}}\par\vspace{0.5pt}
\noindent\hspace*{2.0em}\hyperref[app-data]{\makebox[2.3em][l]{\sffamily\fontsize{7.9}{10.8}\selectfont\color{papermuted}C.3}{\fontsize{8.3}{10.8}\selectfont\color{paperink}Data and splits}\hspace{4pt}{\color{paperrowrule}\leaders\hbox to 4.2pt{\hss.\hss}\hfill}\hspace{4pt}\makebox[1.8em][r]{\sffamily\fontsize{7.9}{10.8}\selectfont\color{papermuted}\pageref{app-data}}}\par\vspace{0.5pt}
\noindent\hspace*{2.0em}\hyperref[app-models]{\makebox[2.3em][l]{\sffamily\fontsize{7.9}{10.8}\selectfont\color{papermuted}C.4}{\fontsize{8.3}{10.8}\selectfont\color{paperink}Models}\hspace{4pt}{\color{paperrowrule}\leaders\hbox to 4.2pt{\hss.\hss}\hfill}\hspace{4pt}\makebox[1.8em][r]{\sffamily\fontsize{7.9}{10.8}\selectfont\color{papermuted}\pageref{app-models}}}\par\vspace{0.5pt}
\noindent\hspace*{2.0em}\hyperref[app-metrics]{\makebox[2.3em][l]{\sffamily\fontsize{7.9}{10.8}\selectfont\color{papermuted}C.5}{\fontsize{8.3}{10.8}\selectfont\color{paperink}Metrics}\hspace{4pt}{\color{paperrowrule}\leaders\hbox to 4.2pt{\hss.\hss}\hfill}\hspace{4pt}\makebox[1.8em][r]{\sffamily\fontsize{7.9}{10.8}\selectfont\color{papermuted}\pageref{app-metrics}}}\par\vspace{0.5pt}
\vspace{3pt}
\noindent\hyperref[app-agent-hillclimb]{\makebox[2.0em][l]{\sffamily\bfseries\fontsize{8.7}{11.2}\selectfont\color{paperaccent}D}{\sffamily\bfseries\fontsize{8.7}{11.2}\selectfont\color{paperink}Agent-driven algorithm search}\hspace{4pt}{\color{paperrowrule}\leaders\hbox to 4.2pt{\hss.\hss}\hfill}\hspace{4pt}\makebox[1.8em][r]{\sffamily\bfseries\fontsize{8.5}{11.2}\selectfont\color{paperink}\pageref{app-agent-hillclimb}}}\par\nobreak\vspace{1pt}
\vspace{3pt}
\noindent\hyperref[app-backbone-results]{\makebox[2.0em][l]{\sffamily\bfseries\fontsize{8.7}{11.2}\selectfont\color{paperaccent}E}{\sffamily\bfseries\fontsize{8.7}{11.2}\selectfont\color{paperink}Backbone results}\hspace{4pt}{\color{paperrowrule}\leaders\hbox to 4.2pt{\hss.\hss}\hfill}\hspace{4pt}\makebox[1.8em][r]{\sffamily\bfseries\fontsize{8.5}{11.2}\selectfont\color{paperink}\pageref{app-backbone-results}}}\par\nobreak\vspace{1pt}
\noindent\hspace*{2.0em}\hyperref[app-trained-models]{\makebox[2.3em][l]{\sffamily\fontsize{7.9}{10.8}\selectfont\color{papermuted}E.1}{\fontsize{8.3}{10.8}\selectfont\color{paperink}Chain models and comparison with trained models}\hspace{4pt}{\color{paperrowrule}\leaders\hbox to 4.2pt{\hss.\hss}\hfill}\hspace{4pt}\makebox[1.8em][r]{\sffamily\fontsize{7.9}{10.8}\selectfont\color{papermuted}\pageref{app-trained-models}}}\par\vspace{0.5pt}
\noindent\hspace*{2.0em}\hyperref[app-selection]{\makebox[2.3em][l]{\sffamily\fontsize{7.9}{10.8}\selectfont\color{papermuted}E.2}{\fontsize{8.3}{10.8}\selectfont\color{paperink}Component ablations, template-free stages and post-sampling selection}\hspace{4pt}{\color{paperrowrule}\leaders\hbox to 4.2pt{\hss.\hss}\hfill}\hspace{4pt}\makebox[1.8em][r]{\sffamily\fontsize{7.9}{10.8}\selectfont\color{papermuted}\pageref{app-selection}}}\par\vspace{0.5pt}
\noindent\hspace*{2.0em}\hyperref[app-fragment-libraries]{\makebox[2.3em][l]{\sffamily\fontsize{7.9}{10.8}\selectfont\color{papermuted}E.3}{\fontsize{8.3}{10.8}\selectfont\color{paperink}Library scaling and fragment redundancy}\hspace{4pt}{\color{paperrowrule}\leaders\hbox to 4.2pt{\hss.\hss}\hfill}\hspace{4pt}\makebox[1.8em][r]{\sffamily\fontsize{7.9}{10.8}\selectfont\color{papermuted}\pageref{app-fragment-libraries}}}\par\vspace{0.5pt}
\noindent\hspace*{2.0em}\hyperref[app-sample-gallery]{\makebox[2.3em][l]{\sffamily\fontsize{7.9}{10.8}\selectfont\color{papermuted}E.4}{\fontsize{8.3}{10.8}\selectfont\color{paperink}Gallery of generated samples}\hspace{4pt}{\color{paperrowrule}\leaders\hbox to 4.2pt{\hss.\hss}\hfill}\hspace{4pt}\makebox[1.8em][r]{\sffamily\fontsize{7.9}{10.8}\selectfont\color{papermuted}\pageref{app-sample-gallery}}}\par\vspace{0.5pt}
\vspace{3pt}
\noindent\hyperref[app-implementation]{\makebox[2.0em][l]{\sffamily\bfseries\fontsize{8.7}{11.2}\selectfont\color{paperaccent}F}{\sffamily\bfseries\fontsize{8.7}{11.2}\selectfont\color{paperink}Implementation and efficiency}\hspace{4pt}{\color{paperrowrule}\leaders\hbox to 4.2pt{\hss.\hss}\hfill}\hspace{4pt}\makebox[1.8em][r]{\sffamily\bfseries\fontsize{8.5}{11.2}\selectfont\color{paperink}\pageref{app-implementation}}}\par\nobreak\vspace{1pt}
\noindent\hspace*{2.0em}\hyperref[app-search]{\makebox[2.3em][l]{\sffamily\fontsize{7.9}{10.8}\selectfont\color{papermuted}F.1}{\fontsize{8.3}{10.8}\selectfont\color{paperink}Candidate retrieval}\hspace{4pt}{\color{paperrowrule}\leaders\hbox to 4.2pt{\hss.\hss}\hfill}\hspace{4pt}\makebox[1.8em][r]{\sffamily\fontsize{7.9}{10.8}\selectfont\color{papermuted}\pageref{app-search}}}\par\vspace{0.5pt}
\noindent\hspace*{2.0em}\hyperref[app-speed]{\makebox[2.3em][l]{\sffamily\fontsize{7.9}{10.8}\selectfont\color{papermuted}F.2}{\fontsize{8.3}{10.8}\selectfont\color{paperink}Runtime bottlenecks, CPU optimizations and sampling speed}\hspace{4pt}{\color{paperrowrule}\leaders\hbox to 4.2pt{\hss.\hss}\hfill}\hspace{4pt}\makebox[1.8em][r]{\sffamily\fontsize{7.9}{10.8}\selectfont\color{papermuted}\pageref{app-speed}}}\par\vspace{0.5pt}
\noindent\hspace*{2.0em}\hyperref[app-steps]{\makebox[2.3em][l]{\sffamily\fontsize{7.9}{10.8}\selectfont\color{papermuted}F.3}{\fontsize{8.3}{10.8}\selectfont\color{paperink}Integration steps and equilibration}\hspace{4pt}{\color{paperrowrule}\leaders\hbox to 4.2pt{\hss.\hss}\hfill}\hspace{4pt}\makebox[1.8em][r]{\sffamily\fontsize{7.9}{10.8}\selectfont\color{papermuted}\pageref{app-steps}}}\par\vspace{0.5pt}
\noindent\hspace*{2.0em}\hyperref[app-browser]{\makebox[2.3em][l]{\sffamily\fontsize{7.9}{10.8}\selectfont\color{papermuted}F.4}{\fontsize{8.3}{10.8}\selectfont\color{paperink}HTMLdiffusion: in-browser sampler and visualizer}\hspace{4pt}{\color{paperrowrule}\leaders\hbox to 4.2pt{\hss.\hss}\hfill}\hspace{4pt}\makebox[1.8em][r]{\sffamily\fontsize{7.9}{10.8}\selectfont\color{papermuted}\pageref{app-browser}}}\par\vspace{0.5pt}
\vspace{3pt}
\noindent\hyperref[app-scaffold]{\makebox[2.0em][l]{\sffamily\bfseries\fontsize{8.7}{11.2}\selectfont\color{paperaccent}G}{\sffamily\bfseries\fontsize{8.7}{11.2}\selectfont\color{paperink}Motif scaffolding}\hspace{4pt}{\color{paperrowrule}\leaders\hbox to 4.2pt{\hss.\hss}\hfill}\hspace{4pt}\makebox[1.8em][r]{\sffamily\bfseries\fontsize{8.5}{11.2}\selectfont\color{paperink}\pageref{app-scaffold}}}\par\nobreak\vspace{1pt}
\noindent\hspace*{2.0em}\hyperref[app-scaffold-factor]{\makebox[2.3em][l]{\sffamily\fontsize{7.9}{10.8}\selectfont\color{papermuted}G.1}{\fontsize{8.3}{10.8}\selectfont\color{paperink}Motif likelihood conditioning}\hspace{4pt}{\color{paperrowrule}\leaders\hbox to 4.2pt{\hss.\hss}\hfill}\hspace{4pt}\makebox[1.8em][r]{\sffamily\fontsize{7.9}{10.8}\selectfont\color{papermuted}\pageref{app-scaffold-factor}}}\par\vspace{0.5pt}
\noindent\hspace*{2.0em}\hyperref[app-scaffold-algorithm]{\makebox[2.3em][l]{\sffamily\fontsize{7.9}{10.8}\selectfont\color{papermuted}G.2}{\fontsize{8.3}{10.8}\selectfont\color{paperink}Scaffolding algorithm}\hspace{4pt}{\color{paperrowrule}\leaders\hbox to 4.2pt{\hss.\hss}\hfill}\hspace{4pt}\makebox[1.8em][r]{\sffamily\fontsize{7.9}{10.8}\selectfont\color{papermuted}\pageref{app-scaffold-algorithm}}}\par\vspace{0.5pt}
\noindent\hspace*{2.0em}\hyperref[app-scaffold-protocol]{\makebox[2.3em][l]{\sffamily\fontsize{7.9}{10.8}\selectfont\color{papermuted}G.3}{\fontsize{8.3}{10.8}\selectfont\color{paperink}Benchmark protocol and baselines}\hspace{4pt}{\color{paperrowrule}\leaders\hbox to 4.2pt{\hss.\hss}\hfill}\hspace{4pt}\makebox[1.8em][r]{\sffamily\fontsize{7.9}{10.8}\selectfont\color{papermuted}\pageref{app-scaffold-protocol}}}\par\vspace{0.5pt}
\noindent\hspace*{2.0em}\hyperref[app-scaffold-ablations]{\makebox[2.3em][l]{\sffamily\fontsize{7.9}{10.8}\selectfont\color{papermuted}G.4}{\fontsize{8.3}{10.8}\selectfont\color{paperink}Ablations}\hspace{4pt}{\color{paperrowrule}\leaders\hbox to 4.2pt{\hss.\hss}\hfill}\hspace{4pt}\makebox[1.8em][r]{\sffamily\fontsize{7.9}{10.8}\selectfont\color{papermuted}\pageref{app-scaffold-ablations}}}\par\vspace{0.5pt}
\noindent\hspace*{2.0em}\hyperref[app-scaffold-results]{\makebox[2.3em][l]{\sffamily\fontsize{7.9}{10.8}\selectfont\color{papermuted}G.5}{\fontsize{8.3}{10.8}\selectfont\color{paperink}Detailed results}\hspace{4pt}{\color{paperrowrule}\leaders\hbox to 4.2pt{\hss.\hss}\hfill}\hspace{4pt}\makebox[1.8em][r]{\sffamily\fontsize{7.9}{10.8}\selectfont\color{papermuted}\pageref{app-scaffold-results}}}\par\vspace{0.5pt}
\vspace{3pt}
\noindent\hyperref[app-sketches]{\makebox[2.0em][l]{\sffamily\bfseries\fontsize{8.7}{11.2}\selectfont\color{paperaccent}H}{\sffamily\bfseries\fontsize{8.7}{11.2}\selectfont\color{paperink}Topology sketches}\hspace{4pt}{\color{paperrowrule}\leaders\hbox to 4.2pt{\hss.\hss}\hfill}\hspace{4pt}\makebox[1.8em][r]{\sffamily\bfseries\fontsize{8.5}{11.2}\selectfont\color{paperink}\pageref{app-sketches}}}\par\nobreak\vspace{1pt}
\noindent\hspace*{2.0em}\hyperref[app-sketches-chain-level]{\makebox[2.3em][l]{\sffamily\fontsize{7.9}{10.8}\selectfont\color{papermuted}H.1}{\fontsize{8.3}{10.8}\selectfont\color{paperink}Sketch conditioning at the chain level}\hspace{4pt}{\color{paperrowrule}\leaders\hbox to 4.2pt{\hss.\hss}\hfill}\hspace{4pt}\makebox[1.8em][r]{\sffamily\fontsize{7.9}{10.8}\selectfont\color{papermuted}\pageref{app-sketches-chain-level}}}\par\vspace{0.5pt}
\noindent\hspace*{2.0em}\hyperref[app-sketches-single-sheet]{\makebox[2.3em][l]{\sffamily\fontsize{7.9}{10.8}\selectfont\color{papermuted}H.2}{\fontsize{8.3}{10.8}\selectfont\color{paperink}New topologies from single-sheet sketches}\hspace{4pt}{\color{paperrowrule}\leaders\hbox to 4.2pt{\hss.\hss}\hfill}\hspace{4pt}\makebox[1.8em][r]{\sffamily\fontsize{7.9}{10.8}\selectfont\color{papermuted}\pageref{app-sketches-single-sheet}}}\par\vspace{0.5pt}
\noindent\hspace*{2.0em}\hyperref[app-sketches-by-hand]{\makebox[2.3em][l]{\sffamily\fontsize{7.9}{10.8}\selectfont\color{papermuted}H.3}{\fontsize{8.3}{10.8}\selectfont\color{paperink}Hand-drawn sketches}\hspace{4pt}{\color{paperrowrule}\leaders\hbox to 4.2pt{\hss.\hss}\hfill}\hspace{4pt}\makebox[1.8em][r]{\sffamily\fontsize{7.9}{10.8}\selectfont\color{papermuted}\pageref{app-sketches-by-hand}}}\par\vspace{0.5pt}
\noindent\hspace*{2.0em}\hyperref[app-sketches-fold-left-out]{\makebox[2.3em][l]{\sffamily\fontsize{7.9}{10.8}\selectfont\color{papermuted}H.4}{\fontsize{8.3}{10.8}\selectfont\color{paperink}Leave-fold-out evaluation}\hspace{4pt}{\color{paperrowrule}\leaders\hbox to 4.2pt{\hss.\hss}\hfill}\hspace{4pt}\makebox[1.8em][r]{\sffamily\fontsize{7.9}{10.8}\selectfont\color{papermuted}\pageref{app-sketches-fold-left-out}}}\par\vspace{0.5pt}
\vspace{3pt}
\noindent\hyperref[app-joint]{\makebox[2.0em][l]{\sffamily\bfseries\fontsize{8.7}{11.2}\selectfont\color{paperaccent}I}{\sffamily\bfseries\fontsize{8.7}{11.2}\selectfont\color{paperink}Sequence, side chains and all atoms}\hspace{4pt}{\color{paperrowrule}\leaders\hbox to 4.2pt{\hss.\hss}\hfill}\hspace{4pt}\makebox[1.8em][r]{\sffamily\bfseries\fontsize{8.5}{11.2}\selectfont\color{paperink}\pageref{app-joint}}}\par\nobreak\vspace{1pt}
\noindent\hspace*{2.0em}\hyperref[app-joint-energy]{\makebox[2.3em][l]{\sffamily\fontsize{7.9}{10.8}\selectfont\color{papermuted}I.1}{\fontsize{8.3}{10.8}\selectfont\color{paperink}Sequence and side-chain energy}\hspace{4pt}{\color{paperrowrule}\leaders\hbox to 4.2pt{\hss.\hss}\hfill}\hspace{4pt}\makebox[1.8em][r]{\sffamily\fontsize{7.9}{10.8}\selectfont\color{papermuted}\pageref{app-joint-energy}}}\par\vspace{0.5pt}
\noindent\hspace*{2.0em}\hyperref[app-joint-sampling]{\makebox[2.3em][l]{\sffamily\fontsize{7.9}{10.8}\selectfont\color{papermuted}I.2}{\fontsize{8.3}{10.8}\selectfont\color{paperink}Sequence and side-chain sampling}\hspace{4pt}{\color{paperrowrule}\leaders\hbox to 4.2pt{\hss.\hss}\hfill}\hspace{4pt}\makebox[1.8em][r]{\sffamily\fontsize{7.9}{10.8}\selectfont\color{papermuted}\pageref{app-joint-sampling}}}\par\vspace{0.5pt}
\noindent\hspace*{2.0em}\hyperref[app-joint-all-atom]{\makebox[2.3em][l]{\sffamily\fontsize{7.9}{10.8}\selectfont\color{papermuted}I.3}{\fontsize{8.3}{10.8}\selectfont\color{paperink}All-atom model}\hspace{4pt}{\color{paperrowrule}\leaders\hbox to 4.2pt{\hss.\hss}\hfill}\hspace{4pt}\makebox[1.8em][r]{\sffamily\fontsize{7.9}{10.8}\selectfont\color{papermuted}\pageref{app-joint-all-atom}}}\par\vspace{0.5pt}
\noindent\hspace*{2.0em}\hyperref[app-joint-protocol]{\makebox[2.3em][l]{\sffamily\fontsize{7.9}{10.8}\selectfont\color{papermuted}I.4}{\fontsize{8.3}{10.8}\selectfont\color{paperink}Protocol}\hspace{4pt}{\color{paperrowrule}\leaders\hbox to 4.2pt{\hss.\hss}\hfill}\hspace{4pt}\makebox[1.8em][r]{\sffamily\fontsize{7.9}{10.8}\selectfont\color{papermuted}\pageref{app-joint-protocol}}}\par\vspace{0.5pt}
\noindent\hspace*{2.0em}\hyperref[app-joint-parts]{\makebox[2.3em][l]{\sffamily\fontsize{7.9}{10.8}\selectfont\color{papermuted}I.5}{\fontsize{8.3}{10.8}\selectfont\color{paperink}Ablations}\hspace{4pt}{\color{paperrowrule}\leaders\hbox to 4.2pt{\hss.\hss}\hfill}\hspace{4pt}\makebox[1.8em][r]{\sffamily\fontsize{7.9}{10.8}\selectfont\color{papermuted}\pageref{app-joint-parts}}}\par\vspace{0.5pt}
\vspace{3pt}
\noindent\hyperref[app-interpretability]{\makebox[2.0em][l]{\sffamily\bfseries\fontsize{8.7}{11.2}\selectfont\color{paperaccent}J}{\sffamily\bfseries\fontsize{8.7}{11.2}\selectfont\color{paperink}Interpretability}\hspace{4pt}{\color{paperrowrule}\leaders\hbox to 4.2pt{\hss.\hss}\hfill}\hspace{4pt}\makebox[1.8em][r]{\sffamily\bfseries\fontsize{8.5}{11.2}\selectfont\color{paperink}\pageref{app-interpretability}}}\par\nobreak\vspace{1pt}
\noindent\hspace*{2.0em}\hyperref[app-likelihood]{\makebox[2.3em][l]{\sffamily\fontsize{7.9}{10.8}\selectfont\color{papermuted}J.1}{\fontsize{8.3}{10.8}\selectfont\color{paperink}The likelihood and shared evaluation protocol}\hspace{4pt}{\color{paperrowrule}\leaders\hbox to 4.2pt{\hss.\hss}\hfill}\hspace{4pt}\makebox[1.8em][r]{\sffamily\fontsize{7.9}{10.8}\selectfont\color{papermuted}\pageref{app-likelihood}}}\par\vspace{0.5pt}
\noindent\hspace*{2.0em}\hyperref[app-decoys-mutants]{\makebox[2.3em][l]{\sffamily\fontsize{7.9}{10.8}\selectfont\color{papermuted}J.2}{\fontsize{8.3}{10.8}\selectfont\color{paperink}Structure scoring: Rosetta decoys and CASP15 models}\hspace{4pt}{\color{paperrowrule}\leaders\hbox to 4.2pt{\hss.\hss}\hfill}\hspace{4pt}\makebox[1.8em][r]{\sffamily\fontsize{7.9}{10.8}\selectfont\color{papermuted}\pageref{app-decoys-mutants}}}\par\vspace{0.5pt}
\noindent\hspace*{2.0em}\hyperref[app-sidechain-ddg]{\makebox[2.3em][l]{\sffamily\fontsize{7.9}{10.8}\selectfont\color{papermuted}J.3}{\fontsize{8.3}{10.8}\selectfont\color{paperink}Mutational stability, antisymmetry and binding}\hspace{4pt}{\color{paperrowrule}\leaders\hbox to 4.2pt{\hss.\hss}\hfill}\hspace{4pt}\makebox[1.8em][r]{\sffamily\fontsize{7.9}{10.8}\selectfont\color{papermuted}\pageref{app-sidechain-ddg}}}\par\vspace{0.5pt}
\noindent\hspace*{2.0em}\hyperref[app-membrane-surgery]{\makebox[2.3em][l]{\sffamily\fontsize{7.9}{10.8}\selectfont\color{papermuted}J.4}{\fontsize{8.3}{10.8}\selectfont\color{paperink}Query-time library edits: active sites and transmembrane proteins}\hspace{4pt}{\color{paperrowrule}\leaders\hbox to 4.2pt{\hss.\hss}\hfill}\hspace{4pt}\makebox[1.8em][r]{\sffamily\fontsize{7.9}{10.8}\selectfont\color{papermuted}\pageref{app-membrane-surgery}}}\par\vspace{0.5pt}
\noindent\hspace*{2.0em}\hyperref[app-conformational-paths]{\makebox[2.3em][l]{\sffamily\fontsize{7.9}{10.8}\selectfont\color{papermuted}J.5}{\fontsize{8.3}{10.8}\selectfont\color{paperink}Backbone energy landscapes: conformational paths and interfaces}\hspace{4pt}{\color{paperrowrule}\leaders\hbox to 4.2pt{\hss.\hss}\hfill}\hspace{4pt}\makebox[1.8em][r]{\sffamily\fontsize{7.9}{10.8}\selectfont\color{papermuted}\pageref{app-conformational-paths}}}\par\vspace{0.5pt}
\vspace{3pt}
\noindent\hyperref[additional-references-for-the-appendix]{\makebox[2.0em][l]{\sffamily\bfseries\fontsize{8.7}{11.2}\selectfont\color{paperaccent}}{\sffamily\bfseries\fontsize{8.7}{11.2}\selectfont\color{paperink}Additional references for the appendix}\hspace{4pt}{\color{paperrowrule}\leaders\hbox to 4.2pt{\hss.\hss}\hfill}\hspace{4pt}\makebox[1.8em][r]{\sffamily\bfseries\fontsize{8.5}{11.2}\selectfont\color{paperink}\pageref{additional-references-for-the-appendix}}}\par\nobreak\vspace{1pt}
\vspace{7pt}{\color{paperrowrule}\hrule height 0.5pt}
\endgroup}\clearpage

\subsection*{A. Derivations}\label{app-derivations}
\addcontentsline{toc}{subsection}{A. Derivations}

This appendix derives the estimators used in \OracleDiff{} and the
reference quantities tested in
Appendix~\hyperref[app-kernel-narrows]{B}; core notation is summarized
in Table~\hyperref[tbl-notation]{A1}. We derive the
rotation-marginalized empirical denoiser and its chain-level copying
limit (Appendix~\hyperref[app-empirical-denoiser]{A.1}), the mode
spectrum of correlated diffusion ({[}\hyperref[ref-3]{3}{]};
Appendix~\hyperref[app-correlated-modes]{A.2}), the linear denoiser
baseline (Appendix~\hyperref[app-linear-denoiser]{A.3}),
overlapping-token products, Gaussian merging, smooth-mode separation and
smoothed chain kernels (Appendix~\hyperref[app-token-merge]{A.4}), and
energy-tilted sampling~(Appendix~\hyperref[app-tilt]{A.5}).

\begingroup\fontsize{7}{8.4}\selectfont\ttfamily\setlength{\tabcolsep}{3pt}\renewcommand{\arraystretch}{1.02}\wholetable
\begin{longtable}[]{@{}
  >{\raggedright\arraybackslash}p{(\linewidth - 2\tabcolsep) * \real{0.4094}}
  >{\raggedright\arraybackslash}p{(\linewidth - 2\tabcolsep) * \real{0.5706}}@{}}
\caption{\tabletarget{tbl-notation}Summary of recurring symbols used
across the main text and appendices.}\tabularnewline
\toprule\noalign{}
\begin{minipage}[b]{\linewidth}\raggedright
{\tblheadfont Symbol}
\end{minipage} & \begin{minipage}[b]{\linewidth}\raggedright
{\tblheadfont Meaning}
\end{minipage} \\
\midrule\noalign{}
\endfirsthead
\toprule\noalign{}
\begin{minipage}[b]{\linewidth}\raggedright
{\tblheadfont Symbol}
\end{minipage} & \begin{minipage}[b]{\linewidth}\raggedright
{\tblheadfont Meaning}
\end{minipage} \\
\midrule\noalign{}
\endhead
\bottomrule\noalign{}
\endlastfoot
\(\mathbf{x}_0, \mathbf{x}_t, \tilde{\mathbf{x}}, \hat{\mathbf{x}}_0\) &
Clean CA backbone, noisy chain at time \(t\), rescaled noisy chain
\(\mathbf{x}_t / \alpha_t\), and denoised estimate (\(L \times 3\)) \\
\tblrowrule \(\mathbf{y}_j\) & Training chain or library fragment \(j\)
(\(j = 1, \dots, N\)) \\
\tblrowrule \(\alpha_t, \sigma_t, \lambda\) & Forward signal and noise
scales and log SNR \(\lambda = -2\ln(\sigma_t / \alpha_t)\) \\
\tblrowrule \(\mathbf{R}, \boldsymbol{\Sigma}, \boldsymbol{\Lambda}\) &
Correlated-noise factor, centered covariance
\(\boldsymbol{\Sigma} = \mathbf{R}\mathbf{R}^\top\), and noise precision
\(\boldsymbol{\Lambda} = e^{\lambda}\boldsymbol{\Sigma}^{-1}\) \\
\tblrowrule \(\mathbf{u}_k, \nu_k, \mathbf{U}, K\) & Correlated-noise
eigenmodes and eigenvalues, matrix
\(\mathbf{U} = [\mathbf{u}_1, \dots, \mathbf{u}_K]\) of the \(K\)
smoothest modes \\
\tblrowrule \(L, L_{\mathrm{win}}, N\) & Chain length, contiguous window
length, and library size \\
\tblrowrule \(w_j, S, N_{\mathrm{eff}}\) & Softmax posterior weights,
Shannon entropy \(S = -\sum_j w_j \ln w_j\), and effective count
\(N_{\mathrm{eff}} = 1 / \sum_j w_j^2\) \\
\tblrowrule \(\mathbf{f}, \mathbf{c}, s\) & Merged local estimate,
chain-model smooth-mode estimate, and global blend strength
\(s \in [0, 1]\) \\
\tblrowrule \(E_{\mathrm{bb}}, E_{\mathrm{seq}}, E_{\mathrm{sc}}\) &
Backbone, sequence-count, and side-chain contact energies (lower is
better) \\
\end{longtable}
\endgroup

\subsubsection*{A.1 Empirical denoiser, rigid invariance and why chains
copy}\label{app-empirical-denoiser}
\addcontentsline{toc}{subsubsection}{A.1 Empirical denoiser, rigid
invariance and why chains copy}

This subsection derives the closed-form empirical denoiser, its integral
over rigid motions, and why chain-level retrieval copies at
moderate~noise.

\textbf{Conditional mean.} Represent a protein backbone of \(L\)
residues by its \(L \times 3\) CA coordinate matrix \(\mathbf{x}_0\). A
diffusion model is trained by regression: draw a clean CA backbone
\(\mathbf{x}_0\), noise it to \(\mathbf{x}_t\), and minimize
\(\|f(\mathbf{x}_t) - \mathbf{x}_0\|^2\). Because the model observes
only \(\mathbf{x}_t\), multiple clean structures remain consistent with
the input. For a fixed \(\mathbf{x}_t\), the expected squared loss of
any prediction \(\mathbf{a}\) splits into two nonnegative~terms,

\[\mathbb{E}\big[\|\mathbf{a} - \mathbf{x}_0\|^2 \mid \mathbf{x}_t\big] = \big\|\mathbf{a} - \mathbb{E}[\mathbf{x}_0 \mid \mathbf{x}_t]\big\|^2 + \mathrm{tr}\,\mathrm{Cov}(\mathbf{x}_0 \mid \mathbf{x}_t).\]

Only the first term depends on \(\mathbf{a}\), so the unique minimizer
is the posterior mean
\(f^*(\mathbf{x}_t) = \mathbb{E}[\mathbf{x}_0 \mid \mathbf{x}_t]\).
Under the true protein distribution \(p_{\mathrm{true}}\), \(f^*\) is
the unobtainable oracle, and expected denoising error on held-out native
proteins equals expected squared distance to the oracle plus an
irreducible variance term independent of \(f\). Score and noise
prediction are affine rescalings of this conditional mean (Tweedie's
formula; {[}\hyperref[ref-131]{131}, \hyperref[ref-132]{132}{]}).
Training never computes the posterior; the regression averages over
plausible \(\mathbf{x}_0\) implicitly. Under a finite training set, the
exact minimizer is the empirical denoiser~below.

\textbf{Softmax posterior.} Under correlated diffusion,
\(\mathbf{x}_t = \alpha_t \mathbf{x}_0 + \sigma_t \mathbf{R}\mathbf{z}\)
with \(\mathbf{z} \sim \mathcal{N}(\mathbf{0}, \mathbf{I})\) and noise
covariance \(\boldsymbol{\Sigma} = \mathbf{R}\mathbf{R}^\top\), write
\(\tilde{\mathbf{x}} = \mathbf{x}_t / \alpha_t = \mathbf{x}_0 + e^{-\lambda/2}\mathbf{R}\mathbf{z}\)
for the rescaled noisy chain at log SNR
\(\lambda = -2\ln(\sigma_t / \alpha_t)\). Replacing
\(p_{\mathrm{true}}\) with the empirical prior over \(N\) training CA
chains,
\(p_{\mathcal D}(\mathbf{x}_0) = \frac1N \sum_j \delta(\mathbf{x}_0 - \mathbf{y}_j)\),
gives a discrete posterior over the~library,

\[p_{\mathcal D}(\mathbf{y}_j \mid \mathbf{x}_t) = \frac{\mathcal N(\tilde{\mathbf{x}};\ \mathbf{y}_j,\ e^{-\lambda}\boldsymbol{\Sigma})}{\sum_{j'} \mathcal N(\tilde{\mathbf{x}};\ \mathbf{y}_{j'},\ e^{-\lambda}\boldsymbol{\Sigma})} .\]

The uniform prior weight \(1/N\) and the Gaussian normalizing constant
are shared across \(j\) and cancel, leaving the softmax weights \(w_j\)
of Section~\hyperref[sec-oracle-diffusion]{2} and posterior mean
\(\hat{\mathbf{x}}_0 = \sum_j w_j \mathbf{y}_j\). Writing
\(\boldsymbol{\Lambda} = e^{\lambda}\boldsymbol{\Sigma}^{-1}\) (the
pseudo-inverse of the centered covariance) and
\(\|\mathbf{u}\|_{\boldsymbol{\Lambda}}^2 = \mathrm{tr}(\mathbf{u}^\top \boldsymbol{\Lambda}\mathbf{u})\)
for the precision-weighted squared norm, expanding
\(-\tfrac12 \|\tilde{\mathbf{x}} - \mathbf{y}_j\|_{\boldsymbol{\Lambda}}^2\)
and dropping the
\(-\tfrac12 \|\tilde{\mathbf{x}}\|_{\boldsymbol{\Lambda}}^2\) term
common to all entries yields the form evaluated in the~code:

\[w_j = \mathrm{softmax}_j\Big(\mathrm{tr}\big(\mathbf{y}_j^\top \boldsymbol{\Lambda} \tilde{\mathbf{x}}\big) - \tfrac12\,\mathrm{tr}\big(\mathbf{y}_j^\top \boldsymbol{\Lambda} \mathbf{y}_j\big)\Big).\]

The first term measures alignment between candidate \(\mathbf{y}_j\) and
\(\tilde{\mathbf{x}}\) in noise-precision units; the second is a
precomputed self-energy term for each library entry. For a local token,
\(\boldsymbol{\Sigma}\) is replaced by its marginal
\(\boldsymbol{\Sigma}_p\) over the token's residues. Because the
uncentered correlated diffusion process is Markov along the sequence,
its marginal precision over any sequence-ordered residue subset \(p\) is
tridiagonal, and marginalizing out translation cancels the global
centering term so scoring a candidate takes time linear in the
token's~length.

\textbf{Translation and rotation.} A protein has no preferred position
or orientation in space, so each library entry stands for all of its
rigid copies, and we integrate over translations and rotations
analytically. For local tokens, removing rigid motions and sequence
position pools recurring local geometries across unrelated proteins and
positions along the chain. Integrating translation under a flat prior
projects out constant shifts in the noise-precision metric, which is
equivalent to centering the rescaled noisy token
\(\tilde{\mathbf{x}}_p\) and every library entry \(\mathbf{y}_j\) with
weights proportional to \(\boldsymbol{\Lambda}_p \mathbf{1}\) (canceling
the global centering term of \(\boldsymbol{\Sigma}\) so the uncentered
tridiagonal precision applies directly). Integrating rotation
\(\mathbf{Q}\) over SO(3) under the uniform measure then gives, with
\(\boldsymbol{\Lambda}_p = e^{\lambda}\boldsymbol{\Sigma}_p^{-1}\),

\[w_j = \mathrm{softmax}_j\Big[\ln \int_{\mathrm{SO}(3)} \exp \mathrm{tr}\big(\mathbf{Q}^\top \mathbf{y}_j^\top \boldsymbol{\Lambda}_p \tilde{\mathbf{x}}_p\big)\, d\mathbf{Q} - \tfrac12 \mathrm{tr}\big(\mathbf{y}_j^\top \boldsymbol{\Lambda}_p \mathbf{y}_j\big)\Big], \qquad \hat{\mathbf{x}}_0(\tilde{\mathbf{x}}_p) = \sum_j w_j\, \mathbf{y}_j\, \mathbb{E}[\mathbf{Q} \mid \tilde{\mathbf{x}}_p, \mathbf{y}_j] ,\]

with coordinates as rows so that \(\mathbf{y}_j\mathbf{Q}\) is the
rotated~entry.

\textbf{Limiting behavior.} At high noise
(\(\boldsymbol{\Lambda}_p \to \mathbf{0}\)), the rotation posterior
spreads nearly uniformly over SO(3) and
\(\mathbb{E}[\mathbf{Q} \mid \tilde{\mathbf{x}}_p, \mathbf{y}_j] \approx \frac{1}{3}\mathbf{y}_j^\top \boldsymbol{\Lambda}_p \tilde{\mathbf{x}}_p\),
reducing retrieval to linear shrinkage
(Appendix~\hyperref[app-linear-denoiser]{A.3}). At low noise, the
integral concentrates around the optimal precision-weighted rigid
superposition (Kabsch alignment) of \(\mathbf{y}_j\) onto
\(\tilde{\mathbf{x}}_p\).

Numerically, the rotation integral is the normalizing constant of a
matrix Fisher distribution over SO(3) {[}\hyperref[ref-133]{133},
\hyperref[ref-134]{134}{]} parameterized by the \(3 \times 3\)
cross-covariance
\(\mathbf{y}_j^\top \boldsymbol{\Lambda}_p \tilde{\mathbf{x}}_p\). Via
singular value decomposition, it reduces to a one-dimensional integral
evaluated by quadrature, switching to a Laplace approximation when the
rotation posterior is sharp. Daigavane et
al.~{[}\hyperref[ref-135]{135}{]} derive the same rotation posterior for
point clouds under uncorrelated noise, with rigid superposition as its
low-noise limit. The per-residue variance a token reports includes both
the spread across fragments and the uncertainty in their orientations.
The chain-level empirical denoiser in Figs.~\hyperref[fig-denoiser]{1}a,
\hyperref[fig-oracle-curves]{A3}a, b and \hyperref[fig-collapse]{A13}a,
b applies this formula with the token taken as the entire~chain.

\textbf{Chain-level copying.} Matching evidence adds up residue by
residue, causing full chains to collapse onto a single training protein
at moderate noise while short windows stay broad. Suppose the noisy
chain was drawn from \(\mathbf{y}_1\), so
\(\tilde{\mathbf{x}} = \mathbf{y}_1 + \boldsymbol{\eta}\) with
\(\boldsymbol{\eta} = e^{-\lambda/2}\mathbf{R}\mathbf{z}\). With
\(\boldsymbol{\Delta} = \mathbf{y}_1 - \mathbf{y}_{j'}\) denoting the
difference to another entry \(\mathbf{y}_{j'}\), the log-odds of
\(\mathbf{y}_1\) over \(\mathbf{y}_{j'}\) is

\[\ln \frac{w_1}{w_{j'}} = \tfrac12 \|\boldsymbol{\Delta}\|^2_{\boldsymbol{\Lambda}} + \mathrm{tr}\big(\boldsymbol{\Delta}^\top \boldsymbol{\Lambda} \boldsymbol{\eta}\big) .\]

The noise term
\(\mathrm{tr}(\boldsymbol{\Delta}^\top \boldsymbol{\Lambda} \boldsymbol{\eta})\)
has mean zero and variance
\(\|\boldsymbol{\Delta}\|^2_{\boldsymbol{\Lambda}}\), so the log-odds
has mean
\(m = \tfrac12 \|\boldsymbol{\Delta}\|^2_{\boldsymbol{\Lambda}}\) and
standard deviation \(\sqrt{2m}\). Once \(m\) exceeds \(2\ln N\) against
\(N\) competitors (matching the Gaussian mutual-information bound
\(I(\mathbf{x}_0; \tilde{\mathbf{x}}) \le \tfrac12\mathrm{tr}(\boldsymbol{\Lambda}\mathbf{S}) = \tfrac12\mathbb{E}[m]\)
crossing \(\ln N\) in Appendix~\hyperref[app-windows]{B.1}),
\(\mathbf{y}_1\) dominates the softmax. Because
\(\|\boldsymbol{\Delta}\|^2_{\boldsymbol{\Lambda}}\) sums squared
deviations over all residues in the query, \(m\) scales linearly with
token length at fixed noise level and per-residue distance. A full chain
accumulates enough evidence across 100 to 300 residues to single out one
training protein while still at high noise
(Appendix~\hyperref[app-critical]{B.5}); a 9-residue window sums far
fewer terms and continues averaging across many fragments until low
noise~(Appendix~\hyperref[app-windows]{B.1}).

\textbf{Any forward process.} This copying limit is not specific to
Gaussian noise. For any forward kernel
\(p(\mathbf{x}_t \mid \mathbf{x}_0)\) starting at the data, the
empirical posterior remains discrete with weights
\(w_j \propto p(\mathbf{x}_t \mid \mathbf{y}_j)\), so
\(\mathbb{E}_{p_{\mathcal D}}[\mathbf{x}_0 \mid \mathbf{x}_t] = \sum_j w_j \mathbf{y}_j\)
always lies in the convex hull of the training chains and their rigid
copies, and the exact reverse process ends on the training set. Changing
the noise kernel shifts the noise level at which the weights narrow, not
the memorizing~endpoint.

\subsubsection*{A.2 Correlated diffusion and mode
spectra}\label{app-correlated-modes}
\addcontentsline{toc}{subsubsection}{A.2 Correlated diffusion and mode
spectra}

Under uncorrelated (isotropic) noise, natural signals emerge
coarse-to-fine because low-frequency modes carry far more variance than
high-frequency detail. Correlated diffusion on protein backbones does
not share this spectral ordering: matching the noise covariance to a
polymer equalizes signal-to-noise across spatial frequencies, so token
size rather than frequency orders the~run.

\textbf{Correlated noise construction.} Following Ingraham et
al.~{[}\hyperref[ref-3]{3}{]}, the forward noise is built as a
stationary Gaussian AR(1) polymer over the \(4L\) backbone atoms (N, CA,
C, O per residue) with step scale \(a \approx 1.56\) Å:

\[\mathbf{g}_0 = \frac{a}{\sqrt{1 - B^2}}\,\mathbf{z}_0, \qquad \mathbf{g}_m = B\,\mathbf{g}_{m-1} + a\,\mathbf{z}_m \quad (m = 1, \dots, 4L - 1), \qquad \mathbf{z}_m \stackrel{\text{i.i.d.}}{\sim} \mathcal{N}(\mathbf{0}, \mathbf{I}_3),\]

where the correlation factor \(B \in (0, 1)\) is solved from \(4L\) so
the Gaussian chain reproduces globular protein radius-of-gyration
scaling (\(R_g \propto (4L)^{0.4}\)), followed by partial mean-centering
\(\mathbf{g}_m \leftarrow \mathbf{g}_m - (1 - \sqrt{1 - B^2})\,\bar{\mathbf{g}}\).
Restricting this \(4L\)-atom process to the \(L\) CA positions
(\(m = 4i + 1\), \(i = 0, \dots, L - 1\)) defines the exact CA marginal
covariance \(\mathbf{S}_{\mathrm{CA}} \in \mathbb{R}^{L \times L}\):
without centering, subsampling a stationary AR(1) chain every 4 atoms
leaves an exact stationary AR(1) chain along residues with correlation
\(B^4\) and marginal variance \(a^2/(1 - B^2)\), which is why its
marginal precision over any sequence-ordered residue subset is
tridiagonal (Appendix~\hyperref[app-empirical-denoiser]{A.1}). Applying
the centering projection
\(\mathbf{P} = \mathbf{I}_L - \frac{1}{L}\mathbf{1}\mathbf{1}^\top\)
removes global translation (and annihilates any constant shift across
residues, so the partial mean-centering drops out of
\(\boldsymbol{\Sigma}\)) and yields the rank-\((L - 1)\) centered CA
noise covariance
\(\boldsymbol{\Sigma} = \mathbf{P}\mathbf{S}_{\mathrm{CA}}\mathbf{P}\),
acting identically across the three spatial~coordinates.

\textbf{Chain eigenmodes.} Eigendecomposing the symmetric
positive-semidefinite covariance \(\boldsymbol{\Sigma}\) gives

\[\boldsymbol{\Sigma} = \sum_{k=1}^{L-1} \nu_k\, \mathbf{u}_k \mathbf{u}_k^\top, \qquad \nu_1 \ge \nu_2 \ge \dots \ge \nu_{L-1} > 0,\]

omitting the zero-eigenvalue constant vector
\(\mathbf{u}_0 = L^{-1/2}\mathbf{1}\) (global translation). Because the
polymer precision couples adjacent residues along an open chain like a
bead-spring chain with free ends, the eigenvectors
\(\mathbf{u}_k \in \mathbb{R}^L\) resemble standing cosine waves along
the sequence
(Fig.~\hyperref[fig-mode-snr]{A1}\begin{paperfigure}[fig-mode-snr]{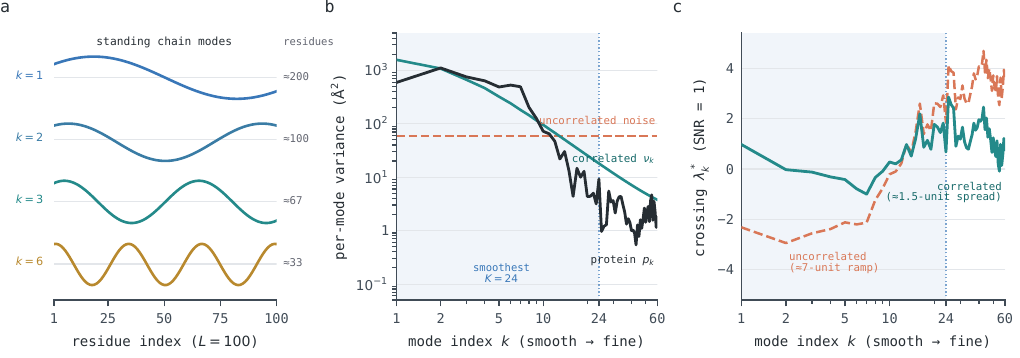}\textbf{Fig.
A1. Correlated diffusion equalizes per-mode signal-to-noise across
spatial wavelengths (\(L = 100\)).} \textbf{a,} Representative
eigenvectors (\(k = 1, 2, 3, 6\)) of the centered correlated-diffusion
covariance \(\boldsymbol{\Sigma}\) along the residue index, with
approximate wavelengths \(2L/k\) (residues) on the right. \textbf{b,}
Per-mode protein variance \(p_k\) of held-out natives (black; from
held-out natives' median mode-variance spectrum scaled by
\(R_g = 2.2\,L^{0.38}\) Å; Appendix~\hyperref[app-sampling-setup]{C.1}),
correlated noise variance \(\nu_k\) (teal), and variance-matched
uncorrelated noise (dashed terracotta) across modes \(k = 1\) to 60;
shaded band marks the \(K = 24\) smoothest chain modes. \textbf{c,}
Resulting crossing log SNR \(\lambda_k^* = \ln(\nu_k / p_k)\) where
per-mode SNR reaches 1: uncorrelated noise ramps by about 7 units from
coarse to fine, whereas correlated diffusion stays within about 1.5
units across mode
bands~(Table~\hyperref[tbl-mode-snr]{A2}).\end{paperfigure}a): low-index
modes (\(k = 1, 2, \dots\)) have the largest noise variance \(\nu_k\)
and vary slowly with wavelength about \(2L/k\) residues (broad global
bends of the fold), whereas high-index modes oscillate rapidly with
small variance (local backbone detail). Projecting any centered
\(L \times 3\) backbone \(\mathbf{x}\) onto this orthonormal basis
decomposes it as
\(\mathbf{x} = \sum_{k=1}^{L-1} \mathbf{u}_k (\mathbf{u}_k^\top \mathbf{x})\),
where the \(1 \times 3\) row \(\mathbf{u}_k^\top \mathbf{x}\) is the
chain's coordinate in mode \(k\). Retaining only the leading \(K\)
columns
\(\mathbf{U} = [\mathbf{u}_1, \dots, \mathbf{u}_K] \in \mathbb{R}^{L \times K}\)
acts as an orthogonal low-pass filter
\(\mathbf{U}\mathbf{U}^\top \mathbf{x}\) that preserves the coarse 3D
path while removing local twist and bond-level secondary-structure
geometry
(Fig.~\hyperref[fig-motifs]{2}c;~Appendix~\hyperref[app-sampling-setup]{C.1}).

Because the eigenbasis diagonalizes \(\boldsymbol{\Sigma}\), the
rescaled noise \(e^{-\lambda/2}\mathbf{R}\mathbf{z}\) projects to
independent Gaussian noise of variance \(e^{-\lambda}\nu_k\) per spatial
coordinate in mode \(k\), so the noise likelihood on the \(K\) smoothest
modes factors cleanly from the remaining \(L - 1 - K\) high-frequency
modes (Appendices~\hyperref[app-token-merge]{A.4} and
\hyperref[app-sampling-setup]{C.1}). The forward noise kernel and the
smooth-mode basis play separable roles: correlated diffusion shapes
noisy trajectories like a polymer and equalizes per-mode SNR, whereas
\(\mathbf{U}\) simply provides an orthogonal low-pass basis along the
chain. Because isotropic noise (\(c^2\mathbf{I}\)) is diagonal in every
orthonormal basis, the same basis \(\mathbf{U}\) and exact smooth-mode
likelihood factorization carry over unchanged when the all-atom model
replaces correlated diffusion with independent isotropic
noise~(Appendix~\hyperref[app-joint-all-atom]{I.3}).

\textbf{Per-mode signal-to-noise.} In this eigenbasis, a backbone with
per-coordinate mode power
\(p_k = \frac{1}{3}\mathbb{E}[\|\mathbf{u}_k^\top \mathbf{x}_0\|^2]\) in
mode \(k\) has per-mode signal-to-noise ratio
\(\mathrm{snr}_k = e^{\lambda} p_k / \nu_k\), crossing 1 at
\(\lambda_k^* = \ln(\nu_k / p_k)\). Under uncorrelated noise (\(\nu_k\)
constant), \(\lambda_k^*\) mirrors the protein's power spectrum: because
backbone variance drops by about 3 orders of magnitude from the
smoothest modes to the finest, smooth modes emerge roughly 7 units of
log SNR ahead of local detail, as in image diffusion
{[}\hyperref[ref-136]{136}--\hyperref[ref-138]{138}{]}. Correlated
diffusion shapes the noise like a polymer chain, so \(\nu_k\) falls
alongside \(p_k\) and keeps \(\lambda_k^*\) nearly flat across
wavelengths (Fig.~\hyperref[fig-mode-snr]{A1}b,
c;~Table~\hyperref[tbl-mode-snr]{A2}).

\begingroup\fontsize{7}{8.4}\selectfont\ttfamily\setlength{\tabcolsep}{3pt}\renewcommand{\arraystretch}{1.14}\wholetable
\begin{longtable}[]{@{}
  >{\raggedleft\arraybackslash}p{(\linewidth - 8\tabcolsep) * \real{0.1400}}
  >{\raggedleft\arraybackslash}p{(\linewidth - 8\tabcolsep) * \real{0.2100}}
  >{\raggedleft\arraybackslash}p{(\linewidth - 8\tabcolsep) * \real{0.2100}}
  >{\raggedleft\arraybackslash}p{(\linewidth - 8\tabcolsep) * \real{0.2100}}
  >{\raggedleft\arraybackslash}p{(\linewidth - 8\tabcolsep) * \real{0.2100}}@{}}
\caption{\tabletarget{tbl-mode-snr}Median log SNR
\(\lambda_k^* = \ln(\nu_k / p_k)\) at which per-mode signal-to-noise
ratio reaches 1 for held-out natives under correlated diffusion, by mode
band (modes per 100 residues beyond modes 1-4).}\tabularnewline
\toprule\noalign{}
\begin{minipage}[b]{\linewidth}\raggedleft
{\tblheadfont \(L\)}
\end{minipage} & \begin{minipage}[b]{\linewidth}\raggedleft
{\tblheadfont Modes 1-4}
\end{minipage} & \begin{minipage}[b]{\linewidth}\raggedleft
{\tblheadfont 5-12 per 100}
\end{minipage} & \begin{minipage}[b]{\linewidth}\raggedleft
{\tblheadfont 12-24 per 100}
\end{minipage} & \begin{minipage}[b]{\linewidth}\raggedleft
{\tblheadfont 24-60 per 100}
\end{minipage} \\
\midrule\noalign{}
\endfirsthead
\toprule\noalign{}
\begin{minipage}[b]{\linewidth}\raggedleft
{\tblheadfont \(L\)}
\end{minipage} & \begin{minipage}[b]{\linewidth}\raggedleft
{\tblheadfont Modes 1-4}
\end{minipage} & \begin{minipage}[b]{\linewidth}\raggedleft
{\tblheadfont 5-12 per 100}
\end{minipage} & \begin{minipage}[b]{\linewidth}\raggedleft
{\tblheadfont 12-24 per 100}
\end{minipage} & \begin{minipage}[b]{\linewidth}\raggedleft
{\tblheadfont 24-60 per 100}
\end{minipage} \\
\midrule\noalign{}
\endhead
\bottomrule\noalign{}
\endlastfoot
100 & −0.07 & −0.21 & 1.18 & 1.23 \\
200 & 0.23 & −0.24 & 0.95 & 1.00 \\
300 & 0.64 & −0.14 & 0.89 & 0.84 \\
\end{longtable}
\endgroup

\textbf{Token-length ordering.} Across all three chain lengths, every
wavelength band crosses \(\mathrm{snr}_k = 1\) within about 1.5 units of
log SNR of every other band, with fine bands emerging only slightly
later. Per-mode power \(p_k\) comes from the natives' median cumulative
variance scaled by a radius of gyration of \(2.2\,L^{0.38}\) Å
(rescaling this prefactor shifts every entry equally and leaves the
spread unchanged; computing \(p_k\) directly from a single 100-residue
native gives the same narrow spread, from 0.1 to 2.0). What orders
\OracleDiff{} from global to local is therefore not spectral separation
across wavelengths, but the token-length scaling of
Appendix~\hyperref[app-empirical-denoiser]{A.1}: the chain template
pools all \(L\) residues and locks in near the critical noise level
while individual modes still have \(\mathrm{snr}_k \ll 1\), followed
sequentially by shorter windows as noise~falls.

\subsubsection*{A.3 The linear denoiser
baseline}\label{app-linear-denoiser}
\addcontentsline{toc}{subsubsection}{A.3 The linear denoiser baseline}

Throughout Appendix~\hyperref[app-kernel-narrows]{B}, we benchmark
retrieval against the linear denoiser, which uses only bulk second-order
statistics (chain compactness and smoothness) without consulting
individual training proteins and equals the high-noise limit of every
empirical~denoiser.

\textbf{Wiener filter.} Replacing the discrete library with a zero-mean
Gaussian prior matching only its second moments \(\mathbf{S}\) (mode
variances for chains; fragment covariance for windows) yields a linear
posterior mean under Gaussian noise \(e^{-\lambda}\boldsymbol{\Sigma}\)
(the Wiener filter; {[}\hyperref[ref-139]{139}{]}), which is the
minimum-MSE linear estimator of \(\mathbf{x}_0\):

\[\hat{\mathbf{x}}_0 = \mathbf{S}\,(\mathbf{S} + e^{-\lambda}\boldsymbol{\Sigma})^{-1}\,\tilde{\mathbf{x}}.\]

In the independent-mode basis of
Appendix~\hyperref[app-correlated-modes]{A.2}, this reduces to scalar
shrinkage in each mode \(k\) and spatial~coordinate:

\[\hat{x}_{0,k} = \frac{p_k}{p_k + e^{-\lambda}\nu_k}\,\tilde{x}_k = \frac{\mathrm{snr}_k}{1 + \mathrm{snr}_k}\,\tilde{x}_k, \qquad \mathrm{snr}_k = \frac{e^{\lambda} p_k}{\nu_k}.\]

Modes well above the noise (\(\mathrm{snr}_k \gg 1\)) pass through
nearly unchanged, whereas modes buried in noise
(\(\mathrm{snr}_k \ll 1\)) shrink toward zero in proportion to
\(\mathrm{snr}_k\). No individual fold, secondary structure or tertiary
contact enters this~estimate.

\textbf{High-noise limit.} As \(\lambda \to -\infty\), the noise
precision \(\boldsymbol{\Lambda} = e^{\lambda}\boldsymbol{\Sigma}^{-1}\)
becomes small and library entries become indistinguishable under the
noise, driving the softmax weights toward uniform (\(w_j \approx 1/N\)).
Expanding the rotation-marginalized empirical denoiser of
Appendix~\hyperref[app-empirical-denoiser]{A.1} to first order in
\(\boldsymbol{\Lambda}\) using the uniform SO(3) identity
\(\int_{\mathrm{SO}(3)} \mathbf{Q}\,\mathrm{tr}(\mathbf{Q}^\top \mathbf{M})\,d\mathbf{Q} = \frac{1}{3}\mathbf{M}\)
gives

\[\hat{\mathbf{x}}_0(\tilde{\mathbf{x}}) \approx \mathbf{S}\,\boldsymbol{\Lambda}\,\tilde{\mathbf{x}}, \qquad \mathbf{S} = \frac{1}{3N}\sum_{j=1}^N \mathbf{y}_j \mathbf{y}_j^\top,\]

matching the high-noise limit of the Wiener filter
\(\mathbf{S}(\mathbf{S} + \boldsymbol{\Lambda}^{-1})^{-1}\tilde{\mathbf{x}} \approx \mathbf{S}\boldsymbol{\Lambda}\tilde{\mathbf{x}}\)
with the library's rotation-averaged second moments \(\mathbf{S}\). When
noise overwhelms differences between fragments, retrieval adds nothing
beyond linear~shrinkage.

\textbf{Held-out error yardstick.} Because empirical retrieval converges
to the linear denoiser at high noise, comparing held-out one-step
denoising error against the linear denoiser (root-mean-square error
relative to input noise in Fig.~\hyperref[fig-oracle-curves]{A3}b;
squared-error ratio in Fig.~\hyperref[fig-token-reach]{A11}a, b)
separates three regimes: ratios near 1 mark the noise floor where
fragments are indistinguishable; ratios below 1 show that retrieved
fragments capture non-Gaussian backbone geometry shared across folds;
and ratios above 1 indicate that the posterior has narrowed onto a
mismatched library~entry.

\subsubsection*{A.4 Token products, Gaussian merging and smoothed chain
kernels}\label{app-token-merge}
\addcontentsline{toc}{subsubsection}{A.4 Token products, Gaussian
merging and smoothed chain kernels}

Appendix~\hyperref[app-empirical-denoiser]{A.1} shows that chain-level
empirical denoising stays inside the training set's convex hull and
copies at moderate noise. \OracleDiff{} leaves the training set through
two constructions derived below: decomposing the chain into overlapping
local tokens merged as Gaussians (with an orthogonal split for smooth
chain modes), and widening each training chain into a smooth Gaussian
kernel at the chain~level.

\textbf{Overlapping-window product.} Cover the chain with overlapping
windows \(W_1, \dots, W_m\) sharing overlaps \(S_n = W_n \cap W_{n+1}\).
If sequence dependencies do not reach past an overlap, a joint
distribution over chains is fixed by multiplying window marginals and
dividing out overlaps so shared residues are not counted twice:
\(p(\mathbf{x}_0) = \prod_n p(\mathbf{x}_0[W_n]) / \prod_n p(\mathbf{x}_0[S_n])\).
Because correlated diffusion is Markov along the sequence, the forward
noise likelihood factorizes identically as
\(p(\mathbf{x}_t \mid \mathbf{x}_0) = \prod_n p(\mathbf{x}_t[W_n] \mid \mathbf{x}_0[W_n]) / \prod_n p(\mathbf{x}_t[S_n] \mid \mathbf{x}_0[S_n])\),
so applying Bayes' rule gives the exact noisy chain posterior as the
ratio of window and overlap posteriors (which
Section~\hyperref[sec-motifs]{3.1} approximates without
overlap~division):

\[p(\mathbf{x}_0 \mid \mathbf{x}_t) \;\propto\; \frac{\prod_n p\big(\mathbf{x}_0[W_n] \mid \mathbf{x}_t[W_n]\big)}{\prod_n p\big(\mathbf{x}_0[S_n] \mid \mathbf{x}_t[S_n]\big)}.\]

\textbf{Window-length KL trade-off.} On a discrete chain distribution
\(p\), letting
\(p_{\mathrm{win}}(\mathbf{x}_0) = \prod_n p(\mathbf{x}_0[W_n]) / \prod_n p(\mathbf{x}_0[S_n])\)
be the glued window model of length \(L_{\mathrm{win}}\) built from
\(p\)'s exact marginals and \(\hat{p}_{\mathrm{win}}\) its
finite-library estimate gives an exact Pythagorean split: because
\(\ln(p_{\mathrm{win}} / \hat{p}_{\mathrm{win}})\) depends only on
window and overlap marginals, which \(p\) and \(p_{\mathrm{win}}\)
share,
\(\mathbb{E}_{p}[\ln(p_{\mathrm{win}} / \hat{p}_{\mathrm{win}})] = \mathbb{E}_{p_{\mathrm{win}}}[\ln(p_{\mathrm{win}} / \hat{p}_{\mathrm{win}})]\),~so

\[D_{\mathrm{KL}}(p \,\|\, \hat{p}_{\mathrm{win}}) \;=\; D_{\mathrm{KL}}(p \,\|\, p_{\mathrm{win}}) \;+\; D_{\mathrm{KL}}(p_{\mathrm{win}} \,\|\, \hat{p}_{\mathrm{win}}).\]

Here \(D_{\mathrm{KL}}(p \,\|\, p_{\mathrm{win}})\) measures long-range
correlations lost by restricting to windows of length
\(L_{\mathrm{win}}\) (falling to zero as \(L_{\mathrm{win}} \to L\)),
and \(D_{\mathrm{KL}}(p_{\mathrm{win}} \,\|\, \hat{p}_{\mathrm{win}})\)
measures finite-library estimation error on \(L_{\mathrm{win}}\)-residue
marginals (rising as longer windows become sparse; illustrated on a toy
chain in~Fig.~\hyperref[fig-recombination]{A10}b).

\textbf{Gaussian consensus merging.} Evaluated directly on exact
(zero-width) 3D fragments from a finite library, the overlapping-window
product still copies training fragments because fragments from different
proteins never coincide identically across an overlap
(Fig.~\hyperref[fig-recombination]{A10}a, bottom). \OracleDiff{} instead
summarizes each active token \(p\)'s posterior (over its residue subset)
as a per-residue Gaussian with mean \(\hat{\mathbf{x}}_p[i]\) and finite
variance \(v_p[i]\) at each covered residue \(i \in p\) (floored at
library resolution; Appendix~\hyperref[app-sampling-setup]{C.1}),
allowing fragments whose overlaps are close to blend. Multiplying these
Gaussian token posteriors without overlap division gives, at each
residue \(i\),

\[\prod_{p \ni i} \exp\!\Big(-\frac{\|\mathbf{x}_0[i] - \hat{\mathbf{x}}_p[i]\|^2}{2 v_p[i]}\Big) \;\propto\; \exp\!\Big(-\frac12 \sum_{p \ni i} \frac{1}{v_p[i]}\,\big\|\mathbf{x}_0[i] - \mathbf{f}[i]\big\|^2\Big), \qquad \mathbf{f}[i] = \frac{\sum_{p \ni i} \hat{\mathbf{x}}_p[i] / v_p[i]}{\sum_{p \ni i} 1 / v_p[i]},\]

recovering the inverse-variance average of
Section~\hyperref[sec-motifs]{3.1}. Four approximations separate this
merged estimate from the exact overlapping-window posterior~above:

\begin{itemize}
\tightlist
\item
  \textbf{Per-residue factorization:} summarizing each multi-residue
  token posterior by independent per-residue Gaussians drops intra-token
  cross-residue covariances.
\item
  \textbf{Omitted overlap division:} dropping the denominator
  \(\prod_n p(\mathbf{x}_0[S_n] \mid \mathbf{x}_t[S_n])\) overcounts
  shared residues (which cancels from the mean only under uniform
  coverage and matching overlap means).
\item
  \textbf{Iterative per-token alignment:} rigid motions are aligned per
  token to the current consensus \(\mathbf{f}\) rather than coupled
  jointly across overlapping tokens.
\item
  \textbf{Non-local contact loops:} edges and neighborhoods introduce
  loops beyond a linear chain of sequence overlaps, reconciled by
  Procrustes alignment and iterative reverse-SDE steps (Appendices
  \hyperref[app-phase-composability]{B.3} and
  \hyperref[app-steps]{F.3}).
\end{itemize}

Together, overlapping windows and non-local edges yield chain-level
generalization over a constrained product space of local posteriors:
keeping each token in the averaging regime
(\(I(L_{\mathrm{win}}, \lambda) < \ln N\)) prevents overlap constraints
from propagating memorization, while consensus merging and reverse-SDE
steps propagate local compatibility along sequence overlaps and 3D
contact~loops.

\textbf{Smooth-mode separation.} Pairing a global chain prior with local
tokens (Section~\hyperref[sec-chain-models]{3.2}) by simple averaging
would dilute the global fold or double-count smooth modes already
present in the local product. Letting the columns of \(\mathbf{U}\) span
the \(K\) smoothest chain modes
(Appendix~\hyperref[app-correlated-modes]{A.2}), we split any backbone
orthogonally into its smooth component
\(\mathbf{x}_0^c = \mathbf{U}^\top \mathbf{x}_0\) and local residual
\(\mathbf{x}_0^\perp = (\mathbf{I} - \mathbf{U}\mathbf{U}^\top)\mathbf{x}_0\),
so \(\mathbf{x}_0 = \mathbf{U}\mathbf{x}_0^c + \mathbf{x}_0^\perp\).
Factoring the posterior across these orthogonal subspaces as
\(q(\mathbf{x}_0 \mid \mathbf{x}_t) = q_{\mathrm{chain}}(\mathbf{x}_0^c \mid \mathbf{x}_t^c)\,q_{\mathrm{loc}}(\mathbf{x}_0^\perp \mid \mathbf{x}_t)\)
yields the decoupled mean (and its blended form at strength
\(s \in [0, 1]\);~Appendix~\hyperref[app-sampling-setup]{C.1}),

\[\hat{\mathbf{x}}_0 \;=\; \underbrace{\mathbf{U}\mathbf{c}}_{\text{chain modes}} + \underbrace{(\mathbf{I} - \mathbf{U}\mathbf{U}^\top)\mathbf{f}}_{\text{local residual}} \;=\; \mathbf{f} + \mathbf{U}(\mathbf{c} - \mathbf{U}^\top \mathbf{f}), \qquad \hat{\mathbf{x}}_0(s) = \mathbf{f} + s\,\mathbf{U}(\mathbf{c} - \mathbf{U}^\top \mathbf{f}),\]

where \(\mathbf{c}\) is the chain model's prediction in the \(K\) smooth
modes and \(\mathbf{f}\) is the merged local prediction. Setting
\(s = 0\) leaves the template-free local estimate \(\mathbf{f}\)
untouched, whereas \(s = 1\) replaces only the \(K\) smooth coordinates
of \(\mathbf{f}\) with \(\mathbf{c}\), keeping global arrangement and
local geometry separated without~double-counting.

\textbf{Smoothed chain kernels.} At the chain level, broadening each
training chain into a Gaussian rather than a point mass lets the
denoiser leave the training chains' convex hull. For each spatial
coordinate in mode \(k\), give training chain \(j\) a
variance-preserving Gaussian prior
\(\mathcal N(\rho y_{jk},\, (1-\rho^2)p_k)\) with \(0 \leq \rho \leq 1\)
(preserving prior variance \(p_k\)), entered at its mean rotation onto
the noisy chain. Combining this Gaussian mixture prior with noise
variance \(e^{-\lambda}\nu_k\) gives the posterior~mean

\[\hat{x}_{0,k} = \sum_j w_j \big[\rho\, y_{jk} + g_k\,(\tilde{x}_k - \rho\, y_{jk})\big], \qquad g_k = \frac{(1 - \rho^2)\, p_k}{(1 - \rho^2)\, p_k + e^{-\lambda}\nu_k},\]

where \(w_j\) is the softmax weight under the widened marginal
likelihood variance \((1-\rho^2)p_k + e^{-\lambda}\nu_k\). Varying
\(\rho\) interpolates between the two reference estimators: at
\(\rho = 1\) the width vanishes (\(g_k = 0\)), recovering the empirical
denoiser of Appendix~\hyperref[app-empirical-denoiser]{A.1}; at
\(\rho = 0\) every component collapses to the same zero-mean Gaussian,
recovering the linear denoiser of
Appendix~\hyperref[app-linear-denoiser]{A.3}. Unlike a template mixture,
which stays inside the convex hull of training chains, each component
retains a fraction \(g_k\) of the noisy chain's deviation
\((\tilde{x}_k - \rho y_{jk})\), allowing the estimate to leave the hull
(tested in~Appendix~\hyperref[app-critical]{B.5}).

\subsubsection*{A.5 Energy-tilted sampling}\label{app-tilt}
\addcontentsline{toc}{subsubsection}{A.5 Energy-tilted sampling}

Once a denoiser defines a base distribution \(p_{\mathrm{sampler}}\),
steering generation toward a target property (foldability, sequence
compatibility or a fixed motif) corresponds to tilting
\(p_{\mathrm{sampler}}\) by an energy \(E\) (lower is preferred).
Selection, guidance and reweighted retrieval all target the same tilted
distribution at different sampling~costs:

\[\pi(\mathbf{x}) = \frac{p_{\mathrm{sampler}}(\mathbf{x})\,e^{-E(\mathbf{x})}}{Z}, \qquad Z = \mathbb{E}_{p_{\mathrm{sampler}}}[e^{-E}].\]

This distribution is uniquely closest to \(p_{\mathrm{sampler}}\) in
Kullback--Leibler divergence among distributions with the same mean
energy, with
\(D_{\mathrm{KL}}(\pi \,\|\, p_{\mathrm{sampler}}) = -\mathbb{E}_\pi[E] - \ln Z\).

\textbf{Batch selection.} Keeping the lowest-energy fraction \(\theta\)
draws, in the large-batch limit, from the quantile cut at \(c_\theta\):

\[\pi_\theta(\mathbf{x}) = \frac{p_{\mathrm{sampler}}(\mathbf{x})\,\mathbf{1}[E(\mathbf{x}) \le c_\theta]}{\theta}, \qquad D_{\mathrm{KL}}(\pi_\theta \,\|\, p_{\mathrm{sampler}}) = \ln(1/\theta).\]

This is an energy-tilted target (\(\tilde{E}(\mathbf{x}) = 0\) for
\(E(\mathbf{x}) \le c_\theta\), \(\infty\) otherwise) at a sampling cost
of \(1/\theta = e^{D_{\mathrm{KL}}}\) chains per returned chain. For any
property set \(A\),
\(\pi_\theta(A) \le p_{\mathrm{sampler}}(A)/\theta\), while the yield in
\(A\) per started chain cannot increase; selection can therefore enrich
a target property by at most \(1/\theta\) (its factor in started chains)
and cannot create structures outside the support of
\(p_{\mathrm{sampler}}\). The same bounds hold for staged selection
during a run, where \(\theta\) is the product of the stage
keep~fractions.

\textbf{Guidance.} Noising \(\pi\) gives
\(\pi_t(\mathbf{x}_t) = p_t(\mathbf{x}_t) h_t(\mathbf{x}_t) / Z\), where
\(h_t(\mathbf{x}_t) = \mathbb{E}[e^{-E(\mathbf{x}_0)} \mid \mathbf{x}_t]\)
adds a guidance term to the~score:

\[\nabla_{\mathbf{x}_t}\ln\pi_t = \nabla_{\mathbf{x}_t}\ln p_t + \nabla_{\mathbf{x}_t}\ln h_t.\]

Exact guidance avoids discards, but \(h_t\) generally has no closed
form: approximating it requires training a separate energy-specific
predictor across noise levels {[}\hyperref[ref-140]{140}{]} or
resampling particles at a sampling cost, as in the guided parametric
chain
({[}\hyperref[ref-64]{64}{]};~Appendix~\hyperref[app-scaffold-algorithm]{G.2}).

\textbf{Reweighted retrieval.} Under the empirical denoiser with
posterior weights \(w_j(\mathbf{x}_t)\) on training chains
\(\mathbf{y}_j\), \(h_t\) is a finite sum requiring neither training nor
energy~gradients:

\[h_t(\mathbf{x}_t) = \sum_j w_j(\mathbf{x}_t)\,e^{-E(\mathbf{y}_j)}, \qquad \mathbb{E}_\pi[\mathbf{x}_0 \mid \mathbf{x}_t] = \frac{\sum_j w_j(\mathbf{x}_t)\,e^{-E(\mathbf{y}_j)}\,\mathbf{y}_j}{\sum_{j'} w_{j'}(\mathbf{x}_t)\,e^{-E(\mathbf{y}_{j'})}}.\]

Taking \(e^{-E(\mathbf{y}_j)}\) to be the motif likelihood and
multiplying the empirical posterior weights by it therefore gives exact
guidance under the empirical
prior~(Appendix~\hyperref[app-scaffold-factor]{G.1}).

\textbf{Interacting particles.} Resampling selects protein chains during
the run, duplicating particles with high weights and discarding
particles with low weights {[}\hyperref[ref-63]{63}{]}. With a twisted
proposal guided by an approximation to \(h_t\), correcting weights make
the sampler asymptotically exact for \(\pi\) as the number of particles
grows {[}\hyperref[ref-64]{64}{]}. The guided parametric chain samples 8
weighted chains per chain returned. Other interactions apply forces
between particles: particle guidance pushes them apart to increase batch
diversity {[}\hyperref[ref-141]{141}{]}, while kernel flows move them
toward the data and away from one another to match the data's kernel
statistics {[}\hyperref[ref-107]{107}, \hyperref[ref-111]{111}{]}. These
methods aim at properties of the batch jointly rather than the
energy-tilted target \(\pi\) for each~chain.

\begingroup\fontsize{7}{8.4}\selectfont\ttfamily\setlength{\tabcolsep}{3pt}\renewcommand{\arraystretch}{1.02}\wholetable
\begin{longtable}[]{@{}
  >{\raggedright\arraybackslash}p{(\linewidth - 8\tabcolsep) * \real{0.1787}}
  >{\raggedright\arraybackslash}p{(\linewidth - 8\tabcolsep) * \real{0.2845}}
  >{\raggedright\arraybackslash}p{(\linewidth - 8\tabcolsep) * \real{0.1456}}
  >{\raggedright\arraybackslash}p{(\linewidth - 8\tabcolsep) * \real{0.0668}}
  >{\raggedright\arraybackslash}p{(\linewidth - 8\tabcolsep) * \real{0.3044}}@{}}
\caption{\tabletarget{tbl-tilt-methods}Comparison of energy-tilting
strategies targeting
\(\pi(\mathbf{x}) \propto p_{\mathrm{sampler}}(\mathbf{x})\,e^{-E(\mathbf{x})}\).}\tabularnewline
\toprule\noalign{}
\begin{minipage}[b]{\linewidth}\raggedright
{\tblheadfont Method}
\end{minipage} & \begin{minipage}[b]{\linewidth}\raggedright
{\tblheadfont Exact for \(\pi\)}
\end{minipage} & \begin{minipage}[b]{\linewidth}\raggedright
{\tblheadfont Needs training or gradients}
\end{minipage} & \begin{minipage}[b]{\linewidth}\raggedright
{\tblheadfont Requires \(E\) over library entries}
\end{minipage} & \begin{minipage}[b]{\linewidth}\raggedright
{\tblheadfont Sampling cost per returned chain}
\end{minipage} \\
\midrule\noalign{}
\endfirsthead
\toprule\noalign{}
\begin{minipage}[b]{\linewidth}\raggedright
{\tblheadfont Method}
\end{minipage} & \begin{minipage}[b]{\linewidth}\raggedright
{\tblheadfont Exact for \(\pi\)}
\end{minipage} & \begin{minipage}[b]{\linewidth}\raggedright
{\tblheadfont Needs training or gradients}
\end{minipage} & \begin{minipage}[b]{\linewidth}\raggedright
{\tblheadfont Requires \(E\) over library entries}
\end{minipage} & \begin{minipage}[b]{\linewidth}\raggedright
{\tblheadfont Sampling cost per returned chain}
\end{minipage} \\
\midrule\noalign{}
\endhead
\bottomrule\noalign{}
\endlastfoot
Batch / staged selection & Quantile cut \(\pi_\theta\) (large-batch
limit) & No & No & \(1/\theta\) started chains \\
\tblrowrule Score guidance & Exact if \(h_t\) is exact & Yes (or
surrogate) & No & 1 chain (plus guidance evaluations) \\
\tblrowrule Reweighted retrieval & Exact under empirical prior & No &
Yes & 1 chain \\
\tblrowrule Interacting particles (SMC) & Asymptotically exact in
particle count & Proposal approximation & No & \(M\) parallel particles
(8 for guided parametric chain) \\
\end{longtable}
\endgroup

\textbf{Practical choice.} For general energies defined on finished
backbones (which need not decompose over library entries), we sample a
batch and select by energy, whereas motif conditioning uses exact
reweighted retrieval (Table~\hyperref[tbl-tilt-methods]{A3};
Appendices~\hyperref[app-template-free]{C.2},
\hyperref[app-selection]{E.2} and \hyperref[app-scaffold-factor]{G.1}).
Because CPU sampling takes seconds per chain, selection is cheap
relative to downstream sequence design and~refolding.

\subsection*{B. Generalization and memorization
analysis}\label{app-kernel-narrows}
\addcontentsline{toc}{subsection}{B. Generalization and memorization
analysis}

This appendix examines when a non-parametric denoiser generates valid
new proteins rather than copying its training set, and what properties
of protein structure make local denoising effective. Non-parametric
generation rests on three properties: local denoising without
memorization (shrinking fragment scale so retrieval averages rather than
copies), local-to-global composability (dense library coverage and
transferable 3D packing across overlapping pieces), and a coarse
residual global shape captured by the \(K\) smooth modes. Mirroring
Sections~\hyperref[sec-oracle-diffusion]{2} and
\hyperref[sec-denoising-choices]{3}, we first map the local
averaging-to-copying boundary and multi-scale schedule
(Appendix~\hyperref[app-windows]{B.1}) and compare exact window
retrieval against a trained neural network
(Appendix~\hyperref[app-window-net]{B.2}); next we analyze local
composability across physical controls and data modalities alongside 3D
consensus merging (Appendix~\hyperref[app-phase-composability]{B.3});
finally we quantify the limits of locality as chain length grows
(Appendix~\hyperref[app-scale-gap]{B.4}) and show why chain-level
retrieval cannot fill the resulting global
slot~(Appendix~\hyperref[app-critical]{B.5}).

Every denoising analysis below uses the same noising probe and four
diagnostics (derivations in~Appendix~\hyperref[app-derivations]{A}):

\begin{itemize}
\tightlist
\item
  \textbf{One-step noising probe.} We add fresh correlated noise to
  clean training or held-out native CA structures across log SNR
  \(\lambda = -2\ln(\sigma_t/\alpha_t)\) (low \(\lambda\), high noise;
  high \(\lambda\), low noise) and score them with the exact
  rotation-marginalized empirical denoiser over the corresponding
  fragment library (Appendix \hyperref[app-empirical-denoiser]{A.1}).
\item
  \textbf{Posterior breadth (\(e^S\), \(N_{\mathrm{eff}}\), \(S\) and
  \(\partial S/\partial \ln N\)).} For each noisy query with softmax
  weights \(\{w_j\}_{j=1}^N\) over \(N\) library windows, we track two
  effective counts: the perplexity \(e^S = \exp(-\sum_j w_j \ln w_j)\)
  (from Shannon entropy \(S = -\sum_j w_j \ln w_j\)) and the inverse
  participation ratio \(N_{\mathrm{eff}} = 1/\sum_j w_j^2\), both
  satisfying \(1 \le N_{\mathrm{eff}} \le e^S \le N\) (equaling \(M\) on
  \(M\) uniform weights and \(1\) when collapsed onto a single
  neighbor). Library-size sensitivity \(\partial S/\partial \ln N\)
  distinguishes averaging (slope near 1) from copying (slope near 0;
  derived in Appendix \hyperref[app-windows]{B.1}),
  \(N_{\mathrm{eff}} < 2\) marks per-query window narrowing, and the
  heat capacity \(-dS/d\lambda\) locates the critical noise level
  (Appendix \hyperref[app-critical]{B.5}).
\item
  \textbf{Linear denoiser baseline.} At high noise, fragments become
  indistinguishable and the empirical denoiser reduces to the Wiener
  filter
  \(\hat{\mathbf{x}}_0 = \mathbf{S}(\mathbf{S} + e^{-\lambda}\boldsymbol{\Sigma})^{-1}\tilde{\mathbf{x}}\),
  which uses only the library's second moments \(\mathbf{S}\) (Appendix
  \hyperref[app-linear-denoiser]{A.3}). Comparing held-out one-step
  denoising error against the linear denoiser separates accurate
  non-Gaussian averaging (below linear error) from copying a mismatched
  library entry (above linear error).
\item
  \textbf{Dataset-independence checks.} Comparing denoisers built on
  disjoint halves of the training set (\(\mathcal{D}_1\) and
  \(\mathcal{D}_2\)), subsampling nested library fractions and removing
  same-fold relatives test whether an estimate reflects shared protein
  geometry or specific library entries.
\end{itemize}

\subsubsection*{B.1 Local averaging-to-copying boundary and multi-scale
schedule}\label{app-windows}
\addcontentsline{toc}{subsubsection}{B.1 Local averaging-to-copying
boundary and multi-scale schedule}

We first derive why mutual information sets the boundary between
averaging and copying across window length and noise level, then verify
how local library density, disjoint-split consistency and OracleDiff's
window schedule align with that~boundary.

\textbf{Mutual information and the copying boundary (Figs.
\hyperref[fig-denoiser]{1}a and
\hyperref[fig-rem-intuition]{A2}\begin{paperfigure}[fig-rem-intuition]{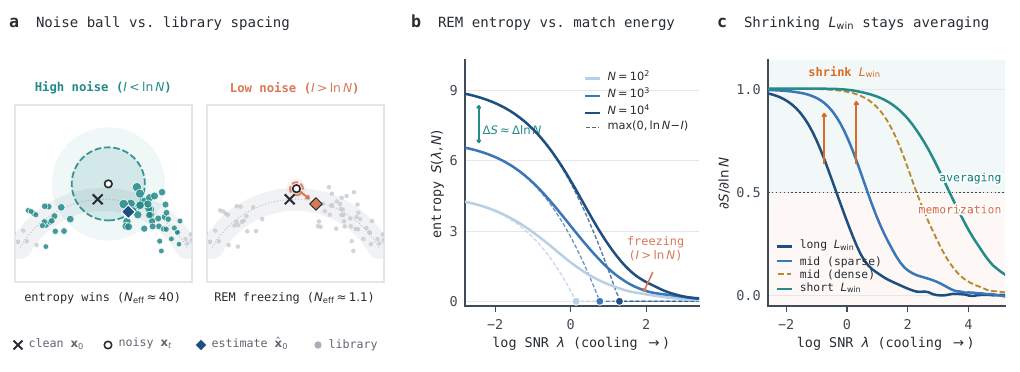}\textbf{Fig.
A2. The random-energy-model (REM) freezing transition occurs when
noise-ball volume falls below neighbor spacing.} \textbf{a,} Exact
empirical denoiser on a 2D curved manifold (\(N = 69\) fragments): at
high noise (\(I < \ln N\), left), the noise ball spans many fragments
(\(N_{\mathrm{eff}} \approx 40\)) and their average
\(\hat{\mathbf{x}}_0\) stays near \(\mathbf{x}_0\); at low noise
(\(I > \ln N\), right), the noise ball shrinks below neighbor spacing
and softmax weight freezes onto one offset fragment
(\(N_{\mathrm{eff}} \approx 1.1\)). \textbf{b,} Exact posterior entropy
\(S(\lambda, N)\) for an isotropic Gaussian toy model in \(d = 12\)
dimensions (\(N = 10^2, 10^3, 10^4\); solid) against the REM asymptote
\(\max(0, \ln N - I)\) (dashed), showing
\(\Delta S \approx \Delta \ln N\) until freezing at \(I = \ln N\)
(dots). \textbf{c,} Order parameter \(\partial S/\partial \ln N\) versus
\(\lambda\) for long (\(d = 24\)), mid (\(d = 12\); fragments drawn with
standard deviation \(\sigma_0 = 1.0\), sparse, or \(\sigma_0 = 0.45\),
dense), and short (\(d = 4\)) toy tokens: shrinking \(L_{\mathrm{win}}\)
as \(\lambda\) increases (orange arrows) keeps retrieval above the
\(\partial S/\partial \ln N = 0.5\) boundary.\end{paperfigure}).} For a
window of length \(L_{\mathrm{win}}\) at log SNR \(\lambda\), let
\(\mathbf{x}_0^{\mathrm{win}}\) be a clean native fragment and
\(\mathbf{x}_\lambda^{\mathrm{win}}\) its noisy observation under the
rotation-marginalized correlated-noise kernel. The mutual information
between clean and noisy windows~is

\[I(L_{\mathrm{win}}, \lambda) = I\big(\mathbf{x}_0^{\mathrm{win}};\, \mathbf{x}_\lambda^{\mathrm{win}}\big) = \mathbb{E}_{p(\mathbf{x}_0^{\mathrm{win}},\, \mathbf{x}_\lambda^{\mathrm{win}})}\!\left[\ln \frac{p\big(\mathbf{x}_\lambda^{\mathrm{win}} \mid \mathbf{x}_0^{\mathrm{win}}\big)}{p\big(\mathbf{x}_\lambda^{\mathrm{win}}\big)}\right],\]

measured in nats. This quantity increases monotonically with both
arguments: raising \(\lambda\) lowers the noise variance and sharpens
the conditional likelihood
\(p(\mathbf{x}_\lambda^{\mathrm{win}} \mid \mathbf{x}_0^{\mathrm{win}})\)
relative to the noisy marginal \(p(\mathbf{x}_\lambda^{\mathrm{win}})\),
while increasing \(L_{\mathrm{win}}\) appends residues whose coordinates
add geometric constraints on the clean shape (appending residues to both
the clean and noisy windows adds nonnegative conditional
mutual-information terms and cannot reduce
\(I(\mathbf{x}_0^{\mathrm{win}}; \mathbf{x}_\lambda^{\mathrm{win}})\)).

Geometrically, noise at log SNR \(\lambda\) blurs each clean shape into
a Gaussian noise ball whose volume \(V_{\mathrm{noise}}\) partitions the
total volume \(V_{\mathrm{total}}\) of the window distribution into
roughly
\(V_{\mathrm{total}} / V_{\mathrm{noise}} \approx e^{I(L_{\mathrm{win}}, \lambda)}\)
distinguishable neighborhoods (Fig.~\hyperref[fig-rem-intuition]{A2}a).
Equivalently, by the typical-set (asymptotic equipartition) relation,
observing \(\mathbf{x}_\lambda^{\mathrm{win}}\) restricts the clean
shapes compatible with the query to an effective fraction of roughly
\(e^{-I(L_{\mathrm{win}}, \lambda)}\) of the underlying window
distribution. Out of \(N\) independent library windows drawn from that
distribution, the expected number of windows landing inside this
compatible noise-ball neighborhood is therefore
\(M \approx N / e^{I(L_{\mathrm{win}}, \lambda)} = N e^{-I(L_{\mathrm{win}}, \lambda)}\).
When \(I(L_{\mathrm{win}}, \lambda) < \ln N\), many library windows
(\(M \gg 1\)) share comparable likelihood; because the perplexity
\(e^S\) equals \(M\) on a uniform distribution over \(M\) neighbors
(matching \(N_{\mathrm{eff}}\) in that limit), taking logs gives the
additive scaling
\(S \approx \ln(N e^{-I(L_{\mathrm{win}}, \lambda)}) = \ln N - I(L_{\mathrm{win}}, \lambda)\).
In this averaging (non-copying) regime, doubling the library doubles the
effective number of contributing fragments, yielding unit slope
\(\partial S/\partial \ln N \approx 1\).

Once \(I(L_{\mathrm{win}}, \lambda) > \ln N\), the expected compatible
count \(N e^{-I(L_{\mathrm{win}}, \lambda)}\) drops below 1. Viewing the
rotation-marginalized softmax weights \(w_j \propto \exp(\ell_j)\)
(Appendix~\hyperref[app-empirical-denoiser]{A.1}, with effective inverse
temperature \(e^{\lambda}\) scaling the whitened mismatch energy) as a
Boltzmann distribution over \(N\) library windows maps this crossover
directly onto the freezing (condensation) transition of the random
energy model {[}\hyperref[ref-40]{40}, \hyperref[ref-48]{48},
\hyperref[ref-54]{54}{]}: mismatch energy overcomes library entropy
\(\ln N\), the single lowest-energy nearest neighbor captures the
posterior, and entropy pins near \(S \approx 0\) with slope
\(\partial S/\partial \ln N \approx 0\) (the copying, or memorizing,
regime), accompanied by the heat-capacity peak \(-dS/d\lambda\) of
Appendix~\hyperref[app-critical]{B.5}. Combining both regimes~gives

\[S \approx \max\!\big(0,\; \ln N - I(L_{\mathrm{win}}, \lambda)\big),\]

whose crossover occurs at
\(I(L_{\mathrm{win}}, \lambda) \approx \ln N\). Empirically,
\(\partial S/\partial \ln N = 0.5\) serves as the operational midpoint
contour separating slope 1 (averaging) from slope 0 (copying).
Geometrically, the transition occurs when the Gaussian noise ball
shrinks below the spacing between library neighbors
(Fig.~\hyperref[fig-rem-intuition]{A2}a, b); because longer tokens and
sparser \(\beta\)/loop regions freeze earlier than short tokens or dense
\(\alpha\)-helices, shrinking \(L_{\mathrm{win}}\) as noise falls keeps
retrieval on the averaging
side~(Fig.~\hyperref[fig-rem-intuition]{A2}c).

\textbf{Phase diagram protocol (Fig. \hyperref[fig-denoiser]{1}a).} We
evaluate exact rotation-marginalized
\(S(\lambda, N) = -\sum_{j=1}^{N} w_j \ln w_j\) on
\(L_{\mathrm{win}} \in \{9, 13, 19, 27, 39, 100\}\) across 20 log-SNR
levels \(\lambda \in [-2.5, 7.0]\) (step 0.5): 96 held-out
\texttt{cath\_s40} windows (\(L = 100\), 5 noise draws,
Fig.~\hyperref[fig-window-shape]{A4}) on nested random prefixes
\(N \in \{10^4, 10^5, N_{\mathrm{full}}\}\)
(\(N_{\mathrm{full}} = 2 \times 10^6\) at \(L_{\mathrm{win}} = 9, 13\);
\(10^6\) at \(19, 27, 39\)), and 48 held-out chains (3 draws) on
\(N \in \{100, 300, 1{,}105\}\) exact-length training domains at
\(L_{\mathrm{win}} = 100\). At each \((L_{\mathrm{win}}, \lambda)\),
with smallest subset size \(N_0\) (\(N_0 = 10^4\) for windows, \(100\)
for chains), we~estimate

\[\frac{\partial S}{\partial \ln N} \approx \frac{S(\lambda, N_{\mathrm{full}}) - S(\lambda, N_0)}{\ln(N_{\mathrm{full}} / N_0)} ,\]

averaged over queries and draws, interpolate bilinearly in
\((\log_{10} L_{\mathrm{win}}, \lambda)\), and split \(\alpha\)-helices
from \(\beta\)/loops at helix share 0.75 (merged-chain one-step held-out
denoising root-mean-square error \(\mathcal{E}\) alongside the linear
denoiser \(\mathcal{E}_{\mathrm{lin}}\) is evaluated separately
below,~Fig.~\hyperref[fig-oracle-curves]{A3}\begin{paperfigure}[fig-oracle-curves]{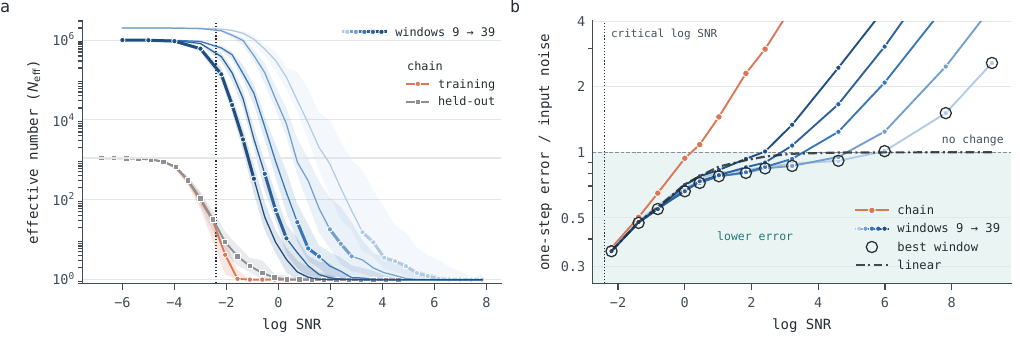}\textbf{Fig.
A3. Shorter windows keep averaging and beat the linear denoiser at low
noise, whereas full chains and long windows narrow onto mismatched
entries.} \textbf{a,} Effective number of fragments \(N_{\mathrm{eff}}\)
at \(L = 100\) for chains (1,105 training domains) versus 9- to
39-residue windows (full libraries of 1 or 2 million fragments; medians
and quartiles over 96 windows, bold over each length's scheduled range).
Full chains collapse to \(N_{\mathrm{eff}} = 1\) at high noise, whereas
shorter windows keep averaging down to low noise. \textbf{b,} One-step
denoising error relative to input noise on held-out \(L = 100\) natives
for single-length merged window estimates
(Section~\hyperref[sec-motifs]{3.1}), alongside the linear denoiser
(dash-dot; Appendix~\hyperref[app-linear-denoiser]{A.3}). Longer windows
cut error at high noise but worsen it at low noise once they narrow to
single fragments, whereas shorter windows stay accurate at low noise
(values above 1 worsen input noise; open rings mark the lowest-error
window length at each log SNR; dotted lines in a and b mark the critical
noise level,~Fig.~\hyperref[fig-collapse]{A13}a).\end{paperfigure}b).

Across window lengths, the \(\partial S/\partial \ln N = 0.5\) contour
crosses at \(\lambda = -2.04\) (\(L_{\mathrm{win}} = 100\)), \(-0.36\)
(\(39\); \(\beta\)/loop \(-0.39\), \(\alpha\) \(-0.25\)), \(+0.18\)
(\(27\); \(+0.06\), \(+0.77\)), \(+0.97\) (\(19\); \(+0.69\),
\(+2.28\)), \(+2.36\) (\(13\); \(+1.82\), \(+4.45\)), and \(+3.83\)
(\(9\); \(+3.18\), \(+6.02\)), tracking OracleDiff's window switches
(\(-0.81, +0.45, +1.83, +3.22\);~Fig.~\hyperref[fig-denoiser]{1}a).

\textbf{Effective number of fragments and one-step denoising error.}
Plotting \(N_{\mathrm{eff}}\) and merged-chain one-step denoising
root-mean-square error \(\mathcal{E}\) directly against log SNR shows
why switching window length with noise is necessary
(Fig.~\hyperref[fig-oracle-curves]{A3}). Relative to the linear Wiener
filter's error \(\mathcal{E}_{\mathrm{lin}}\) (which models backbones as
a Gaussian chain from mean and pairwise covariances alone and smooths
out discrete secondary structure; lying below the dash-dot linear curve
in Fig.~\hyperref[fig-oracle-curves]{A3}b corresponds to
\(\mathcal{E}/\mathcal{E}_{\mathrm{lin}} < 1\)), high noise washes out
local geometry (\(\mathcal{E}/\mathcal{E}_{\mathrm{lin}} \approx 1\)),
intermediate noise resolves helices, strands, and turns by averaging
unrelated fragments (\(\mathcal{E}/\mathcal{E}_{\mathrm{lin}} < 1\)),
and crossing into copying snaps onto one mismatched fragment
(\(\mathcal{E}/\mathcal{E}_{\mathrm{lin}} > 1\)). Chain-level retrieval
collapses onto a single training chain (\(N_{\mathrm{eff}} = 1\)) near
the critical noise level and stays above the linear denoiser at every
noise level tested (Fig.~\hyperref[fig-oracle-curves]{A3}a, b). By
contrast, overlapping windows of a single length \(L_{\mathrm{win}}\)
stay above \(N_{\mathrm{eff}} = 1\) to much lower noise and beat the
linear denoiser over a bounded noise band before narrowing onto
mismatched fragments and climbing above it
(Fig.~\hyperref[fig-oracle-curves]{A3}b). Stepping down from 39 to 9
residues tracks the lowest-error window length across the noise
schedule. On individual held-out native windows, retrieval beats the
linear denoiser while \(N_{\mathrm{eff}} \geq 3\) and matches it from 3
down to 1.5; below 1.5, the posterior concentrates on one fragment and
becomes confidently wrong, reproducing the chain-level collapse of
Appendix~\hyperref[app-critical]{B.5} at a much lower noise~level.

\textbf{Window posterior narrowing and local density.} The
single-threshold picture \(I(L_{\mathrm{win}}, \lambda) \approx \ln N\)
sharpens into one transition across all queries only when the pointwise
log-density ratio
\(\ln[p(\mathbf{x}_\lambda^{\mathrm{win}} \mid \mathbf{x}_0^{\mathrm{win}}) / p(\mathbf{x}_\lambda^{\mathrm{win}})]\)
concentrates around its mean \(I(L_{\mathrm{win}}, \lambda)\), which
holds when every local shape is equally common in the library. Protein
windows break that uniformity because library density spans orders of
magnitude across conformations: marking narrowing where
\(N_{\mathrm{eff}}\) falls below 2 (inside the range where a held-out
window is about as accurate as the linear denoiser;
Fig.~\hyperref[fig-oracle-curves]{A3}a, b), helical windows narrow last
(Fig.~\hyperref[fig-window-shape]{A4}\begin{paperfigure}[fig-window-shape]{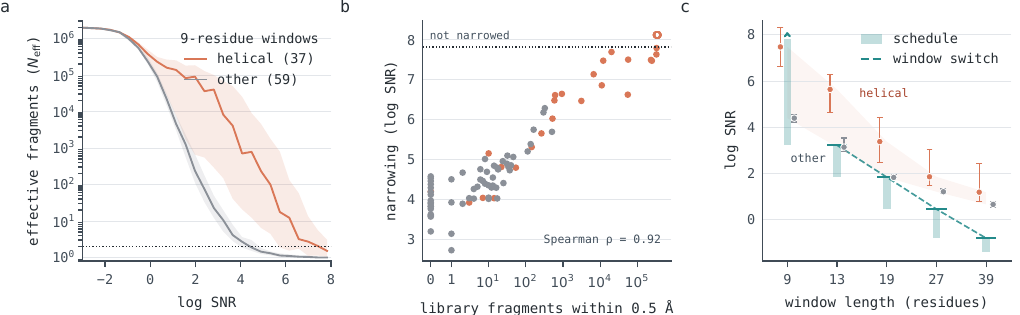}\textbf{Fig.
A4. Windows with many near fragments narrow last.} Windows of held-out
natives (\(L = 100\); 96 per length), each scored against every fragment
of its library; effective numbers are geometric means of 5 noise draws.
\textbf{a,} Effective number of fragments \(N_{\mathrm{eff}}\) in the
posterior of 9-residue windows, helical (helix share at least 0.75) and
other: median and quartiles; dotted, 2. \textbf{b,} The same windows,
one point each: the log SNR at which \(N_{\mathrm{eff}}\) falls below 2
(narrowing; open circles above the top dotted line have not narrowed by
the highest log SNR tested) against the number of library fragments
within 0.5 Å RMSD of the window (Spearman 0.92). \textbf{c,} Median
narrowing of the two classes by window length (bars, 95\% intervals with
natives resampled; shaded band spans the two medians) overlaid with the
sampler's scheduled active range (teal bars) and switches (teal ticks
and dashed line; 9-residue windows remain active to
the~end).\end{paperfigure}a). At 9 and 13 residues, counting library
fragments near a clean window (within 0.5 Å at 9 residues and 1 Å at 13
residues) ranks narrowing across queries as accurately as repeating the
measurement with independent noise draws (Spearman 0.92 and 0.91,
against noise-repeat correlations of 0.88 and 0.91;
Fig.~\hyperref[fig-window-shape]{A4}b). Local library density, rather
than secondary structure itself, therefore sets when a window narrows.
The gap between helical and non-helical narrowing shrinks from 3.1 units
of log SNR at 9 residues to 0.5 units at 39 residues, because longer
stretches rarely stay uniform single helices
(Fig.~\hyperref[fig-window-shape]{A4}c). Overlaid on the same axes, the
agent-selected window schedule switches each length near the non-helical
narrowing boundary rather than the helical one, keeping the global
schedule at the edge of copying for sparser conformations
(Fig.~\hyperref[fig-window-shape]{A4}c); repeating the measurement on
the \texttt{levels} split gives the same separation and~alignment.

\textbf{Secondary structure and window narrowing.} Because
Fig.~\hyperref[fig-window-shape]{A4} pools \(\beta\)-strands with loops,
we next separate helical, strand, and mixed windows on the
\texttt{levels} split and measure how each class narrows and responds to
library growth
(Fig.~\hyperref[fig-window-classes]{A5}\begin{paperfigure}[fig-window-classes]{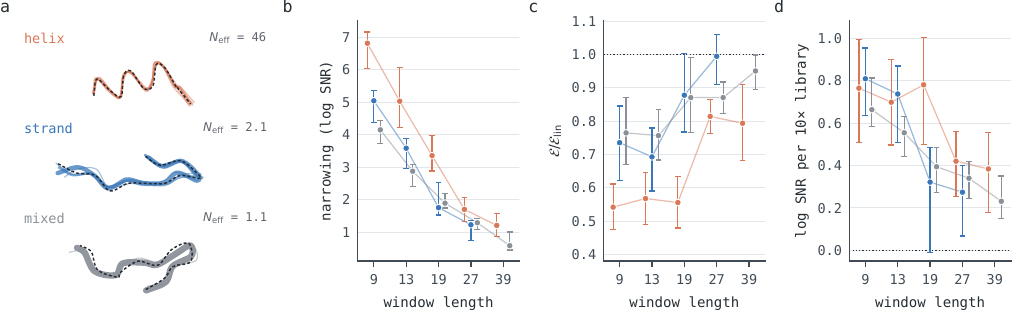}\textbf{Fig.
A5. Helical windows narrow later than mixed windows and often gain more
from retrieval.} Held-out \texttt{levels} windows at \(L = 100\) (96 per
window length) are evaluated with one noise draw per level and the exact
posterior over the whole fragment library. Helical windows have helix
share at least 0.75; strand windows are not helical and have strand
share at least 0.5; mixed windows are the remainder. \textbf{a,} One
13-residue window per class at \(\lambda = 3.5\), nearest its class
medians in \(N_{\mathrm{eff}}\) and
\(\mathcal{E}/\mathcal{E}_{\mathrm{lin}}\) around that level: dashed,
clean window; colored lines, up to the 8 heaviest fragments with at
least 0.01 posterior weight, with strength by weight, aligned to the
posterior mean. Traces are smooth curves through the CA positions.
Helical, strand and mixed examples have \(N_{\mathrm{eff}}\) 46, 2.1 and
1.1; the 8, 4 and 2 fragments drawn hold 0.34, 0.97 and 1.00 of the
weight, respectively. \textbf{b,} Narrowing: log SNR where class median
\(N_{\mathrm{eff}}\) falls below 2. \textbf{c,} Single-window
\(\mathcal{E}/\mathcal{E}_{\mathrm{lin}}\) at the level where all
windows together are lowest; dotted, 1. \textbf{d,} Narrowing shift per
tenfold increase in library size; dotted, zero. In \textbf{b--d,} points
and 95\% intervals with windows resampled are plotted against
window~length.\end{paperfigure}). This measurement uses a different
sample from Fig.~\hyperref[fig-window-shape]{A4}: held-out validation
windows from the \texttt{levels} split, with one noise draw per window
and log-SNR level. Of the 96 windows per length, 32 come from each of
three holdouts: a domain alone, with its superfamily, or with its
topology. The full fragment libraries contain 2 million fragments at 9
and 13 residues and 1 million at 19, 27 and 39 residues; nested random
parts of each library are also evaluated. Each class drawn holds 13 to
69 windows; the strand class at 39 residues (6 windows) is not drawn.
Mixed windows are not a loop class: at 9 residues, 10 of 30 are at least
half loops and 11 of 30 are at least half helical; at 39 residues, the
counts are 2 of 69 and 38 of 69,~respectively.

At 9 and 13 residues, strand windows narrow between mixed and helical
windows; from 19 residues up, strand and mixed windows are not
distinguished, while helical windows narrow later than both at every
length (Fig.~\hyperref[fig-window-classes]{A5}b). At the same noise
level, the helical example's posterior spreads over many fragments, the
strand example's over a few, and the mixed example's sits on one
(Fig.~\hyperref[fig-window-classes]{A5}a). The helical-minus-mixed
narrowing gap is 2.66, 2.15, 1.46, 0.41 and 0.62 units of log SNR at 9,
13, 19, 27 and 39 residues, respectively; the gaps at 27 and 39 residues
are marginal (Fig.~\hyperref[fig-window-classes]{A5}b). The
single-window \(\mathcal{E}/\mathcal{E}_{\mathrm{lin}}\) is the
root-mean-square distance of the exact posterior mean to the clean
window divided by that of the linear denoiser; it is distinct from the
merged-chain error in Fig.~\hyperref[fig-oracle-curves]{A3}b. Its level
is chosen separately for each window length and is the same for the
three classes. Helical windows gain more over the linear denoiser than
mixed windows at 9, 13, 19 and 39 residues (permutation
\(p \leq 0.01\)); at 27 residues, the difference is not resolved at the
level drawn (Fig.~\hyperref[fig-window-classes]{A5}c). At that level and
27 residues, strand windows have a higher ratio, and thus a smaller
gain, than mixed windows (0.99 against 0.87, \(p = 0.02\)); the
strand--mixed difference is unresolved at 9, 13 and 19 residues. Larger
libraries move narrowing to lower noise for every class, with a greater
shift for short than for long windows
(Fig.~\hyperref[fig-window-classes]{A5}d). At 19 residues, helical
windows shift about twice as much as mixed and strand windows per
tenfold increase in library size; at the other lengths, the classes are
not distinguished by their shifts. The shift is the least-squares slope
against \(\log_{10}\) library size over nested sizes from 1,000
fragments to the whole~library.

\textbf{Disjoint-split consistency.} A direct test of non-copying
estimation is whether two denoisers built on independent training sets
agree {[}\hyperref[ref-44]{44}, \hyperref[ref-48]{48}{]}. Built on
disjoint halves \(\mathcal{D}_1\) and \(\mathcal{D}_2\) of the training
domains, both denoisers should return the same estimate while the log
library size (\(\ln N\)) covers the noisy window, and diverge once their
posteriors narrow onto individual library fragments. Splitting the
\texttt{levels} training domains evenly into \(\mathcal{D}_1\) and
\(\mathcal{D}_2\) (up to 250,000 windows per half) and scoring 96
validation windows per length at \(L = 100\) confirms this behavior:
longer windows diverge at higher noise than shorter ones, and each
scheduled window range switches before its disagreement reaches its
low-noise plateau
(Fig.~\hyperref[fig-disjoint-consistency]{A6}\begin{paperfigure}[fig-disjoint-consistency]{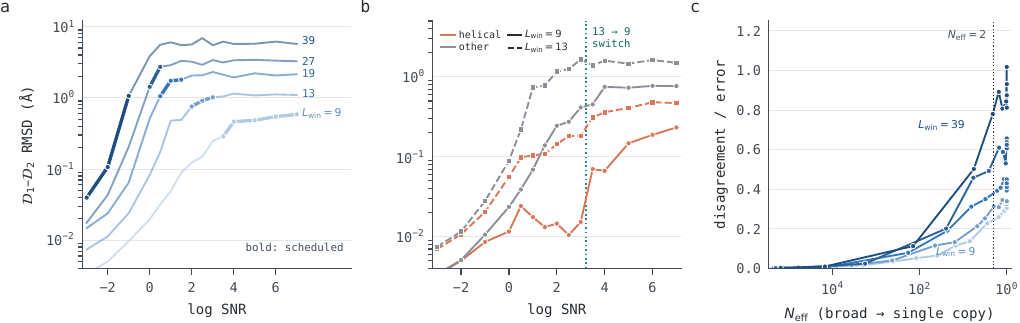}\textbf{Fig.
A6. Disjoint-split denoisers agree while averaging and diverge as
\(N_{\mathrm{eff}}\) approaches 1.} The \texttt{levels} training domains
are split into two disjoint halves \(\mathcal{D}_1\) and
\(\mathcal{D}_2\) (up to 250,000 windows per half), and 96 validation
windows per length (\(L = 100\)) are denoised under identical noise
draws. \textbf{a,} Median RMSD between the \(\mathcal{D}_1\) and
\(\mathcal{D}_2\) posterior means across window lengths
\(L_{\mathrm{win}} = 9\) to 39 (light to dark); bold segments mark each
length's scheduled range. \textbf{b,} The same disagreement split into
helical (helix share at least 0.75) and other windows for
\(L_{\mathrm{win}} = 9\) (solid) and \(L_{\mathrm{win}} = 13\) (dashed);
dotted vertical line, the switch from 13 to 9 residues. \textbf{c,}
Disagreement divided by held-out denoising error against median
\(N_{\mathrm{eff}}\) (high to low) for all five lengths; dotted vertical
line, \(N_{\mathrm{eff}} = 2\).\end{paperfigure}a). Matching the density
split above, helical windows remain consistent across \(\mathcal{D}_1\)
and \(\mathcal{D}_2\) well past the noise level where non-helical
windows diverge (Fig.~\hyperref[fig-disjoint-consistency]{A6}b).
Normalized by held-out one-step denoising error and plotted against
\(N_{\mathrm{eff}}\), all five window lengths collapse onto a single
transition from dataset-independent averaging to narrowing as
\(N_{\mathrm{eff}} \to 1\)
(Fig.~\hyperref[fig-disjoint-consistency]{A6}c).

\subsubsection*{B.2 Trained window network vs.~exact window
posterior}\label{app-window-net}
\addcontentsline{toc}{subsubsection}{B.2 Trained window network
vs.~exact window posterior}

Appendix~\hyperref[app-windows]{B.1} locates where finite-library
retrieval averages across many library fragments
(\(\partial S/\partial \ln N \approx 1\)) and where it freezes onto
single fragments (\(\partial S/\partial \ln N \to 0\)). To test how a
learned denoiser behaves on the same fragments
({[}\hyperref[ref-45]{45}{]}; Table~\hyperref[tbl-models-past]{A14}), we
compare a neural network trained on each window library against that
library's exact posterior. For 9, 19 and 39 residues, one residual MLP
(6 blocks of width 1,024, about 14 million parameters; one seed per
length) is trained for 100,000 steps on the \texttt{cath\_s40:levels}
window library (2 million fragments of 9 residues; 1 million of 19 and
39) under correlated noise from log SNR −4 to 10 with uniform random
rotations. We evaluate both estimators on 128 library fragments and 384
held-out windows (128 each held out alone, with their superfamily, or
with their topology) against the linear denoiser built from the
library's second moments. Because even the linear denoiser reaches high
\(r^2\) to the exact posterior on single windows, we measure agreement
by the normalized network-to-exact distance
\(\|\hat{\mathbf{x}}_{\mathrm{net}} - \hat{\mathbf{x}}_{\mathrm{exact}}\| / \|\hat{\mathbf{x}}_{\mathrm{lin}} - \hat{\mathbf{x}}_{\mathrm{exact}}\|\)
(0: matches exact retrieval; 1: no closer than the linear~filter).

Where library coverage is dense and the exact posterior averages many
fragments, the trained network reproduces it closely; where coverage
thins out, the two diverge
(Fig.~\hyperref[fig-window-net]{A7}\begin{paperfigure}[fig-window-net]{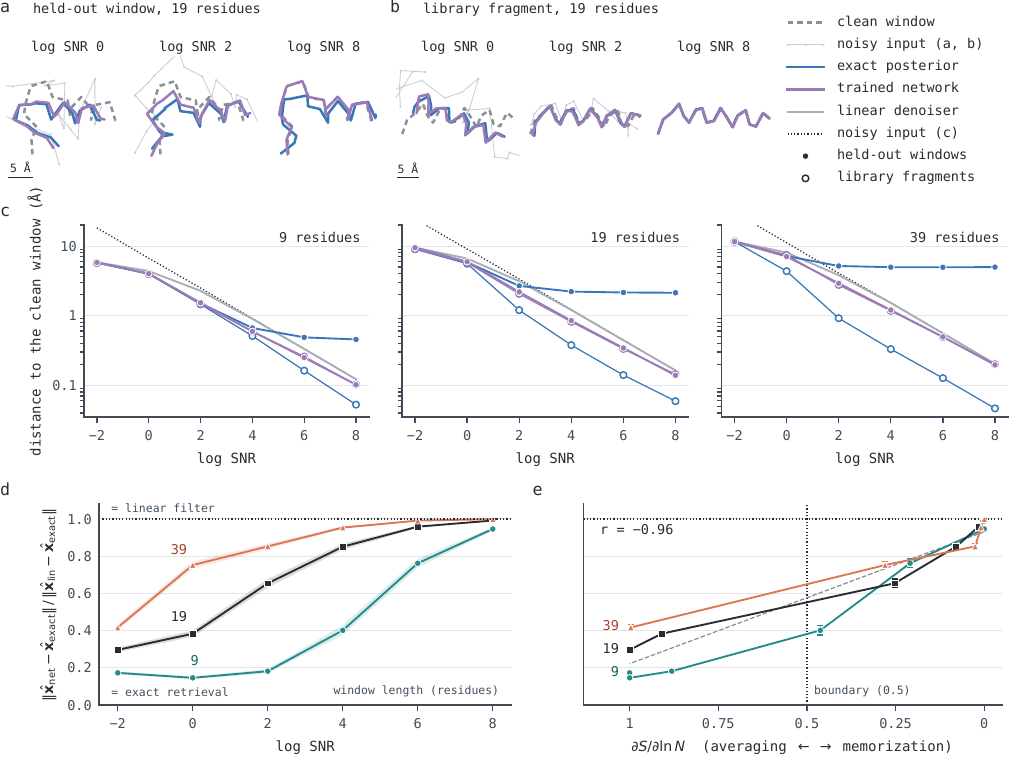}\textbf{Fig.
A7. A trained window network matches the exact posterior at high noise
and avoids single-fragment copying at low noise.} \textbf{a,}
Representative (median-error) 19-residue held-out window (topology
removed) at log SNR 0, 2 and 8: clean backbone, noisy input, exact
library posterior and trained residual MLP. \textbf{b,} The same for a
library fragment (at log SNR 8, the clean backbone, exact posterior and
network coincide). \textbf{c,} Mean root-mean-square error to the clean
window across 9, 19 and 39 residues for held-out windows (filled
circles, three held-out splits pooled) and library fragments (open
circles; filled and open purple circles overlap), alongside the linear
denoiser (gray) and noisy input (dotted). \textbf{d,} Normalized
distance between the trained network and the exact posterior,
\(\|\hat{\mathbf{x}}_{\mathrm{net}} - \hat{\mathbf{x}}_{\mathrm{exact}}\| / \|\hat{\mathbf{x}}_{\mathrm{lin}} - \hat{\mathbf{x}}_{\mathrm{exact}}\|\)
(0: matches exact retrieval; 1: no closer than the linear filter; 95\%
bootstrap intervals over queries; exact values in
Table~\hyperref[tbl-window-net]{A4}). \textbf{e,} The same normalized
distance replotted against posterior-entropy sensitivity
\(\partial S/\partial \ln N\) (from averaging at 1 to memorization at 0)
across 9, 19 and 39 residues, collapsing all three lengths onto one
curve (Pearson \(r = -0.957\), Spearman \(\rho = -0.946\); dashed line,
linear fit; dotted vertical line, \(\partial S/\partial \ln N = 0.5\)
midpoint~contour).\end{paperfigure};
Table~\hyperref[tbl-window-net]{A4}). Across all three window lengths
and 6 noise levels, the trained MLP's departure from the exact posterior
collapses onto one curve against \(\partial S/\partial \ln N\)
(\(r = -0.957\), Spearman \(\rho = -0.946\),
\(p = 4.8 \times 10^{-10}\); Fig.~\hyperref[fig-window-net]{A7}e). On
9-residue windows up to log SNR 2, the network stays within 0.05 to 0.30
Å of the exact posterior (0.15 to 0.18 of the linear denoiser's
distance) and tracks its clean-window error within 0.03 Å; on 19-residue
windows it reaches 0.38 of the linear denoiser's distance at log SNR 0,
and on 39-residue windows it never approaches the exact posterior. As
noise decreases, the exact posterior narrows onto a single fragment
while the network continues to smooth: on held-out windows the network
becomes closer to the clean window from log SNR 4 for 9 residues, 2 for
19 residues, and 0 for 39 residues once superfamily or topology
relatives are held out (at 39 residues and log SNR 0, close relatives in
the library still favor the exact posterior by 0.67 Å when a domain is
held out alone, reversing to 0.50--0.54 Å in favor of the network once
superfamily or topology relatives are~removed).

At low noise (log SNR 8), the exact posterior copies a single fragment
(achieving 0.05 to 0.06 Å error on library fragments while stalling at
0.46, 2.13 and 4.97 Å across held-out windows for 9, 19 and 39 residues,
and 0.52, 2.35 and 5.82 Å with topology removed), whereas the network
shows nearly identical error on library fragments and held-out windows
alike (0.10, 0.14 and 0.20 Å, near the linear denoiser's 0.12, 0.16 and
0.20 Å). At this capacity and training budget (about 14 million
parameters against 1 to 2 million fragments), the network therefore does
not memorize individual fragments; this single-size comparison does not
separate whether that departure arises from parameter capacity,
optimization or architectural~bias.

\begingroup\fontsize{7}{8.4}\selectfont\ttfamily\setlength{\tabcolsep}{3pt}\renewcommand{\arraystretch}{1.14}\wholetable
\begin{longtable}[]{@{}
  >{\raggedright\arraybackslash}p{(\linewidth - 12\tabcolsep) * \real{0.2262}}
  >{\raggedright\arraybackslash}p{(\linewidth - 12\tabcolsep) * \real{0.1256}}
  >{\raggedright\arraybackslash}p{(\linewidth - 12\tabcolsep) * \real{0.1256}}
  >{\raggedright\arraybackslash}p{(\linewidth - 12\tabcolsep) * \real{0.1256}}
  >{\raggedright\arraybackslash}p{(\linewidth - 12\tabcolsep) * \real{0.1256}}
  >{\raggedright\arraybackslash}p{(\linewidth - 12\tabcolsep) * \real{0.1256}}
  >{\raggedright\arraybackslash}p{(\linewidth - 12\tabcolsep) * \real{0.1256}}@{}}
\caption{\tabletarget{tbl-window-net}Trained window network's distance
to the exact posterior relative to the linear denoiser, by window length
and noise level (0: exact agreement; 1: no better than linear; plotted
in Fig. \hyperref[fig-window-net]{A7}d).}\tabularnewline
\toprule\noalign{}
\begin{minipage}[b]{\linewidth}\raggedright
{\tblheadfont residues}
\end{minipage} & \begin{minipage}[b]{\linewidth}\raggedright
{\tblheadfont log SNR −2}
\end{minipage} & \begin{minipage}[b]{\linewidth}\raggedright
{\tblheadfont 0}
\end{minipage} & \begin{minipage}[b]{\linewidth}\raggedright
{\tblheadfont 2}
\end{minipage} & \begin{minipage}[b]{\linewidth}\raggedright
{\tblheadfont 4}
\end{minipage} & \begin{minipage}[b]{\linewidth}\raggedright
{\tblheadfont 6}
\end{minipage} & \begin{minipage}[b]{\linewidth}\raggedright
{\tblheadfont 8}
\end{minipage} \\
\midrule\noalign{}
\endfirsthead
\toprule\noalign{}
\begin{minipage}[b]{\linewidth}\raggedright
{\tblheadfont residues}
\end{minipage} & \begin{minipage}[b]{\linewidth}\raggedright
{\tblheadfont log SNR −2}
\end{minipage} & \begin{minipage}[b]{\linewidth}\raggedright
{\tblheadfont 0}
\end{minipage} & \begin{minipage}[b]{\linewidth}\raggedright
{\tblheadfont 2}
\end{minipage} & \begin{minipage}[b]{\linewidth}\raggedright
{\tblheadfont 4}
\end{minipage} & \begin{minipage}[b]{\linewidth}\raggedright
{\tblheadfont 6}
\end{minipage} & \begin{minipage}[b]{\linewidth}\raggedright
{\tblheadfont 8}
\end{minipage} \\
\midrule\noalign{}
\endhead
\bottomrule\noalign{}
\endlastfoot
9 & 0.17 & 0.15 & 0.18 & 0.40 & 0.76 & 0.95 \\
19 & 0.30 & 0.38 & 0.65 & 0.85 & 0.96 & 0.99 \\
39 & 0.42 & 0.75 & 0.85 & 0.95 & 0.99 & 1.00 \\
\end{longtable}
\endgroup

\subsubsection*{B.3 Local composability, cross-modality coverage and 3D
merging}\label{app-phase-composability}
\addcontentsline{toc}{subsubsection}{B.3 Local composability,
cross-modality coverage and 3D merging}

Appendices~\hyperref[app-windows]{B.1} and
\hyperref[app-window-net]{B.2} evaluate one-step denoising on noised
natives, which measures local non-memorization rather than whether
pieces from different proteins assemble into a coherent new fold. Here
we quantify why protein structure is unusually composable compared with
matched physical controls and image modalities
(Fig.~\hyperref[fig-denoiser]{1}b), and how OracleDiff's Gaussian
consensus merging and rigid alignment splice overlapping 3D fragments
without~copying.

\textbf{Pose-free physical reassembly spectrum (Fig.
\hyperref[fig-denoiser]{1}b).} We compare 48 topology-held-out
\texttt{cath\_s40:levels} domains at \(L = 100\) (radius of gyration
\(R_g = 13.37\) Å) and \(L = 200\) (\(17.03\) Å) against four
\(R_g\)-matched controls: an isotropic Gaussian cloud (random gas),
\(L/2\) rigid 3.8 Å bond pairs (dimer gas), a 3D Gaussian polymer using
the empirical \(L \times L\) covariance \(\mathbf{C}_{\mathrm{emp}}\) of
15,000 CATH S40 training chains (with synthetic libraries from 6,000 or
3,500 chains at \(L = 100, 200\)), and a \(5 \times 5 \times 4\) cubic
lattice (6.14 Å spacing, \(R_g = 14.06\) Å; repeated in
Table~\hyperref[tbl-assembly-spectrum]{A5} at \(L = 200\)). For CATH S40
and the polymer, we extract overlapping 11-residue windows (stride 5)
and \(2 \times 7\) contact edges (separation \(\ge 12\), CA distance
\(\le 8.0\) Å, up to 2 nearest contacts per residue, centers \(\ge 4\)
apart; median 15 edges at \(L = 100\), 38 at \(L = 200\)), replacing
each by its exact Kabsch nearest neighbor from 500,000 unrelated windows
or 200,000 edges (median token RMSD at \(L = 100\): 0.52 and 0.98 Å on
CATH S40 vs.~1.55 and 2.23 Å on the polymer; median 33 and 76 source
domains at \(L = 100, 200\)).

Reassembly takes only retrieved coordinates and residue indices, without
target poses. Windows alone are chained on overlaps by Kabsch alignment
and refined with 20 Procrustes iterations; with edges (weight 1.5
vs.~1.0), we run 40 iterations from both window-stitching and classical
MDS on shortest-path within-fragment distances (10 iterations per
chirality) and keep the lower fragment-fit residual. To supply \(K\)
smooth modes for CATH S40 and the polymer, we take the native's
coefficients on the top \(K\) eigenvectors of
\(\mathbf{C}_{\mathrm{emp}}\), align the \(K = 0\) reassembly to the
chain these coefficients give and reset the reassembly's coefficients on
those eigenvectors to the native's after each of 15 Procrustes
iterations. For the uncoupled gases (the random gas on
\(\mathbf{C}_{\mathrm{emp}}\) and the dimer gas on its own covariance
eigenbasis), the \(K\)-mode error is the direct projection residual
without local stitching, and the 3D crystal is shown as a constant
horizontal reference at its \(K = 0\) pose-free RMSD (0.18~Å).

Without supplied global modes (\(K = 0\)), pose-free reassembly places
proteins sharply between disordered polymers and periodic crystals
(Table~\hyperref[tbl-assembly-spectrum]{A5}). Uncoupled controls (random
and dimer gases) remain near full-chain radius-of-gyration error
(13.32--17.20 Å), and overlapping windows on a covariance-matched
Gaussian polymer drift to 12.13 Å (\(L = 100\)) and 19.03 Å
(\(L = 200\)). Held-out CATH S40 domains reassemble far more tightly
from windows alone (4.75 and 9.40 Å) and tighten more than threefold
when \(2 \times 7\) contact edges are added (1.39 Å at \(L = 100\) and
2.00 Å at \(L = 200\), over threefold tighter than the matched polymer
with edges at 4.56 and 6.69 Å). Supplying \(K = 6\) to 12 smooth modes
at \(L = 100\) (or 12 to 24 at \(L = 200\)) lowers CATH S40 reassembly
error below 0.9 Å, whereas the same modes barely improve uncoupled gases
(11.68--16.38 Å) and windows-only protein error still nearly doubles
from \(L = 100\) to \(200\), anticipating the local--global scale gap
of~Appendix~\hyperref[app-scale-gap]{B.4}.

\begingroup\fontsize{7}{8.4}\selectfont\ttfamily\setlength{\tabcolsep}{3pt}\renewcommand{\arraystretch}{1.14}\wholetable
\begin{longtable}[]{@{}
  >{\raggedright\arraybackslash}p{(\linewidth - 12\tabcolsep) * \real{0.4612}}
  >{\raggedleft\arraybackslash}p{(\linewidth - 12\tabcolsep) * \real{0.0865}}
  >{\raggedleft\arraybackslash}p{(\linewidth - 12\tabcolsep) * \real{0.0865}}
  >{\raggedleft\arraybackslash}p{(\linewidth - 12\tabcolsep) * \real{0.0865}}
  >{\raggedleft\arraybackslash}p{(\linewidth - 12\tabcolsep) * \real{0.0865}}
  >{\raggedleft\arraybackslash}p{(\linewidth - 12\tabcolsep) * \real{0.0865}}
  >{\raggedleft\arraybackslash}p{(\linewidth - 12\tabcolsep) * \real{0.0865}}@{}}
\caption{\tabletarget{tbl-assembly-spectrum}Median pose-free reassembly
RMSD (Å) across 48 topology-held-out \protect\texttt{cath\_s40:levels}
domains and matched-\(R_g\) physical controls at \(L = 100\) and
\(L = 200\) as a function of supplied smooth global modes \(K\) (plotted
at \(L = 100\) in Fig. \hyperref[fig-denoiser]{1}b).}\tabularnewline
\toprule\noalign{}
\begin{minipage}[b]{\linewidth}\raggedright
{\tblheadfont system (pose-free reassembly)}
\end{minipage} & \begin{minipage}[b]{\linewidth}\raggedleft
{\tblheadfont \(L = 100\) (\(K = 0\))}
\end{minipage} & \begin{minipage}[b]{\linewidth}\raggedleft
{\tblheadfont \(L = 100\) (\(K = 6\))}
\end{minipage} & \begin{minipage}[b]{\linewidth}\raggedleft
{\tblheadfont \(L = 100\) (\(K = 12\))}
\end{minipage} & \begin{minipage}[b]{\linewidth}\raggedleft
{\tblheadfont \(L = 200\) (\(K = 0\))}
\end{minipage} & \begin{minipage}[b]{\linewidth}\raggedleft
{\tblheadfont \(L = 200\) (\(K = 12\))}
\end{minipage} & \begin{minipage}[b]{\linewidth}\raggedleft
{\tblheadfont \(L = 200\) (\(K = 24\))}
\end{minipage} \\
\midrule\noalign{}
\endfirsthead
\toprule\noalign{}
\begin{minipage}[b]{\linewidth}\raggedright
{\tblheadfont system (pose-free reassembly)}
\end{minipage} & \begin{minipage}[b]{\linewidth}\raggedleft
{\tblheadfont \(L = 100\) (\(K = 0\))}
\end{minipage} & \begin{minipage}[b]{\linewidth}\raggedleft
{\tblheadfont \(L = 100\) (\(K = 6\))}
\end{minipage} & \begin{minipage}[b]{\linewidth}\raggedleft
{\tblheadfont \(L = 100\) (\(K = 12\))}
\end{minipage} & \begin{minipage}[b]{\linewidth}\raggedleft
{\tblheadfont \(L = 200\) (\(K = 0\))}
\end{minipage} & \begin{minipage}[b]{\linewidth}\raggedleft
{\tblheadfont \(L = 200\) (\(K = 12\))}
\end{minipage} & \begin{minipage}[b]{\linewidth}\raggedleft
{\tblheadfont \(L = 200\) (\(K = 24\))}
\end{minipage} \\
\midrule\noalign{}
\endhead
\bottomrule\noalign{}
\endlastfoot
random gas & 13.32 & 12.86 & 12.40 & 16.91 & 16.38 & 15.83 \\
dimer gas & 13.43 & 12.70 & 11.68 & 17.20 & 16.05 & 14.94 \\
smooth modes only & 13.37 & 6.43 & 3.12 & 17.03 & 6.54 & 3.17 \\
random polymer (windows) & 12.13 & 4.80 & 1.57 & 19.03 & 6.19 & 1.87 \\
random polymer (windows + edges) & 4.56 & 1.96 & 1.45 & 6.69 & 2.06 &
1.44 \\
CATH S40 (windows) & 4.75 & 1.72 & 0.64 & 9.40 & 2.77 & 0.79 \\
CATH S40 (windows + edges) & 1.39 & 0.86 & 0.67 & 2.00 & 0.90 & 0.73 \\
3D crystal (repeat) & 0.18 & 0.18 & 0.18 & 0.18 & 0.18 & 0.18 \\
\end{longtable}
\endgroup

\textbf{Contact loops and global-mode scaling.} Why do \(2 \times 7\)
contact edges cut the \(K = 0\) reassembly error more than threefold and
remove the near-doubling with length seen for windows alone in
Table~\hyperref[tbl-assembly-spectrum]{A5}? Overlapping windows connect
the chain sequentially, but without long-range contacts they form a 1D
tree with no loops: small local pose errors integrate quietly into slow
global drift without creating local tension
(Fig.~\hyperref[fig-rigidity-loops]{A8}\begin{paperfigure}[fig-rigidity-loops]{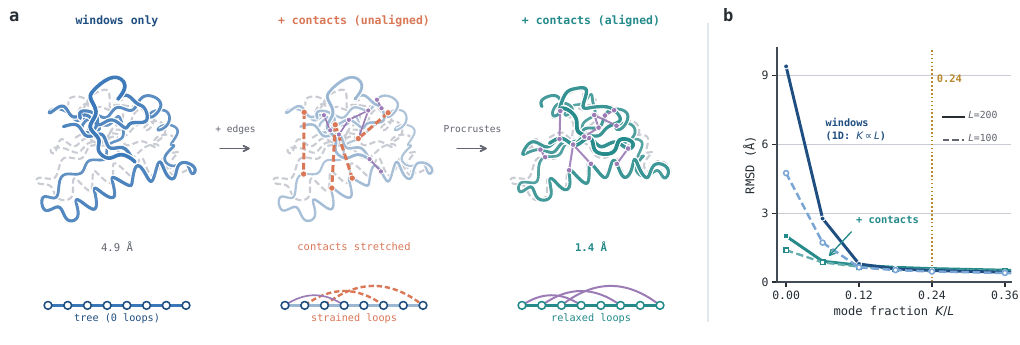}\textbf{Fig.
A8. 3D contact loops expose drift for rigid alignment and cut the
global-mode requirement from \(K \propto L\) to \(O(1)\).} \textbf{a,}
Pose-free reassembly (\(K = 0\)) of a representative held-out
\(L = 100\) domain (dashed gray, native) with its schematic 8-node token
graph below. Overlapping windows alone form a loopless tree and
accumulate 4.9 Å drift (left). Adding \(2 \times 7\) contact edges
closes loops and exposes that drift as stretched contacts (middle;
dashed terracotta, \(> 9\) Å; solid purple, satisfied; \emph{strained
loops}). Joint rigid Procrustes alignment relaxes the loop mismatch to
1.4 Å without distorting local bonds (right; \emph{relaxed loops}).
\textbf{b,} Median pose-free reassembly CA RMSD over 48
topology-held-out \texttt{cath\_s40:levels} domains at \(L = 100\)
(dashed) and \(L = 200\) (solid) versus smooth-mode fraction \(K/L\).
Windows alone (blue) nearly double in error with length at \(K = 0\)
(4.75 vs.~9.40 Å) and converge once \(K/L \ge 0.12\) (dotted line,
sampler's \(K/L = 0.24\)), whereas adding 3D contacts (teal) keeps error
low down to \(K = 0\)
(Table~\hyperref[tbl-assembly-spectrum]{A5}).\end{paperfigure}a, left).
Placing retrieved non-local 3D contact edges onto that drifted chain
closes loops across space and exposes the accumulated drift as stretched
contact distances; jointly running rigid Procrustes alignment across
windows and contacts absorbs this loop mismatch without stretching
internal fragment bonds (Fig.~\hyperref[fig-rigidity-loops]{A8}a, middle
and~right).

The same graph change governs how many smooth global modes \(K\) are
needed as chain length \(L\) grows. Model overlapping tokens as springs
coupling the \(L\) residues, with local per-coordinate fragment error
\(\sigma_{\mathrm{loc}}^2\) and residue graph-Laplacian eigenvalues
\(0 = \mu_0 < \mu_1 \le \dots \le \mu_{L-1}\) (ordered from the slowest
global bend \(\mu_1\) to the finest local wiggle \(\mu_{L-1}\), distinct
from the correlated-noise eigenvalues \(\nu_k\) of
Appendix~\hyperref[app-correlated-modes]{A.2}). Anchoring the \(K\)
smoothest global modes leaves per-residue mean-squared error across the
3 spatial~coordinates

\[\mathrm{MSE}(L, K) \;=\; \frac{3\sigma_{\mathrm{loc}}^2}{L}\sum_{k=K+1}^{L-1} \frac{1}{\mu_k}.\]

For a 1D chain of overlapping windows, slow standing-wave bends have
stiffness \(\mu_k \propto (k/L)^2\), so the sum scales as \((K/L)^{-1}\)
(and grows linearly with \(L\) at \(K = 0\)): holding global error fixed
as \(L\) increases therefore requires a fixed mode fraction
\(K \propto L\), matching why OracleDiff's early chain model scales its
mode count linearly with length (\(K = 0.24L\);
Appendix~\hyperref[app-sampling-setup]{C.1}) before distant contacts
form. Once 3D contacts cross-link distant segments into a 3D globular
web, slow eigenvalues rise toward 3D scaling
(\(\mu_k \propto (k/L)^{2/3}\)), keeping the sum \(O(1)\) even at
\(K = 0\) (Fig.~\hyperref[fig-rigidity-loops]{A8}b) and explaining why
windows and contact edges can take over global shape after
the~hand-over.

\textbf{Cross-modality fragment tiling and library coverage (Figs.
\hyperref[fig-denoiser]{1}b and
\hyperref[fig-cross-modality]{A9}\begin{paperfigure}[fig-cross-modality]{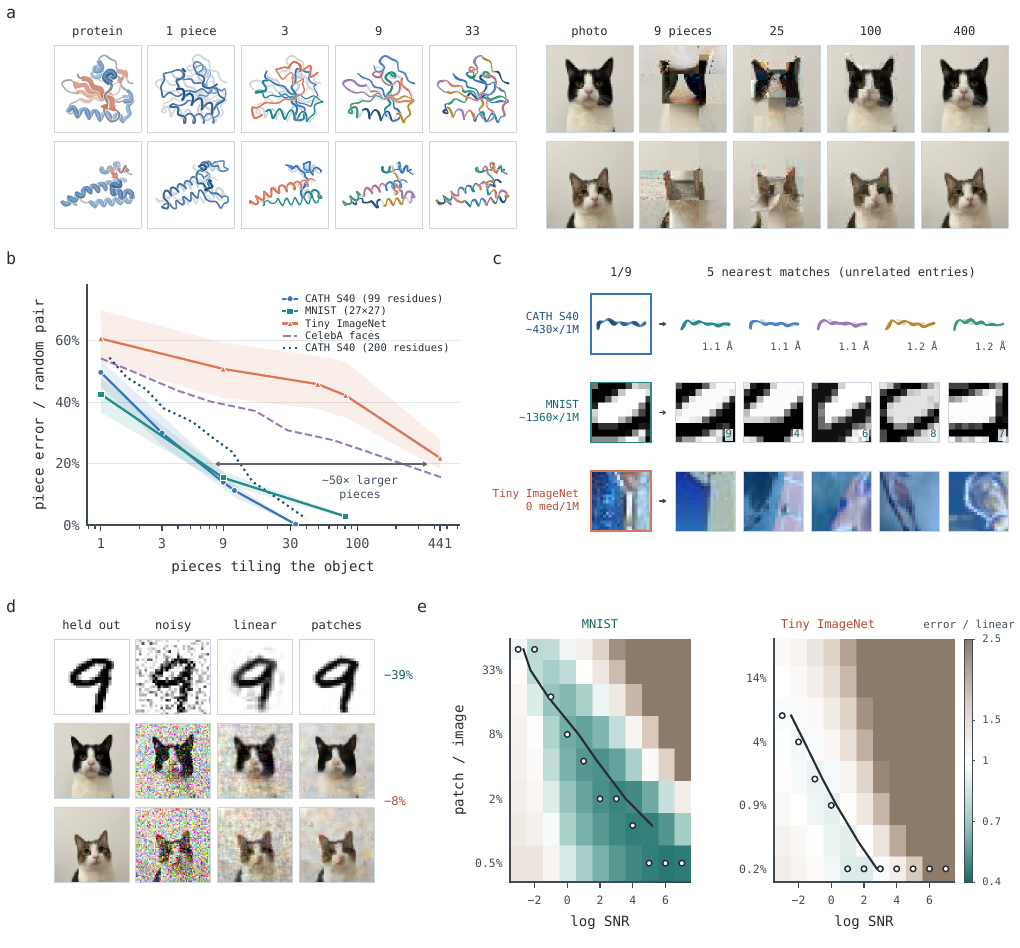}\textbf{Fig.
A9. Protein fragments recur across unrelated folds at far larger piece
shares than natural images (\(N = 10^6\)).} \textbf{a,} In-place
reconstructions as piece count increases: two held-out CATH S40
topologies (central 99 residues, \(\alpha/\beta\) and all-\(\alpha\))
rebuilt from 1, 3, 9 and 33 training windows (left), versus two
out-of-dataset photographs rebuilt from 9, 25, 100 and 400 Tiny ImageNet
patches (right). \textbf{b,} Normalized reconstruction error versus
tiling piece count for CATH S40 (\(L = 99, 200\)), MNIST, CelebA and
Tiny ImageNet (medians and quartiles; reaching about 20\% error takes 9
pieces on CATH S40 versus 441 on Tiny ImageNet). \textbf{c,} A single
\(1/9\) query piece and its 5 nearest matches from unrelated library
entries (close matches per \(10^6\): about 430 on CATH S40, about 1,360
across distinct MNIST digit classes, median 0 on Tiny ImageNet).
\textbf{d,} One-step denoising at log SNR 0 comparing the linear
denoiser and patch denoising (8-pixel patches for MNIST, 6-pixel for
photographs). Percentages report error change relative to the linear
denoiser on held-out sets (64 MNIST digits, 30 Tiny ImageNet images),
not the shown examples. \textbf{e,} Patch-to-linear denoising error
ratio over log SNR and patch area share (teal \(< 1\), brown \(> 1\));
open circles mark lowest-error patch sizes and the black contour marks
the copying boundary \(\partial S/\partial \ln N = 0.5\)
(Fig.~\hyperref[fig-denoiser]{1}a).\end{paperfigure}).} All modalities
use \(10^6\)-piece training libraries. In
Fig.~\hyperref[fig-denoiser]{1}b, we evaluate coverage across 8 to 11
piece shares (residue fraction \(L_{\mathrm{win}}/L\) for proteins;
patch area fraction for images) in \([0.1\%, 100\%]\) (5--90 residues on
\(L \in [90, 110]\) and 5--180 on \(L \in [180, 220]\) CATH S40 domains;
2--28 pixel patches on MNIST, 2--64 on CelebA
{[}\hyperref[ref-142]{142}{]} and Tiny ImageNet; 300 held-out queries
per size, excluding flat patches). Distance is proper-rotation CA RMSD
for proteins and mean-centered pixel RMSD on \([0, 1]\) for images,
normalized by the median across 10,000 random training-piece pairs;
coverage is the fraction matched within 20\% of that scale (at
\(L_{\mathrm{win}}/L = 10\%\): 97\% CATH S40, 79\% MNIST, 11\% Tiny
ImageNet). The top strip of Fig.~\hyperref[fig-denoiser]{1}b shows
\(5 \times 5\)-grid (25-patch) reconstructions for a held-out MNIST
digit and an out-of-dataset \(60 \times 60\) photograph rebuilt from the
Tiny ImageNet library (alongside 120-image held-out medians of 8\%
and~47\%).

In Fig.~\hyperref[fig-cross-modality]{A9}, held-out objects (central 99
residues of 90 \texttt{cath\_s40:levels} domains, 120 center-cropped
\(27\times 27\) MNIST digits, and 120 top-left-cropped \(63\times 63\)
Tiny ImageNet images) are split into non-overlapping tiles
(\(1\)--\(33\), \(1\)--\(81\), \(1\)--\(441\)). Each tile is replaced by
its nearest library piece (restoring query mean color for images), and
error is the RMS tile distance divided by the random-pair median. At 9
tiles (\(1/9\) share, retaining all tiles including blank border tiles),
coverage is 96.9\% on CATH S40 (median 8 topologies) and 90.7\% on MNIST
vs.~14.4\% on Tiny ImageNet and 6.3\% on~CelebA.

\textbf{One-step image denoising (Fig.
\hyperref[fig-cross-modality]{A9}d, e).} To test whether the same
\(\partial S/\partial \ln N = 0.5\) copying boundary predicts optimal
patch scale outside proteins, we evaluate one-step patch denoising on
MNIST and Tiny ImageNet. We scale pixels to training mean 0 and variance
1, then add white Gaussian noise at \(\lambda=-3\) to 7 in steps of 1.
For each patch on a grid of positions covering every pixel, we compute
the exact posterior mean over \(N=10^6\) library patches drawn at random
positions in training images, scoring every library patch, and average
the overlapping estimates at each pixel. Patch sides span 2--20 pixels
for \(28\times28\) gray MNIST digits and 3--32 pixels for \(64\times64\)
color Tiny ImageNet images. The linear denoiser uses the training-image
mean and covariance; error is root mean square error over 64 held-out
digits or 30 held-out images, expressed relative to the linear denoiser.
Two photographs outside every dataset, reduced to \(64\times64\), serve
as examples only. The copying boundary is
\(\partial S/\partial \ln N=0.5\), where \(S\) is posterior entropy over
library patches and the slope is taken between nested libraries of
\(10^4\) and \(10^6\) patches, averaging over patches that are not a
single flat~color.

\textbf{Image denoising results.} Patch denoising reduces error relative
to the optimal linear denoiser over a range of log SNRs, with a large
gain for digits and a small gain for photographs. At its best patch
size, the patch denoiser has 21--55\% lower error than the linear
denoiser on MNIST at log SNR \(-2\) to 7; the best patch shrinks from 20
pixels (51\% of image area) at \(-2\) to 2 pixels (0.5\%) at 5 and
above. On Tiny ImageNet, error is 4--11\% lower at log SNR \(-2\) to 2,
with best patches shrinking from 12 to 3 pixels (3.5\% to 0.2\% of image
area). The difference is unresolved at 3; from 4, error is higher than
the linear denoiser's at the library size \(N = 10^6\), where even the
smallest measured patch, 3 pixels, copies. The lowest-error patch is
within one size-grid step of the largest noncopying patch at 10 of 11
log SNRs for MNIST and all 6 levels with a noncopying measured patch for
Tiny ImageNet. We use one noise draw per image; the coarser grid for
larger patches understates the Tiny ImageNet gain of 4--8-pixel patches
by up to 0.05 in the error ratio. The example photographs denoise more
easily than the held-out Tiny ImageNet images, so panel \textbf{d}
reports the held-out sets'~changes.

\textbf{Overlap splicing and 3D consensus merging.} To see how
overlapping windows generate chains absent from the library, consider a
toy chain whose positions take discrete labels rather than continuous 3D
coordinates
(Fig.~\hyperref[fig-recombination]{A10}\begin{paperfigure}[fig-recombination]{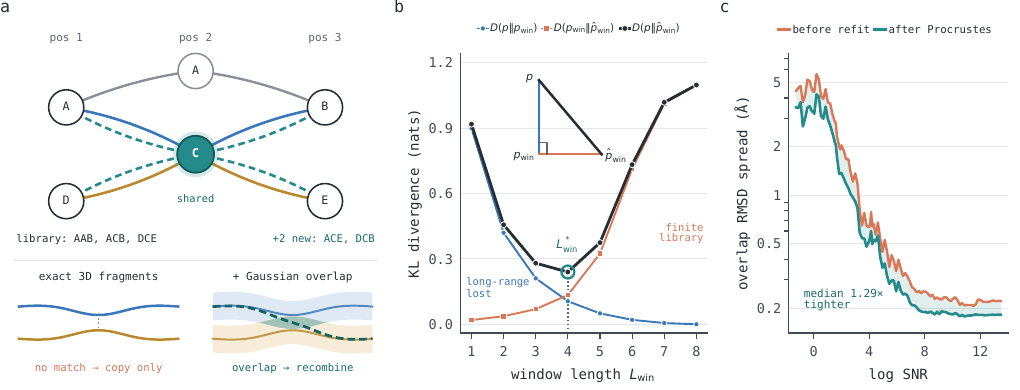}\textbf{Fig.
A10. Finite Gaussian overlap width enables 3D fragment splicing, and
Procrustes alignment tightens window consensus.} \textbf{a,} Top: in a
three-chain discrete library (\texttt{AAB}, \texttt{ACB}, \texttt{DCE}),
sharing the middle label \texttt{C} splices two new chains
(\texttt{ACE}, \texttt{DCB}, dashed teal) while \texttt{AAB} stays
isolated. Bottom: continuous 3D fragments never match identically across
an overlap, so representing each window with Gaussian variance lets
distinct source fragments overlap and recombine. \textbf{b,} Pythagorean
KL split
\(D_{\mathrm{KL}}(p \,\|\, \hat{p}_{\mathrm{win}}) = D_{\mathrm{KL}}(p \,\|\, p_{\mathrm{win}}) + D_{\mathrm{KL}}(p_{\mathrm{win}} \,\|\, \hat{p}_{\mathrm{win}})\)
on an 8-site all-pairs binary Ising chain
(\(p(\mathbf{s}) \propto \exp(0.14\sum_{i<j} s_i s_j)\); \(N = 200\)
draws averaged over 1,000 libraries; inset, right-triangle KL relation).
An interior optimum \(L_{\mathrm{win}}^* = 4\) balances lost long-range
correlations (blue) against finite-library error (terracotta).
\textbf{c,} Median per-residue RMSD spread across overlapping windows
(\(\ge 3\) covering windows) over a 97-step \(L = 100\) run, before
(terracotta) and after rigid Procrustes alignment (teal; median
1.29-fold tighter). Derivations appear
in~Appendix~\hyperref[app-token-merge]{A.4}.\end{paperfigure}a, top).
When a chain distribution is built by gluing overlapping windows of
length \(L_{\mathrm{win}}\) through shared
\((L_{\mathrm{win}}-1)\)-residue overlaps
(Appendix~\hyperref[app-token-merge]{A.4}), new chains appear if and
only if two training chains share an identical overlap and differ on
both sides of it. In a three-chain library (\texttt{AAB}, \texttt{ACB},
\texttt{DCE}), \texttt{ACB} and \texttt{DCE} share the middle label
\texttt{C}, so stitching their overlapping pairs produces two new chains
(\texttt{ACE}, \texttt{DCB}) alongside the three training entries, while
\texttt{AAB} shares no middle label and stays isolated. On this discrete
model, total Kullback--Leibler error splits into long-range correlations
lost beyond length \(L_{\mathrm{win}}\),
\(D_{\mathrm{KL}}(p \,\|\, p_{\mathrm{win}})\), plus finite-library
estimation error
\(D_{\mathrm{KL}}(p_{\mathrm{win}} \,\|\, \hat{p}_{\mathrm{win}})\),
yielding an interior optimal window length \(L_{\mathrm{win}}^*\)
(Appendix~\hyperref[app-token-merge]{A.4};~Fig.~\hyperref[fig-recombination]{A10}b).

In continuous 3D coordinates, fragments from different proteins never
match identically across an overlap, so an exact-overlap product still
copies training fragments (Appendix~\hyperref[app-token-merge]{A.4};
Fig.~\hyperref[fig-recombination]{A10}a, bottom). Representing each
window's posterior as a Gaussian mean and variance (floored at library
resolution) lets nearby fragments from different proteins overlap and
average smoothly, while rigid alignment (generalized Procrustes;
Section~\hyperref[sec-motifs]{3.1}) brings overlapping windows into 3D
agreement without distorting local bonds. Along a traced sampling run at
\(L = 100\), rigid alignment reduces the median per-residue RMSD spread
among overlapping windows across the full noise schedule, from 4.43 to
3.50 Å early in the run (peak 5.63 to 4.22 Å) down to 0.22 to 0.18 Å at
low noise, a median 1.29-fold tightening
(Fig.~\hyperref[fig-recombination]{A10}c). Because protein foldability
is governed largely by local backbone geometry and 3D packing, pairing
Gaussian consensus merging with edges, neighborhoods and iterative
Langevin reverse-SDE steps that resolve conflicting local proposals
(Fig.~\hyperref[fig-steps]{A29}; Appendix~\hyperref[app-steps]{F.3})
already produces new, designable chains at short lengths (\(L \le 100\))
without a global chain
model~(Fig.~\hyperref[fig-template-free-parts]{A22}).

\subsubsection*{B.4 Limits of locality and the local--global scale
gap}\label{app-scale-gap}
\addcontentsline{toc}{subsubsection}{B.4 Limits of locality and the
local--global scale gap}

Merged local tokens yield new, foldable chains at \(L = 100\), but at
longer lengths local coverage and global chain order pull apart, with no
single window length satisfying both. Below we quantify this
local--global scale gap, which motivates separating the chain's
smoothest modes~(Appendix~\hyperref[app-token-merge]{A.4}).

\textbf{Long-wavelength error and the parametric chain.} Local tokens
reduce error at long wavelengths only modestly, whereas adding a global
prior on the smoothest modes (the parametric chain) removes much of the
remaining global error
(Fig.~\hyperref[fig-token-reach]{A11}\begin{paperfigure}[fig-token-reach]{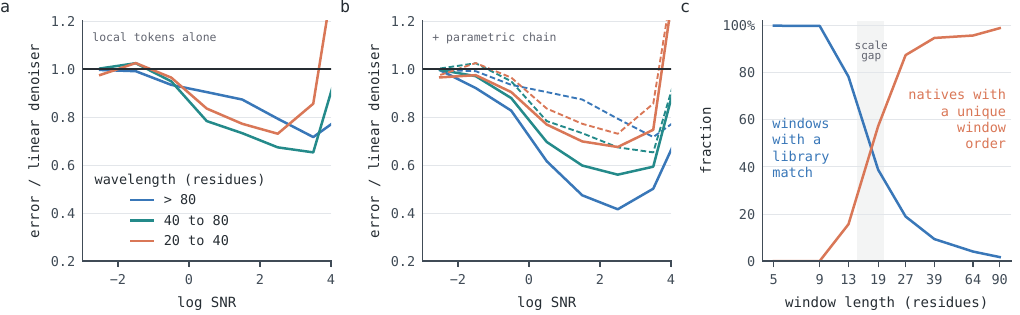}\textbf{Fig.
A11. Local tokens leave long-wavelength error at \(L = 200\) because no
single window length both recurs reliably and fixes chain order.}
\textbf{a,} One-step denoising error from local tokens relative to the
linear denoiser across wavelength bands (\(> 80\), 40--80 and 20--40
residues) versus log SNR. \textbf{b,} The same with the parametric chain
added (dashed, local tokens alone). \textbf{c,} Fraction of held-out
windows matching a training fragment (blue) and fraction of held-out
natives whose own overlapping windows determine a unique chain order
(terracotta) at 1 Å CA RMSD tolerance across window lengths of 5 to 90
residues, showing that short windows recur reliably while long windows
fix chain order, with no length doing both. All panels show \(L = 200\)
over 96 held-out natives (three held-out groups pooled; 2 noise draws
across 48 noise levels, with 1--3 levels per bin below log SNR 0, each
call seeing one noisy native). Standard errors (not drawn) are
\(\le 0.035\) in c and 0.01--0.04 in a, b (0.05--0.08 at 3 points). The
window-order test uses each native's own windows without steric or
closure checks (a bound in neither direction); the text's 5\%
random-pair cutoff was chosen post hoc, and the library-match check was
not blind to an earlier~record.\end{paperfigure}a, b). Between log SNR 0
and 2 at \(L = 200\), local tokens reduce error relative to the linear
denoiser by 10\% to 13\% at wavelengths over 80 residues and by 16\% to
27\% from 20 to 80 residues, while increasing it at some wavelengths
below 10 residues. Adding the parametric chain removes a further 32\% to
46\% of the error left above 80 residues and 8\% to 18\% from 10 to 80
residues. Below log SNR 0, local tokens change error by less than 10\%
in every band, whereas at \(L = 200\) the parametric chain already
lowers error above 20~residues.

\textbf{Coverage versus chain-order determination.} This long-wavelength
deficit arises because no single window length both recurs reliably in
the training library and uniquely specifies the order of a chain
(Fig.~\hyperref[fig-token-reach]{A11}c). At a 1 Å CA RMSD tolerance, we
compare two fractions across window lengths: the fraction of held-out
windows that have a close match in the training library, and the
fraction of held-out natives whose own overlapping windows can be
stitched back together in only one way (admitting a unique chain walk of
length \(L\) from start to end when sequence positions are discarded and
windows within 1 Å are merged into the same state). At \(L = 200\),
0.999 of held-out 9-residue windows have a library match, yet none of
the natives has a unique window order; at 39 residues, the two fractions
reverse to 0.09 and 0.95. Across tolerances for which at most 5\% of
random training-window pairs match, the two fractions never both reach
0.8: their best pair is 0.64 and 0.68 at \(L = 200\) and 0.77 and 0.79
at \(L = 100\), both for 27-residue windows at 2.5 Å. Even then, a
library match is only a match in shape; it does not establish that
retrieval from a noisy window will find~it.

\textbf{Mutual information bounds and the chain-length scale gap.}
Window entropies follow the expected information-theoretic ceiling,
while the same calculation on chain modes shows why larger libraries
alone cannot close the global gap at long \(L\). Under the
random-energy-model analysis of Hunt et al.~{[}\hyperref[ref-48]{48}{]},
a denoiser's posterior entropy behaves as
\(S \approx \max(0, \ln N - I)\). The drop in entropy below its maximum
value, \(\ln N - S\), measures how many nats of information the noisy
query extracts from the library: it follows one library-size-independent
curve at high noise and flattens at the ceiling \(\ln N\) once the
posterior narrows to a single fragment. Scoring nested random subsets of
the window libraries confirms this behavior for 9- and 39-residue
windows, bounded above by the Gaussian mutual-information~ceiling

\[I_{\mathrm{G}}(\lambda) = \frac{1}{2}\ln\det\!\Big(\mathbf{I} + e^{\lambda}(\boldsymbol{\Sigma}_p \otimes \mathbf{I}_3)^{-1}\mathbf{S}_{3\mathrm{D}}\Big)\]

computed on vectorized \(3L_{\mathrm{win}}\)-dimensional
Procrustes-aligned coordinates on the centered subspace (reducing to
\(\frac{3}{2}\ln\det(\mathbf{I} + e^{\lambda}\boldsymbol{\Sigma}^{-1}\mathbf{S})\)
for spatially isotropic unaligned modes). Because a Gaussian maximizes
differential entropy at fixed covariance, \(I_{\mathrm{G}}(\lambda)\)
upper-bounds the true mutual information and stays above the empirical
curve at low noise where backbone geometry occupies a lower-dimensional
non-Gaussian manifold
(Fig.~\hyperref[fig-scale-gap]{A12}\begin{paperfigure}[fig-scale-gap]{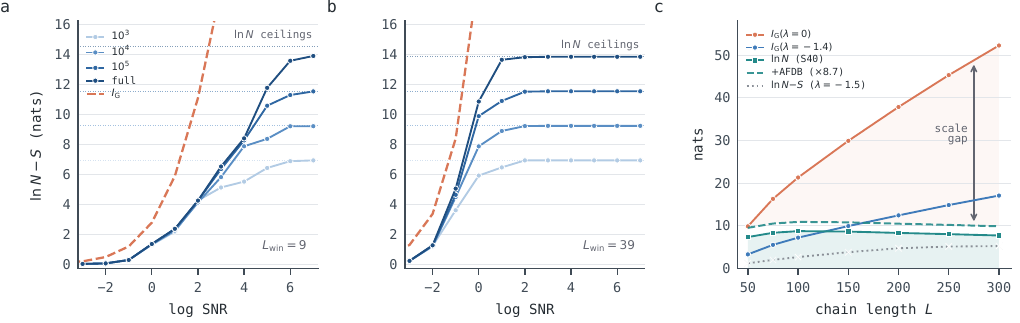}\textbf{Fig.
A12. Required chain-level information grows linearly with length while
library log size declines, leaving a global scale gap.} \textbf{a, b,}
Median entropy drop \(\ln N - S\) for 24 held-out native windows
(\(L = 100\)) of 9 and 39 residues scored over nested random subsets of
the window libraries (\(10^3\) to full 1 or 2 million rows; dotted
lines, \(\ln N\)) against the Gaussian mutual-information upper bound
\(I_{\mathrm{G}}\) computed from 12,000 Procrustes-aligned library
windows under correlated noise. \textbf{c,} Chain-level information
versus log library size across chain length \(L\) (\(K = 0.24L\)
smoothest modes, \texttt{levels} split): \(I_{\mathrm{G}}\) at
\(\lambda = 0\) and \(\lambda = -1.4\), empirical \(\ln N - S\) on 48
validation chains at \(\lambda = -1.5\), single-segment log library size
\(\ln N\) in CATH S40 (\([0.75L, 1.25L]\)), and the same curve shifted
by an 8.7-fold AlphaFold Database
expansion~(Appendix~\hyperref[app-data]{C.3}).\end{paperfigure}a, b).
Because each independent smooth mode contributes a positive term to the
log-determinant, evaluating \(I_{\mathrm{G}}\) on the \(K = 0.24L\)
smoothest chain modes from 50 to 300 residues shows that required
information grows roughly linearly with \(L\), while available
single-segment log library size \(\ln N(L)\) in CATH S40 declines at
longer lengths. Even an 8.7-fold library expansion with AlphaFold
Database domains adds only \(\ln 8.7\) nats, leaving a wide gap at
\(L \ge 200\) (Fig.~\hyperref[fig-scale-gap]{A12}c).

\subsubsection*{B.5 Why chain-level retrieval cannot fill the global
slot}\label{app-critical}
\addcontentsline{toc}{subsubsection}{B.5 Why chain-level retrieval
cannot fill the global slot}

Appendix~\hyperref[app-scale-gap]{B.4} shows that longer chains require
a global prior on the smoothest modes to maintain coherence. Exact
retrieval over full training chains cannot fill that role without
copying: it collapses onto a single training chain at high noise
(Appendix~\hyperref[app-empirical-denoiser]{A.1}), becomes overconfident
on held-out folds, locks onto templates earlier as \(L\) grows, and
operates in a sparse fold space where larger libraries barely shrink
nearest-neighbor distances. This motivates OracleDiff's non-copying
chain models (half-chains, relaxed templates, template mixtures, the
parametric chain and topology~sketches).

\textbf{The empirical chain posterior.} To probe chain-level collapse
directly, we noise 48 training chains and 48 held-out natives
(\(L = 100\)) afresh across 41 log-SNR levels from −6 to 10 (step 0.4)
and score them against 1,105 training domains (100--108 residues,
center-trimmed to 100; rotations integrated out), with held-out natives
also scored against random half and quarter libraries. Computing heat
capacity \(-dS/d\lambda\) from median entropy by finite differences
locates the critical noise level, analogous to symmetry-breaking phase
transitions in diffusion theory {[}\hyperref[ref-40]{40},
\hyperref[ref-143]{143},~\hyperref[ref-144]{144}{]}.

Chain-level retrieval collapses rapidly onto a single training chain at
high noise and becomes confidently wrong on held-out folds
(Fig.~\hyperref[fig-collapse]{A13}\begin{paperfigure}[fig-collapse]{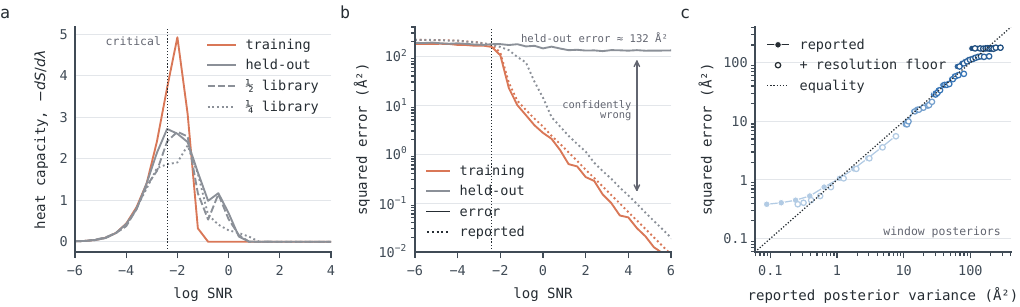}\textbf{Fig.
A13. Chain-level retrieval collapses at high noise and becomes
overconfident on held-out folds, unlike calibrated local windows
(\(L = 100\)).} \textbf{a,} Heat capacity \(-dS/d\lambda\) of the exact
chain posterior over 1,105 training domains (48 noised training chains
and 48 held-out natives; held-out natives also scored against random
half and quarter libraries); dotted vertical line in \textbf{a} and
\textbf{b}, the critical noise level at the peak. \textbf{b,} True
per-residue squared error of the chain posterior mean (solid) versus its
reported posterior variance (dotted): held-out variance collapses to
zero while error stalls at 132.0 Å². \textbf{c,} For contrast, reported
posterior variance versus true held-out squared error for local windows;
open markers add the library's resolution floor,
restoring~calibration.\end{paperfigure}a, b). Across quarter, half and
full libraries on held-out natives, the heat capacity forms a broad
plateau peaking near log SNR −1.6, −2.0 and −2.4 (heights 2.32, 2.65 and
2.72, within 48-chain finite-difference sampling noise on the 0.4 grid),
much flatter than the sharp training-chain peak at −2.0 (height 4.93),
while median entropy remains higher and narrows slightly later as
library size grows. Training chains narrow onto themselves by log SNR
−1.2; held-out natives narrow later onto their nearest training chain,
where reported posterior variance drops to zero while true squared error
remains stuck at 132.0 Å² per residue (11.5 Å RMSD; 13.0 and 13.1 Å on
half and quarter libraries). By contrast, local window posteriors remain
calibrated against their true held-out squared error once the library's
resolution floor is included~(Fig.~\hyperref[fig-collapse]{A13}c).

\textbf{Chain modes and template lock-in during sampling.} To test how
chain-level collapse plays out during generation rather than one-step
noising, we apply the same heat-capacity probe to the sampler's \(K\)
smoothest chain modes (48 noised training chains and 48 held-out natives
per length; Figs.~\hyperref[fig-run]{A15} and
\hyperref[fig-template]{A14}\begin{paperfigure}[fig-template]{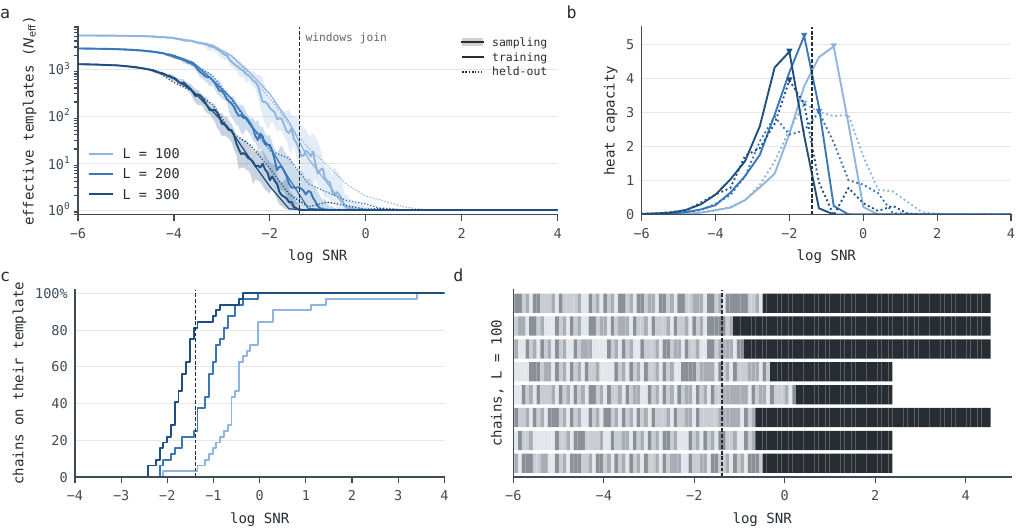}\textbf{Fig.
A14. During sampling, the chain-mode posterior narrows like a noised
training chain and locks onto a single template earlier at longer
lengths.} \textbf{a,} Effective number of templates \(N_{\mathrm{eff}}\)
in the chain posterior along sampling runs (median and quartiles over 32
chains per length), and on noised training chains (thin) and held-out
natives (dotted) of the same length (48 each). \textbf{b,} Heat capacity
of the chain posterior on noised training chains (solid) and held-out
natives (dotted) per length; triangles, peaks. \textbf{c,} Fraction of
chains already on the template they keep. \textbf{d,} One run's 8 chains
at \(L = 100\): black from the call at which the chain selects its final
template, gray tones for earlier leading templates, until the chain's
hand-over. Dashed, the windows~join.\end{paperfigure}b; held-out peaks
vary within grid resolution and sample size) and record the chain
posterior at every call of unchanged chain-template runs (32 chains per
length up to the hand-over at \(2\ln(L/30)\), or \(2\ln(L/10)\) for
\(\beta\)-containing~chains).

During sampling, the chain-mode posterior narrows like a noised training
chain rather than a held-out native: once a trajectory leans toward a
template (defined as the highest-weight training chain at the
hand-over), iterative denoising locks it onto that chain near the
training-chain heat-capacity peak
(Fig.~\hyperref[fig-template]{A14}a--d). As chain length grows (more
modes scored against fewer resampled training chains), the template
settles earlier relative to window activation (log SNR −1.39 at every
length), leaving finished samples closer to their templates (1 of 96
samples is a copy: \(L = 100\), TM-score 0.94 to its own
template;~Table~\hyperref[tbl-template-lockin]{A6}).

\begingroup\fontsize{7}{8.4}\selectfont\ttfamily\setlength{\tabcolsep}{3pt}\renewcommand{\arraystretch}{1.14}\wholetable
\begin{longtable}[]{@{}
  >{\raggedright\arraybackslash}p{(\linewidth - 6\tabcolsep) * \real{0.5856}}
  >{\raggedleft\arraybackslash}p{(\linewidth - 6\tabcolsep) * \real{0.1315}}
  >{\raggedleft\arraybackslash}p{(\linewidth - 6\tabcolsep) * \real{0.1315}}
  >{\raggedleft\arraybackslash}p{(\linewidth - 6\tabcolsep) * \real{0.1315}}@{}}
\caption{\tabletarget{tbl-template-lockin}Chain-mode posterior narrowing
and template lock-in during sampling across chain lengths (32
chain-template sampling chains, 48 noised training chains and 48
held-out natives per length; library counts reflect the earlier
\protect\texttt{cath\_s40} parse; Fig.
\hyperref[fig-template]{A14}).}\tabularnewline
\toprule\noalign{}
\begin{minipage}[b]{\linewidth}\raggedright
{\tblheadfont Quantity}
\end{minipage} & \begin{minipage}[b]{\linewidth}\raggedleft
{\tblheadfont \(L = 100\)}
\end{minipage} & \begin{minipage}[b]{\linewidth}\raggedleft
{\tblheadfont \(L = 200\)}
\end{minipage} & \begin{minipage}[b]{\linewidth}\raggedleft
{\tblheadfont \(L = 300\)}
\end{minipage} \\
\midrule\noalign{}
\endfirsthead
\toprule\noalign{}
\begin{minipage}[b]{\linewidth}\raggedright
{\tblheadfont Quantity}
\end{minipage} & \begin{minipage}[b]{\linewidth}\raggedleft
{\tblheadfont \(L = 100\)}
\end{minipage} & \begin{minipage}[b]{\linewidth}\raggedleft
{\tblheadfont \(L = 200\)}
\end{minipage} & \begin{minipage}[b]{\linewidth}\raggedleft
{\tblheadfont \(L = 300\)}
\end{minipage} \\
\midrule\noalign{}
\endhead
\bottomrule\noalign{}
\endlastfoot
Modes \(K\) / library chains & 24 / 5,299 & 48 / 2,804 & 72 / 1,305 \\
Heat-capacity peak, training / held-out (log SNR) & −0.8 / −1.6 & −1.6 /
−1.2 & −2.0 / −2.0 \\
Median template lock-in (log SNR) & −0.45 & −1.10 & −1.68 \\
Median TM-score to template & 0.59 & 0.65 & 0.69 \\
Template is nearest training chain (of 32) & 2 & 11 & 23 \\
\end{longtable}
\endgroup

\textbf{Training chain distances.} Global fold space is sparse: a
held-out native of a missing fold sits nearly as far from its nearest
training chain as a random Gaussian draw sits from its nearest neighbor,
a tenfold larger library closes that distance by only 4.8\% to 6.7\%,
and even the best weighted mean of the 16 nearest training chains (with
weights chosen knowing the clean native) reaches a similar distance to
the native as in the Gaussian
comparison~(Table~\hyperref[tbl-chain-distances]{A7}).

\textbf{Chain interpolation versus smoothed chain kernels.} Averaging
distant training chains in sampling erodes \(\beta\)-strands, whereas
adding a Gaussian kernel width around each training chain
(Appendix~\hyperref[app-token-merge]{A.4}) improves the held-out density
estimate and prevents copying. At \(L = 100\), setting the chain level
in sampling by averaging each of 12 sheet-containing training chains
with a distant training chain gives finished chains with strand and
helix fractions of 0.14 and 0.79, versus 0.37 and 0.45 using each
chain's own smoothest modes. On about 190 other held-out natives per
length, adding that Gaussian kernel width reduces squared error relative
to the linear denoiser by 12\% to 24\% at \(L = 100\) and 6\% to 17\% at
\(L = 200\) with the full library, depending on noise level; with the
fold removed, reductions drop to 3\% to 5\% and about 1\%. At both
lengths, when each training chain is denoised with itself left out of
the library, empirical-denoiser estimates collapse to 0.02 Å of another
training chain, whereas in reverse-process sampling from noise, no
sample from the smoothed-kernel estimate lies within 1 Å of any
training~chain.

\begingroup\fontsize{7}{8.4}\selectfont\ttfamily\setlength{\tabcolsep}{3pt}\renewcommand{\arraystretch}{1.14}\wholetable
\begin{longtable}[]{@{}
  >{\raggedright\arraybackslash}p{(\linewidth - 6\tabcolsep) * \real{0.6618}}
  >{\raggedright\arraybackslash}p{(\linewidth - 6\tabcolsep) * \real{0.1909}}
  >{\raggedleft\arraybackslash}p{(\linewidth - 6\tabcolsep) * \real{0.0636}}
  >{\raggedleft\arraybackslash}p{(\linewidth - 6\tabcolsep) * \real{0.0636}}@{}}
\caption{\tabletarget{tbl-chain-distances}Chain-level distances for 200
held-out natives per length, after best superposition. For ``fold
removed,'' every training chain of the native's CATH topology is
removed. ``Gaussian'' compares a chain drawn from a Gaussian with the
training chains' second moments against as many library chains drawn
from it. The best mean is a weighted mean of the 16 nearest training
chains, with weights chosen knowing the clean native. Library-size
effects are measured on subsets.}\tabularnewline
\toprule\noalign{}
\begin{minipage}[b]{\linewidth}\raggedright
{\tblheadfont Measurement}
\end{minipage} & \begin{minipage}[b]{\linewidth}\raggedright
{\tblheadfont Condition}
\end{minipage} & \begin{minipage}[b]{\linewidth}\raggedleft
{\tblheadfont \(L = 100\)}
\end{minipage} & \begin{minipage}[b]{\linewidth}\raggedleft
{\tblheadfont \(L = 200\)}
\end{minipage} \\
\midrule\noalign{}
\endfirsthead
\toprule\noalign{}
\begin{minipage}[b]{\linewidth}\raggedright
{\tblheadfont Measurement}
\end{minipage} & \begin{minipage}[b]{\linewidth}\raggedright
{\tblheadfont Condition}
\end{minipage} & \begin{minipage}[b]{\linewidth}\raggedleft
{\tblheadfont \(L = 100\)}
\end{minipage} & \begin{minipage}[b]{\linewidth}\raggedleft
{\tblheadfont \(L = 200\)}
\end{minipage} \\
\midrule\noalign{}
\endhead
\bottomrule\noalign{}
\endlastfoot
Nearest distance / random distance & Fold removed & 0.72 & 0.80 \\
Nearest distance / random distance & Fold in library & 0.63 & 0.76 \\
Nearest distance / random distance & Gaussian & 0.74 & 0.81 \\
Best mean distance / nearest distance & Fold removed & 0.69 & 0.75 \\
Best mean distance / nearest distance & Gaussian & 0.70 & 0.74 \\
Nearest distance closed per tenfold library increase & Fold removed &
6.7\% & 4.8\% \\
\end{longtable}
\endgroup

\textbf{Conditions for non-parametric generalization.} Across
Appendices~\hyperref[app-windows]{B.1}--\hyperref[app-critical]{B.5},
generating chains that are both new and designable rests on three
properties: local denoising without memorization, local-to-global
composability, and a coarse residual global shape captured by a few
smooth modes. Local coverage (\(\partial S/\partial \ln N \approx 1\),
\(N_{\mathrm{eff}} \ge 3\) and noise-matched multi-scale windows;
Appendices~\hyperref[app-windows]{B.1} and
\hyperref[app-window-net]{B.2}) keeps retrieval inside the averaging
regime where exact retrieval and trained networks agree. Global
arrangement is handled locally at short lengths (\(L \le 100\)) by
proteins' compact local geometry, 3D packing edges, Gaussian consensus
merging, rigid alignment and noisy reverse-SDE steps
(Appendix~\hyperref[app-phase-composability]{B.3}), and at longer
lengths by an orthogonal, non-copying global prior in the chain's
smoothest modes once global fold order outgrows local token reach
(Appendices~\hyperref[app-scale-gap]{B.4}
and~\hyperref[app-critical]{B.5}).

\subsection*{C. Setup, data and models}\label{app-setup}
\addcontentsline{toc}{subsection}{C. Setup, data and models}

\subsubsection*{C.1 Backbone sampling and
schedule}\label{app-sampling-setup}
\addcontentsline{toc}{subsubsection}{C.1 Backbone sampling and schedule}

The tokens are cut from the training domains of
\texttt{cath\_s40:random} unless a result names another split
(Table~\hyperref[tbl-data]{A11}; how each set is made:
Appendix~\hyperref[app-data]{C.3}). The reference natives at each
benchmark length are 478 held-out \texttt{cath\_s40:levels} validation
domains (100 per length at \(L = 50\)--\(200\) and 78 at \(L = 250\)),
center-trimmed to \(L\) from \(L\) to \(L + 8\) residues (\(L + 24\)
above \(L = 128\)) and evaluated under the same sequence-design and
refolding protocol as generated backbones
(Appendix~\hyperref[app-data]{C.3};
Table~\hyperref[tbl-benchmark]{A17}). Figures name source domains by
their CATH v4.4 topology or superfamily~name.

Appendix~\hyperref[app-metrics]{C.5} defines designable and new designs
and the diversity of a set. The sequence designer and the number of
sequences per backbone depend on the result
(Table~\hyperref[tbl-metrics]{A16}). Figs.~\hyperref[fig-compare]{3} and
\hyperref[fig-selection]{A23} use ProteinMPNN's CA-only weights. Fold
classes come from the CA secondary-structure assignment of each
backbone: \(\beta\)-containing if strand share \(\ge 0.15\)
(\(\alpha\)/\(\beta\) if helix share \(\ge 0.15\) too, \(\beta\)
otherwise), else \(\alpha\).

Sampling uses 250 reverse-SDE steps on CA atoms only; N, C and O are
placed on the CA trace afterward (below). In the
\texttt{cath\_s40:random} chain-template run at \(L = 100\)
(Fig.~\hyperref[fig-run]{A15}\begin{paperfigure}[fig-run]{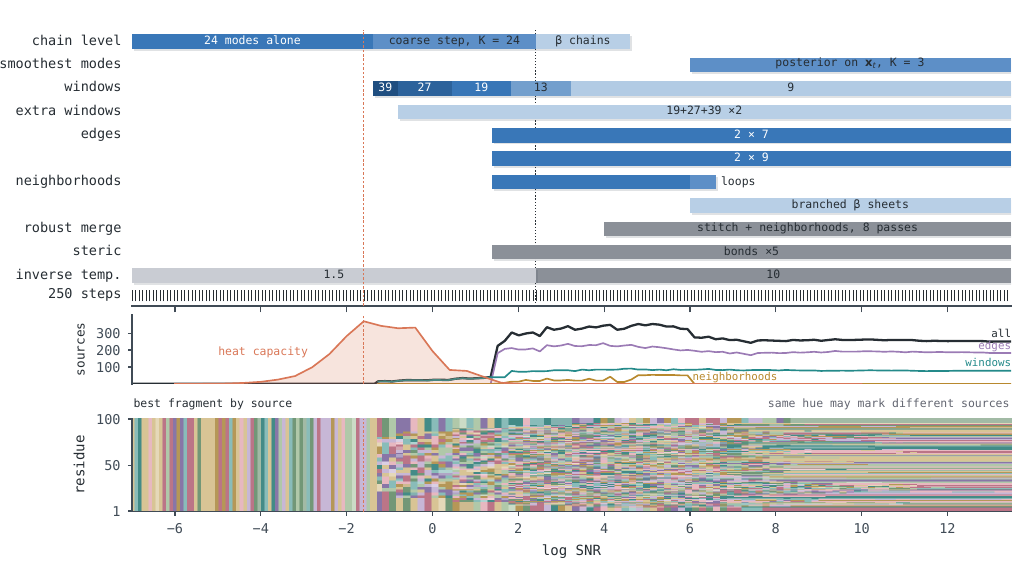}\textbf{Fig.
A15. Components and source proteins during sampling (\(L = 100\)).}
Rows: the chain template (alone, then replacing the smoothest modes up
to the hand-over, held longer for chains with sheets), the smoothest
modes taken from the noisy chain late, windows by length (and long
windows counted twice), edges, neighborhoods, the robust merge, steric
constraints and the sampler's inverse temperature (constants in the
surrounding text and Table~\hyperref[tbl-chain-settings]{A10}). Below,
the number of distinct source proteins in the estimate and each
residue's source protein. Shaded, the heat capacity of the chain
template's posterior on held-out natives (the quantity of
Fig.~\hyperref[fig-collapse]{A13}a), dashed at
its~peak.\end{paperfigure}; 31,004 domains, 4.82 million residues;
Table~\hyperref[tbl-data]{A11}), top matches in one step come from 205
training proteins on average (69 windows, 132 edges, 8 neighborhoods, or
27 over steps where neighborhoods act), and 6,555 distinct proteins
across every second step of one run's window stage. The schedule blends
the chain level with local tokens up to the hand-over;
Table~\hyperref[tbl-chain-settings]{A10} lists their activation levels.
Neighborhoods (2.50 million 3- and 4-segment motifs;
Table~\hyperref[tbl-tokens]{A12}) have length-dependent cutoffs
alongside the \(\beta\)-sheet~hold:

\begin{itemize}
\tightlist
\item
  \emph{Template hand-over:} log SNR \(2\ln(L/30)\) (2.41 at
  \(L = 100\)), extended to \(2\ln(L/10)\) (4.61 at \(L = 100\)) for
  \(\beta\)-containing chains to prevent sheet fusion (re-finishing real
  \(\beta\) proteins from log SNR 2.4 reduces sheets per chain from 1.5
  to 1.07).
\item
  \emph{Core and loop cutoffs:} core neighborhoods stop at log SNR
  \(2\ln 20 = 5.99\) (so from \(L = 200\), where the \(\beta\) hold
  reaches 5.99 or 6.80 at \(L = 300\), core neighborhoods on \(\beta\)
  chains act only alongside the template); loop neighborhoods continue
  to \(2\ln(L/10) + 2\) (6.61 at \(L = 100\)).
\item
  \emph{Branching sheets:} \(\beta\)-containing chains with any strand
  having \(\ge 3\) partners retain all neighborhoods to
  \(2\ln 20 + 11\ln(200/L)\) (end of run up to \(L = 100\), 8.45 at
  \(L = 160\), inactive from \(L = 200\)).
\end{itemize}

From log SNR 6, the coefficients on the \(\lfloor 2L/60 \rfloor\)
smoothest modes \(\mathbf{U}_{\mathrm{long}}\) (wavelength
\textgreater{} 60 residues; 3 at \(L = 100\)) are updated with those of
the rescaled noisy chain \(\tilde{\mathbf{x}} = \mathbf{x}_t/\alpha_t\)
as an observation with noise variance \(e^{-\lambda}\nu_k\) in mode
\(k\) (column \(k\) of \(\mathbf{U}_{\mathrm{long}}\) and \(\nu_k\) an
eigenpair of \(\boldsymbol{\Sigma}\)) and those of the merged estimate
\(\hat{\mathbf{x}}_0\) as prior with uncertainty matching the noise at
log SNR 6:
\(\mathbf{U}_{\mathrm{long}}^\top \hat{\mathbf{x}}_0 \gets (e^{6-\lambda}\, \mathbf{U}_{\mathrm{long}}^\top \hat{\mathbf{x}}_0 + \mathbf{U}_{\mathrm{long}}^\top \tilde{\mathbf{x}}) / (1 + e^{6-\lambda})\)
(Algorithm~\hyperref[alg-denoise]{A1}). Timing and hardware are given in
Appendix~\hyperref[app-speed]{F.2};
Table~\hyperref[tbl-chain-settings]{A10} lists the settings for all
chain models in the benchmark of Fig.~\hyperref[fig-compare]{3}
and~Table~\hyperref[tbl-benchmark]{A17}.

\textbf{Backbone atoms.} ProteinMPNN's CA-only weights need only CA
coordinates and are used for our main designability metric
(Appendix~\hyperref[app-metrics]{C.5}). Full-backbone weights also
require N, C and O, reconstructed from the CA trace in one of two ways:
lookup places each peptide plane from the 4 surrounding CA atoms
(Fig.~\hyperref[fig-rebuild]{A16}\begin{paperfigure}[fig-rebuild]{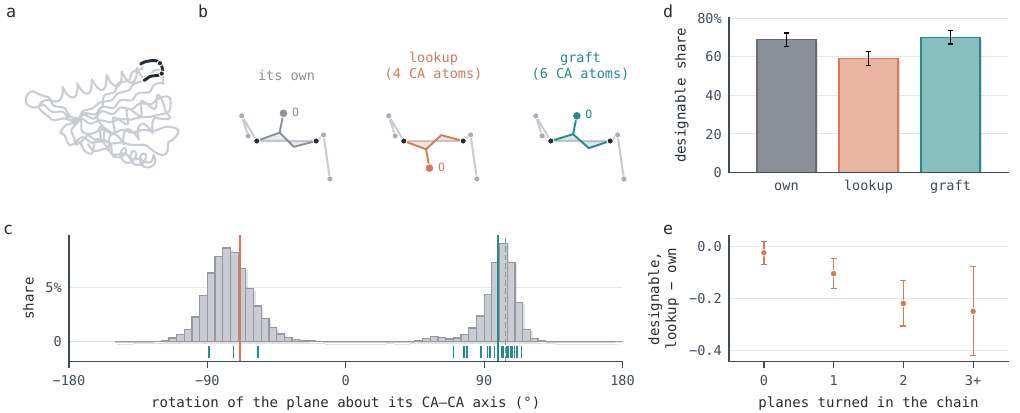}\textbf{Fig.
A16. Backbone atoms from a CA trace.} \textbf{a,} A chain of RFdiffusion
(\(L = 200\)). \textbf{b,} One peptide plane: its own, from the lookup,
and from the graft (a training plane whose 6 CA atoms match).
\textbf{c,} Its rotation: the lookup's table (gray), the backbones of b
(lines; dashed, own), the planes retrieved for the graft (ticks).
\textbf{d,} Designable chains on each backbone (ProteinMPNN, 1
sequence). \textbf{e,} Lookup minus own, by the planes the lookup turns
by more than 90°. For the parametric chain, lookup and graft yield
designable shares of 0.49 and~0.51.\end{paperfigure}), whereas graft
copies peptide planes retrieved from training domains by matching 6 CA
atoms. Where the appendix reports full-backbone designability for a CA
trace, N, C and O come from lookup. In both
Figs.~\hyperref[fig-compare]{3} and \hyperref[fig-motif-scaffolding]{4},
all methods are designed on their CA atoms with ProteinMPNN's CA-only
weights (full-backbone weights on each baseline's own N, C and O are
reported alongside CA-only weights
in~Table~\hyperref[tbl-scaffold-designers]{A23}).

\textbf{Chain modes.} Write
\(\tilde{\mathbf{x}} = \mathbf{x}_t / \alpha_t\) for the rescaled noisy
chain. With
\(\boldsymbol{\Sigma} = \mathbf{U}_{\mathrm{all}} \mathrm{diag}(\boldsymbol{\nu}) \mathbf{U}_{\mathrm{all}}^\top\),
the noise \(\mathbf{R}\mathbf{z}\) has covariance
\(\mathrm{diag}(\boldsymbol{\nu})\) in the eigenbasis, so the
coefficients of the centered noisy chain,
\(\mathbf{U}_{\mathrm{all}}^\top \tilde{\mathbf{x}} = \mathbf{U}_{\mathrm{all}}^\top \mathbf{x}_0 + e^{-\lambda/2}\, \mathbf{U}_{\mathrm{all}}^\top \mathbf{R}\mathbf{z}\),
carry independent noise of variance \(e^{-\lambda}\nu_k\) in mode \(k\).
Conditional on a clean chain, the noise likelihood of the \(K\)
smoothest coefficients \(\mathbf{U}^\top \tilde{\mathbf{x}}\)
(\(\mathbf{U}\): the first \(K\) columns of
\(\mathbf{U}_{\mathrm{all}}\)) factors from that of the remaining
coefficients. The posterior over chain templates given only these
smoothest coefficients is the retrieval of
Algorithm~\hyperref[alg-denoise]{A1} on \(K \times 3\) coefficients with
precision
\(\boldsymbol{\Lambda}_K = e^{\lambda} \mathrm{diag}(\nu_1 \dots \nu_K)^{-1}\)
and prior weight \(\pi_j\) for template \(j\):

\[w_j \propto \pi_j \int_{\mathrm{SO}(3)} \exp \mathrm{tr}\big(\mathbf{Q}^\top \mathbf{c}_j^\top \boldsymbol{\Lambda}_K \mathbf{U}^\top \tilde{\mathbf{x}}\big)\, d\mathbf{Q}\; e^{-\frac12 \mathrm{tr}(\mathbf{c}_j^\top \boldsymbol{\Lambda}_K \mathbf{c}_j)}, \qquad \mathbf{c} = \sum_j w_j\, \mathbf{c}_j\, \mathbb{E}[\mathbf{Q} \mid \tilde{\mathbf{x}}, \mathbf{c}_j].\]

Coordinates are rows, so a rotation multiplies each template on the
right, as in Appendix~\hyperref[app-empirical-denoiser]{A.1}. The
templates \(\mathbf{c}_j = \mathbf{U}^\top \mathbf{y}_j\) are every
unbroken training chain of \(L / 1.25\) to \(1.25 L\) residues resampled
to \(L\) (6,681 at \(L = 100\); Table~\hyperref[tbl-tokens]{A12}; linear
in residue index, the coordinates of a chain of \(n\) residues scaled by
\((L/n)^{0.4}\)), stored only as their \(K\) smoothest coefficients so a
resampled chain's stretched local geometry never enters; every template
is scored, \(O(NK)\) per chain, with
\(K = \max(8, \mathrm{round}(0.24 L))\). Scaling mode count with \(L\)
captures 98.1\%, 98.4\% and 98.8\% of held-out coordinate variance at
\(L = 100, 200\) and \(300\) without local twist geometry (a rebuilt
native keeps 97\% of its variance at 2.0 Å CA RMSD with zero assigned
helix or strand residues under local virtual-angle criteria;
Fig.~\hyperref[fig-motifs]{2}c), while still encoding coarse
secondary-structure layout implicitly through CA bead spacing along the
smooth curve (below;
Fig.~\hyperref[fig-mode-sse]{A17}\begin{paperfigure}[fig-mode-sse]{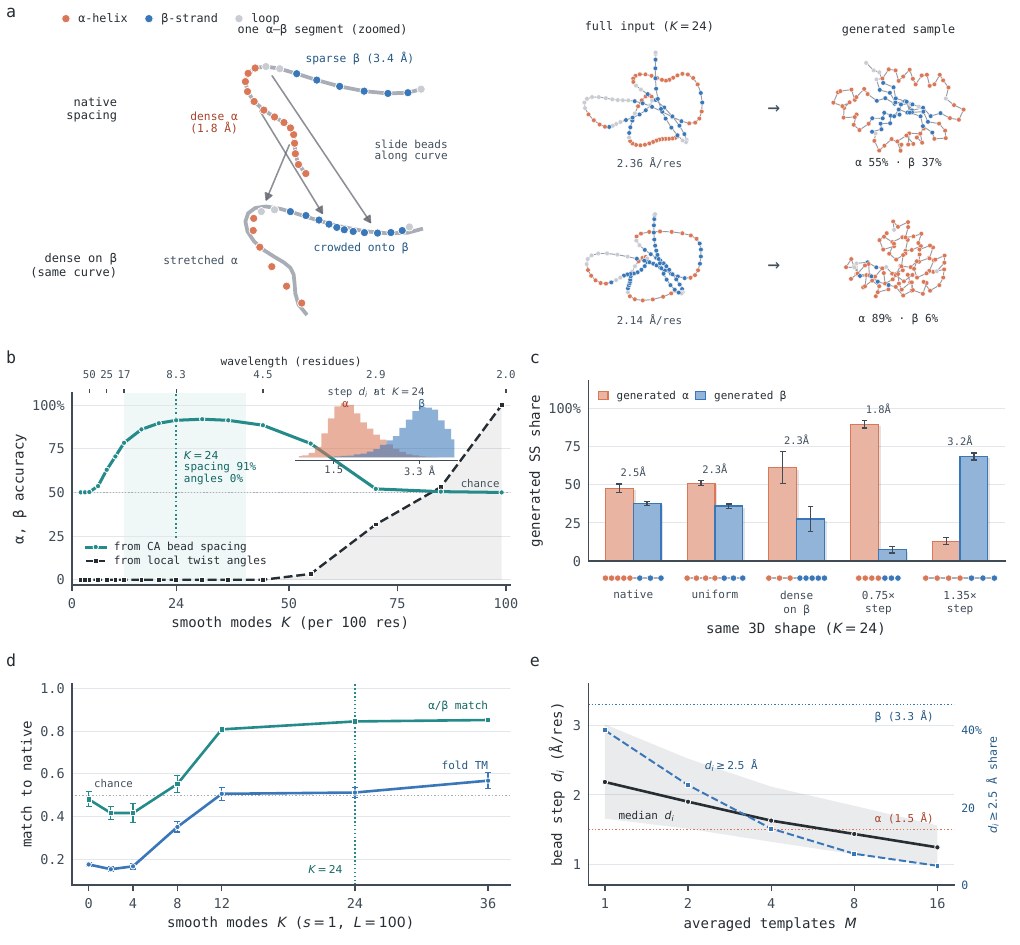}\textbf{Fig.
A17. Smooth modes remove local twists, yet CA spacing along the smooth
curve still encodes secondary structure.} \textbf{a,} Re-spacing CA
beads on the exact same \(K = 24\) curve flips generated secondary
structure (\texttt{3ieyA02}, \(L = 100\)): native spacing packs beads
tightly in \(\alpha\)-helices (1.8 Å/residue) and loosely in
\(\beta\)-strands (3.4 Å/residue), reproducing both (55\% \(\alpha\),
37\% \(\beta\), top), whereas sliding beads onto the \(\beta\) path
makes the sample mostly helical (89\% \(\alpha\), 6\% \(\beta\),
bottom). \textbf{b,} Accuracy separating true \(\alpha\) from \(\beta\)
residues on smoothed natives versus smooth modes \(K\) per 100 residues
(top axis, wavelength): local-angle assignment sees 0\% at \(K = 24\)
(dashed black; 100\% once local twists return), while a threshold on
neighboring CA step \(d_i\) reaches 91\% (teal; 50\% chance at
\(K \le 4\) and at \(K = 99\), where all bonds return to 3.8 Å; inset,
\(d_i\) distributions at \(K = 24\), medians 1.85 vs.~3.36 Å).
\textbf{c,} Generated \(\alpha\) and \(\beta\) shares for five
CA-spacing edits on the same \(K = 24\) shape---native, uniform, crowded
onto \(\beta\), and uniformly spaced curves at 0.75× and 1.35× step
length (icons show spacing; mean input \(d_i\) above bars). \textbf{d,}
Fold similarity (TM-score, blue) and \(\alpha/\beta\) match (teal;
dotted, 0.5 chance) versus template modes \(K\) (\(s = 1\)): both stay
at chance through \(K = 4\), lock in by \(K = 12\), and plateau at
\(K = 24\). \textbf{e,} Averaging \(M\) nearest aligned templates in
\(K = 24\) modes shortens \(d_i\) (median and IQR, black) and cuts
strand-like steps (\(d_i \ge 2.5\) Å, dashed blue, 40\% to 5\%),
shifting the curve toward helical density. Held-out data: 465
\(\alpha/\beta\) domains (\(L \in [85, 115]\)) in b (250 domains with
\(L \in [180, 220]\) match identically); \texttt{3ieyA02} and
\texttt{4ushA00} (\(L = 100\), 3 chains each; error bars, s.e.) in c, d;
60 \(L = 100\) anchors in~e.\end{paperfigure}), whereas a fixed 24 modes
(92.9\% variance at \(L = 300\)) collapses a 300-residue chain into a
globule. Where the chain level acts alone, the estimate is
\(\mathbf{U}\mathbf{c}\); after the local merge, whose estimate is
\(\mathbf{f}\), and up to the hand-over, its correction enters at
strength \(s\):
\(\hat{\mathbf{x}}_0 = \mathbf{f} + s\,\mathbf{U}(\mathbf{c} - \mathbf{U}^\top\mathbf{f})\).
The chain template and relaxed template also use the local estimate's
smoothest coefficients as a second observation, with a length-dependent
weight in the chain posterior; the template mixture uses them in the
same way after its widened posterior ends
(Table~\hyperref[tbl-chain-settings]{A10}).
Table~\hyperref[tbl-chain-slots]{A9} gives the chain level and strength
for each~model.

\textbf{Secondary-structure signal in smooth modes.} Although low-pass
projection onto the \(K\) smoothest modes removes helical turns and
local strand geometry---yielding zero assigned helix or strand residues
from local virtual angles and dihedrals---the smooth curve
\(\bar{\mathbf{x}} = \mathbf{U}\mathbf{U}^\top \mathbf{x}\) remains
indexed by residue and therefore retains local CA bead spacing, measured
by the centered consecutive step
\(d_i = \tfrac{1}{2}(\|\bar{\mathbf{x}}_i - \bar{\mathbf{x}}_{i-1}\| + \|\bar{\mathbf{x}}_{i+1} - \bar{\mathbf{x}}_i\|)\)
(one-sided at the chain ends). Because low-pass filtering averages
helical turns onto the helix axis while leaving extended strands nearly
unchanged, \(d_i\) separates \(\alpha\)-helices from \(\beta\)-strands
once \(K\) resolves individual segments
(Fig.~\hyperref[fig-mode-sse]{A17}b). The very lowest modes capture only
the broad domain arc and stay at chance; separation rises steeply across
intermediate mode counts, peaks near \(K = 0.24L\), and drops back to
chance at high \(K\) once local twists return and all consecutive CA
steps revert to the 3.8 Å covalent~bond.

Controlled interventions show that the local denoiser actively uses this
bead-spacing signal (Fig.~\hyperref[fig-mode-sse]{A17}a, c). Keeping a
chain's \(K = 24\) smooth 3D curve fixed while sliding beads along it to
crowd them onto \(\beta\) segments, or uniformly compressing and
expanding bead spacing on the same 3D shape, directly shifts generated
secondary structure between \(\alpha\)-helices and \(\beta\)-strands.
This makes coarse secondary-structure layout a modeling choice
controlled by \(K\) and coupling strength \(s\): both fold fidelity and
\(\alpha/\beta\) agreement remain at chance through \(K = 4\), lock in
around \(K = 8\text{–}12\), and plateau by \(K = 24\) per 100 residues
(Fig.~\hyperref[fig-mode-sse]{A17}d), which enables rod-sketch
conditioning at \(s = 1\) while letting smaller \(K\) or relaxed \(s\)
hand secondary-structure choice back to the local tokens. Finally,
averaging multiple aligned templates in smooth modes contracts
consecutive bead spacing toward the helical regime
(Fig.~\hyperref[fig-mode-sse]{A17}e), helping explain why the
template-mixture chain model skews
helical~(Section~\hyperref[sec-chain-models]{3.2}).

\textbf{Mode-amplitude restoration in the template mixture.} Because the
smooth eigenmodes nearly diagonalize consecutive CA differences,
intermediate modes (\(k \ge 6\)) carry most of the squared bead step
\(\sum_i d_i^2\), so averaging aligned templates damps the amplitudes
that sustain \(\beta\)-strands
(Fig.~\hyperref[fig-mix-norm]{A18}\begin{paperfigure}[fig-mix-norm]{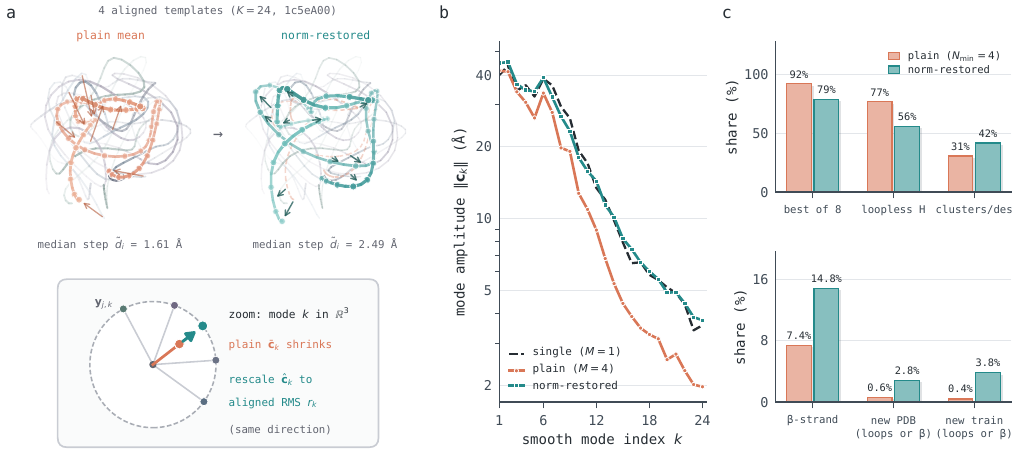}\textbf{Fig.
A18. Restoring per-mode amplitudes trades template-mixture designability
for \(\beta\)-strand content, fold diversity, and non-helical novelty.}
\textbf{a,} Merging 4 aligned \(K = 24\) training templates around
\texttt{1c5eA00} (\(L = 100\), depth-shaded background): plain averaging
pulls the backbone inward and crowds CA beads (orange, median step
\(\tilde{d}_i = 1.61\) Å; inward arrows from the anchor template),
whereas per-mode RMS restoration expands it back to the template
envelope (teal, \(\tilde{d}_i = 2.49\) Å; outward arrows from the dashed
plain mean). Bottom zoom: in each mode \(k \in \mathbb{R}^3\), averaging
\(\mathbf{y}_{j,k}\) shrinks \(\bar{\mathbf{c}}_k\) inward, and radial
rescaling restores the aligned RMS radius \(r_k\) along the same
direction. \textbf{b,} Median mode amplitude \(\|\mathbf{c}_k\|\) across
\(k = 1\text{–}24\) on 60 \(\beta\)-containing CATH domains
(\(L = 100\), \(M = 4\)): averaging damps \(k \ge 6\) by over half,
whereas rescaling matches single templates (dashed). \textbf{c,}
Five-length benchmark comparison (\(L = 50\text{–}250\), 500 chains
each; Table~\hyperref[tbl-mix-norm]{A8}): rescaling (\(N_{\min} = 8\),
\(\gamma = 0.8\)) trades best-of-8 designability while cutting loopless
helical bundles, increasing clusters per designable chain (142 to 166
clusters), doubling \(\beta\)-strand share, and multiplying
designable-and-new chains with loops or
\(\beta\)-sheets.\end{paperfigure}a, b). Rescaling each mixed mode
radially toward the templates' aligned root-mean-square~amplitude,

\[\hat{\mathbf{c}}_k = \bar{\mathbf{c}}_k \left(\frac{\sqrt{\sum_j w_j \|\mathbf{y}_{j,k}\|^2}}{\|\bar{\mathbf{c}}_k\|}\right)^{\!\gamma}, \qquad \mathbf{y}_{j,k} = \mathbf{c}_{j,k}\,\mathbb{E}[\mathbf{R}_j],\]

preserves the interpolated direction while restoring bead spacing, and
reduces to the standard posterior when one template dominates. Under the
benchmark protocol (\(L = 50\text{–}250\), \(N_{\min} = 8\),
\(\gamma = 0.8\), without single-template \(\beta\)-retention), this
doubles \(\beta\)-strand share, raises fold diversity, and lifts
non-loopless-helical novelty nearly fivefold, trading overall
designability as \(\beta\)-containing folds replace loopless helical
bundles
(Fig.~\hyperref[fig-mix-norm]{A18}c;~Table~\hyperref[tbl-mix-norm]{A8}).

\begingroup\fontsize{7}{8.4}\selectfont\ttfamily\setlength{\tabcolsep}{3pt}\renewcommand{\arraystretch}{1.14}\wholetable
\begin{longtable}[]{@{}
  >{\raggedright\arraybackslash}p{(\linewidth - 12\tabcolsep) * \real{0.4731}}
  >{\raggedleft\arraybackslash}p{(\linewidth - 12\tabcolsep) * \real{0.0563}}
  >{\raggedleft\arraybackslash}p{(\linewidth - 12\tabcolsep) * \real{0.0563}}
  >{\raggedleft\arraybackslash}p{(\linewidth - 12\tabcolsep) * \real{0.1126}}
  >{\raggedleft\arraybackslash}p{(\linewidth - 12\tabcolsep) * \real{0.0563}}
  >{\raggedleft\arraybackslash}p{(\linewidth - 12\tabcolsep) * \real{0.1014}}
  >{\raggedleft\arraybackslash}p{(\linewidth - 12\tabcolsep) * \real{0.1239}}@{}}
\caption{\tabletarget{tbl-mix-norm}Five-length benchmark comparison (500
chains each; Table \hyperref[tbl-benchmark]{A17} protocol) of the plain
template mixture against mode-amplitude restoration (\(N_{\min} = 8\),
\(\gamma = 0.8\), without single-template
\(\beta\)-retention).}\tabularnewline
\toprule\noalign{}
\begin{minipage}[b]{\linewidth}\raggedright
{\tblheadfont Template-mixture variant}
\end{minipage} & \begin{minipage}[b]{\linewidth}\raggedleft
{\tblheadfont Best of 8 (\%) ↑}
\end{minipage} & \begin{minipage}[b]{\linewidth}\raggedleft
{\tblheadfont Best of 1 (\%) ↑}
\end{minipage} & \begin{minipage}[b]{\linewidth}\raggedleft
{\tblheadfont Clusters / des (clusters) ↑}
\end{minipage} & \begin{minipage}[b]{\linewidth}\raggedleft
{\tblheadfont Des. \& new, PDB (\%) ↑}
\end{minipage} & \begin{minipage}[b]{\linewidth}\raggedleft
{\tblheadfont Excl. loopless helical (\%) ↑}
\end{minipage} & \begin{minipage}[b]{\linewidth}\raggedleft
{\tblheadfont Helix / Strand (\%)}
\end{minipage} \\
\midrule\noalign{}
\endfirsthead
\toprule\noalign{}
\begin{minipage}[b]{\linewidth}\raggedright
{\tblheadfont Template-mixture variant}
\end{minipage} & \begin{minipage}[b]{\linewidth}\raggedleft
{\tblheadfont Best of 8 (\%) ↑}
\end{minipage} & \begin{minipage}[b]{\linewidth}\raggedleft
{\tblheadfont Best of 1 (\%) ↑}
\end{minipage} & \begin{minipage}[b]{\linewidth}\raggedleft
{\tblheadfont Clusters / des (clusters) ↑}
\end{minipage} & \begin{minipage}[b]{\linewidth}\raggedleft
{\tblheadfont Des. \& new, PDB (\%) ↑}
\end{minipage} & \begin{minipage}[b]{\linewidth}\raggedleft
{\tblheadfont Excl. loopless helical (\%) ↑}
\end{minipage} & \begin{minipage}[b]{\linewidth}\raggedleft
{\tblheadfont Helix / Strand (\%)}
\end{minipage} \\
\midrule\noalign{}
\endhead
\bottomrule\noalign{}
\endlastfoot
Plain (\(N_{\min} = 4\), benchmark) & 92.4 & 72.0 & 0.31 (142) & 14.8 &
0.6 & 89.1 / 7.4 \\
Norm-restored (\(N_{\min} = 8, \gamma = 0.8\)) & 79.2 & 54.4 & 0.42
(166) & 13.0 & 2.8 & 79.7 / 14.8 \\
\end{longtable}
\endgroup

\textbf{Sampler.} Euler--Maruyama integration of the reverse SDE of
correlated diffusion {[}\hyperref[ref-3]{3}{]}, with \(dt < 0\) and
\(\beta_t\), \(g_t\) from the noise schedule, uses a factor \(\kappa_t\)
on the denoiser term and a Langevin factor \(\psi\):

\[d\mathbf{x}_t = \Big[-\tfrac12\beta_t \mathbf{x}_t + g_t^2\,\kappa_t\,\frac{\mathbf{x}_t - \alpha_t\,\hat{\mathbf{x}}_0}{\sigma_t^2}\Big]dt + g_t\sqrt{1+\psi}\,\mathbf{R}\,d\bar{\mathbf{w}},\]

with
\(\kappa_t = (1 + \psi/2)\,\kappa_0(\alpha_t^2 + \sigma_t^2)/(\kappa_0\sigma_t^2 + \alpha_t^2)\);
Table~\hyperref[tbl-chain-settings]{A10} lists \(\psi\) and the inverse
temperature \(\kappa_0\) for each sampler. At \(\psi = 0\) and
\(\kappa_0 = 1\) this is the plain reverse SDE.
Appendix~\hyperref[app-steps]{F.3} examines why \OracleDiff{} requires
roughly 250 stochastic steps and how exact exponential, deterministic
ODE and non-uniform step grids affect designability and token~consensus.

\textbf{Merging.} The variance \(v_p[i]\) of a token includes a floor
for the held-out resolution of its library. The inverse-variance weights
are justified because the reported variances match the actual errors on
held-out natives (Fig.~\hyperref[fig-collapse]{A13}c). Within a step,
active windows (39 down to 9 residues) and contact edges (two 7- or
9-residue segments; Table~\hyperref[tbl-tokens]{A12}) covering a residue
vote and are superposed on their weighted mean (generalized Procrustes;
{[}\hyperref[ref-60]{60}{]}; per-residue spread 3.9 → 2.2 Å;
Fig.~\hyperref[fig-motifs]{2}b), 3 times. From log SNR 4, 8 reweighted
robust-consensus passes divide each token's weight by \(1 + \chi^2\)
(\(\chi^2\): squared residual in units of its own variance), limiting
the influence of a single wrong~fragment.

\textbf{Chain models (Section \hyperref[sec-chain-models]{3.2}).} The
schedule above is the relaxed template's. In motif scaffolding and
Fig.~\hyperref[fig-joint]{6}f, the relaxed template holds its template's
strands (widened by 2 residues on either side) at \(s = 1\) up to
\(L = 100\) and \(s = 0.5\) from \(L = 200\), linear in \(\ln L\)
between; in Fig.~\hyperref[fig-joint]{6}f, it also runs twice the batch
to log SNR 4 and retains the half with better library evidence. For the
template mixture, while its widened posterior is active
(Table~\hyperref[tbl-chain-slots]{A9}), the chain-level weights temper
the rotation-marginalized log-likelihood \(\ell_j\) of the noisy chain's
smoothest coefficients under each template \(\mathbf{c}_j\) (above) by
an exponent \(\tau\), found by bisection so that at least \(N_{\min}\)
effective chains~contribute:

\[w_j \propto \pi_j \exp(\tau \ell_j), \qquad \tau = \max\Big\{\tau \le 1 : 1 \big/ \textstyle\sum_j w_j^2 \ge N_{\min}\Big\}.\]

Here \(\tau = 1\) whenever the exact kernel already satisfies
\(N_{\mathrm{eff}} = 1/\sum_j w_j^2 \ge N_{\min}\).

For the \textbf{template-free} models, no chain-level model acts during
high-noise symmetry breaking (\(\lambda = -7\) to \(0\)): unlike the
three template models (where the chain level runs alone below
\(\lambda = -1.39\)), 39-residue local windows start immediately at
\(\lambda = -7\) (joined by 27-residue windows at \(-0.81\)), so early
fold formation relies solely on overlapping local windows and correlated
noise. From \(\lambda = 0\) to the hand-over \(2\ln(L/30)\), overlapping
half-chain (\(L/2\)) windows (size \(\mathrm{round}(L/2)\), stride
\(\mathrm{round}(L/4)\)) retrieve 256 library fragments of the same
length, score their smoothest modes (\(0.24 \times (L/2)\) modes) under
the rotation-marginalized posterior with noise precision scaled by an
inverse-temperature factor of 8
(Table~\hyperref[tbl-chain-settings]{A10}), and replace the smoothest
modes on each segment (\(s = 1\), assigning each residue to its most
central \(L/2\) window). The windows start at the first residue and
advance by the stride; when the last of them stops short of the chain
end, one more window is placed to end at the last residue. With halves
rounded to the even integer (a stride of 12 at \(L = 50\) and 62 at
\(L = 250\)), the chain has 4 windows at \(L = 50\) and \(250\), the
last two offset by 1 residue, and 3 windows at \(L = 100\), \(150\) and
\(200\). Template-free refinement and post-sampling selection energies
are defined in~Appendix~\hyperref[app-template-free]{C.2}.

For the \textbf{parametric chain}, a 10-layer, width-64 Transformer
(\textasciitilde0.5 M parameters; trained for 60,000 steps in 53 min on
one H100 GPU over 21,240 \texttt{cath\_s40:levels} chains of 48--375
residues; Appendix~\hyperref[app-models]{C.4}) directly predicts the
conditional mean \(\mathbf{c}\) of the \(K = \mathrm{round}(0.24 L)\)
smoothest modes without a per-length template library. For rotational
equivariance, the \(K\) noisy mode coefficients are mapped to \(K + 1\)
coarse curve points expressed in the noisy chain's principal-axis frame,
processed with sequence-separation attention biases, log SNR
\(\lambda\), chain length \(L\), and self-conditioning on the previous
step's prediction, and mapped back to mode coefficients. During
sampling, the network runs alongside local windows from \(\lambda = -7\)
(39-residue windows active from the start, never acting alone) up to the
hand-over \(2\ln(L/30)\), replacing the local estimate's smoothest modes
at \(s = 1\) (Table~\hyperref[tbl-chain-slots]{A9}).

\begingroup\fontsize{7}{8.4}\selectfont\ttfamily\setlength{\tabcolsep}{3pt}\renewcommand{\arraystretch}{1.02}\wholetable
\begin{longtable}[]{@{}
  >{\raggedright\arraybackslash}p{(\linewidth - 10\tabcolsep) * \real{0.1058}}
  >{\raggedright\arraybackslash}p{(\linewidth - 10\tabcolsep) * \real{0.2116}}
  >{\raggedright\arraybackslash}p{(\linewidth - 10\tabcolsep) * \real{0.1380}}
  >{\raggedright\arraybackslash}p{(\linewidth - 10\tabcolsep) * \real{0.1380}}
  >{\raggedright\arraybackslash}p{(\linewidth - 10\tabcolsep) * \real{0.1748}}
  >{\raggedright\arraybackslash}p{(\linewidth - 10\tabcolsep) * \real{0.2116}}@{}}
\caption{\tabletarget{tbl-chain-slots}The slots of Algorithms
\hyperref[alg-oracle-diffusion]{1} and \hyperref[alg-denoise]{A1} for
the seven samplers underlying the \OracleDiff{} columns in Fig.
\hyperref[fig-compare]{3} and Table \hyperref[tbl-benchmark]{A17} (Table
\hyperref[tbl-models]{A13}). The parametric chain with selection uses
the parametric-chain sampler followed by the selection of Appendix
\hyperref[app-template-free]{C.2} (evaluated in Appendix
\hyperref[app-selection]{E.2}). Template-free with selection also
selects chains during the run at log SNR 2. The hand-over is
\(2\ln(L/30)\), or \(2\ln(L/10)\) for \(\beta\)-containing chains in the
three columns with chain templates; the class is decided once per chain.
Strength applies when the chain level acts with the local estimate.
``None'' means that the slot has no action.}\tabularnewline
\toprule\noalign{}
\begin{minipage}[b]{\linewidth}\raggedright
{\tblheadfont Slot}
\end{minipage} & \begin{minipage}[b]{\linewidth}\raggedright
{\tblheadfont template-free variants}
\end{minipage} & \begin{minipage}[b]{\linewidth}\raggedright
{\tblheadfont chain template}
\end{minipage} & \begin{minipage}[b]{\linewidth}\raggedright
{\tblheadfont relaxed template}
\end{minipage} & \begin{minipage}[b]{\linewidth}\raggedright
{\tblheadfont template mixture}
\end{minipage} & \begin{minipage}[b]{\linewidth}\raggedright
{\tblheadfont parametric chain}
\end{minipage} \\
\midrule\noalign{}
\endfirsthead
\toprule\noalign{}
\begin{minipage}[b]{\linewidth}\raggedright
{\tblheadfont Slot}
\end{minipage} & \begin{minipage}[b]{\linewidth}\raggedright
{\tblheadfont template-free variants}
\end{minipage} & \begin{minipage}[b]{\linewidth}\raggedright
{\tblheadfont chain template}
\end{minipage} & \begin{minipage}[b]{\linewidth}\raggedright
{\tblheadfont relaxed template}
\end{minipage} & \begin{minipage}[b]{\linewidth}\raggedright
{\tblheadfont template mixture}
\end{minipage} & \begin{minipage}[b]{\linewidth}\raggedright
{\tblheadfont parametric chain}
\end{minipage} \\
\midrule\noalign{}
\endhead
\bottomrule\noalign{}
\endlastfoot
Chain level & library fragments on each \(L/2\) window's smoothest modes
& posterior over chain templates & posterior over chain templates &
widened posterior over chain templates & trained network \\
\tblrowrule Inputs & noisy chain & noisy chain and local estimate &
noisy chain and local estimate & noisy chain; later local estimate &
noisy modes, log SNR, length, previous prediction \\
\tblrowrule Acts from, to (log SNR) & \(0\) to \(2\ln(L/30)\) & \(-7\)
to hand-over & \(-7\) to hand-over & \(-7\) to hand-over; widened to
\(2\ln(L/30)\) & \(-7\) to \(2\ln(L/30)\) \\
\tblrowrule Alone below (log SNR) & none & \(-2\ln 2\) & \(-2\ln 2\) &
\(-2\ln 2\) & none \\
\tblrowrule Strength \(s\) & \(1\) & \(1\) & \(0.25\) & \(1\) & \(1\) \\
\tblrowrule After the run & one-pass: none; with refinement: 3 rounds of
further passes; with selection: selection and further passes & none &
none & none & none \\
\end{longtable}
\endgroup

For a topology sketch, the sketch's CA trace fills the sole chain
template through its \(K\) smoothest modes while all remaining slots
match the chain-template method
(Appendix~\hyperref[app-sketches-chain-level]{H.1}).
Algorithm~\hyperref[alg-scaffold]{A3} and
Appendix~\hyperref[app-scaffold-algorithm]{G.2} give the conditioning
steps for the five motif-scaffolding~variants.

\Needspace{178pt}\begingroup\fontsize{7}{8.4}\selectfont\ttfamily\setlength{\tabcolsep}{2.5pt}\renewcommand{\arraystretch}{1.02}
\begin{longtable}[]{@{}
  >{\raggedright\arraybackslash}p{(\linewidth - 16\tabcolsep) * \real{0.1601}}
  >{\raggedright\arraybackslash}p{(\linewidth - 16\tabcolsep) * \real{0.3203}}
  >{\centering\arraybackslash}p{(\linewidth - 16\tabcolsep) * \real{0.0692}}
  >{\centering\arraybackslash}p{(\linewidth - 16\tabcolsep) * \real{0.0769}}
  >{\centering\arraybackslash}p{(\linewidth - 16\tabcolsep) * \real{0.0692}}
  >{\centering\arraybackslash}p{(\linewidth - 16\tabcolsep) * \real{0.0692}}
  >{\centering\arraybackslash}p{(\linewidth - 16\tabcolsep) * \real{0.0692}}
  >{\centering\arraybackslash}p{(\linewidth - 16\tabcolsep) * \real{0.0692}}
  >{\centering\arraybackslash}p{(\linewidth - 16\tabcolsep) * \real{0.0769}}@{}}
\caption{\tabletarget{tbl-chain-settings}Settings of OracleDiff's seven
samplers for Fig. \hyperref[fig-compare]{3} and Table
\hyperref[tbl-benchmark]{A17}, with 100 chains returned per benchmark
column at each of \(L = 50, 100, 150, 200\) and \(250\). Each row is a
value of a setting; the first two columns name the setting and value,
and the other columns are sampler columns. A ✓ marks the value used by a
benchmark column; no mark for a setting means the benchmark column has
no such part.}\tabularnewline
\toprule\noalign{}
\begin{minipage}[b]{\linewidth}\raggedright
{\tblheadfont Setting}
\end{minipage} & \begin{minipage}[b]{\linewidth}\raggedright
{\tblheadfont Value}
\end{minipage} & \begin{minipage}[b]{\linewidth}\centering
{\tblheadfont template-free}
\end{minipage} & \begin{minipage}[b]{\linewidth}\centering
{\tblheadfont template-free + refinement}
\end{minipage} & \begin{minipage}[b]{\linewidth}\centering
{\tblheadfont template-free + selection}
\end{minipage} & \begin{minipage}[b]{\linewidth}\centering
{\tblheadfont chain template}
\end{minipage} & \begin{minipage}[b]{\linewidth}\centering
{\tblheadfont relaxed template}
\end{minipage} & \begin{minipage}[b]{\linewidth}\centering
{\tblheadfont template mixture}
\end{minipage} & \begin{minipage}[b]{\linewidth}\centering
{\tblheadfont parametric chain}
\end{minipage} \\
\midrule\noalign{}
\endfirsthead
\toprule\noalign{}
\begin{minipage}[b]{\linewidth}\raggedright
{\tblheadfont Setting}
\end{minipage} & \begin{minipage}[b]{\linewidth}\raggedright
{\tblheadfont Value}
\end{minipage} & \begin{minipage}[b]{\linewidth}\centering
{\tblheadfont template-free}
\end{minipage} & \begin{minipage}[b]{\linewidth}\centering
{\tblheadfont template-free + refinement}
\end{minipage} & \begin{minipage}[b]{\linewidth}\centering
{\tblheadfont template-free + selection}
\end{minipage} & \begin{minipage}[b]{\linewidth}\centering
{\tblheadfont chain template}
\end{minipage} & \begin{minipage}[b]{\linewidth}\centering
{\tblheadfont relaxed template}
\end{minipage} & \begin{minipage}[b]{\linewidth}\centering
{\tblheadfont template mixture}
\end{minipage} & \begin{minipage}[b]{\linewidth}\centering
{\tblheadfont parametric chain}
\end{minipage} \\
\midrule\noalign{}
\endhead
\bottomrule\noalign{}
\endlastfoot
\multicolumn{9}{@{}>{\columncolor{paperband}\raggedright\arraybackslash}p{\linewidth}@{}}{%
\rule{0pt}{7.6pt}\rule[-3.2pt]{0pt}{0pt}\hspace{3pt}{\tblgroupfont Sampler}} \\
\tblaftergroup Reverse steps & 250 & ✓ & ✓ & ✓ & ✓ & ✓ & ✓ & ✓ \\
\tblrowrule Log SNR range & \(-7\) to \(13.5\) & ✓ & ✓ & ✓ & ✓ & ✓ & ✓ &
✓ \\
\tblrowrule Fold-formation \(\kappa_0\) & 1 & ✓ & ✓ & ✓ & & & & \\
\tblsubrow  & 1.5 & & & & ✓ & ✓ & ✓ & ✓ \\
\tblrowrule Late \(\kappa_0\); from log SNR & 10; \(2\ln(10/3) = 2.41\)
& ✓ & ✓ & ✓ & ✓ & ✓ & ✓ & ✓ \\
\tblrowrule Langevin factor \(\psi\) & 2 & ✓ & ✓ & ✓ & ✓ & ✓ & ✓ & ✓ \\
\tblgroupgap\multicolumn{9}{@{}>{\columncolor{paperband}\raggedright\arraybackslash}p{\linewidth}@{}}{%
\rule{0pt}{7.6pt}\rule[-3.2pt]{0pt}{0pt}\hspace{3pt}{\tblgroupfont Chain level}
{\sffamily\fontsize{5.9}{7.4}\selectfont\color{papermuted} (thresholds
in log SNR)}} \\
\tblaftergroup Model (to hand-over) & \(L/2\)-window stretches
(\(s = 1\)) & ✓ & ✓ & ✓ & & & & \\
\tblsubrow  & 1 chain template (\(s = 1\)) & & & & ✓ & & & \\
\tblsubrow  & 1 chain template (\(s = 0.25\)) & & & & & ✓ & & \\
\tblsubrow  & mixture of \(N_{\min} = 4\) templates & & & & & & ✓ & \\
\tblsubrow  & trained network (0.5 M parameters) & & & & & & & ✓ \\
\tblrowrule Smoothest modes \(K\) & \(\max(8, \mathrm{round}(24L/100))\)
& & & & ✓ & ✓ & ✓ & \\
\tblsubrow  & \(24L/100\) & & & & & & & ✓ \\
\tblrowrule Template lengths (residues) & \(L/1.25\) to \(1.25L\) & & &
& ✓ & ✓ & ✓ & \\
\tblrowrule Chain level alone, below & \(-2\ln 2 = -1.39\) & & & & ✓ & ✓
& ✓ & \\
\tblrowrule Hand-over & \(2\ln(L/30)\) & ✓ & ✓ & ✓ & ✓ & ✓ & ✓ & ✓ \\
\tblrowrule Hand-over, \(\beta\)-containing & \(2\ln(L/10)\) & & & & ✓ &
✓ & ✓ & \\
\tblrowrule Local-estimate weight in posterior &
\(0.5\min(1, \max(0, \ln(L/100)/\ln 2))\) & & & & ✓ & ✓ & ✓ & \\
\tblrowrule Local estimate enters posterior, from & \(-2\ln 2 = -1.39\)
& & & & ✓ & ✓ & & \\
\tblsubrow  & \(2\ln(L/30)\) & & & & & & ✓ & \\
\tblrowrule \(L/2\) windows (size; stride; modes/100) &
\(\mathrm{round}(L/2)\); \(\mathrm{round}(L/4)\); 24 & ✓ & ✓ & ✓ & & &
& \\
\tblrowrule \(L/2\) windows (range) & \(0\) to \(2\ln(L/30)\) & ✓ & ✓ &
✓ & & & & \\
\tblrowrule \(L/2\)-window candidates; log-likelihood factor & 256; 8 &
✓ & ✓ & ✓ & & & & \\
\tblgroupgap\multicolumn{9}{@{}>{\columncolor{paperband}\raggedright\arraybackslash}p{\linewidth}@{}}{%
\rule{0pt}{7.6pt}\rule[-3.2pt]{0pt}{0pt}\hspace{3pt}{\tblgroupfont Local tokens}
{\sffamily\fontsize{5.9}{7.4}\selectfont\color{papermuted} (thresholds
in log SNR)}} \\
\tblaftergroup 39-residue windows, from & \(-7\) & ✓ & ✓ & ✓ & & & &
✓ \\
\tblsubrow  & \(-2\ln 2 = -1.39\) & & & & ✓ & ✓ & ✓ & \\
\tblrowrule 27-residue windows, from & \(-2\ln 1.5 = -0.81\) & ✓ & ✓ & ✓
& ✓ & ✓ & ✓ & ✓ \\
\tblrowrule 19-residue windows, from & \(-2\ln 0.8 = 0.45\) & ✓ & ✓ & ✓
& ✓ & ✓ & ✓ & ✓ \\
\tblrowrule 13-residue windows, from & \(-2\ln 0.4 = 1.83\) & ✓ & ✓ & ✓
& ✓ & ✓ & ✓ & ✓ \\
\tblrowrule 9-residue windows, from & \(-2\ln 0.2 = 3.22\) & ✓ & ✓ & ✓ &
✓ & ✓ & ✓ & ✓ \\
\tblrowrule Extra windows (lengths; weight; from) & 19, 27, 39; 2;
\(-2\ln 1.5 = -0.81\) & ✓ & ✓ & ✓ & ✓ & ✓ & ✓ & ✓ \\
\tblrowrule Edges (segment lengths; from) & 7, 9; \(2\ln 2 = 1.39\) & ✓
& ✓ & ✓ & ✓ & ✓ & ✓ & ✓ \\
\tblrowrule Neighborhoods (range) & \(2\ln 2 = 1.39\) to
\(2\ln 20 = 5.99\) & ✓ & ✓ & ✓ & ✓ & ✓ & ✓ & ✓ \\
\tblrowrule Loop neighborhoods, to & \(2\ln(L/10) + 2\) & ✓ & ✓ & ✓ & ✓
& ✓ & ✓ & ✓ \\
\tblrowrule Branching-sheet neighborhoods, to &
\(2\ln 20 + 11\ln(200/L)\) & ✓ & ✓ & ✓ & ✓ & ✓ & ✓ & ✓ \\
\tblrowrule Excluded volume, from & \(2\ln 2 = 1.39\) & ✓ & ✓ & ✓ & ✓ &
✓ & ✓ & ✓ \\
\tblrowrule Robust consensus merge, from & \(4\) & ✓ & ✓ & ✓ & ✓ & ✓ & ✓
& ✓ \\
\tblrowrule Long-mode posterior (from; modes) & \(6\);
\(\lfloor 2L/60 \rfloor\) & ✓ & ✓ & ✓ & ✓ & ✓ & ✓ & ✓ \\
\tblgroupgap\multicolumn{9}{@{}>{\columncolor{paperband}\raggedright\arraybackslash}p{\linewidth}@{}}{%
\rule{0pt}{7.6pt}\rule[-3.2pt]{0pt}{0pt}\hspace{3pt}{\tblgroupfont After the run}
{\sffamily\fontsize{5.9}{7.4}\selectfont\color{papermuted} (thresholds
in log SNR)}} \\
\tblaftergroup Further passes, from & \(4\) & & ✓ & ✓ & & & & \\
\tblrowrule Decoded sequence pair weight & \(0.25\) & & ✓ & ✓ & & & & \\
\tblrowrule Further-pass rounds (1 pass/chain) & \(3\) & & ✓ & & & &
& \\
\tblrowrule Knotted/crowded pass (from; \(n_{\mathrm{cr}} >\)) &
\(1.5\); \(0.18\) & & ✓ & & & & & \\
\tblrowrule Acceptance energy & \(E_{\mathrm{own}}\) & & ✓ & & & & & \\
\tblrowrule Chains started per returned & \(16\) & & & ✓ & & & & \\
\tblrowrule Selection 1 (at; keep; energy) & \(2\); \(1/2\); \(E_1\) & &
& ✓ & & & & \\
\tblrowrule Selection 2, finished (keep; energy) & \(1/4\); \(E_2\) & &
& ✓ & & & & \\
\tblrowrule Further passes per kept chain & \(2\) & & & ✓ & & & & \\
\tblrowrule Selection 3, passes (keep; energy) & \(1/2\); \(E_3\) & & &
✓ & & & & \\
\tblrowrule Strand-share threshold & \(0.15\) & & ✓ & ✓ & & & & \\
\tblgroupgap\multicolumn{9}{@{}>{\columncolor{paperband}\raggedright\arraybackslash}p{\linewidth}@{}}{%
\rule{0pt}{7.6pt}\rule[-3.2pt]{0pt}{0pt}\hspace{3pt}{\tblgroupfont Data}} \\
\tblaftergroup Tokens from & \texttt{cath\_s40:random} & ✓ & ✓ & ✓ & ✓ &
✓ & ✓ & \\
\tblsubrow  & \texttt{cath\_s40:levels} & & & & & & & ✓ \\
\tblrowrule Network trained on & \texttt{cath\_s40:levels} (48-375
residues) & & & & & & & ✓ \\
\tblrowrule Dataset version & \texttt{cath\_s40/v2} & ✓ & ✓ & ✓ & ✓ & ✓
& ✓ & ✓ \\
\end{longtable}
\endgroup

Algorithm~\hyperref[alg-denoise]{A1} details one step of
Algorithm~\hyperref[alg-oracle-diffusion]{1} for every chain model,
using the chain level and strength \(s\) of
Table~\hyperref[tbl-chain-slots]{A9}.
Algorithm~\hyperref[alg-search]{A2}
(Appendix~\hyperref[app-search]{F.1}) describes the search that supplies
the candidates of Algorithm~\hyperref[alg-denoise]{A1}. Chain retrieval
scores every template with multiplicity \(n_j = 1\). Window and edge
retrieval uses Algorithm~\hyperref[alg-search]{A2}'s candidates and
multiplicities \(n_j\); the log multiplicity is added before
the~softmax.

\begin{algorithm}
\caption{Subroutines for one denoising step of Algorithm~\hyperref[alg-oracle-diffusion]{1} on $\tilde{\mathbf{x}} = \mathbf{x}_t / \alpha_t$. Table~\hyperref[tbl-chain-slots]{A9} specifies when the chain level acts alone or with $\mathbf{f}$, its inputs and strength $s$; the hand-over is decided per chain. $\mathbf{U}$ contains the smoothest modes and $\mathbf{U}_{\mathrm{long}}$ the longest-wavelength modes. For the template-free model, \textsc{ChainUpdate} acts per $L/2$ window on its own modes, taking each residue from its most central window.}
\label{alg-denoise}
\begin{algorithmic}[1]
\Function{Retrieve}{$\mathbf{P}, \mathcal{L}, \boldsymbol{\Lambda}, \ln\pi$}
\State $\bar{\mathbf{P}} \gets (\mathbf{1}^\top \boldsymbol{\Lambda}\mathbf{P}) / (\mathbf{1}^\top \boldsymbol{\Lambda}\mathbf{1})$;\quad $\mathbf{P}_c \gets \mathbf{P} - \mathbf{1}\bar{\mathbf{P}}$ \Comment{precision-weighted centering (library $\mathbf{y}_j$ pre-centered)}
\For{each candidate $(\mathbf{y}_j, n_j)$ from $\mathcal{L}$} \Comment{Algorithm~\hyperref[alg-search]{A2} (local); all templates (chain)}
\State $\ell_j \gets \ln \int_{\mathrm{SO}(3)} e^{\mathrm{tr}(\mathbf{Q}^\top \mathbf{y}_j^\top \boldsymbol{\Lambda} \mathbf{P}_c)} d\mathbf{Q} - \tfrac12 \mathrm{tr}(\mathbf{y}_j^\top \boldsymbol{\Lambda} \mathbf{y}_j)$
\EndFor
\State $\mathbf{w} \gets \mathrm{softmax}(\tau\,\boldsymbol{\ell} + \ln\boldsymbol{\pi} + \ln\mathbf{n})$ \Comment{log prior and log multiplicity; $\tau = 1$ unless tempered (template mixture or $L/2$ windows)}
\State \Return $\mathbf{1}\bar{\mathbf{P}} + \sum_j w_j\, \mathbf{y}_j\, \mathbb{E}[\mathbf{Q} \mid \mathbf{P}_c, \mathbf{y}_j]$, variance $v$ \Comment{posterior mean and variance}
\EndFunction
\Function{LocalDenoise}{$\tilde{\mathbf{x}}, \lambda, \mathcal{L}$}
\If{chain level acts alone at $\lambda$}
\State \Return $\varnothing$ \Comment{skip local tokens}
\EndIf
\For{each active window and edge $p$ of $\tilde{\mathbf{x}}$}
\State $(\hat{\mathbf{x}}_p, v_p) \gets$ \Call{Retrieve}{$\tilde{\mathbf{x}}[p], \mathcal{L}_p, e^{\lambda} \boldsymbol{\Sigma}_p^{-1}, 0$}
\EndFor
\State \Return \Call{Merge}{$\{\hat{\mathbf{x}}_p, v_p\}$} \Comment{Procrustes merge; robust from $\lambda = 4$}
\EndFunction
\Function{ChainUpdate}{$\tilde{\mathbf{x}}, \mathbf{f}, \lambda, s$}
\If{chain level acts alone at $\lambda$}
\State $\mathbf{c} \gets$ \Call{ChainLevel}{$\tilde{\mathbf{x}}, \lambda$} \Comment{evaluate chain-level slot}
\State \Return $\mathbf{U}\mathbf{c}$
\EndIf
\If{chain level acts at $\lambda$}
\State $\mathbf{c} \gets$ \Call{ChainLevel}{$\tilde{\mathbf{x}}, \mathbf{f}, \lambda$} \Comment{uses $\mathbf{f}$ when specified in Table~\hyperref[tbl-chain-slots]{A9}}
\State \Return $\mathbf{f} + s\,\mathbf{U}(\mathbf{c} - \mathbf{U}^\top\mathbf{f})$ \Comment{blend smoothest modes at strength $s$}
\EndIf
\State \Return $\mathbf{f}$
\EndFunction
\Function{Refine}{$\hat{\mathbf{x}}_0, \tilde{\mathbf{x}}, \lambda, \mathcal{L}$}
\If{neighborhoods act at $\lambda$}
\State $\mathcal{T} \gets$ \Call{RetrieveNeighborhoods}{$\hat{\mathbf{x}}_0, \mathcal{L}$} \Comment{3- and 4-segment neighborhoods}
\State $\hat{\mathbf{x}}_0 \gets$ \Call{Merge}{$\hat{\mathbf{x}}_0, \mathcal{T}$}
\EndIf
\If{$\lambda \ge 6$}
\State $\hat{\mathbf{x}}_0 \gets \hat{\mathbf{x}}_0 + (1 + e^{6-\lambda})^{-1}\mathbf{U}_{\mathrm{long}} \mathbf{U}_{\mathrm{long}}^\top (\tilde{\mathbf{x}} - \hat{\mathbf{x}}_0)$ \Comment{late update of the longest-wavelength modes}
\EndIf
\If{$\lambda \ge 2\ln 2$}
\State $\hat{\mathbf{x}}_0 \gets$ \Call{ProjectGeometry}{$\hat{\mathbf{x}}_0$} \Comment{alternating excluded-volume and bond lengths}
\EndIf
\State \Return $\hat{\mathbf{x}}_0$
\EndFunction
\end{algorithmic}
\end{algorithm}

\subsubsection*{C.2 Refinement and post-sampling
selection}\label{app-template-free}
\addcontentsline{toc}{subsubsection}{C.2 Refinement and post-sampling
selection}

The energy terms, weights and procedures for refinement and selection
(Table~\hyperref[tbl-models]{A13}) came from the agent search
(Appendix~\hyperref[app-agent-hillclimb]{D}). Empirical ablations of
both template-free stages and parametric-chain selection appear
in~Appendix~\hyperref[app-selection]{E.2}.

\textbf{Energy terms.} Let \(\mathbf{x}[i]\) be the CA position of
residue \(i\) in a chain \(\mathbf{x}\) of \(L\) residues.

\begin{itemize}
\tightlist
\item
  \(E_{\mathrm{seq}}^{\mathrm{pair}}\) is the per-residue pair term of a
  sequence decoded by annealing under a single-residue burial term (from
  fragments retrieved for 9- and 13-residue windows) plus 0.25 times the
  pair term (from residue-pair contact counts over training domains);
  \(n_{\mathrm{lr}}\) is the number of long-range contacts per residue
  (CA pairs within 8 Å separated by at least 12 residues along the
  chain); and
  \(E_{\mathrm{sel}}(\mathbf{x}) = z\big(E_{\mathrm{seq}}^{\mathrm{pair}}\big) + z\big(n_{\mathrm{lr}}\big)\)
  combines them in batch selection, where \(z(\cdot)\) subtracts the
  mean and divides by the standard deviation over the chains evaluated
  together, while template-free with refinement uses fixed scales
  without \(z\).
\item
  \(E_{\mathrm{bb}}\) is the equal-weight negative library evidence at
  log SNR 6 over 5 kinds of local token (19-, 27- and 39-residue
  windows; 7- and 9-residue edges), comparing local tokens of at most 39
  residues with training fragments and favoring chains whose local
  geometry the library explains better; it is not the
  \(E_{\mathrm{bb}}\) of Section \hyperref[sec-likelihood]{6}, which has
  fitted weights over 8 kinds of token.
\item
  Crowding:
  \(n_{\mathrm{cr}} = \frac{1}{L}\,\big|\{(i,j) : |i-j| \ge 4,\ \lVert\mathbf{x}[i] - \mathbf{x}[j]\rVert < 4.5\ \text{Å}\}\big|\),
  with ordered pairs.
\item
  \(f_{\mathrm{NO}}\) is the fraction of the \(2L\) backbone N and O
  atoms without a partner on the backbone rebuilt from the CA trace
  (Appendix \hyperref[app-sampling-setup]{C.1}); N and O are partners
  within 3.5 Å when their residues are at least 2 apart.
\item
  Normalized radius of gyration: \(R_g/L^{1/3}\), where
  \(R_g^2 = \frac{1}{L}\sum_i \lVert\mathbf{x}[i] - \bar{\mathbf{x}}\rVert^2\)
  and \(\bar{\mathbf{x}}\) is the mean CA position.
\item
  Algebraic connectivity \(\lambda_2\) is the second-smallest eigenvalue
  of \(\mathbf{I} - \mathbf{D}^{-1/2}\mathbf{A}\mathbf{D}^{-1/2}\), with
  \(A_{ij} = 1\) if \(i \ne j\) and
  \(\lVert\mathbf{x}[i] - \mathbf{x}[j]\rVert < 10\ \text{Å}\), and 0
  otherwise; \(\mathbf{D}\) contains the row sums of \(\mathbf{A}\) on
  its diagonal.
\item
  \(d_{\mathrm{pass}}\) is the CA RMSD after superposition between 2
  further passes of one chain.
\item
  Helix share \(f_{\mathrm{H}}\) and strand share are the fractions
  assigned helix and strand by the CA secondary-structure assignment
  (Appendix \hyperref[app-sampling-setup]{C.1}); a chain has strands at
  the threshold in Table \hyperref[tbl-chain-settings]{A10}.
\item
  \(b_{\mathrm{knot}}\) is 1 for a knotted chain and 0 otherwise; the
  Alexander polynomial identifies a knot after the ends are carried
  outward from the center and joined far away.
\end{itemize}

\textbf{Template-free refinement and staged selection.} Template-free
with refinement uses fixed scales so each chain's energy depends on no
other~chain:

\[E_{\mathrm{own}} = \frac{E_{\mathrm{seq}}^{\mathrm{pair}}}{0.1} + \frac{n_{\mathrm{lr}}}{0.35} + 0.5\,\frac{f_{\mathrm{NO}}}{0.04} + 0.5\,\frac{n_{\mathrm{cr}}}{0.08} + 8\,f_{\mathrm{H}} + 100\,b_{\mathrm{knot}}.\]

Template-free with selection returns 100 of 1,600 started chains at each
length across three stages, evaluating \(E_1\) on the denoiser's
estimate \(\hat{\mathbf{x}}_0\) during the run, \(E_2\) on finished
chains, and \(E_3\) on 2 further passes of each chain kept by selection
2, with \(E_2\) evaluated on those~passes:

\[E_1 = z(R_g/L^{1/3}) + z(-\lambda_2),\]

\[E_2 = z(E_{\mathrm{sel}}) + 0.5\,z(E_{\mathrm{bb}}) + 0.5\,z(f_{\mathrm{NO}}) + 0.5\,z(n_{\mathrm{cr}}) + 0.5\,z(R_g/L^{1/3}) + 0.5\,z(-\lambda_2),\]

\[E_3 = E_2 + 0.5\,z(d_{\mathrm{pass}}).\]

Every batch selection removes the energy's least-squares fit on helix
and strand shares and keeps the specified fraction separately among
chains with strands (strand share \(\ge 0.15\)) and among the others,
preserving secondary-structure composition. Knotted chains rank last in
selections 2 and 3. For Figs.~\hyperref[fig-motif-scaffolding]{4},
\hyperref[fig-sketch]{5} and \hyperref[fig-joint]{6}f and their appendix
figures and tables, template-free with selection runs each of the 2
further passes twice in succession, noising to log SNR 4 and denoising
to the end each time, and also ranks chains with a branched sheet---a
strand paired with 3 or more other strands---last in selections 2 and~3.

Fig.~\hyperref[fig-template-free]{A19}\begin{paperfigure}[fig-template-free]{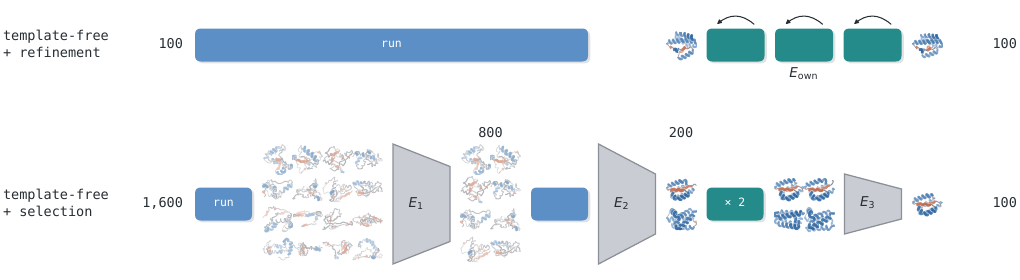}\textbf{Fig.
A19. Template-free sampling and selection.} Blue boxes show the run,
teal boxes further passes, and funnels selections. Each drawn chain
represents 100 chains; pale chains are \(\hat{\mathbf{x}}_0\) estimates.
The chains shown are from benchmark batches at \(L = 100\); chains kept
by each selection are on~top.\end{paperfigure} shows the flow and chain
counts, and Table~\hyperref[tbl-chain-settings]{A10} lists the levels,
rounds, shares and thresholds. A further pass noises a finished chain to
a log SNR and denoises it to the end with the same sampler, using a
lower log SNR for a knotted or crowded chain. Template-free with
refinement accepts the new version only if its \(E_{\mathrm{own}}\) is
lower, and a chain with strands and no knot accepts only a version with
strands; selection 3 takes the further pass with lower \(E_3\) for each
chain, then keeps a share by that~energy.

\textbf{Parametric-chain likelihood reweighting.} For finished
parametric-chain batches, reweighting \(p_{\mathrm{sampler}}\) by the
unnormalized backbone likelihood
\(p(\mathbf{x}) \propto e^{-E_{\mathrm{bb}}(\mathbf{x})}\), decoded
sequence likelihood
\(p(\mathbf{s} \mid \mathbf{x}) \propto e^{-z(E_{\mathrm{seq}}^{\mathrm{pair}})}\),
and non-likelihood contact factor
\(p_{\mathrm{lr}}(\mathbf{x}) \propto e^{-z(n_{\mathrm{lr}})}\) favoring
fewer long-range contacts defines the energy-tilted~target

\[\pi_a(\mathbf{x}) \propto p_{\mathrm{sampler}}(\mathbf{x})\; p(\mathbf{s} \mid \mathbf{x})\; p_{\mathrm{lr}}(\mathbf{x})\; p(\mathbf{x})^{a}, \qquad \ln \frac{\pi_a(\mathbf{x})}{p_{\mathrm{sampler}}(\mathbf{x})} = -E_{\mathrm{sel}}(\mathbf{x}) - a\, E_{\mathrm{bb}}(\mathbf{x}) + \text{const},\]

where both \(E_{\mathrm{sel}}\) and \(E_{\mathrm{bb}}\) are standardized
over the batch so \(a\) weights them in units of batch spread: \(a = 1\)
tilts by the joint likelihood (times \(p_{\mathrm{lr}}\)), \(a = 0\) by
the sequence likelihood (times \(p_{\mathrm{lr}}\)), and \(a < 0\)
favors sequence-compatible chains with lower backbone library evidence.
The parametric chain with selection retains the lower-energy half (100
of 200 finished chains per length) under
\(E_{\mathrm{sel}} - \tfrac{1}{2} E_{\mathrm{bb}}\) using the same
helix/strand residualization and strand-share stratification as above
(evaluated across five energies in
Appendix~\hyperref[app-selection]{E.2} and
Fig.~\hyperref[fig-selection]{A23}). Appendix~\hyperref[app-tilt]{A.5}
relates batch quantile cuts to \(\pi_a\) and bounds within-class changes
in any property's share under single- and multi-stage~selection.

Across all refinement and selection procedures, every energy term
depends only on the chain's own geometry, its local token evidence
against training fragments (\(E_{\mathrm{bb}}\)), or the sequence
decoded by the model itself (\(E_{\mathrm{seq}}^{\mathrm{pair}}\)); no
term compares a chain with a training chain or uses the sequence
designer or structure predictor used for evaluation. The agent search
(Appendix~\hyperref[app-agent-hillclimb]{D}) adopted the template-free
energy terms in groups, and no experiment under the benchmark's protocol
(Table~\hyperref[tbl-benchmark]{A17}) has measured the contribution of
each term by removing it~individually.

\subsubsection*{C.3 Data and splits}\label{app-data}
\addcontentsline{toc}{subsubsection}{C.3 Data and splits}

A dataset and its split are named \texttt{dataset:split}
(Table~\hyperref[tbl-data]{A11}).
Fig.~\hyperref[fig-data]{A20}\begin{paperfigure}[fig-data]{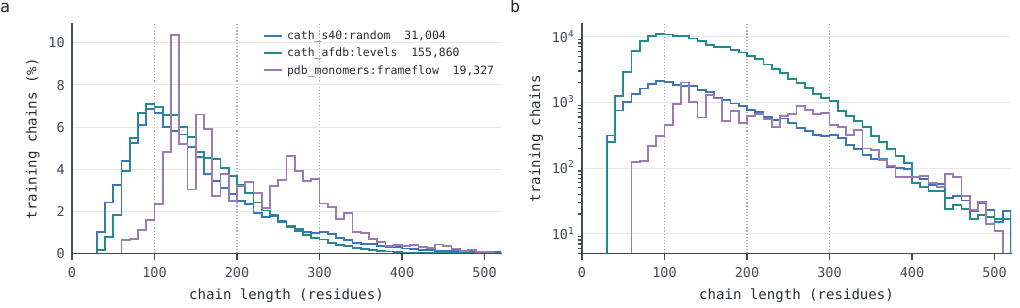}\textbf{Fig.
A20. Three quarters of the training domains are shorter than 200
residues.} The training chains of three sets of
Table~\hyperref[tbl-data]{A11}, counted in bins of 10 residues.
\textbf{a,} The share of each set's training chains. The domains of
\texttt{cath\_s40:random} have a median of 133 residues and those of
\texttt{cath\_afdb:levels} a median of 136; 76\% and 79\% of them are
shorter than 200 residues. \texttt{pdb\_monomers:frameflow} holds whole
chains, with a median of 195 residues, and 51\% of them are shorter than
200. Its peaks are proteins with many entries, because no redundancy is
removed from this set. \textbf{b,} The number of training chains, on a
logarithmic axis. Below 300 residues \texttt{cath\_afdb:levels} holds
151,009 training chains and \texttt{cath\_s40:random} 28,671. From 400
residues they hold 464 and 580, because the added domains are nearly all
shorter: 27 of the 255,868 domains of \texttt{ted\_afdb\_scale} have 400
residues or more. Dotted lines mark 100, 200 and 300 residues, reference
chain lengths used across analyses (Table~\hyperref[tbl-tokens]{A12};
Fig.~\hyperref[fig-joint]{6}f). Domains of 520 residues or more are not
drawn: 110 in \texttt{cath\_s40:random} and 101 in
\texttt{cath\_afdb:levels}.\end{paperfigure} compares the chain lengths
of three of the training~sets.

\begingroup\fontsize{7}{8.4}\selectfont\ttfamily\setlength{\tabcolsep}{3pt}\renewcommand{\arraystretch}{1.02}\wholetable
\begin{longtable}[]{@{}
  >{\raggedright\arraybackslash}p{(\linewidth - 8\tabcolsep) * \real{0.1977}}
  >{\raggedright\arraybackslash}p{(\linewidth - 8\tabcolsep) * \real{0.1289}}
  >{\raggedright\arraybackslash}p{(\linewidth - 8\tabcolsep) * \real{0.1118}}
  >{\raggedright\arraybackslash}p{(\linewidth - 8\tabcolsep) * \real{0.1461}}
  >{\raggedright\arraybackslash}p{(\linewidth - 8\tabcolsep) * \real{0.3954}}@{}}
\caption{\tabletarget{tbl-data}The data and their splits, with the main
results evaluated on each. Training: what the libraries are built from
and the networks trained on. Validation: held out, evaluated during
development. Test: held out for the reported result.}\tabularnewline
\toprule\noalign{}
\begin{minipage}[b]{\linewidth}\raggedright
{\tblheadfont Data}
\end{minipage} & \begin{minipage}[b]{\linewidth}\raggedright
{\tblheadfont Training}
\end{minipage} & \begin{minipage}[b]{\linewidth}\raggedright
{\tblheadfont Validation}
\end{minipage} & \begin{minipage}[b]{\linewidth}\raggedright
{\tblheadfont Test}
\end{minipage} & \begin{minipage}[b]{\linewidth}\raggedright
{\tblheadfont Main results on it}
\end{minipage} \\
\midrule\noalign{}
\endfirsthead
\toprule\noalign{}
\begin{minipage}[b]{\linewidth}\raggedright
{\tblheadfont Data}
\end{minipage} & \begin{minipage}[b]{\linewidth}\raggedright
{\tblheadfont Training}
\end{minipage} & \begin{minipage}[b]{\linewidth}\raggedright
{\tblheadfont Validation}
\end{minipage} & \begin{minipage}[b]{\linewidth}\raggedright
{\tblheadfont Test}
\end{minipage} & \begin{minipage}[b]{\linewidth}\raggedright
{\tblheadfont Main results on it}
\end{minipage} \\
\midrule\noalign{}
\endhead
\bottomrule\noalign{}
\endlastfoot
\texttt{cath\_s40:levels} & 26,259 domains & 4,122 domains & 4,068
domains & the network of the parametric chain; its tokens in Fig.
\hyperref[fig-compare]{3} \\
\tblrowrule \texttt{cath\_s40:random} & 31,004 domains & 3,445 domains &
none & the tokens of the other chain models and library size in Fig.
\hyperref[fig-compare]{3}; motif scaffolding (Fig.
\hyperref[fig-motif-scaffolding]{4}); topology sketches (Fig.
\hyperref[fig-sketch]{5}); whole designs (Fig.
\hyperref[fig-joint]{6}f); decoys and mutants (Fig.
\hyperref[fig-decoys-mutants]{7}) \\
\tblrowrule \texttt{cath\_afdb:levels} & 155,860 domains & 4,122 domains
& 4,068 domains & chain-length distribution (Fig.
\hyperref[fig-data]{A20}) \\
\tblrowrule \texttt{pdb\_mpnn:proteinmpnn} & 23,357 chains & 112 natives
& 58 and 70 natives & sequences for native backbones (Fig.
\hyperref[fig-joint]{6}d) \\
\tblrowrule \texttt{pdb\_mpnn:ligandmpnn} & 21,251 chains & none & 99
CASP targets & side chains (Fig. \hyperref[fig-joint]{6}e) \\
\tblrowrule \texttt{pdb\_monomers:frameflow} & 19,327 chains & none &
none & FrameFlow's training set (Fig. \hyperref[fig-compare]{3});
chain-length and token counts (Fig. \hyperref[fig-data]{A20}; Table
\hyperref[tbl-tokens]{A12}) \\
\end{longtable}
\endgroup

\textbf{\texttt{cath\_s40}.} CATH domains at 40\% sequence identity
{[}\hyperref[ref-58]{58}{]}: 34,449 domains, 5.36 million residues,
every residue with a CA record in CATH's files. A residue without
coordinates is a break in the chain. An earlier parse of the same files
omitted 33,452 of these~residues.

\textbf{\texttt{cath\_s40:random}.} A random 10\% of the domains is held
out, and there is no test set. S40 is non-redundant within one CATH
chopping but not across choppings: 400 of the 3,445 held-out domains
(12\%) have a training domain at \(\ge 40\%\) sequence identity over
50\% of the shorter chain. Removing those training domains moves the
natives' mean max TM by at most 0.012 and their copies by at most 4
points at every~length.

\textbf{\texttt{cath\_s40:levels}.} Domains are held out at three levels
of the CATH tree: whole topologies, then whole superfamilies of the
remaining topologies, then single domains of the remaining
superfamilies. Each level gives 1/3 of each held-out set (1,329 to 1,411
domains), within each CATH class in proportion to its size, and no
topology or superfamily of more than 100 domains is held out whole. The
test set has not been evaluated. The parametric chain's network trains
on the 21,240 training chains of one segment and 48 to 375 residues. In
Fig.~\hyperref[fig-compare]{3}, the parametric chain uses tokens from
the training domains of \texttt{cath\_s40:levels}, and its new chains
are counted as new against those domains. The native CATH domains are
\texttt{cath\_s40:levels} validation domains trimmed to the five lengths
and designed and refolded like the sampled chains. Of the 478 domains,
423 are in the \texttt{cath\_s40:random} libraries of several
\OracleDiff{} models, and 96\% were deposited in the PDB before both the
ProteinMPNN and ESMFold training~cutoffs.

\textbf{\texttt{ted\_afdb\_scale}.} TED domains
{[}\hyperref[ref-124]{124}{]} of the AlphaFold Database
{[}\hyperref[ref-2]{2}{]}: 255,868 predicted structures, representatives
of sequence clusters, globular, with pLDDT of 85 or~more.

\textbf{\texttt{cath\_afdb:levels}.} \texttt{cath\_s40} and the 198,594
domains of \texttt{ted\_afdb\_scale} with a CATH topology from TED:
233,043 domains. Validation and test are those of
\texttt{cath\_s40:levels}. An added domain trains (129,601) unless it
may be a relative of a held-out one (68,993): its topology or
superfamily is held out whole, it has a topology without a superfamily
and a superfamily of that topology is held out whole, or its sequence is
at least 30\% identical to a held-out domain over 50\% of the shorter
chain. A network of the parametric chain trains on 120,755 of its
chains, 21,240 of them experimental~structures.

\textbf{\texttt{pdb\_mpnn}.} ProteinMPNN's training set
{[}\hyperref[ref-7]{7}{]}: chains of biological assemblies in the PDB
{[}\hyperref[ref-1]{1}{]} to 2 August 2021 at 3.5 Å or better, split by
its authors by cluster at 30\% sequence identity. The library keeps the
best-resolved chain of each training cluster, each represented within
its biological assembly (Appendix~\hyperref[app-joint-protocol]{I.4}).
In \texttt{pdb\_mpnn:proteinmpnn} the natives are chains of the
validation and test clusters, alone in their assembly, with no training
sequence above 30\% identity; the test natives were evaluated about 12
times during the search. In \texttt{pdb\_mpnn:ligandmpnn} the library is
the chains whose PDB entry is in LigandMPNN's training list
{[}\hyperref[ref-75]{75}{]}, without those at 30\% identity or more to
the~target.

\textbf{\texttt{pdb\_monomers}.} The training chains of FrameFlow's
public PDB model {[}\hyperref[ref-5]{5}{]}: PDB entries that are
monomers with one chain, of 60 to 512 residues, with loops in at most
50\% of the residues and not among the most extended for their length;
19,327 chains, 4.06 million residues. A chain is whole, not a domain
(median 195 residues), and no redundancy is removed: 3,912 clusters at
30\% sequence identity, the ten largest with 29\% of the chains. In
\texttt{pdb\_monomers:frameflow} every chain trains and none is held
out, as in FrameFlow's training. FrameDiff {[}\hyperref[ref-66]{66}{]}
trains on a close selection of its own. The 234 bound amino acids that
FrameFlow's files hold as residues of a chain are left~out.

\textbf{Fragment library counts and row caps.} Window and edge libraries
keep a uniform random sample up to a fixed row cap
(Table~\hyperref[tbl-tokens]{A12}), so larger training sets past the cap
change which fragments are kept rather than how~many.

\begingroup\fontsize{7}{8.4}\selectfont\ttfamily\setlength{\tabcolsep}{3pt}\renewcommand{\arraystretch}{1.14}\wholetable
\begin{longtable}[]{@{}
  >{\raggedright\arraybackslash}p{(\linewidth - 8\tabcolsep) * \real{0.3417}}
  >{\raggedright\arraybackslash}p{(\linewidth - 8\tabcolsep) * \real{0.1888}}
  >{\raggedright\arraybackslash}p{(\linewidth - 8\tabcolsep) * \real{0.1888}}
  >{\raggedright\arraybackslash}p{(\linewidth - 8\tabcolsep) * \real{0.1888}}
  >{\raggedright\arraybackslash}p{(\linewidth - 8\tabcolsep) * \real{0.0719}}@{}}
\caption{\tabletarget{tbl-tokens}Fragments of each kind in the training
chains of three sets (Table \hyperref[tbl-data]{A11}), and the number a
library keeps. The training chains of the three sets hold 4.82 million,
4.09 million and 4.06 million residues. Chain templates: the training
chains of \(L/1.25\) to \(1.25L\) residues without a chain
break.}\tabularnewline
\toprule\noalign{}
\begin{minipage}[b]{\linewidth}\raggedright
{\tblheadfont Kind}
\end{minipage} & \begin{minipage}[b]{\linewidth}\raggedright
{\tblheadfont \texttt{cath\_s40:random}}
\end{minipage} & \begin{minipage}[b]{\linewidth}\raggedright
{\tblheadfont \texttt{cath\_s40:levels}}
\end{minipage} & \begin{minipage}[b]{\linewidth}\raggedright
{\tblheadfont \texttt{pdb\_monomers:frameflow}}
\end{minipage} & \begin{minipage}[b]{\linewidth}\raggedright
{\tblheadfont A library keeps}
\end{minipage} \\
\midrule\noalign{}
\endfirsthead
\toprule\noalign{}
\begin{minipage}[b]{\linewidth}\raggedright
{\tblheadfont Kind}
\end{minipage} & \begin{minipage}[b]{\linewidth}\raggedright
{\tblheadfont \texttt{cath\_s40:random}}
\end{minipage} & \begin{minipage}[b]{\linewidth}\raggedright
{\tblheadfont \texttt{cath\_s40:levels}}
\end{minipage} & \begin{minipage}[b]{\linewidth}\raggedright
{\tblheadfont \texttt{pdb\_monomers:frameflow}}
\end{minipage} & \begin{minipage}[b]{\linewidth}\raggedright
{\tblheadfont A library keeps}
\end{minipage} \\
\midrule\noalign{}
\endhead
\bottomrule\noalign{}
\endlastfoot
Chain templates at \(L = 100\) / \(200\) / \(300\) & 6,681 / 4,079 /
2,094 & 5,738 / 3,471 / 1,865 & 2,311 / 4,065 / 3,145 & all \\
Windows of 9 residues & 4.5 M & 3.8 M & 3.8 M & 2.0 M \\
Windows of 13 residues & 4.3 M & 3.6 M & 3.7 M & 2.0 M \\
Windows of 19 residues & 4.0 M & 3.4 M & 3.5 M & 1.0 M \\
Windows of 27 residues & 3.7 M & 3.1 M & 3.3 M & 1.0 M \\
Windows of 39 residues & 3.2 M & 2.7 M & 3.0 M & 1.0 M \\
Edges, 2 segments of 7 residues & 6.1 M & 5.2 M & 5.3 M & 4.0 M \\
Edges, 2 segments of 9 residues & 5.8 M & 4.9 M & 5.2 M & 4.0 M \\
Neighborhoods of 3 and 4 segments & 2.5 M & 2.1 M & 2.3 M & all \\
\end{longtable}
\endgroup

\textbf{Benchmark-specific exclusions and additions.} Motif scaffolding
uses \texttt{cath\_s40:random} without the relatives of each case's
source protein (Appendix~\hyperref[app-scaffold-protocol]{G.3}); decoy
and mutant scoring excludes the scored protein's~relatives.

\subsubsection*{C.4 Models}\label{app-models}
\addcontentsline{toc}{subsubsection}{C.4 Models}

Tables~\hyperref[tbl-models]{A13} and \hyperref[tbl-models-past]{A14}
list the models that generate a backbone and those that act beyond the
backbone, respectively, together with their libraries, training sets and
main~results.

\Needspace{210pt}\begingroup\fontsize{7}{8.4}\selectfont\ttfamily\setlength{\tabcolsep}{3pt}\renewcommand{\arraystretch}{1.02}
\begin{longtable}[]{@{}
  >{\raggedright\arraybackslash}p{(\linewidth - 8\tabcolsep) * \real{0.1677}}
  >{\raggedright\arraybackslash}p{(\linewidth - 8\tabcolsep) * \real{0.2031}}
  >{\raggedright\arraybackslash}p{(\linewidth - 8\tabcolsep) * \real{0.2031}}
  >{\raggedright\arraybackslash}p{(\linewidth - 8\tabcolsep) * \real{0.2031}}
  >{\raggedright\arraybackslash}p{(\linewidth - 8\tabcolsep) * \real{0.2031}}@{}}
\caption{\tabletarget{tbl-models}The models that make a backbone.
Tokens: the set the windows, edges and neighborhoods are cut from; the
chain templates are chains of the same set. Network: the set a model's
trained network is trained on.}\tabularnewline
\toprule\noalign{}
\begin{minipage}[b]{\linewidth}\raggedright
{\tblheadfont Model}
\end{minipage} & \begin{minipage}[b]{\linewidth}\raggedright
{\tblheadfont Chain level, to the hand-over}
\end{minipage} & \begin{minipage}[b]{\linewidth}\raggedright
{\tblheadfont Tokens from}
\end{minipage} & \begin{minipage}[b]{\linewidth}\raggedright
{\tblheadfont Network trained on}
\end{minipage} & \begin{minipage}[b]{\linewidth}\raggedright
{\tblheadfont Main results on it}
\end{minipage} \\
\midrule\noalign{}
\endfirsthead
\toprule\noalign{}
\begin{minipage}[b]{\linewidth}\raggedright
{\tblheadfont Model}
\end{minipage} & \begin{minipage}[b]{\linewidth}\raggedright
{\tblheadfont Chain level, to the hand-over}
\end{minipage} & \begin{minipage}[b]{\linewidth}\raggedright
{\tblheadfont Tokens from}
\end{minipage} & \begin{minipage}[b]{\linewidth}\raggedright
{\tblheadfont Network trained on}
\end{minipage} & \begin{minipage}[b]{\linewidth}\raggedright
{\tblheadfont Main results on it}
\end{minipage} \\
\midrule\noalign{}
\endhead
\bottomrule\noalign{}
\endlastfoot
One-pass template-free & library fragments on the smoothest modes of
each \(L/2\) window & \texttt{cath\_s40:random} & none & Fig.
\hyperref[fig-compare]{3}; Table \hyperref[tbl-benchmark]{A17}; Fig.
\hyperref[fig-template-free-parts]{A22} \\
\tblrowrule Template-free with refinement & library fragments on the
smoothest modes of each \(L/2\) window; 3 rounds of refinement after the
run & \texttt{cath\_s40:random} & none & Fig. \hyperref[fig-compare]{3};
Table \hyperref[tbl-benchmark]{A17}; the comparison of Fig.
\hyperref[fig-sketch]{5}; the backbones of Fig.
\hyperref[fig-joint]{6}f \\
\tblrowrule Template-free with selection & library fragments on the
smoothest modes of each \(L/2\) window; selection in three stages &
\texttt{cath\_s40:random} & none & Fig. \hyperref[fig-compare]{3}; Table
\hyperref[tbl-benchmark]{A17}; the comparison of Fig.
\hyperref[fig-sketch]{5} and the backbones of Fig.
\hyperref[fig-joint]{6}f (both use the later version; Appendix
\hyperref[app-template-free]{C.2}) \\
\tblrowrule Chain template & one training chain at full strength,
\(s = 1\) & \texttt{cath\_s40:random} & none & Fig.
\hyperref[fig-compare]{3}; Table \hyperref[tbl-benchmark]{A17} \\
\tblrowrule Relaxed template & one training chain at \(s = 0.25\) &
\texttt{cath\_s40:random} & none & Fig. \hyperref[fig-compare]{3}; Table
\hyperref[tbl-benchmark]{A17}; the backbones of Fig.
\hyperref[fig-joint]{6}f \\
\tblrowrule Template mixture & a mixture of \(N_{\min} = 4\) training
chains & \texttt{cath\_s40:random} & none & Fig.
\hyperref[fig-compare]{3}; Table \hyperref[tbl-benchmark]{A17} \\
\tblrowrule Parametric chain & a network of 0.5 M parameters &
\texttt{cath\_s40:levels} (Fig. \hyperref[fig-compare]{3}; Table
\hyperref[tbl-benchmark]{A17}); \texttt{cath\_s40:random} (Figs.
\hyperref[fig-sketch]{5} and \hyperref[fig-joint]{6}f) &
\texttt{cath\_s40:levels}, 21,240 chains & Fig.
\hyperref[fig-compare]{3}; Table \hyperref[tbl-benchmark]{A17}; the
comparison of Fig. \hyperref[fig-sketch]{5}; the backbones of Fig.
\hyperref[fig-joint]{6}f \\
\tblrowrule Parametric chain with selection & the same network; retains
the lowest-energy half of 200 finished chains by
\(E_{\mathrm{sel}} - \tfrac{1}{2} E_{\mathrm{bb}}\) &
\texttt{cath\_s40:levels} & \texttt{cath\_s40:levels}, 21,240 chains &
Fig. \hyperref[fig-compare]{3}; Table \hyperref[tbl-benchmark]{A17};
Fig. \hyperref[fig-selection]{A23} \\
\tblrowrule Template-free with refinement (motif) & library fragments on
the smoothest modes of each \(L/2\) window; local tokens and \(L/2\)
windows reweighted by the motif; 1 chain & \texttt{cath\_s40:random}
without the case's relatives & none & Fig.
\hyperref[fig-motif-scaffolding]{4} \\
\tblrowrule Template-free with selection (motif) & the same with staged
selection in three stages (1 of 16 started chains) &
\texttt{cath\_s40:random} without the case's relatives & none & Fig.
\hyperref[fig-motif-scaffolding]{4} \\
\tblrowrule Relaxed template (motif) & chain templates weighted by the
motif's likelihood; no test-time selection & \texttt{cath\_s40:random}
without the case's relatives & none & Fig.
\hyperref[fig-motif-scaffolding]{4} \\
\tblrowrule Guided parametric chain (motif) & a network of 0.5 M
parameters, guided to the motif by the twisted diffusion sampler; 8
chains, 1 returned & \texttt{cath\_s40:random} without the case's
relatives & \texttt{cath\_s40:random} without every case's relatives,
25,030 chains & Fig. \hyperref[fig-motif-scaffolding]{4} \\
\tblrowrule Motif-trained parametric chain (motif) & a network of 0.7 M
parameters with the motif as an input; 1 chain &
\texttt{cath\_s40:random} without the case's relatives & the same
chains, a motif cut from each & Fig.
\hyperref[fig-motif-scaffolding]{4} \\
\tblrowrule Sketch-conditioned chain template & the sketch as the only
chain template; no test-time selection & \texttt{cath\_s40:random} &
none & Fig. \hyperref[fig-sketch]{5} \\
\end{longtable}
\endgroup

\textbf{Backbone-model notes.} Slots and benchmark settings are in
Tables~\hyperref[tbl-chain-slots]{A9} and
\hyperref[tbl-chain-settings]{A10}. The parametric-chain network trains
for 60,000 steps (53 min on one H100 GPU). In
Fig.~\hyperref[fig-joint]{6}f, the relaxed template holds its template's
strands and uses the log-SNR-4 selection of
Appendix~\hyperref[app-sampling-setup]{C.1}. For motif scaffolding
(Appendices~\hyperref[app-scaffold-algorithm]{G.2} and
\hyperref[app-scaffold-protocol]{G.3}), the relaxed template samples 1
chain per design (or 1 of 8 in
Fig.~\hyperref[fig-scaffold-every-case]{A33}), and on long-segment
motifs only the motif-trained parametric chain in
Fig.~\hyperref[fig-motif-scaffolding]{4}c runs with local-token
tolerance at 0.5 of the resolution floor. For topology sketches
(Appendix~\hyperref[app-sketches-chain-level]{H.1}),
Fig.~\hyperref[fig-sketch]{5} sketch samples---as well as the
library-scaling sweep of Fig.~\hyperref[fig-compare]{3}e, f
(Appendix~\hyperref[app-fragment-libraries]{E.3}) and the HTMLdiffusion
browser bundle (Appendix~\hyperref[app-browser]{F.4})---use the earlier
CATH parse lacking 33,452 residues (Appendix~\hyperref[app-data]{C.3};
sketches also use an earlier state of the chain-template method),
whereas the unconditional benchmark models beside them use the
current~version.

\Needspace{298pt}\begingroup\fontsize{7}{8.4}\selectfont\ttfamily\setlength{\tabcolsep}{3pt}\renewcommand{\arraystretch}{1.02}
\begin{longtable}[]{@{}
  >{\raggedright\arraybackslash}p{(\linewidth - 8\tabcolsep) * \real{0.1980}}
  >{\raggedright\arraybackslash}p{(\linewidth - 8\tabcolsep) * \real{0.2277}}
  >{\raggedright\arraybackslash}p{(\linewidth - 8\tabcolsep) * \real{0.2277}}
  >{\raggedright\arraybackslash}p{(\linewidth - 8\tabcolsep) * \real{0.2277}}
  >{\raggedright\arraybackslash}p{(\linewidth - 8\tabcolsep) * \real{0.0990}}@{}}
\caption{\tabletarget{tbl-models-past}The models that act past the
backbone, the two energies of Section \hyperref[sec-likelihood]{6} and
the trained window network.}\tabularnewline
\toprule\noalign{}
\begin{minipage}[b]{\linewidth}\raggedright
{\tblheadfont Model}
\end{minipage} & \begin{minipage}[b]{\linewidth}\raggedright
{\tblheadfont What it is}
\end{minipage} & \begin{minipage}[b]{\linewidth}\raggedright
{\tblheadfont Library}
\end{minipage} & \begin{minipage}[b]{\linewidth}\raggedright
{\tblheadfont Fitted or trained}
\end{minipage} & \begin{minipage}[b]{\linewidth}\raggedright
{\tblheadfont Main results on it}
\end{minipage} \\
\midrule\noalign{}
\endfirsthead
\toprule\noalign{}
\begin{minipage}[b]{\linewidth}\raggedright
{\tblheadfont Model}
\end{minipage} & \begin{minipage}[b]{\linewidth}\raggedright
{\tblheadfont What it is}
\end{minipage} & \begin{minipage}[b]{\linewidth}\raggedright
{\tblheadfont Library}
\end{minipage} & \begin{minipage}[b]{\linewidth}\raggedright
{\tblheadfont Fitted or trained}
\end{minipage} & \begin{minipage}[b]{\linewidth}\raggedright
{\tblheadfont Main results on it}
\end{minipage} \\
\midrule\noalign{}
\endhead
\bottomrule\noalign{}
\endlastfoot
Factorized approach & on a finished backbone, a sequence by simulated
annealing on the energy of single-residue and pair counts, and side
chains from library residues & the result's own:
\texttt{pdb\_mpnn:proteinmpnn} (Fig. \hyperref[fig-joint]{6}d),
\texttt{pdb\_mpnn:ligandmpnn} (Fig. \hyperref[fig-joint]{6}e),
\texttt{cath\_s40:random} (Fig. \hyperref[fig-joint]{6}b, c, f; Table
\hyperref[tbl-benchmark]{A17}) & nothing & Fig.
\hyperref[fig-joint]{6}b-f; Table \hyperref[tbl-benchmark]{A17} \\
\tblrowrule All-atom (template-free with refinement) & every atom from
noise: 14 atom positions per residue under isotropic noise, 3 bare-CA
single-chain refinement rounds then one joint all-atom pass; every chain
returned & \texttt{cath\_s40:random} & nothing & Fig.
\hyperref[fig-joint]{6}f \\
\tblrowrule All-atom (template-free with selection) & the same all-atom
head on template-free with selection under isotropic noise: bare-CA
first pass and staged selection before energy onset, followed by the
final joint all-atom pass & \texttt{cath\_s40:random} & nothing & Fig.
\hyperref[fig-joint]{6}f \\
\tblrowrule All-atom (relaxed template) & every atom from noise: 14 atom
positions per residue under isotropic noise, the other atoms behind the
CA atoms by a lag; 2 chains started per returned chain &
\texttt{cath\_s40:random} & nothing & Fig. \hyperref[fig-joint]{6}f \\
\tblrowrule All-atom (parametric chain) & the same, with the
parametric-chain network trained again under isotropic noise; every
chain returned & \texttt{cath\_s40:random} & the network:
\texttt{cath\_s40:levels} & Fig. \hyperref[fig-joint]{6}f \\
\tblrowrule Sequence energy (\(E_{\mathrm{seq}}\)) & the two count terms
of the factorized energy, with no side chain placed &
\texttt{cath\_s40:random} without the scored protein's relatives &
nothing on the two benchmarks & Fig. \hyperref[fig-decoys-mutants]{7} \\
\tblrowrule Backbone energy (\(E_{\mathrm{bb}}\)) & the library evidence
of 8 kinds of token & \texttt{cath\_s40:random} without the scored
protein's relatives & 8 weights, on the decoys of 66 validation proteins
& Fig. \hyperref[fig-decoys-mutants]{7}b \\
\tblrowrule Trained window network & a residual network per window
length & none & the fragments of the window library of
\texttt{cath\_s40:levels} & Fig. \hyperref[fig-window-net]{A7}; Table
\hyperref[tbl-window-net]{A4} \\
\end{longtable}
\endgroup

\textbf{Joint, energy and diagnostic notes.} The factorized approach
(Appendices~\hyperref[app-joint-energy]{I.1},
\hyperref[app-joint-sampling]{I.2} and
\hyperref[app-joint-protocol]{I.4};
Table~\hyperref[tbl-factorized-settings]{A26}) uses all
\texttt{cath\_s40:random} training domains in
Table~\hyperref[tbl-benchmark]{A17}. The all-atom head is described in
Appendix~\hyperref[app-joint-all-atom]{I.3}. For
Section~\hyperref[sec-likelihood]{6}
(Appendices~\hyperref[app-likelihood]{J.1} and
\hyperref[app-decoys-mutants]{J.2}), \(E_{\mathrm{seq}}\) fixes the
factorized count weights, and \(E_{\mathrm{bb}}\) fits 8 token weights
on 66 validation decoy proteins, excluding \(\ge 40\%\)
sequence-identity relatives. Post-sampling selection
(Fig.~\hyperref[fig-selection]{A23};
Appendix~\hyperref[app-template-free]{C.2}) instead sums unweighted
evidence over 5 kinds of token from each model's full training split
(\texttt{cath\_s40:levels} for the parametric chain,
\texttt{cath\_s40:random} for template-free with selection). The trained
window network (Appendix~\hyperref[app-window-net]{B.2}) trains one
14-million-parameter residual network per window length (9, 19 and 39
residues) for posterior comparison only and enters no~sampler.

\textbf{Other methods.} ESMFold {[}\hyperref[ref-14]{14}{]} refolds
every design, while sequence design uses ProteinMPNN
{[}\hyperref[ref-7]{7}{]} or Chroma Design {[}\hyperref[ref-3]{3}{]}
(Table~\hyperref[tbl-metrics]{A16}).
Table~\hyperref[tbl-other-methods]{A15} lists the methods' repositories,
checkpoints and settings alongside Foldseek and~TM-align.

\Needspace{208pt}\begingroup\fontsize{7}{8.4}\selectfont\ttfamily\setlength{\tabcolsep}{3pt}\renewcommand{\arraystretch}{1.02}
\begin{longtable}[]{@{}
  >{\raggedright\arraybackslash}p{(\linewidth - 6\tabcolsep) * \real{0.2021}}
  >{\raggedright\arraybackslash}p{(\linewidth - 6\tabcolsep) * \real{0.2593}}
  >{\raggedright\arraybackslash}p{(\linewidth - 6\tabcolsep) * \real{0.2593}}
  >{\raggedright\arraybackslash}p{(\linewidth - 6\tabcolsep) * \real{0.2593}}@{}}
\caption{\tabletarget{tbl-other-methods}Other methods and tools run in
this paper. Used for: the figures, tables or appendices that use each
row. Code and weights: the repository and commit, or package or release
version, followed by the checkpoint or model name; tools without weights
list the code alone. Settings: the settings that decide the result.
Where a cell ends with the repository's or package's defaults, the named
values are those defaults.}\tabularnewline
\toprule\noalign{}
\begin{minipage}[b]{\linewidth}\raggedright
{\tblheadfont Method}
\end{minipage} & \begin{minipage}[b]{\linewidth}\raggedright
{\tblheadfont Used for}
\end{minipage} & \begin{minipage}[b]{\linewidth}\raggedright
{\tblheadfont Code and weights}
\end{minipage} & \begin{minipage}[b]{\linewidth}\raggedright
{\tblheadfont Settings}
\end{minipage} \\
\midrule\noalign{}
\endfirsthead
\toprule\noalign{}
\begin{minipage}[b]{\linewidth}\raggedright
{\tblheadfont Method}
\end{minipage} & \begin{minipage}[b]{\linewidth}\raggedright
{\tblheadfont Used for}
\end{minipage} & \begin{minipage}[b]{\linewidth}\raggedright
{\tblheadfont Code and weights}
\end{minipage} & \begin{minipage}[b]{\linewidth}\raggedright
{\tblheadfont Settings}
\end{minipage} \\
\midrule\noalign{}
\endhead
\bottomrule\noalign{}
\endlastfoot
ESMFold {[}\hyperref[ref-14]{14}{]} & every refold &
\texttt{transformers} 4.24.0; \texttt{facebook/esmfold\_v1} & single
sequence; language model in half precision; trunk chunk size 64 \\
\tblrowrule ProteinMPNN {[}\hyperref[ref-7]{7}{]}, CA-only weights &
Figs. \hyperref[fig-compare]{3}, \hyperref[fig-selection]{A23},
\hyperref[fig-motif-scaffolding]{4}, \hyperref[fig-sketch]{5} and
\hyperref[fig-joint]{6}f; Tables \hyperref[tbl-benchmark]{A17} and
\hyperref[tbl-ablation]{A21} & GitHub dauparas/ProteinMPNN at 8907e66;
\texttt{ca\_model\_weights/v\_48\_020.pt} & temperature 0.1; X never
sampled; sequences per backbone in Table \hyperref[tbl-metrics]{A16} \\
\tblrowrule ProteinMPNN, full-backbone weights & Fig.
\hyperref[fig-joint]{6}d; designability from the full backbone (Appendix
\hyperref[app-metrics]{C.5}; Table
\hyperref[tbl-scaffold-designers]{A23}) & GitHub dauparas/ProteinMPNN at
8907e66; \texttt{vanilla\_model\_weights/v\_48\_020.pt} & as the CA-only
weights \\
\tblrowrule ProteinMPNN as a score & Fig.
\hyperref[fig-decoys-mutants]{7} & GitHub dauparas/ProteinMPNN at
8907e66; \texttt{vanilla\_model\_weights/v\_48\_020.pt} & mean
log-probability of the sequence over 16 random decoding orders; backbone
noise 0 \\
\tblrowrule ESM-IF1 {[}\hyperref[ref-8]{8}{]} & Fig.
\hyperref[fig-decoys-mutants]{7} & \texttt{fair-esm} 2.0.0;
\texttt{esm\_if1\_gvp4\_t16\_142M\_UR50} & mean log-likelihood of the
sequence, decoded from the N to the C terminus \\
\tblrowrule Chroma Design {[}\hyperref[ref-3]{3}{]} & Fig.
\hyperref[fig-sketch-tm]{A38} & \texttt{generate-chroma} 1.0.0;
\texttt{chroma\_design\_v1.0.pt} & Potts sampling, 500 sweeps at
temperature 0.01; robust design at \(t = 0.5\); low-complexity penalty;
no Cys \\
\tblrowrule RFdiffusion {[}\hyperref[ref-4]{4}{]} & Figs.
\hyperref[fig-compare]{3}, \hyperref[fig-motif-scaffolding]{4} and
\hyperref[fig-speed]{A28}; Tables \hyperref[tbl-benchmark]{A17} and
\hyperref[tbl-speed]{A22} & GitHub RosettaCommons/RFdiffusion at
86507b6; \texttt{Base\_ckpt.pt} & 50 steps; noise scale 1; the
repository's defaults \\
\tblrowrule FrameFlow {[}\hyperref[ref-5]{5}{]} & Figs.
\hyperref[fig-compare]{3} and \hyperref[fig-speed]{A28}; Tables
\hyperref[tbl-benchmark]{A17} and \hyperref[tbl-speed]{A22} & GitHub
microsoft/protein-frame-flow at f50d8db;
\texttt{weights/pdb/published.ckpt}, doi:10.5281/zenodo.12776473 & 100
steps; the repository's defaults \\
\tblrowrule Chroma {[}\hyperref[ref-3]{3}{]} & Fig.
\hyperref[fig-motif-scaffolding]{4} & \texttt{generate-chroma} 1.0.0;
\texttt{chroma\_backbone\_v1.0.pt} & 500 steps of the reverse SDE at
inverse temperature 10; in Fig. \hyperref[fig-motif-scaffolding]{4} with
its substructure conditioner; the package's defaults \\
\tblrowrule FrameDiff with the twisted diffusion sampler
{[}\hyperref[ref-64]{64}, \hyperref[ref-66]{66}{]} & Fig.
\hyperref[fig-motif-scaffolding]{4} & GitHub
blt2114/twisted\_diffusion\_sampler at 5b6af53, \texttt{protein\_exp/};
\texttt{weights/paper\_weights.pth} & 200 steps; 8 particles, resampled
below an effective sample size of 0.5 of them; twist scale 2; noise
scale 0.5; 100 rotations; at most 1,000 placements; the repository's
defaults \\
\tblrowrule LigandMPNN {[}\hyperref[ref-75]{75}{]} & Fig.
\hyperref[fig-joint]{6}e & GitHub dauparas/LigandMPNN at 26ec57a;
\texttt{ligandmpnn\_sc\_v\_32\_002\_16.pt} & side chains on the native
sequence, every residue repacked; 1 pack; 3 denoising steps; 16
samples \\
\tblrowrule Foldseek {[}\hyperref[ref-145]{145}{]}, search of the PDB &
Fig. \hyperref[fig-compare]{3}; Table \hyperref[tbl-benchmark]{A17} &
release 9-427df8a &
\texttt{easy-search\ -\/-alignment-type\ 1\ -\/-exhaustive-search\ -\/-tmscore-threshold\ 0.0\ -\/-max-seqs\ 10000000000}
on Foldseek's PDB database of 2025-01-01, 324,204 chains; TM-align on
the 10 best targets for max TM; no prefilter at \(L = 50\) \\
\tblrowrule Foldseek, clusters of an unconditional set & Table
\hyperref[tbl-benchmark]{A17} & release 8-ef4e960 &
\texttt{easy-cluster\ -\/-alignment-type\ 1\ -\/-cov-mode\ 0\ -\/-min-seq-id\ 0\ -\/-tmscore-threshold\ 0.5};
median over 21 orders of the files \\
\tblrowrule Foldseek, distinct successes of a case & Fig.
\hyperref[fig-motif-scaffolding]{4} & release 8-ef4e960 &
\texttt{easy-cluster\ -\/-alignment-type\ 1\ -\/-tmscore-threshold\ 0.6\ -\/-alignment-mode\ 2\ -v\ 0},
the call of MotifBench's code at ddb5f05 \\
\tblrowrule TM-align {[}\hyperref[ref-62]{62}{]} & max TM and pairwise
TM-scores (Appendix \hyperref[app-metrics]{C.5}) & \texttt{tmtools}
0.3.0 & max TM normalized by the design; a pair's TM-score is the mean
over both normalizations \\
\end{longtable}
\endgroup

\subsubsection*{C.5 Metrics}\label{app-metrics}
\addcontentsline{toc}{subsubsection}{C.5 Metrics}

We evaluate designs on three properties---designability, novelty and
diversity---defined below; per-benchmark settings appear
in~Table~\hyperref[tbl-metrics]{A16}.

\textbf{Designability.} A backbone is designable when a sequence from
ProteinMPNN {[}\hyperref[ref-7]{7}{]} refolds alone under ESMFold
{[}\hyperref[ref-14]{14}{]} within 2 Å CA RMSD (scRMSD) after CA
superposition (N, C and O are always excluded from this RMSD, whichever
weights designed the sequence). Because \OracleDiff{} generates CA
traces, we default to ProteinMPNN's CA-only weights, as in Proteina
{[}\hyperref[ref-61]{61}{]} and MotifBench {[}\hyperref[ref-65]{65}{]};
where full-backbone weights are also reported, N, C and O are
reconstructed deterministically from CA
(Fig.~\hyperref[fig-rebuild]{A16}) or taken directly from all-atom
outputs (Tables~\hyperref[tbl-joint-values-designs]{A29},
\hyperref[tbl-sketch-random]{A24}, \hyperref[tbl-sketch-hand]{A25} and
\hyperref[tbl-scaffold-designers]{A23}). Sketches and joint models use
best of 1 to keep evaluation cheap (Figs.~\hyperref[fig-sketch]{5} and
\hyperref[fig-joint]{6}; Table~\hyperref[tbl-metrics]{A16}).
Co-designability applies the same 2 Å CA test to a design's own sequence
(plus \textless{} 2 Å all-heavy-atom RMSD in the same CA superposition
for all-atom models), whereas motif-scaffolding follows MotifBench's
evaluation code, requiring mean CA distance \textless{} 2 Å after
superposition and \textless{} 1 Å backbone (N, CA, C, O) RMSD on the
superposed motif~(Appendix~\hyperref[app-scaffold-protocol]{G.3}).

\textbf{Novelty.} A design's max TM is its highest TM-score (TM-align;
{[}\hyperref[ref-62]{62}{]}), normalized by design length, against all
chains used to build or train the method (exhaustive over
Table~\hyperref[tbl-metrics]{A16}'s reference set unless noted as
approximate). A design is new when its max TM is below 0.6. A design is
a copy when its max TM is above 0.9. Evaluated on designable chains,
novelty is reported as the share of designable and new chains or as mean
max TM; figures label max TM ``novelty'' and mean pairwise TM-score
``diversity'' (lower is better for both). New topology is defined
separately with the
sketches~(Appendix~\hyperref[app-sketches-single-sheet]{H.2}).

\textbf{Diversity.} Diversity is the mean pairwise TM-score (TM-align;
lower is more diverse) over designable chains for a given method and
length {[}\hyperref[ref-95]{95}{]}, which depends on neither sample
order nor set size. Motif scaffolding instead follows MotifBench and
counts distinct successes via Foldseek clustering with TM-align at 0.6
TM-score {[}\hyperref[ref-65]{65}, \hyperref[ref-145]{145},
\hyperref[ref-146]{146}{]}, which depends on both order and set~size.

\begingroup\fontsize{7}{8.4}\selectfont\ttfamily\setlength{\tabcolsep}{3pt}\renewcommand{\arraystretch}{1.02}\wholetable
\begin{longtable}[]{@{}
  >{\raggedright\arraybackslash}p{(\linewidth - 6\tabcolsep) * \real{0.1435}}
  >{\raggedright\arraybackslash}p{(\linewidth - 6\tabcolsep) * \real{0.2788}}
  >{\raggedright\arraybackslash}p{(\linewidth - 6\tabcolsep) * \real{0.2788}}
  >{\raggedright\arraybackslash}p{(\linewidth - 6\tabcolsep) * \real{0.2788}}@{}}
\caption{\tabletarget{tbl-metrics}What differs between the results in
how the three properties are evaluated. A result that departs from its
row says so where it is reported.}\tabularnewline
\toprule\noalign{}
\begin{minipage}[b]{\linewidth}\raggedright
{\tblheadfont Result}
\end{minipage} & \begin{minipage}[b]{\linewidth}\raggedright
{\tblheadfont Sequences designed}
\end{minipage} & \begin{minipage}[b]{\linewidth}\raggedright
{\tblheadfont Max TM against training chains of}
\end{minipage} & \begin{minipage}[b]{\linewidth}\raggedright
{\tblheadfont Diversity}
\end{minipage} \\
\midrule\noalign{}
\endfirsthead
\toprule\noalign{}
\begin{minipage}[b]{\linewidth}\raggedright
{\tblheadfont Result}
\end{minipage} & \begin{minipage}[b]{\linewidth}\raggedright
{\tblheadfont Sequences designed}
\end{minipage} & \begin{minipage}[b]{\linewidth}\raggedright
{\tblheadfont Max TM against training chains of}
\end{minipage} & \begin{minipage}[b]{\linewidth}\raggedright
{\tblheadfont Diversity}
\end{minipage} \\
\midrule\noalign{}
\endhead
\bottomrule\noalign{}
\endlastfoot
Chain models (Fig. \hyperref[fig-compare]{3}) & ProteinMPNN, CA-only
weights; best of 8 & PDB for all models; training chains of every length
for \OracleDiff{} & Not shown in the figure; clusters and pairwise
TM-score in Table \hyperref[tbl-benchmark]{A17} \\
\tblrowrule Sketches (Fig. \hyperref[fig-sketch]{5}) & ProteinMPNN,
CA-only weights; best of 1 & every length & mean pairwise TM-score among
the designable chains of a method, over the lengths of one range (Fig.
\hyperref[fig-sketch-cutoffs]{A37}c; Table
\hyperref[tbl-sketch-random]{A24}) \\
\tblrowrule Libraries (Fig. \hyperref[fig-compare]{3}e, f) &
ProteinMPNN, CA-only weights; best of 8 & every length (all 31,004
\texttt{cath\_s40:random} training domains) & not shown in the figure
(Foldseek distinct folds in Appendix
\hyperref[app-fragment-libraries]{E.3}) \\
\tblrowrule Motif scaffolding (Fig. \hyperref[fig-motif-scaffolding]{4})
& ProteinMPNN, CA-only weights for every method; best of 8, by the
benchmark's tests (Appendix \hyperref[app-scaffold-protocol]{G.3}) &
every length & distinct successes within a case \\
\tblrowrule Whole designs (Fig. \hyperref[fig-joint]{6}f) & one
sequence: ProteinMPNN's (CA-only weights) for a designable backbone, the
design's own for a co-designable design & every length & mean pairwise
TM-score among the co-designable designs of a row at one length (Table
\hyperref[tbl-joint-values-designs]{A29}; Appendix
\hyperref[app-joint-protocol]{I.4}) \\
\tblrowrule Beside published models (Table
\hyperref[tbl-benchmark]{A17}) & ProteinMPNN, CA-only weights
{[}\hyperref[ref-7]{7}{]}; best of 8, with best of 1 next to it &
against the PDB: mean highest Foldseek \texttt{alntmscore} (TM-score
normalized by alignment length, rather than design-length TM-align used
in other rows) & clusters per designable chain (Foldseek's clustering at
a TM-score of 0.5) and mean pairwise TM-score among the designable
chains \\
\tblrowrule Component ablations (Table \hyperref[tbl-ablation]{A21}) &
ProteinMPNN, CA-only weights; best of 8, with best of 1 next to it & not
evaluated & not evaluated \\
\end{longtable}
\endgroup

\subsection*{D. Agent-driven algorithm
search}\label{app-agent-hillclimb}
\addcontentsline{toc}{subsection}{D. Agent-driven algorithm search}

Coding agents working across researchers and machines searched over
implementations in a multi-objective hillclimb, with designability and
novelty as primary metrics and efficiency, diversity, and helix bias
among the secondary metrics. The search yielded better implementations
and new insights into the
problem~(Fig.~\hyperref[fig-process]{A21}\begin{paperfigure}[fig-process]{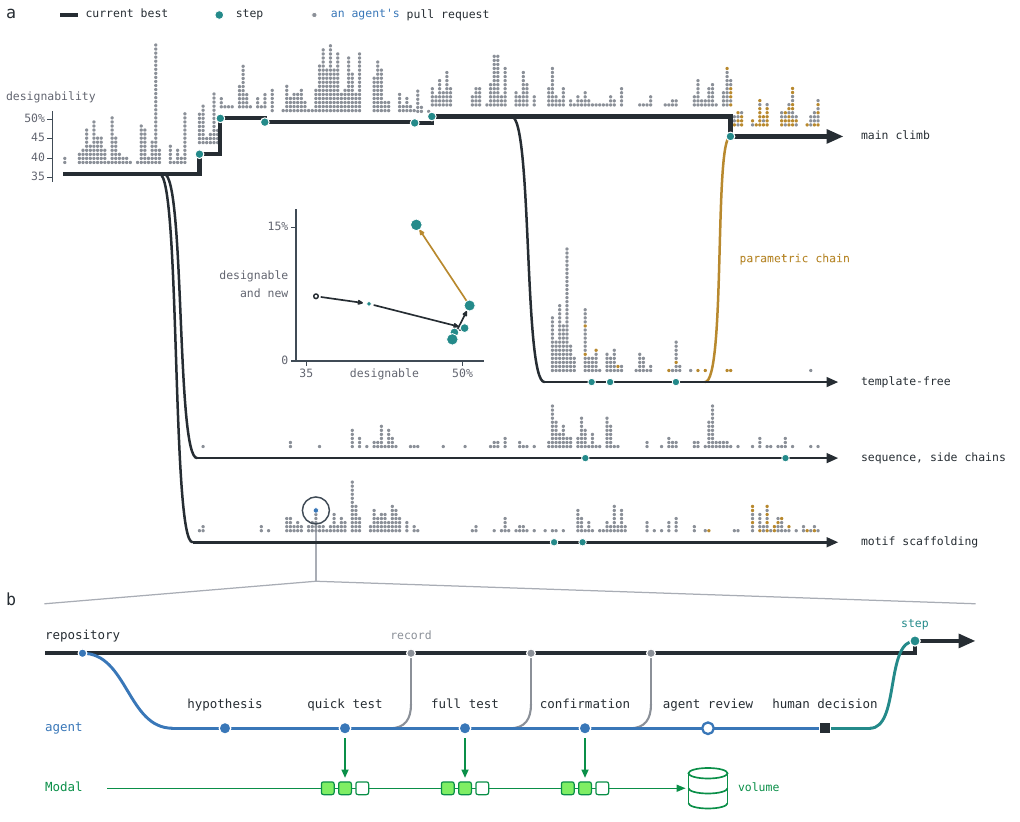}\textbf{Fig.
A21. Algorithm development and idea review.} \textbf{a,} Every pull
request in the repository. The thick line traces the designability of
the current best algorithm along the main climb. Side climbs branch off
as objectives or constraints are altered to enable new applications or
gain new insights. Teal dots mark updates to the algorithm, with dot
size indicating sampling speed. The inset traces the main climb in the
space of designability and novelty. \textbf{b,} The life cycle of a
single idea. A coding agent, with access to the full history of the
repository, formulates a hypothesis, evaluates it on 2 seeds and then 4,
and confirms the results on 4 held-out seeds. A second agent reviews the
results at each stage. A researcher makes the final decision on whether
to update the algorithm. Experimental jobs run in Modal containers, with
all run artifacts persisted on Modal~volumes.\end{paperfigure}).

Agents independently launched CPU jobs for sampling and novelty search
and GPU jobs for sequence design, refolding and training. Compute
resources scaled on demand, enabling highly parallel experimentation.
Experimental results and references to larger artifacts were recorded in
a shared GitHub repository. A parallel workflow combining researchers
and coding agents around tracked ideas and a shared electronic lab
notebook has also been applied to iterative experimental protein
design~{[}\hyperref[ref-123]{123}{]}.

\subsection*{E. Backbone results}\label{app-backbone-results}
\addcontentsline{toc}{subsection}{E. Backbone results}

\subsubsection*{E.1 Chain models and comparison with trained
models}\label{app-trained-models}
\addcontentsline{toc}{subsubsection}{E.1 Chain models and comparison
with trained models}

\textbf{Comparison with published backbone models.}
Table~\hyperref[tbl-benchmark]{A17} sets OracleDiff's chain models
beside the backbone models that Geffner et
al.~{[}\hyperref[ref-61]{61}{]} ran under one protocol, including ESM3
{[}\hyperref[ref-147]{147}{]}, Proteus {[}\hyperref[ref-148]{148}{]} and
Genie2 {[}\hyperref[ref-96]{96}{]}, with our own measurement at the
protocol's full size. We compare novelty against the PDB among the rows
measured here, using our runs of FrameFlow and RFdiffusion. For the
``our run'' rows, we sample FrameFlow and RFdiffusion from their public
code and weights at each repository's default settings, including noise
scale 1 for RFdiffusion~(Table~\hyperref[tbl-other-methods]{A15}).

\begingroup\fontsize{7}{8.4}\selectfont\ttfamily\setlength{\tabcolsep}{3pt}\renewcommand{\arraystretch}{1.14}\wholetable
\begin{longtable}[]{@{}
  >{\raggedright\arraybackslash}p{(\linewidth - 10\tabcolsep) * \real{0.5065}}
  >{\raggedright\arraybackslash}p{(\linewidth - 10\tabcolsep) * \real{0.1211}}
  >{\raggedright\arraybackslash}p{(\linewidth - 10\tabcolsep) * \real{0.0551}}
  >{\raggedright\arraybackslash}p{(\linewidth - 10\tabcolsep) * \real{0.1101}}
  >{\raggedright\arraybackslash}p{(\linewidth - 10\tabcolsep) * \real{0.0991}}
  >{\raggedright\arraybackslash}p{(\linewidth - 10\tabcolsep) * \real{0.0881}}@{}}
\caption{\tabletarget{tbl-benchmark}\OracleDiff{} chain models beside
published backbone models. Upper rows: models as published in Geffner et
al.~{[}\hyperref[ref-61]{61}{]} (500 chains each, 100 at
\(L = 50, 100, 150, 200\) and \(250\)). Lower rows: measured here under
the same protocol at the same size (500 generated chains each; 478
native CATH S40 domains---100 at \(L = 50\)-\(200\) and 78 at
\(L = 250\)---center-trimmed from \(L\) to \(L + 8\), or \(L + 24\)
above 128). Designable: fraction refolding within 2 Å by ESMFold
{[}\hyperref[ref-14]{14}{]} for any of 8 CA-only ProteinMPNN sequences
{[}\hyperref[ref-7]{7}{]} (best of 8) or the first sequence (best of 1);
factorized-design rows reuse the same backbones with 1 sequence from
Section \hyperref[sec-joint]{5} (best of 8 empty). Clusters: Foldseek
clusters of designable chains at TM-score 0.5
{[}\hyperref[ref-145]{145}{]} divided by designable count, with cluster
count in parentheses (median over 21 file orders for lower rows; compare
rows of similar count). Pairwise TM-score: mean over designable chains.
Novelty against the PDB: mean highest Foldseek
\protect\texttt{alntmscore} (TM-score normalized by alignment length,
running \textasciitilde0.15 higher than design-length TM-align in Tables
\hyperref[tbl-compare-chains]{A19} and
\hyperref[tbl-length-trends]{A20}) using the command of Geffner et
al.~{[}\hyperref[ref-61]{61}{]} over designable chains with a search hit
(omitting \(L = 50\) designable chains with no hit: 37 RFdiffusion, 12
chain template, 2 relaxed template, 15 template mixture, 12 parametric
chain, 1 parametric chain with selection, 1 template-free with
refinement; with factorized design: 6 chain template, 6 template
mixture, 5 parametric chain; empty for native CATH domains). ↑, higher
is better; ↓, lower is better. ‡, published PDB novelty, 0.07 to 0.08
lower than the same search on our FrameFlow and RFdiffusion runs and
thus not on the same scale as lower rows.}\tabularnewline
\toprule\noalign{}
\begin{minipage}[b]{\linewidth}\raggedright
{\tblheadfont Model}
\end{minipage} & \begin{minipage}[b]{\linewidth}\raggedright
{\tblheadfont Designable, best of 8 (\%) ↑}
\end{minipage} & \begin{minipage}[b]{\linewidth}\raggedright
{\tblheadfont Best of 1 (\%) ↑}
\end{minipage} & \begin{minipage}[b]{\linewidth}\raggedright
{\tblheadfont Clusters per designable chain (clusters) ↑}
\end{minipage} & \begin{minipage}[b]{\linewidth}\raggedright
{\tblheadfont Pairwise TM-score ↓}
\end{minipage} & \begin{minipage}[b]{\linewidth}\raggedright
{\tblheadfont Novelty against the PDB ↓}
\end{minipage} \\
\midrule\noalign{}
\endfirsthead
\toprule\noalign{}
\begin{minipage}[b]{\linewidth}\raggedright
{\tblheadfont Model}
\end{minipage} & \begin{minipage}[b]{\linewidth}\raggedright
{\tblheadfont Designable, best of 8 (\%) ↑}
\end{minipage} & \begin{minipage}[b]{\linewidth}\raggedright
{\tblheadfont Best of 1 (\%) ↑}
\end{minipage} & \begin{minipage}[b]{\linewidth}\raggedright
{\tblheadfont Clusters per designable chain (clusters) ↑}
\end{minipage} & \begin{minipage}[b]{\linewidth}\raggedright
{\tblheadfont Pairwise TM-score ↓}
\end{minipage} & \begin{minipage}[b]{\linewidth}\raggedright
{\tblheadfont Novelty against the PDB ↓}
\end{minipage} \\
\midrule\noalign{}
\endhead
\bottomrule\noalign{}
\endlastfoot
\multicolumn{6}{@{}>{\columncolor{paperband}\raggedright\arraybackslash}p{\linewidth}@{}}{%
\rule{0pt}{7.6pt}\rule[-3.2pt]{0pt}{0pt}\hspace{3pt}{\tblgroupfont As published
{[}\hyperref[ref-61]{61}{]}}} \\
\tblaftergroup FrameDiff {[}\hyperref[ref-66]{66}{]} & 65.4 & & 0.39
(126) & 0.40 & 0.73‡ \\
FoldFlow (base) {[}\hyperref[ref-95]{95}{]} & 96.6 & & 0.20 (98) & 0.45
& 0.75‡ \\
FoldFlow (stochastic) {[}\hyperref[ref-95]{95}{]} & 97.0 & & 0.25 (121)
& 0.44 & 0.74‡ \\
FoldFlow (OT) {[}\hyperref[ref-95]{95}{]} & 97.2 & & 0.37 (178) & 0.41 &
0.71‡ \\
FrameFlow {[}\hyperref[ref-5]{5}{]} & 88.6 & & 0.53 (236) & 0.36 &
0.69‡ \\
ESM3 {[}\hyperref[ref-147]{147}{]} & 22.0 & & 0.58 (64) & 0.42 &
0.85‡ \\
Chroma {[}\hyperref[ref-3]{3}{]} & 74.8 & & 0.51 (190) & 0.38 & 0.69‡ \\
RFdiffusion {[}\hyperref[ref-4]{4}{]} & 94.4 & & 0.46 (217) & 0.42 &
0.71‡ \\
Proteus {[}\hyperref[ref-148]{148}{]} & 94.2 & & 0.22 (103) & 0.45 &
0.74‡ \\
Genie2 {[}\hyperref[ref-96]{96}{]} & 95.2 & & 0.59 (281) & 0.38 &
0.63‡ \\
Proteina, \(\mathcal{M}_{\mathrm{FS}}\), \(\gamma = 0.45\)
{[}\hyperref[ref-61]{61}{]} & 96.4 & & 0.63 (305) & 0.36 & 0.69‡ \\
\tblgroupgap\multicolumn{6}{@{}>{\columncolor{paperband}\raggedright\arraybackslash}p{\linewidth}@{}}{%
\rule{0pt}{7.6pt}\rule[-3.2pt]{0pt}{0pt}\hspace{3pt}{\tblgroupfont Measured here}} \\
\tblaftergroup FrameFlow, our run & 90.2 & 62.2 & 0.55 (250) & 0.35 &
0.76 \\
RFdiffusion, our run & 94.0 & 74.6 & 0.39 (181) & 0.42 & 0.79 \\
\OracleDiff{} (template-free) & 47.0 & 23.8 & 0.77 (180) & 0.35 &
0.75 \\
\OracleDiff{} (template-free + refinement) & 77.8 & 47.0 & 0.63 (246) &
0.36 & 0.76 \\
\OracleDiff{} (template-free + selection) & 89.0 & 62.0 & 0.45 (199) &
0.38 & 0.77 \\
\OracleDiff{} (chain template) & 86.0 & 65.4 & 0.37 (157) & 0.39 &
0.80 \\
\OracleDiff{} (relaxed template) & 90.0 & 65.4 & 0.39 (177) & 0.40 &
0.78 \\
\OracleDiff{} (template mixture) & 92.4 & 72.0 & 0.31 (142) & 0.38 &
0.81 \\
\OracleDiff{} (parametric chain) & 90.2 & 68.6 & 0.33 (148) & 0.38 &
0.79 \\
\OracleDiff{} (parametric chain + selection) & 93.4 & 74.8 & 0.31 (143)
& 0.39 & 0.79 \\
Native CATH domains & 71.5 & 55.0 & 0.58 (199) & 0.31 & \\
\OracleDiff{} (template-free + refinement, factorized design) & & 21.2 &
0.65 (69) & 0.38 & 0.79 \\
\OracleDiff{} (template-free + selection, factorized design) & & 35.6 &
0.56 (100) & 0.38 & 0.78 \\
\OracleDiff{} (chain template, factorized design) & & 38.4 & 0.36 (70) &
0.41 & 0.82 \\
\OracleDiff{} (relaxed template, factorized design) & & 39.0 & 0.43 (83)
& 0.40 & 0.81 \\
\OracleDiff{} (template mixture, factorized design) & & 52.6 & 0.26 (69)
& 0.40 & 0.83 \\
\OracleDiff{} (parametric chain, factorized design) & & 44.4 & 0.29 (65)
& 0.40 & 0.82 \\
\end{longtable}
\endgroup

\textbf{Per-length shares and training-set novelty.}
Table~\hyperref[tbl-compare-lengths]{A18} gives the PDB shares by length
shown as bars in Fig.~\hyperref[fig-compare]{3}b for OracleDiff's eight
benchmark columns (Table~\hyperref[tbl-models]{A13}); the rings show the
training-set shares. Over the five lengths,
Table~\hyperref[tbl-compare-chains]{A19} gives the shares of designable
and new chains, the mean max TM to the PDB over all chains in
Fig.~\hyperref[fig-compare]{3}d, and the mean max TM to the training
set. OracleDiff's models have at least as high shares of designable and
new chains against their training sets as against the PDB over the five
lengths. The PDB is the shared reference for comparisons with FrameFlow
and RFdiffusion, whose training-set values are not~measured.

\begingroup\fontsize{7}{8.4}\selectfont\ttfamily\setlength{\tabcolsep}{3pt}\renewcommand{\arraystretch}{1.02}\wholetable
\begin{longtable}[]{@{}
  >{\raggedright\arraybackslash}p{(\linewidth - 12\tabcolsep) * \real{0.2690}}
  >{\raggedright\arraybackslash}p{(\linewidth - 12\tabcolsep) * \real{0.2210}}
  >{\raggedright\arraybackslash}p{(\linewidth - 12\tabcolsep) * \real{0.0961}}
  >{\raggedright\arraybackslash}p{(\linewidth - 12\tabcolsep) * \real{0.0961}}
  >{\raggedright\arraybackslash}p{(\linewidth - 12\tabcolsep) * \real{0.0961}}
  >{\raggedright\arraybackslash}p{(\linewidth - 12\tabcolsep) * \real{0.1057}}
  >{\raggedright\arraybackslash}p{(\linewidth - 12\tabcolsep) * \real{0.0961}}@{}}
\caption{\tabletarget{tbl-compare-lengths}Shares of designable chains
and chains both designable and new against the PDB by length, with
shares shown as bars in Fig. \hyperref[fig-compare]{3}b and one row for
each share per model. Values are shares of 100 chains per model and
length ± standard error over chains; designable means best of 8, and new
means max TM below 0.6. Native CATH domains have a designable share
only, based on 78 chains at \(L = 250\) and 100 at each other length.
Max TM to the PDB is measured by TM-align on the 10 best targets from
Foldseek's search using the command of Geffner et
al.~{[}\hyperref[ref-61]{61}{]}, without the prefilter at \(L = 50\).
Template-free and template-free with refinement return every chain they
start; the selection variants retain subsets.}\tabularnewline
\toprule\noalign{}
\begin{minipage}[b]{\linewidth}\raggedright
{\tblheadfont Model}
\end{minipage} & \begin{minipage}[b]{\linewidth}\raggedright
{\tblheadfont Share of chains (\%)}
\end{minipage} & \begin{minipage}[b]{\linewidth}\raggedright
{\tblheadfont \(L = 50\)}
\end{minipage} & \begin{minipage}[b]{\linewidth}\raggedright
{\tblheadfont \(L = 100\)}
\end{minipage} & \begin{minipage}[b]{\linewidth}\raggedright
{\tblheadfont \(L = 150\)}
\end{minipage} & \begin{minipage}[b]{\linewidth}\raggedright
{\tblheadfont \(L = 200\)}
\end{minipage} & \begin{minipage}[b]{\linewidth}\raggedright
{\tblheadfont \(L = 250\)}
\end{minipage} \\
\midrule\noalign{}
\endfirsthead
\toprule\noalign{}
\begin{minipage}[b]{\linewidth}\raggedright
{\tblheadfont Model}
\end{minipage} & \begin{minipage}[b]{\linewidth}\raggedright
{\tblheadfont Share of chains (\%)}
\end{minipage} & \begin{minipage}[b]{\linewidth}\raggedright
{\tblheadfont \(L = 50\)}
\end{minipage} & \begin{minipage}[b]{\linewidth}\raggedright
{\tblheadfont \(L = 100\)}
\end{minipage} & \begin{minipage}[b]{\linewidth}\raggedright
{\tblheadfont \(L = 150\)}
\end{minipage} & \begin{minipage}[b]{\linewidth}\raggedright
{\tblheadfont \(L = 200\)}
\end{minipage} & \begin{minipage}[b]{\linewidth}\raggedright
{\tblheadfont \(L = 250\)}
\end{minipage} \\
\midrule\noalign{}
\endhead
\bottomrule\noalign{}
\endlastfoot
template-free & Designable, best of 8 & 59.0 ± 4.9 & 47.0 ± 5.0 & 54.0 ±
5.0 & 35.0 ± 4.8 & 40.0 ± 4.9 \\
\tblsubrow  & Designable and new, PDB & 2.0 ± 1.4 & 25.0 ± 4.4 & 41.0 ±
4.9 & 30.0 ± 4.6 & 26.0 ± 4.4 \\
\tblrowrule template-free + refinement & Designable, best of 8 & 74.0 ±
4.4 & 79.0 ± 4.1 & 84.0 ± 3.7 & 83.0 ± 3.8 & 69.0 ± 4.6 \\
\tblsubrow  & Designable and new, PDB & 2.0 ± 1.4 & 39.0 ± 4.9 & 60.0 ±
4.9 & 58.0 ± 5.0 & 42.0 ± 5.0 \\
\tblrowrule template-free + selection & Designable, best of 8 & 95.0 ±
2.2 & 85.0 ± 3.6 & 95.0 ± 2.2 & 86.0 ± 3.5 & 84.0 ± 3.7 \\
\tblsubrow  & Designable and new, PDB & 0.0 ± 0.0 & 39.0 ± 4.9 & 52.0 ±
5.0 & 67.0 ± 4.7 & 54.0 ± 5.0 \\
\tblrowrule chain template & Designable, best of 8 & 85.0 ± 3.6 & 95.0 ±
2.2 & 86.0 ± 3.5 & 87.0 ± 3.4 & 77.0 ± 4.2 \\
\tblsubrow  & Designable and new, PDB & 0.0 ± 0.0 & 10.0 ± 3.0 & 14.0 ±
3.5 & 4.0 ± 2.0 & 0.0 ± 0.0 \\
\tblrowrule relaxed template & Designable, best of 8 & 94.0 ± 2.4 & 92.0
± 2.7 & 92.0 ± 2.7 & 89.0 ± 3.1 & 83.0 ± 3.8 \\
\tblsubrow  & Designable and new, PDB & 1.0 ± 1.0 & 22.0 ± 4.2 & 36.0 ±
4.8 & 38.0 ± 4.9 & 22.0 ± 4.2 \\
\tblrowrule template mixture & Designable, best of 8 & 93.0 ± 2.6 & 97.0
± 1.7 & 96.0 ± 2.0 & 91.0 ± 2.9 & 85.0 ± 3.6 \\
\tblsubrow  & Designable and new, PDB & 0.0 ± 0.0 & 4.0 ± 2.0 & 22.0 ±
4.2 & 25.0 ± 4.4 & 23.0 ± 4.2 \\
\tblrowrule parametric chain & Designable, best of 8 & 88.0 ± 3.3 & 90.0
± 3.0 & 88.0 ± 3.3 & 93.0 ± 2.6 & 92.0 ± 2.7 \\
\tblsubrow  & Designable and new, PDB & 1.0 ± 1.0 & 19.0 ± 3.9 & 38.0 ±
4.9 & 39.0 ± 4.9 & 42.0 ± 5.0 \\
\tblrowrule parametric chain + selection & Designable, best of 8 & 89.0
± 3.1 & 89.0 ± 3.1 & 93.0 ± 2.6 & 100.0 ± 0.0 & 96.0 ± 2.0 \\
\tblsubrow  & Designable and new, PDB & 1.0 ± 1.0 & 14.0 ± 3.5 & 37.0 ±
4.9 & 38.0 ± 4.9 & 47.0 ± 5.0 \\
\tblrowrule FrameFlow & Designable, best of 8 & 91.0 ± 2.9 & 95.0 ± 2.2
& 92.0 ± 2.7 & 82.0 ± 3.9 & 91.0 ± 2.9 \\
\tblsubrow  & Designable and new, PDB & 2.0 ± 1.4 & 18.0 ± 3.9 & 46.0 ±
5.0 & 57.0 ± 5.0 & 71.0 ± 4.6 \\
\tblrowrule RFdiffusion & Designable, best of 8 & 95.0 ± 2.2 & 96.0 ±
2.0 & 96.0 ± 2.0 & 94.0 ± 2.4 & 89.0 ± 3.1 \\
\tblsubrow  & Designable and new, PDB & 0.0 ± 0.0 & 21.0 ± 4.1 & 49.0 ±
5.0 & 72.0 ± 4.5 & 75.0 ± 4.4 \\
\tblrowrule native CATH domains & Designable, best of 8 & 58.0 ± 5.0 &
70.0 ± 4.6 & 75.0 ± 4.4 & 81.0 ± 3.9 & 74.4 ± 5.0 \\
\end{longtable}
\endgroup

\begingroup\fontsize{7}{8.4}\selectfont\ttfamily\setlength{\tabcolsep}{3pt}\renewcommand{\arraystretch}{1.14}\wholetable
\begin{longtable}[]{@{}
  >{\raggedright\arraybackslash}p{(\linewidth - 8\tabcolsep) * \real{0.3708}}
  >{\raggedright\arraybackslash}p{(\linewidth - 8\tabcolsep) * \real{0.1324}}
  >{\raggedright\arraybackslash}p{(\linewidth - 8\tabcolsep) * \real{0.1324}}
  >{\raggedright\arraybackslash}p{(\linewidth - 8\tabcolsep) * \real{0.1722}}
  >{\raggedright\arraybackslash}p{(\linewidth - 8\tabcolsep) * \real{0.1722}}@{}}
\caption{\tabletarget{tbl-compare-chains}Chain properties over 500
chains per model across the five lengths. Designable means best of 8;
new means max TM below 0.6. Training-set values use each model's
training chains of every length and are empty for FrameFlow and
RFdiffusion. Designable and new values are shares of 500 chains ±
standard error over chains; max TM values are means over all chains ±
standard error over chains (499 chains for the parametric chain's PDB
mean max TM; see Table \hyperref[tbl-length-trends]{A20}). Template-free
and template-free with refinement return every chain they start; the
selection variants retain subsets.}\tabularnewline
\toprule\noalign{}
\begin{minipage}[b]{\linewidth}\raggedright
{\tblheadfont Model}
\end{minipage} & \begin{minipage}[b]{\linewidth}\raggedright
{\tblheadfont Designable and new, PDB (\%)}
\end{minipage} & \begin{minipage}[b]{\linewidth}\raggedright
{\tblheadfont Designable and new, training set (\%)}
\end{minipage} & \begin{minipage}[b]{\linewidth}\raggedright
{\tblheadfont Max TM to the PDB}
\end{minipage} & \begin{minipage}[b]{\linewidth}\raggedright
{\tblheadfont Max TM to the training set}
\end{minipage} \\
\midrule\noalign{}
\endfirsthead
\toprule\noalign{}
\begin{minipage}[b]{\linewidth}\raggedright
{\tblheadfont Model}
\end{minipage} & \begin{minipage}[b]{\linewidth}\raggedright
{\tblheadfont Designable and new, PDB (\%)}
\end{minipage} & \begin{minipage}[b]{\linewidth}\raggedright
{\tblheadfont Designable and new, training set (\%)}
\end{minipage} & \begin{minipage}[b]{\linewidth}\raggedright
{\tblheadfont Max TM to the PDB}
\end{minipage} & \begin{minipage}[b]{\linewidth}\raggedright
{\tblheadfont Max TM to the training set}
\end{minipage} \\
\midrule\noalign{}
\endhead
\bottomrule\noalign{}
\endlastfoot
template-free & 24.8 ± 1.9 & 24.8 ± 1.9 & 0.568 ± 0.004 & 0.560 ±
0.004 \\
template-free + refinement & 40.2 ± 2.2 & 44.4 ± 2.2 & 0.600 ± 0.004 &
0.588 ± 0.004 \\
template-free + selection & 42.4 ± 2.2 & 48.8 ± 2.2 & 0.619 ± 0.004 &
0.605 ± 0.004 \\
chain template & 5.6 ± 1.0 & 7.2 ± 1.2 & 0.723 ± 0.004 & 0.711 ±
0.004 \\
relaxed template & 23.8 ± 1.9 & 28.2 ± 2.0 & 0.665 ± 0.005 & 0.653 ±
0.004 \\
template mixture & 14.8 ± 1.6 & 16.6 ± 1.7 & 0.710 ± 0.005 & 0.695 ±
0.005 \\
parametric chain & 27.8 ± 2.0 & 33.4 ± 2.1 & 0.665 ± 0.005 & 0.646 ±
0.005 \\
parametric chain + selection & 27.4 ± 2.0 & 34.0 ± 2.1 & 0.662 ± 0.005 &
0.641 ± 0.004 \\
FrameFlow & 38.8 ± 2.2 & & 0.618 ± 0.005 & \\
RFdiffusion & 43.4 ± 2.2 & & 0.655 ± 0.007 & \\
\end{longtable}
\endgroup

\textbf{Length trends in novelty and helix share.} FrameFlow and
RFdiffusion move farther from the PDB as chains grow longer, while
OracleDiff's mean max TM levels off. Mean max TM falls for every model
through \(L = 150\); beyond that, OracleDiff's changes little or rises
(Table~\hyperref[tbl-length-trends]{A20}). The trained models'
designable shares remain high as their chains move farther from the PDB,
and their shares of designable and new chains rise through the longest
length tested (Table~\hyperref[tbl-compare-lengths]{A18}). Template-free
with refinement loses designability at the longest length, and the
template-free variants' shares of designable and new chains peak at
intermediate~lengths.

Helix share changes with length differently across models. RFdiffusion
becomes less helical, approaching the native CATH domains, while the
template-free variants become more helical; FrameFlow has no steady
trend (Table~\hyperref[tbl-length-trends]{A20}). At the two longest
lengths, every \OracleDiff{} model except the chain-template method is
more helical than FrameFlow, RFdiffusion and the native CATH~domains.

\begingroup\fontsize{7}{8.4}\selectfont\ttfamily\setlength{\tabcolsep}{3pt}\renewcommand{\arraystretch}{1.02}\wholetable
\begin{longtable}[]{@{}
  >{\raggedright\arraybackslash}p{(\linewidth - 12\tabcolsep) * \real{0.3659}}
  >{\raggedright\arraybackslash}p{(\linewidth - 12\tabcolsep) * \real{0.2875}}
  >{\raggedright\arraybackslash}p{(\linewidth - 12\tabcolsep) * \real{0.0653}}
  >{\raggedright\arraybackslash}p{(\linewidth - 12\tabcolsep) * \real{0.0653}}
  >{\raggedright\arraybackslash}p{(\linewidth - 12\tabcolsep) * \real{0.0653}}
  >{\raggedright\arraybackslash}p{(\linewidth - 12\tabcolsep) * \real{0.0653}}
  >{\raggedright\arraybackslash}p{(\linewidth - 12\tabcolsep) * \real{0.0653}}@{}}
\caption{\tabletarget{tbl-length-trends}Mean max TM to the PDB and helix
share by length. Values are means over 100 chains per model and length.
Max TM is measured over all chains as in Table
\hyperref[tbl-compare-lengths]{A18}; one parametric-chain sample at
\(L = 100\) has no search result, so its mean is over 99 chains. Helix
share is the fraction of a chain's residues assigned helix by the CA
secondary-structure assignment (Appendix
\hyperref[app-sampling-setup]{C.1}). Native CATH domains are not
searched against the PDB and have a helix share only, over 78 chains at
\(L = 250\) and 100 at each other length.}\tabularnewline
\toprule\noalign{}
\begin{minipage}[b]{\linewidth}\raggedright
{\tblheadfont Model}
\end{minipage} & \begin{minipage}[b]{\linewidth}\raggedright
{\tblheadfont Chain property}
\end{minipage} & \begin{minipage}[b]{\linewidth}\raggedright
{\tblheadfont \(L = 50\)}
\end{minipage} & \begin{minipage}[b]{\linewidth}\raggedright
{\tblheadfont \(L = 100\)}
\end{minipage} & \begin{minipage}[b]{\linewidth}\raggedright
{\tblheadfont \(L = 150\)}
\end{minipage} & \begin{minipage}[b]{\linewidth}\raggedright
{\tblheadfont \(L = 200\)}
\end{minipage} & \begin{minipage}[b]{\linewidth}\raggedright
{\tblheadfont \(L = 250\)}
\end{minipage} \\
\midrule\noalign{}
\endfirsthead
\toprule\noalign{}
\begin{minipage}[b]{\linewidth}\raggedright
{\tblheadfont Model}
\end{minipage} & \begin{minipage}[b]{\linewidth}\raggedright
{\tblheadfont Chain property}
\end{minipage} & \begin{minipage}[b]{\linewidth}\raggedright
{\tblheadfont \(L = 50\)}
\end{minipage} & \begin{minipage}[b]{\linewidth}\raggedright
{\tblheadfont \(L = 100\)}
\end{minipage} & \begin{minipage}[b]{\linewidth}\raggedright
{\tblheadfont \(L = 150\)}
\end{minipage} & \begin{minipage}[b]{\linewidth}\raggedright
{\tblheadfont \(L = 200\)}
\end{minipage} & \begin{minipage}[b]{\linewidth}\raggedright
{\tblheadfont \(L = 250\)}
\end{minipage} \\
\midrule\noalign{}
\endhead
\bottomrule\noalign{}
\endlastfoot
template-free & Mean max TM to the PDB & 0.70 & 0.56 & 0.53 & 0.52 &
0.53 \\
\tblsubrow  & Helix share (\%) & 57 & 64 & 75 & 80 & 83 \\
\tblrowrule template-free + refinement & Mean max TM to the PDB & 0.72 &
0.59 & 0.57 & 0.56 & 0.56 \\
\tblsubrow  & Helix share (\%) & 58 & 65 & 78 & 83 & 85 \\
\tblrowrule template-free + selection & Mean max TM to the PDB & 0.77 &
0.61 & 0.59 & 0.55 & 0.57 \\
\tblsubrow  & Helix share (\%) & 47 & 61 & 75 & 81 & 85 \\
\tblrowrule chain template & Mean max TM to the PDB & 0.81 & 0.71 & 0.68
& 0.70 & 0.72 \\
\tblsubrow  & Helix share (\%) & 80 & 72 & 71 & 70 & 68 \\
\tblrowrule relaxed template & Mean max TM to the PDB & 0.79 & 0.64 &
0.62 & 0.62 & 0.66 \\
\tblsubrow  & Helix share (\%) & 87 & 91 & 91 & 86 & 85 \\
\tblrowrule template mixture & Mean max TM to the PDB & 0.82 & 0.74 &
0.67 & 0.66 & 0.65 \\
\tblsubrow  & Helix share (\%) & 89 & 83 & 91 & 92 & 92 \\
\tblrowrule parametric chain & Mean max TM to the PDB & 0.80 & 0.68 &
0.62 & 0.61 & 0.61 \\
\tblsubrow  & Helix share (\%) & 88 & 69 & 80 & 85 & 84 \\
\tblrowrule parametric chain + selection & Mean max TM to the PDB & 0.76
& 0.68 & 0.63 & 0.62 & 0.62 \\
\tblsubrow  & Helix share (\%) & 82 & 72 & 82 & 86 & 85 \\
\tblrowrule FrameFlow & Mean max TM to the PDB & 0.74 & 0.67 & 0.60 &
0.55 & 0.54 \\
\tblsubrow  & Helix share (\%) & 71 & 61 & 67 & 68 & 78 \\
\tblrowrule RFdiffusion & Mean max TM to the PDB & 0.91 & 0.67 & 0.60 &
0.55 & 0.54 \\
\tblsubrow  & Helix share (\%) & 99 & 89 & 67 & 60 & 59 \\
\tblrowrule native CATH domains & Helix share (\%) & 49 & 56 & 54 & 57 &
57 \\
\end{longtable}
\endgroup

\textbf{Post-cutoff native domains.} Native domains deposited after the
ProteinMPNN and ESMFold training cutoffs are designable at approximately
the rate of the native CATH domains in Fig.~\hyperref[fig-compare]{3}b.
We design and refold together all 170 CATH S40 domains from PDB entries
deposited after 2 August 2021 that pass the same native-domain length
and trimming rule (Table~\hyperref[tbl-benchmark]{A17}) at the five
benchmark lengths, and 170 randomly drawn controls from entries
deposited before May 2020, matched by length. The later date marks the
end of ProteinMPNN's training structures {[}\hyperref[ref-7]{7}{]} and
follows ESMFold's (May 2020; {[}\hyperref[ref-14]{14}{]}). Later and
control shares are 71.8 ± 3.5\% and 78.2 ± 3.2\% best of 8, and 55.3 ±
3.8\% and 64.1 ± 3.7\% best of 1; neither difference is resolved. The
later shares approximately match the 478 native domains (71.5\% and
55.0\%). Best-of-8 X-ray shares are approximately equal (80.7 ± 3.7\%,
114 later; 81.6 ± 3.1\%, 158 controls); the 54 later electron-microscopy
domains reach 55.6 ± 6.8\%, 25 ± 8 percentage points below later X-ray
domains, with 1 electron-microscopy control. Every later domain belongs
to a CATH superfamily with earlier members, so the set tests new entries
on known folds; 148 have no CATH domain above 35\% sequence identity
from an entry deposited on or before 2 August 2021 and reach 71.6 ±
3.7\% best of 8. A best-of-8 drop smaller than about 13 percentage
points could go undetected. Errors are standard errors over~domains.

\subsubsection*{E.2 Component ablations, template-free stages and
post-sampling selection}\label{app-selection}
\addcontentsline{toc}{subsubsection}{E.2 Component ablations,
template-free stages and post-sampling selection}

\textbf{Relaxed-template component ablations.} The chain level, edges,
extra windows and late inverse temperature carry the relaxed template's
designability. We remove one part at a time from the relaxed template
(Table~\hyperref[tbl-ablation]{A21}); its schedule is shown in
Fig.~\hyperref[fig-run]{A15} and its parts are described in
Appendix~\hyperref[app-sampling-setup]{C.1} and
Table~\hyperref[tbl-chain-settings]{A10}. Removing any of these four
parts lowers designability at both lengths, by best of 8 and by best of
1. Removing the robust consensus merge also lowers designability at
\(L = 200\) by best of 8 and best of 1 and at \(L = 100\) by best of 1;
removing the resolution floors lowers the measured shares, though the
differences are not~resolved.

Removing the chain level causes the largest loss of designability, and
the loss grows with length. In this row, 39-residue windows replace the
chain template's initial stage; this is not the template-free model,
whose chain level uses \(L/2\)-window stretches
(Table~\hyperref[tbl-chain-slots]{A9}). Under the same benchmark,
template-free with refinement and with selection are more designable
than this row at both lengths
(Table~\hyperref[tbl-compare-lengths]{A18};
Fig.~\hyperref[fig-compare]{3}b). This row also has a lower helix share
and more knotted chains at both lengths than those~variants.

\begingroup\fontsize{7}{8.4}\selectfont\ttfamily\setlength{\tabcolsep}{3pt}\renewcommand{\arraystretch}{1.14}\wholetable
\begin{longtable}[]{@{}
  >{\raggedright\arraybackslash}p{(\linewidth - 12\tabcolsep) * \real{0.4463}}
  >{\raggedright\arraybackslash}p{(\linewidth - 12\tabcolsep) * \real{0.0970}}
  >{\raggedright\arraybackslash}p{(\linewidth - 12\tabcolsep) * \real{0.0970}}
  >{\raggedright\arraybackslash}p{(\linewidth - 12\tabcolsep) * \real{0.0970}}
  >{\raggedright\arraybackslash}p{(\linewidth - 12\tabcolsep) * \real{0.0970}}
  >{\raggedright\arraybackslash}p{(\linewidth - 12\tabcolsep) * \real{0.0679}}
  >{\raggedright\arraybackslash}p{(\linewidth - 12\tabcolsep) * \real{0.0776}}@{}}
\caption{\tabletarget{tbl-ablation}Component ablations of the relaxed
template at \(L = 100\) and \(200\) (Appendix
\hyperref[app-sampling-setup]{C.1}; Table
\hyperref[tbl-chain-settings]{A10}). Each row evaluates 100 chains per
length; the first row is the benchmark's relaxed-template row (Table
\hyperref[tbl-compare-lengths]{A18}), and the last is the unchanged
model on another random seed. Designability follows Table
\hyperref[tbl-benchmark]{A17}; best of 8 tests any of 8 sequences, best
of 1 the first. Shares are mean ± standard error over chains. Bold marks
differences of at least 2 standard errors from the relaxed template,
with an exact two-sided sign test of \(p < 0.05\) also required for
chain-by-chain comparisons. Rows sharing its noise are compared chain by
chain where chains correspond, and otherwise as independent batches. The
relaxed-template row was designed 2 to 3 days earlier; a shift of up to
about 10 percentage points from the date difference is not excluded. For
helix share and knots, see Table \hyperref[tbl-length-trends]{A20} and
below.}\tabularnewline
\toprule\noalign{}
\begin{minipage}[b]{\linewidth}\raggedright
{\tblheadfont Part removed}
\end{minipage} & \begin{minipage}[b]{\linewidth}\raggedright
{\tblheadfont Best of 8 (\%), \(L = 100\)}
\end{minipage} & \begin{minipage}[b]{\linewidth}\raggedright
{\tblheadfont Best of 8 (\%), \(L = 200\)}
\end{minipage} & \begin{minipage}[b]{\linewidth}\raggedright
{\tblheadfont Best of 1 (\%), \(L = 100\)}
\end{minipage} & \begin{minipage}[b]{\linewidth}\raggedright
{\tblheadfont Best of 1 (\%), \(L = 200\)}
\end{minipage} & \begin{minipage}[b]{\linewidth}\raggedright
{\tblheadfont Helix share (\%), \(L = 100\) / \(200\)}
\end{minipage} & \begin{minipage}[b]{\linewidth}\raggedright
{\tblheadfont Knotted chains, \(L = 100\) / \(200\)}
\end{minipage} \\
\midrule\noalign{}
\endfirsthead
\toprule\noalign{}
\begin{minipage}[b]{\linewidth}\raggedright
{\tblheadfont Part removed}
\end{minipage} & \begin{minipage}[b]{\linewidth}\raggedright
{\tblheadfont Best of 8 (\%), \(L = 100\)}
\end{minipage} & \begin{minipage}[b]{\linewidth}\raggedright
{\tblheadfont Best of 8 (\%), \(L = 200\)}
\end{minipage} & \begin{minipage}[b]{\linewidth}\raggedright
{\tblheadfont Best of 1 (\%), \(L = 100\)}
\end{minipage} & \begin{minipage}[b]{\linewidth}\raggedright
{\tblheadfont Best of 1 (\%), \(L = 200\)}
\end{minipage} & \begin{minipage}[b]{\linewidth}\raggedright
{\tblheadfont Helix share (\%), \(L = 100\) / \(200\)}
\end{minipage} & \begin{minipage}[b]{\linewidth}\raggedright
{\tblheadfont Knotted chains, \(L = 100\) / \(200\)}
\end{minipage} \\
\midrule\noalign{}
\endhead
\bottomrule\noalign{}
\endlastfoot
None (relaxed template) & 92.0 ± 2.7 & 89.0 ± 3.1 & 71.0 ± 4.6 & 57.0 ±
5.0 & 91 / 86 & 4 / 1 \\
Chain template; 39-residue windows in its initial stage & \textbf{59.0 ±
4.9} & \textbf{7.0 ± 2.6} & \textbf{28.0 ± 4.5} & \textbf{1.0 ± 1.0} &
76 / 69 & 9 / 33 \\
Edges & \textbf{65.0 ± 4.8} & \textbf{47.0 ± 5.0} & \textbf{37.0 ± 4.9}
& \textbf{23.0 ± 4.2} & 88 / 87 & 1 / 5 \\
Extra windows & \textbf{70.0 ± 4.6} & \textbf{63.0 ± 4.9} & \textbf{43.0
± 5.0} & \textbf{35.0 ± 4.8} & 89 / 84 & 0 / 3 \\
Resolution floors of windows and edges & 84.0 ± 3.7 & 80.0 ± 4.0 & 65.0
± 4.8 & 48.0 ± 5.0 & 90 / 86 & 1 / 1 \\
Robust consensus merge & 85.0 ± 3.6 & \textbf{77.0 ± 4.2} & \textbf{59.0
± 4.9} & \textbf{41.0 ± 4.9} & 91 / 86 & 2 / 3 \\
Late inverse temperature & \textbf{80.0 ± 4.0} & \textbf{66.0 ± 4.8} &
\textbf{47.0 ± 5.0} & \textbf{36.0 ± 4.8} & 91 / 88 & 2 / 4 \\
None (relaxed template, another seed) & 93.0 ± 2.6 & 83.0 ± 3.8 & 71.0 ±
4.6 & 69.0 ± 4.6 & 91 / 86 & 1 / 3 \\
\end{longtable}
\endgroup

\textbf{Template-free stages and knots.} Local tokens alone produce
designable short chains, but at \(L = 250\) only 4\% are designable and
26\% are knotted
(Fig.~\hyperref[fig-template-free-parts]{A22}\begin{paperfigure}[fig-template-free-parts]{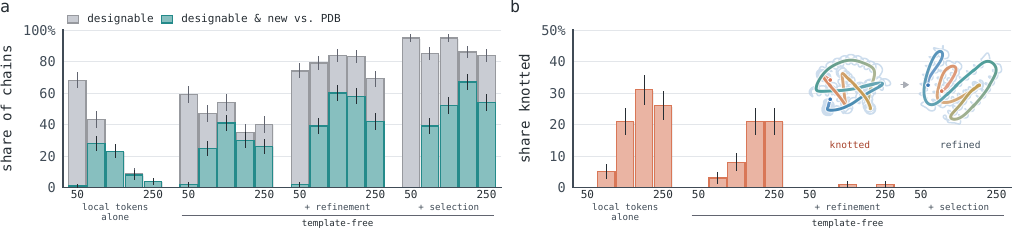}\textbf{Fig.
A22. Half-chain windows and refinement improve long-chain sampling.}
Each bar evaluates one batch of 100 chains on one seed at
\(L = 50, 100, 150, 200\) or \(250\), in order. Local tokens alone use
9- to 39-residue windows, edges and neighborhoods; the three
template-free variants add \(L/2\) windows, the only difference between
local tokens alone and one-pass template-free. \textbf{a,} Shares
designable (best of 8, gray) and designable and new against the PDB (max
TM below 0.6, teal); designability uses CA-only ProteinMPNN and ESMFold
at 2 Å. \textbf{b,} Share of chains with a knot. Inset: one paired
\(L = 200\) helical chain before and after refinement (pale CA trace
overlaid with its Gaussian-smoothed centerline colored N to C, blue to
terracotta): one-pass template-free forms a trefoil knot (\(3_1\),
scRMSD 9.9 Å) that refinement unties into a designable and new backbone
(unknotted, scRMSD 0.63 Å, max TM to PDB 0.59). Error bars in a and b,
standard error over~chains.\end{paperfigure}). Adding \(L/2\) windows in
the same single pass improves designability over \(L = 150\) to \(250\)
and reduces knots by about a third across lengths. Refinement raises
designability across lengths and removes nearly all knots; selection
raises designability further at greater sampling cost
(Table~\hyperref[tbl-compare-lengths]{A18};
Appendix~\hyperref[app-template-free]{C.2};
Fig.~\hyperref[fig-speed]{A28}). Among the benchmark chains, 10.6\% of
the 500 one-pass template-free chains are knotted, as are at most 1.4\%
of the chains from each other model in Fig.~\hyperref[fig-compare]{3}
(0.4\% with refinement and 0\% with selection), and none of the native
CATH~domains.

\textbf{Post-sampling selection on the parametric chain.}
Fig.~\hyperref[fig-selection]{A23}\begin{paperfigure}[fig-selection]{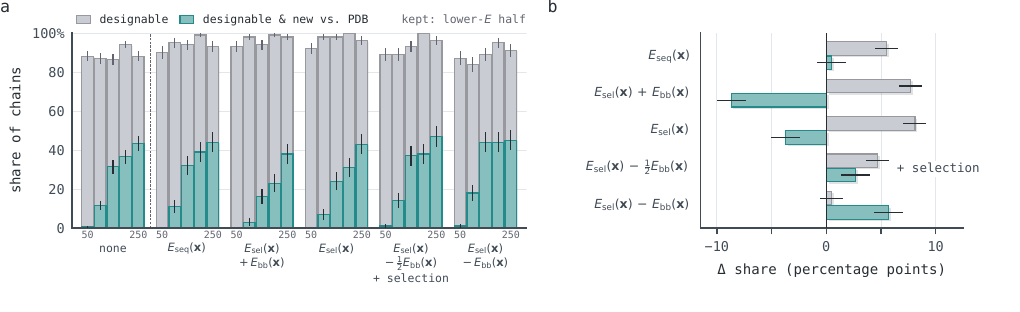}\textbf{Fig.
A23. Post-sampling selection on finished parametric-chain pools.} Pools
of 200 chains per length at \(L = 50, 100, 150, 200\) and \(250\),
evaluated under the benchmark protocol (best of 8 ProteinMPNN CA-only
sequences and ESMFold; Appendix~\hyperref[app-metrics]{C.5}).
\textbf{a,} Shares of designable and designable and new chains (vs.~PDB)
before selection (``none'') and in the lower-energy half (100 chains)
retained by five energies built from the sequence energy
\(E_{\mathrm{seq}}\) (Section~\hyperref[sec-joint]{5};
Appendix~\hyperref[app-joint-energy]{I.1}), selection energy
\(E_{\mathrm{sel}}\) and backbone energy \(E_{\mathrm{bb}}\); ``+
selection'' marks the setting used by the parametric chain + selection
column of Fig.~\hyperref[fig-compare]{3}. \textbf{b,} Mean change in the
two shares after selection, averaged over the five lengths. Error bars,
standard errors over chains (a); in b, standard errors of the mean
change computed as if retained chains were a random half of
each~pool.\end{paperfigure} evaluates five selection energies (defined
in Appendix~\hyperref[app-template-free]{C.2}): \(E_{\mathrm{seq}}\)
(Section~\hyperref[sec-joint]{5};
Appendix~\hyperref[app-joint-energy]{I.1}), evaluated at the sequence of
lowest \(E_{\mathrm{seq}}\) found for the chain;
\(E_{\mathrm{sel}} + E_{\mathrm{bb}}\); \(E_{\mathrm{sel}}\);
\(E_{\mathrm{sel}} - \tfrac{1}{2} E_{\mathrm{bb}}\) (labeled ``+
selection'' and used in Fig.~\hyperref[fig-compare]{3}); and
\(E_{\mathrm{sel}} - E_{\mathrm{bb}}\), each standardized over its pool
of 200 chains. The unselected parametric-chain column of
Fig.~\hyperref[fig-compare]{3} is a separate batch of 100 chains per
length on another random~seed.

\subsubsection*{E.3 Library scaling and fragment
redundancy}\label{app-fragment-libraries}
\addcontentsline{toc}{subsubsection}{E.3 Library scaling and fragment
redundancy}

In the library-scaling sweep of Fig.~\hyperref[fig-compare]{3}e, f,
structural diversity lags behind designability. The sweep uses 10, 30,
100, 300, 1,000, 3,000, 10,000 and 31,004 domains of
\texttt{cath\_s40:random} (from the earlier \texttt{cath\_s40/v1} parse;
Appendix~\hyperref[app-models]{C.4}). At 30 domains, designability turns
on sharply, but \(L = 250\) designs collapse onto 4 Foldseek folds (out
of 47 designable chains; mean pairwise TM-score 0.55). Growing the
library to 3,000 domains reaches 119 pooled Foldseek distinct
folds---84\% of the 142 folds obtained with all 31,004 domains (up from
7 at 10 domains and 43 at 30)---without producing a copy above 0.9
TM-score against either the run's own library or the full 31,004-domain
training set, motivating the compact 3,000-domain random bundle used in
HTMLdiffusion~(Appendix~\hyperref[app-browser]{F.4}).

Most fragments have a near neighbor in another training domain. The
median distance to such a neighbor grows with fragment size within each
kind of token; neighbors from another superfamily are farther
away~(Fig.~\hyperref[fig-redundancy]{A24}\begin{paperfigure}[fig-redundancy]{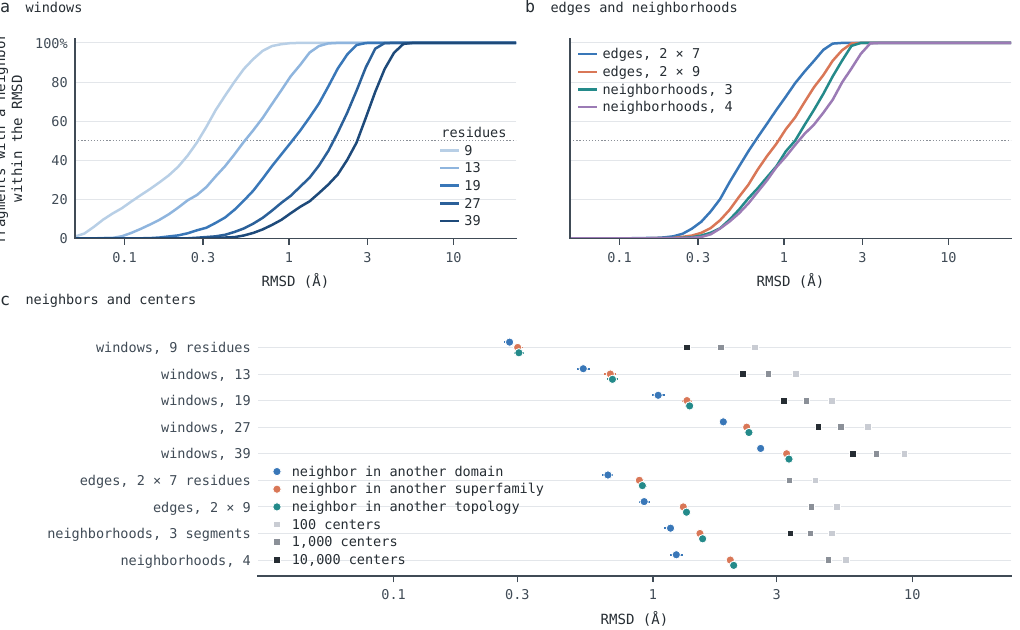}\textbf{Fig.
A24. Fragments have near neighbors, but a library does not reduce to a
few centers.} Fragment libraries as the sampler holds them; RMSD after
superposition over CA atoms (with a virtual CB for neighborhoods).
\textbf{a,} Share of 2,000 fragments drawn per window library with a
fragment from another training domain within the RMSD on the horizontal
axis; each is compared with every fragment in the library. The dotted
line marks one half. \textbf{b,} The same for edge libraries and
neighborhoods of 3 and 4 segments. \textbf{c,} Circles: median RMSD to
the nearest fragment in another domain, superfamily or topology of CATH;
bars: 95\% intervals over the drawn fragments. Squares: RMSD within
which 100, 1,000 or 10,000 farthest-first centers
{[}\hyperref[ref-149]{149}{]} hold every fragment; three libraries stop
before 10,000~centers.\end{paperfigure}a--c).

A library does not reduce to a few centers. From 1,000 to 10,000
farthest-first centers, the RMSD needed to cover every fragment falls by
16\% to 26\%, yet remains 2 to 5 times the median nearest-neighbor
distance (Fig.~\hyperref[fig-redundancy]{A24}c). In the denoiser,
100,000 weighted k-means centers give 19\% to 89\% more error in a
token's estimate on held-out natives than the full library from the
second-highest noise level at which a library is used; a clustered
library matches the full library only at the highest noise level of the
19- and 39-residue~windows.

\subsubsection*{E.4 Gallery of generated
samples}\label{app-sample-gallery}
\addcontentsline{toc}{subsubsection}{E.4 Gallery of generated samples}

Fig.~\hyperref[fig-compare]{3}a shows 6 chains per model at \(L = 200\).
To display the full range of generated structures without selection
bias,
Figs.~\hyperref[fig-gallery-models]{A25}\begin{paperfigure}[fig-gallery-models]{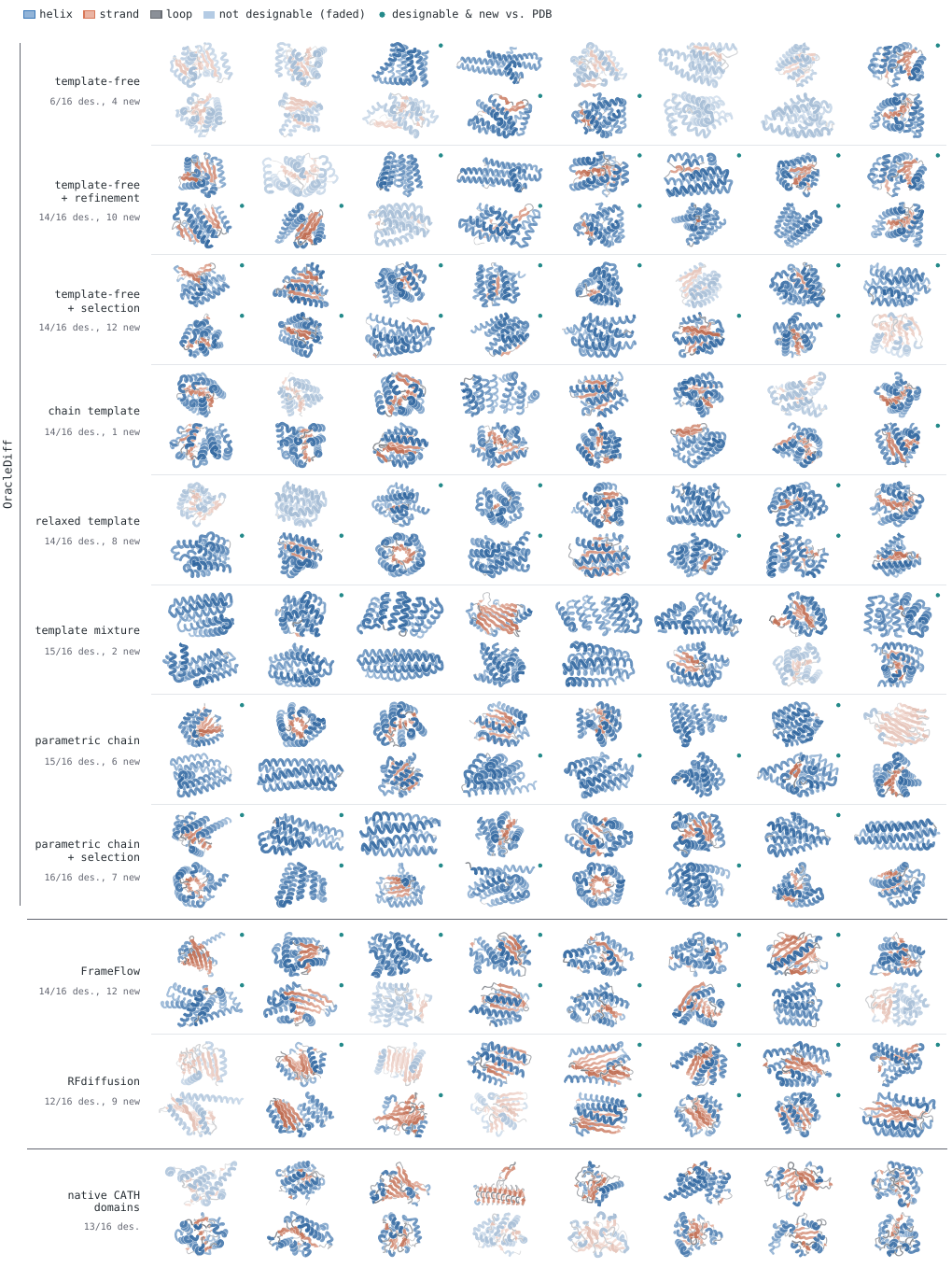}\textbf{Fig.
A25. Uncurated side-by-side gallery of 16 chains per model at
\(L = 200\).} Each row shows the first 16 chains (rows 0 to 15 in batch
order, arranged 2 × 8) from the benchmark batches of
Fig.~\hyperref[fig-compare]{3} and Table~\hyperref[tbl-benchmark]{A17},
drawn in the view that hides the fewest residues and colored by
secondary structure (blue, helix; terracotta, strand; gray, loop).
Chains that are designable under the benchmark protocol (best of 8
ProteinMPNN CA-only sequences refolding within 2 Å by ESMFold;
Appendix~\hyperref[app-metrics]{C.5}) are shown at full opacity;
non-designable chains are faded. A teal dot marks chains that are both
designable and new against the PDB (max TM below 0.6). Native CATH
domains are in the PDB and carry designability only. Counts at the left
summarize each row's 16 displayed~chains.\end{paperfigure} and
\hyperref[fig-gallery-lengths]{A26} show the first 16 uncurated chains
in batch order from the benchmark batches of
Tables~\hyperref[tbl-benchmark]{A17}
and~\hyperref[tbl-compare-lengths]{A18}.

\textbf{Side-by-side comparison at \(L = 200\).} The uncurated batches
in Fig.~\hyperref[fig-gallery-models]{A25} reflect the
secondary-structure and novelty trends of
Fig.~\hyperref[fig-compare]{3}b--d: one-pass template-free sampling
produces varied \(\alpha/\beta\) folds alongside tangled or
non-designable traces, whereas refinement and staged selection yield
compact, designable backbones with high novelty against the PDB; the
chain-template, relaxed-template, template-mixture and parametric-chain
models produce predominantly helical bundles alongside mixed
\(\alpha/\beta\) folds, with selection on the parametric chain
eliminating the remaining non-designable samples in this~batch.

\textbf{Generated backbones across chain lengths.} Both models in
Fig.~\hyperref[fig-gallery-lengths]{A26}\begin{paperfigure}[fig-gallery-lengths]{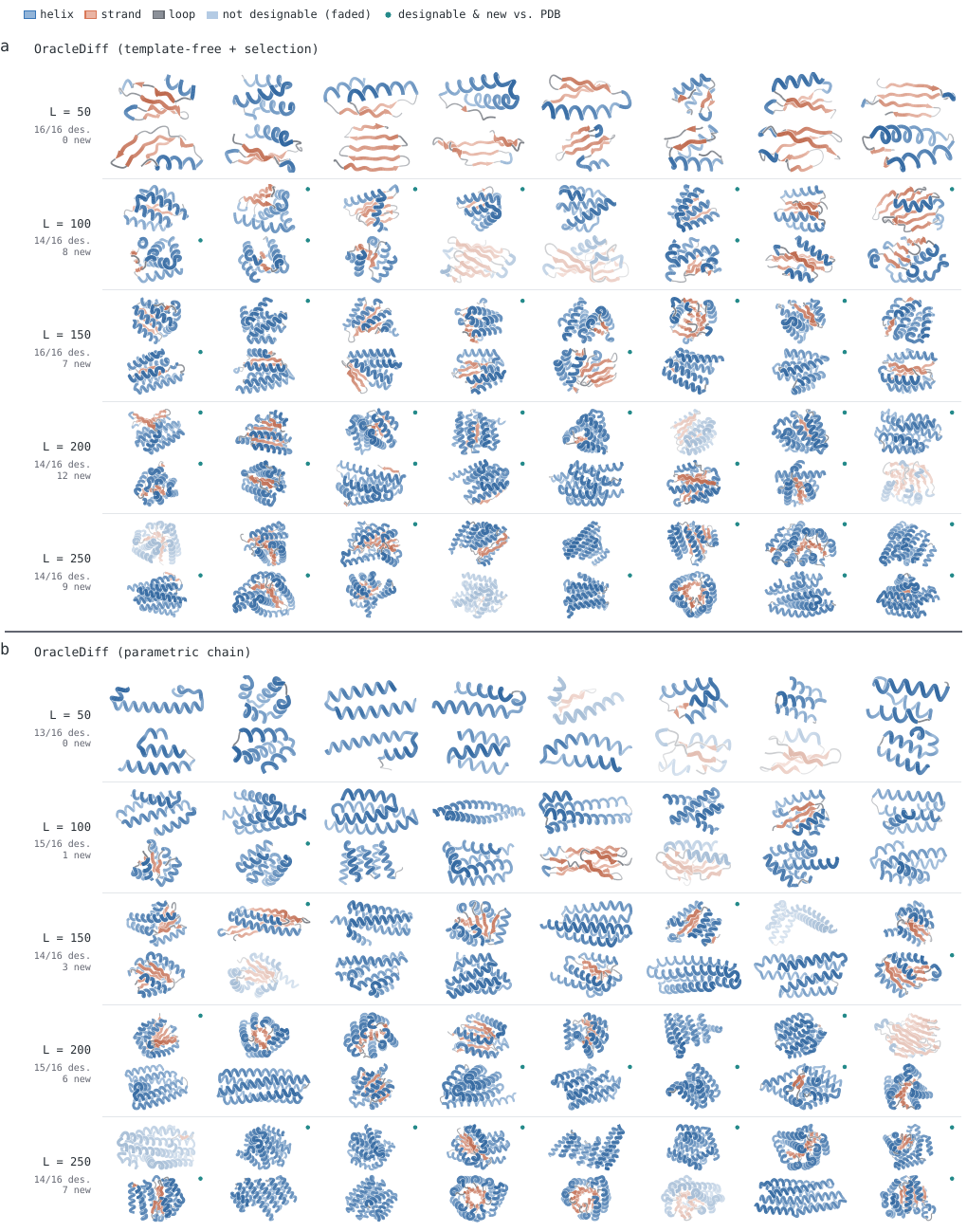}\textbf{Fig.
A26. Uncurated \OracleDiff{} backbones across \(L = 50, 100, 150, 200\)
and \(250\).} First 16 chains per length (rows 0 to 15 in batch order,
arranged 2 × 8) from \textbf{a,} template-free with selection and
\textbf{b,} the parametric chain, under the same rendering and benchmark
protocol as~Fig.~\hyperref[fig-gallery-models]{A25}.\end{paperfigure}
produce compact, folded domains from short 50-residue motifs up to
250-residue backbones, with designable-and-new chains against the PDB
appearing from \(L = 100\) upward as chain length grows beyond common
small~folds.

\subsection*{F. Implementation and efficiency}\label{app-implementation}
\addcontentsline{toc}{subsection}{F. Implementation and efficiency}

\subsubsection*{F.1 Candidate retrieval}\label{app-search}
\addcontentsline{toc}{subsubsection}{F.1 Candidate retrieval}

Scoring all millions of fragments in a library by rigid superposition at
every step is prohibitive, so for each 9- to 39-residue window or
contact edge the sampler selects 192 candidates without superposition
and scores only those (Algorithm~\hyperref[alg-search]{A2};
Fig.~\hyperref[fig-search]{A27}\begin{paperfigure}[fig-search]{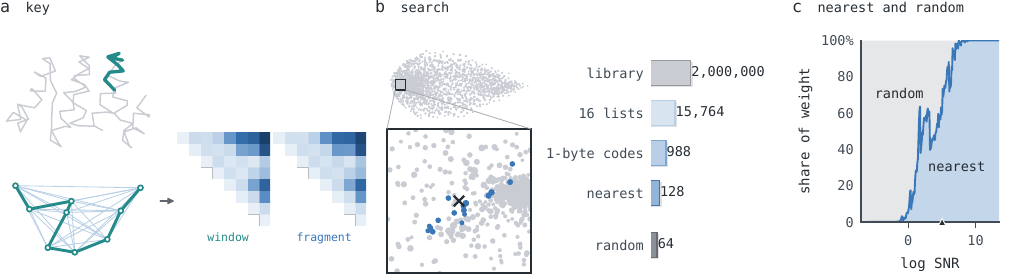}\textbf{Fig.
A27. Indexed candidate retrieval for a window token.} \textbf{a,} A
9-residue window (bold) of a noisy chain, the 36 distances between its
residues, and its key beside that of its heaviest fragment (parametric
chain, \(L = 100\), log SNR 5.0). \textbf{b,} The library's 2,828 lists
(dots), enlarged around the window's key (cross) with the 16 searched
lists in blue; right, the fragments left at each stage of the search.
\textbf{c,} Share of the candidates' weight on the 128 nearest along a
run (triangle: the step of a and b). At that step the 128 nearest hold a
median of 0.05 of the weight over the whole library, and the candidates'
estimate differs from the exact one by a median of
0.17~Å.\end{paperfigure}b, c). Each fragment is indexed by a
rigid-invariant key of squared inter-residue distances
(Fig.~\hyperref[fig-search]{A27}a) and partitioned once into inverted
lists by k-means {[}\hyperref[ref-150]{150}{]}. A single level of lists
outperforms hierarchical trees: sub-lists barely narrow until they
contain about 5 fragments, so a k-means tree evaluates 1.2 to 4 times as
many fragments to achieve the same recall among the 128
nearest~neighbors.

\begin{algorithm}
\caption{Candidate retrieval for \textsc{Retrieve} (Algorithm~\hyperref[alg-denoise]{A1}). $\mathbf{P}$: a window or edge of the noisy chain at log SNR $\lambda$; $\mathcal{L}$: its library of $N$ fragments in about $2\sqrt{N}$ inverted lists. Landmark residues: all residues for windows $\le 13$ residues, 14 evenly spaced residues for longer windows, and 7 evenly spaced residues per segment (14 total) for 7- and 9-residue edges. $\mathbf{v}$: noise-difference variances between landmark pairs; $n_{\mathrm{near}} = 128$, $n_{\mathrm{rand}} = 64$. Each candidate enters \textsc{Retrieve} with $\ell_j + \ln n_j$.}
\label{alg-search}
\begin{algorithmic}[1]
\Function{Candidates}{$\mathbf{P}, \lambda, \mathcal{L}$}
\State $\mathbf{q} \gets$ \Call{LandmarkDistSq}{$\mathbf{P}$} $- 3 e^{-\lambda}\mathbf{v}$ \Comment{noise-debiased squared landmark distances}
\State $S \gets$ \Call{NearestLists}{$\mathbf{q}, \mathcal{L}, 16$} \Comment{16 closest inverted-list centroids}
\State $H \gets$ \Call{TopKeys}{$\mathbf{q}, S, n_{\mathrm{near}}$} \Comment{$n_{\mathrm{near}}$ nearest fragments; 1-byte keys filter most}
\State $R \gets$ \Call{UniformSample}{$\mathcal{L}, n_{\mathrm{rand}}$} \Comment{$n_{\mathrm{rand}}$ background fragments for high-noise tail}
\State \Return $\{(j, 1) : j \in H\} \cup \{(j, N/n_{\mathrm{rand}}) : j \in R \backslash H\}$ \Comment{candidates with multiplicities $n_j$}
\EndFunction
\end{algorithmic}
\end{algorithm}

\subsubsection*{F.2 Runtime bottlenecks, CPU optimizations and sampling
speed}\label{app-speed}
\addcontentsline{toc}{subsubsection}{F.2 Runtime bottlenecks, CPU
optimizations and sampling speed}

Over 97\% of sampling time goes to mid- and low-noise local retrieval,
split between two contrasting hotspots. Rotation-integral posteriors are
compute-bound: they scale across CPU threads and accelerate on custom
CUDA kernels, whereas plain PyTorch runs slower than native CPU kernels.
Candidate search is dominated by the two edge libraries and is
memory-bound, stalling past 16 threads, benefiting strongly from cache
residency and gaining only modestly on GPUs via FAISS. Because search
takes the larger share and native CPU kernels prune weightless low-noise
candidates using upper bounds, GPUs offer little throughput per dollar
over CPUs. Speed instead comes from bit-preserving CPU optimizations:
1-byte key prefiltering rejects about 96\% of scanned edge candidates,
while C/SIMD early-exit kernels, retained working buffers and
cache-friendly list-by-list batch scanning add a further 1.4 times
speedup at batch size 256 on AMD Zen 3. By contrast, approximate
shortcuts such as halving candidate counts or doubling search reuse
consistently lower~designability.

Across single-chain (batch size \(B = 1\)) and batched settings at
\(L = 100\) and \(L = 200\), backbone sampling scales strongly with
batch size on CPUs
(Fig.~\hyperref[fig-speed]{A28}\begin{paperfigure}[fig-speed]{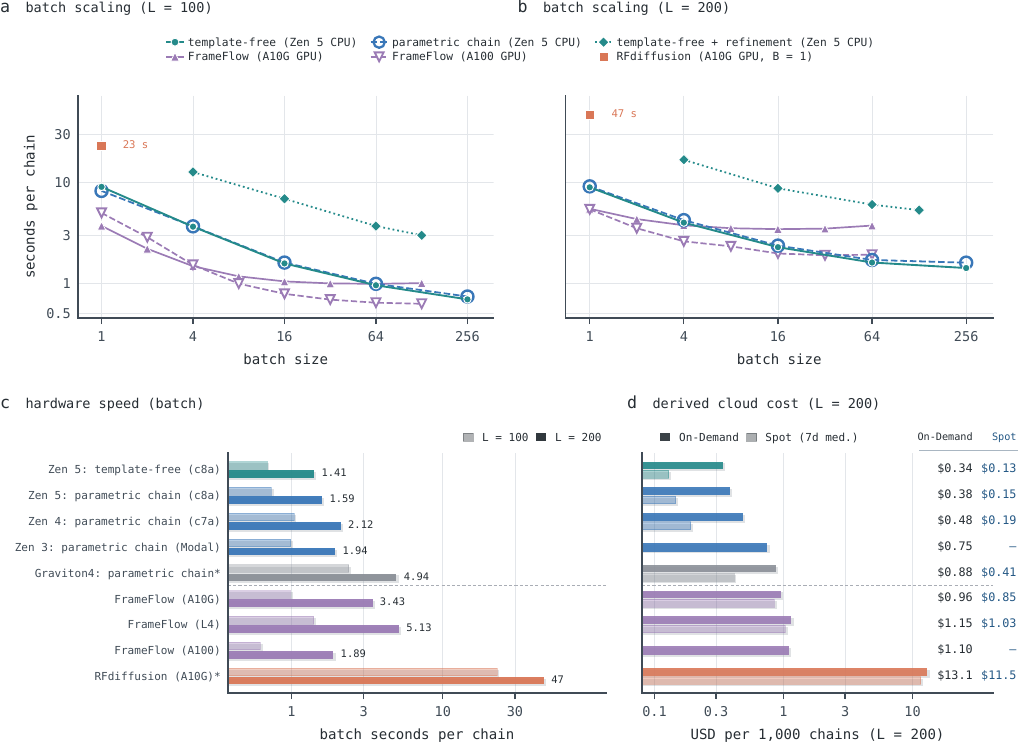}\textbf{Fig.
A28. Sampling speed across batch sizes, chain lengths and hardware, and
derived cloud sampling cost.} Backbone sampling time per chain only
(excluding sequence design and refolding); each model runs at its
default step count (\OracleDiff{} 250 steps, FrameFlow 100 steps,
RFdiffusion 50 steps). \textbf{a, b,} Seconds per chain against batch
size at \(L = 100\) (a) and \(L = 200\) (b) for \OracleDiff{} on a
16-core AMD Zen 5 CPU (\texttt{c8a.4xlarge}), FrameFlow (fp32, default)
on NVIDIA A10G and A100-40GB GPUs (up to the largest batch fitting in
VRAM), and RFdiffusion on A10G (no native batching; \(B = 1\) only).
Template-free with refinement is shown over JIT-warmed batches
(\(B = 4\) to \(128\)). \textbf{c,} Batch seconds per chain at
\(L = 100\) (light) and \(L = 200\) (dark) across 16-core CPU
generations (AWS Zen 5, Zen 4, Modal Zen 3, AWS Graviton4 running scalar
C fallback\emph{) and GPUs (A10G, L4, A100-40GB; RFdiffusion at
\(B = 1\)}). \textbf{d,} Derived sampling cost in USD per 1,000 chains
at \(L = 200\), computed as batch seconds per chain times the hourly
cloud rate divided by 3.6 (On-Demand list rates dark; AWS
\texttt{us-east-1} 7-day Spot median
light;~Table~\hyperref[tbl-speed]{A22}).\end{paperfigure}a--c;
Table~\hyperref[tbl-speed]{A22}, excluding sequence design, refolding
and designability ratios). A single chain underutilizes CPU list
scanning and vector lanes, while larger batches amortize per-step
overhead and share probed inverted lists across queries. Read-only
fragment libraries occupy about 9 GiB regardless of batch size, with
peak memory reaching about 13 GiB at \(B = 256\). At \(L = 200\),
batched one-pass template-free and explicit chain models on a 16-core
AMD Zen 5 CPU with native 512-bit AVX-512 overtake FrameFlow (fp32,
default) on an NVIDIA A10G GPU between \(B = 4\) and \(B = 16\) and on
an A100-40GB GPU by \(B = 64\) to \(256\), while running more than an
order of magnitude faster than RFdiffusion, which has no native
cross-chain batching. CPU generation and SIMD width also
affect~throughput.

Cloud pricing widens the CPU advantage, while multi-pass variants trade
extra compute for quality (Fig.~\hyperref[fig-speed]{A28}d;
Table~\hyperref[tbl-speed]{A22}). CPUs receive roughly a 60\% Spot
discount versus 10 to 12\% on GPUs. Downstream sequence design and
refolding add a fixed per-chain GPU cost shared across backbone~models.

\Needspace{234pt}\begingroup\fontsize{7}{8.4}\selectfont\ttfamily\setlength{\tabcolsep}{3pt}\renewcommand{\arraystretch}{1.02}
\begin{longtable}[]{@{}
  >{\raggedright\arraybackslash}p{(\linewidth - 12\tabcolsep) * \real{0.2310}}
  >{\raggedright\arraybackslash}p{(\linewidth - 12\tabcolsep) * \real{0.2684}}
  >{\raggedleft\arraybackslash}p{(\linewidth - 12\tabcolsep) * \real{0.0687}}
  >{\raggedleft\arraybackslash}p{(\linewidth - 12\tabcolsep) * \real{0.1311}}
  >{\raggedleft\arraybackslash}p{(\linewidth - 12\tabcolsep) * \real{0.1311}}
  >{\raggedleft\arraybackslash}p{(\linewidth - 12\tabcolsep) * \real{0.0687}}
  >{\raggedleft\arraybackslash}p{(\linewidth - 12\tabcolsep) * \real{0.0811}}@{}}
\caption{\tabletarget{tbl-speed}Backbone sampling speed, memory
footprint, cloud hourly rates and implied sampling cost per 1,000 chains
at \(L = 100\) and \(L = 200\) (Fig. \hyperref[fig-speed]{A28}).
\OracleDiff{} runs use 16 physical cores
(\protect\texttt{OPENBLAS\_THREAD\_TIMEOUT=4},
\protect\texttt{ORACLE\_DIFF\_MALLOC\_KEEP=1}); Graviton4* falls back to
scalar C because the native kernels carry x86 SIMD intrinsics only.
FrameFlow runs are native batched PyTorch (fp32 default, plus bf16 on
A10G); RFdiffusion has no native cross-chain batching and is timed at
\(B = 1\). Cloud rates (column 3, priced 2026-12-13) are published AWS
\protect\texttt{us-east-1} Linux On-Demand rates, 7-day AWS Spot medians
(2026-12-06 to 2026-12-13 via
\protect\texttt{aws\ ec2\ describe-spot-price-history}), and published
Modal per-second compute rates. OD, On-Demand; s/ch, seconds per chain;
\(B\), batch size. Cost per 1,000 chains (USD/1k) equals
\((\text{batch s/ch}) \times (\text{USD/hr}) / 3.6\).}\tabularnewline
\toprule\noalign{}
\begin{minipage}[b]{\linewidth}\raggedright
{\tblheadfont Model}
\end{minipage} & \begin{minipage}[b]{\linewidth}\raggedright
{\tblheadfont Hardware}
\end{minipage} & \begin{minipage}[b]{\linewidth}\raggedleft
{\tblheadfont USD/hr, OD (Spot)}
\end{minipage} & \begin{minipage}[b]{\linewidth}\raggedleft
{\tblheadfont \(L = 100\): \(B = 1\) / Batch (s/ch)}
\end{minipage} & \begin{minipage}[b]{\linewidth}\raggedleft
{\tblheadfont \(L = 200\): \(B = 1\) / Batch (s/ch)}
\end{minipage} & \begin{minipage}[b]{\linewidth}\raggedleft
{\tblheadfont Peak mem}
\end{minipage} & \begin{minipage}[b]{\linewidth}\raggedleft
{\tblheadfont USD/1k at \(L = 200\), OD (Spot)}
\end{minipage} \\
\midrule\noalign{}
\endfirsthead
\toprule\noalign{}
\begin{minipage}[b]{\linewidth}\raggedright
{\tblheadfont Model}
\end{minipage} & \begin{minipage}[b]{\linewidth}\raggedright
{\tblheadfont Hardware}
\end{minipage} & \begin{minipage}[b]{\linewidth}\raggedleft
{\tblheadfont USD/hr, OD (Spot)}
\end{minipage} & \begin{minipage}[b]{\linewidth}\raggedleft
{\tblheadfont \(L = 100\): \(B = 1\) / Batch (s/ch)}
\end{minipage} & \begin{minipage}[b]{\linewidth}\raggedleft
{\tblheadfont \(L = 200\): \(B = 1\) / Batch (s/ch)}
\end{minipage} & \begin{minipage}[b]{\linewidth}\raggedleft
{\tblheadfont Peak mem}
\end{minipage} & \begin{minipage}[b]{\linewidth}\raggedleft
{\tblheadfont USD/1k at \(L = 200\), OD (Spot)}
\end{minipage} \\
\midrule\noalign{}
\endhead
\bottomrule\noalign{}
\endlastfoot
\multicolumn{7}{@{}>{\columncolor{paperband}\raggedright\arraybackslash}p{\linewidth}@{}}{%
\rule{0pt}{7.6pt}\rule[-3.2pt]{0pt}{0pt}\hspace{3pt}{\tblgroupfont \OracleDiff{} models}
{\sffamily\fontsize{5.9}{7.4}\selectfont\color{papermuted} (AWS
c8a.4xlarge, 16-core AMD Zen 5, AVX-512)}} \\
\tblaftergroup Template-free & AWS c8a.4xlarge (Zen 5) & 0.86 (0.33) &
9.02 / 0.69 (\(B = 256\)) & 8.93 / 1.41 (\(B = 256\)) & 13.0 GiB & 0.34
(0.13) \\
\tblrowrule Template-free + refinement & AWS c8a.4xlarge (Zen 5) & 0.86
(0.33) & --- / 2.98 (\(B = 128\)) & --- / 5.30 (\(B = 128\)) & 11.5 GiB
& 1.27 (0.48) \\
\tblrowrule Template-free + selection (16× start) & AWS c8a.4xlarge (Zen
5) & 0.86 (0.33) & --- / 9.59 (\(B = 100\)) & --- & 16.2 GiB & --- \\
\tblrowrule Chain template & AWS c8a.4xlarge (Zen 5) & 0.86 (0.33) & ---
/ 0.79 (\(B = 256\)) & --- / 1.66 (\(B = 256\)) & 12.6 GiB & 0.40
(0.15) \\
\tblrowrule Relaxed template & AWS c8a.4xlarge (Zen 5) & 0.86 (0.33) &
6.18 / 0.80 (\(B = 256\)) & 9.13 / 1.56 (\(B = 256\)) & 12.9 GiB & 0.37
(0.14) \\
\tblrowrule Template mixture & AWS c8a.4xlarge (Zen 5) & 0.86 (0.33) &
--- / 0.79 (\(B = 256\)) & --- / 1.64 (\(B = 256\)) & 12.6 GiB & 0.39
(0.15) \\
\tblrowrule Parametric chain & AWS c8a.4xlarge (Zen 5) & 0.86 (0.33) &
8.22 / 0.73 (\(B = 256\)) & 9.12 / 1.59 (\(B = 256\)) & 13.0 GiB & 0.38
(0.15) \\
\tblgroupgap\multicolumn{7}{@{}>{\columncolor{paperband}\raggedright\arraybackslash}p{\linewidth}@{}}{%
\rule{0pt}{7.6pt}\rule[-3.2pt]{0pt}{0pt}\hspace{3pt}{\tblgroupfont \OracleDiff{} CPU hardware sweep}
{\sffamily\fontsize{5.9}{7.4}\selectfont\color{papermuted} (parametric
chain, 16 cores)}} \\
\tblaftergroup Parametric chain & AWS c7a.4xlarge (Zen 4, 16c, AVX-512)
& 0.82 (0.32) & 10.2 / 1.04 (\(B = 256\)) & 11.9 / 2.12 (\(B = 256\)) &
13.0 GiB & 0.48 (0.19) \\
\tblrowrule Parametric chain & Modal 16-core AMD Zen 3 (32t, AVX2) &
1.39 (---) & 12.2 / 0.99 (\(B = 256\)) & 15.3 / 1.94 (\(B = 256\)) &
14.2 GiB & 0.75 \\
\tblrowrule Parametric chain & AWS c8g.4xlarge (Graviton4, 16c, scalar
C*) & 0.64 (0.30) & 25.8 / 2.38 (\(B = 256\)) & 25.6 / 4.94
(\(B = 256\)) & 13.3 GiB & 0.88 (0.41) \\
\tblgroupgap\multicolumn{7}{@{}>{\columncolor{paperband}\raggedright\arraybackslash}p{\linewidth}@{}}{%
\rule{0pt}{7.6pt}\rule[-3.2pt]{0pt}{0pt}\hspace{3pt}{\tblgroupfont Trained GPU baselines}} \\
\tblaftergroup FrameFlow (fp32, default) & 1× NVIDIA A10G (AWS
g5.xlarge) & 1.01 (0.89) & 3.70 / 0.98 (\(B = 64\)) & 5.47 / 3.43
(\(B = 16\)) & 4.2 GB VRAM & 0.96 (0.85) \\
\tblrowrule FrameFlow (bf16) & 1× NVIDIA A10G (AWS g5.xlarge) & 1.01
(0.89) & --- & 4.94 / 2.26 (\(B = 32\)) & 7.0 GB VRAM & 0.63 (0.56) \\
\tblrowrule FrameFlow (fp32, default) & 1× NVIDIA L4 (AWS g6.xlarge) &
0.80 (0.72) & 3.80 / 1.40 (\(B = 32\)) & 6.43 / 5.13 (\(B = 32\)) & 8.3
GB VRAM & 1.15 (1.03) \\
\tblrowrule FrameFlow (fp32, default) & 1× NVIDIA A100-40GB (Modal) &
2.10 (---) & 4.97 / 0.62 (\(B = 128\)) & 5.40 / 1.89 (\(B = 32\)) & 8.3
GB VRAM & 1.10 \\
\tblrowrule RFdiffusion (no native batch) & 1× NVIDIA A10G (AWS
g5.xlarge) & 1.01 (0.89) & 22.9 / --- & 46.7 / --- & 6.6 GB VRAM & 13.05
(11.54) \\
\tblrowrule RFdiffusion (no native batch) & 1× NVIDIA A100-80GB (Modal)
& 2.50 (---) & 28.4 / --- & 39.5 / --- & 6.6 GB VRAM & 27.40 \\
\end{longtable}
\endgroup

\subsubsection*{F.3 Integration steps and
equilibration}\label{app-steps}
\addcontentsline{toc}{subsubsection}{F.3 Integration steps and
equilibration}

Integration steps perform cross-token coordination and Langevin
equilibration (Section~\hyperref[sec-motifs]{3.1}), so sampling
efficiency must come from faster per-step retrieval rather than fewer
reverse steps. Unlike multi-layer neural networks that coordinate a
backbone in one forward pass, \OracleDiff{} relies on these iterative
rounds. Explicit Euler--Maruyama becomes unstable below about 205 steps
in the low-temperature regime, and even closed-form exponential SDE
integration cannot replace the equilibration~rounds.

Fewer steps or deterministic integration cut short equilibration and
lose local precision
(Fig.~\hyperref[fig-steps]{A29}\begin{paperfigure}[fig-steps]{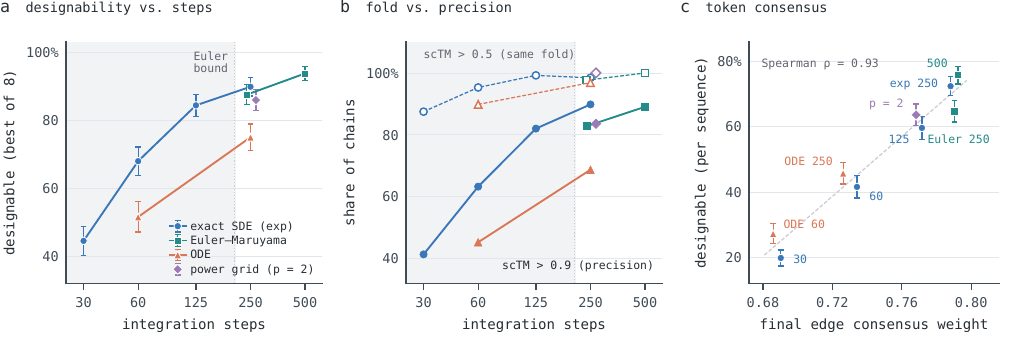}\textbf{Fig.
A29. Effect of integration steps, integrators and step placement on the
parametric chain.} Pooled over \(L = 100\) and \(200\) (64 chains each;
128 chains per point), evaluated with ProteinMPNN CA-only (8 sequences
per chain, temperature 0.1) and ESMFold v1. \textbf{a,} Designable share
(best of 8 within 2 Å CA RMSD; bars, ±1 standard error) against the
number of reverse steps for Euler--Maruyama, the exact exponential SDE
step (\texttt{exp}), deterministic probability-flow ODE and a
non-uniform power grid (\(p = 2\), \texttt{exp}, 250 steps). Shaded
region: below the explicit Euler stability limit (about 205 steps).
\textbf{b,} Fold preservation (refold TM-score to the design, scTM
\(> 0.5\); dashed, open marks) against high-precision refolds (scTM
\(> 0.9\); solid, filled marks) for the same settings; colors and marks
as in a. \textbf{c,} Per-sequence designable share (mean over the 8
sequences per chain; bars, ±1 standard error) against the final-step
mean edge consensus weight \((1 + \chi^2)^{-1}\) in the robust merge
(Spearman \(\rho = 0.93\) across the nine~settings).\end{paperfigure}).
On the parametric chain, reducing exact exponential steps lowers
designability monotonically and shifts composition toward helices as
non-local \(\beta\)-sheet pairing fails to equilibrate. Deterministic
probability-flow ODE integration lowers designability even at 250 steps
and matched composition by removing Langevin noise and locking in early
fragment conflicts; thinning low-noise steps similarly hurts
per-sequence designability, whereas 500 Euler--Maruyama steps improve it
further. Across all nine settings, global folds stay largely intact
while high-precision refolds drop sharply
(Fig.~\hyperref[fig-steps]{A29}b), collapsing onto a single monotonic
relation with final-step edge consensus weight \((1 + \chi^2)^{-1}\)
(Fig.~\hyperref[fig-steps]{A29}c).

\subsubsection*{F.4 HTMLdiffusion: in-browser sampler and
visualizer}\label{app-browser}
\addcontentsline{toc}{subsubsection}{F.4 HTMLdiffusion: in-browser
sampler and visualizer}

HTMLdiffusion runs \OracleDiff{} entirely client-side in a browser tab
with no sampling server
(Fig.~\hyperref[fig-browser]{A30}\begin{paperfigure}[fig-browser]{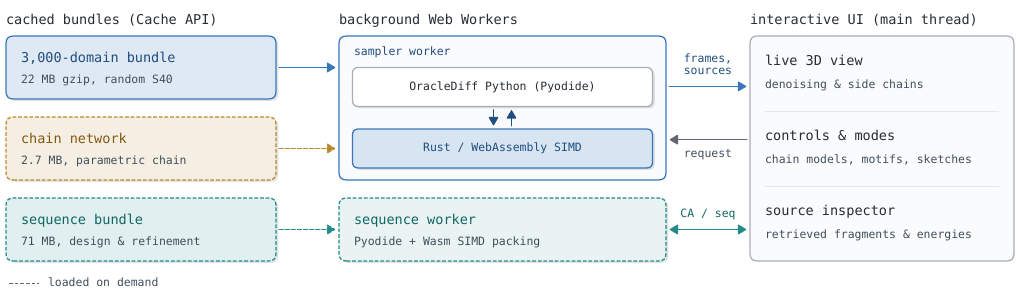}\textbf{Fig.
A30. Client-side architecture of HTMLdiffusion, the in-browser
\OracleDiff{} sampler and visualizer.} Static bundles cached via the
Cache API feed two background Web Workers running OracleDiff's Python
code in Pyodide alongside Rust/WebAssembly SIMD ports of the hot
numerical kernels. A uniform random 3,000-domain bundle drawn from
domains of 30 to 200 residues (22 MB gzipped) replaces the full
31,004-domain fragment libraries (Fig.~\hyperref[fig-compare]{3}e, f;
Table~\hyperref[tbl-speed]{A22}); the parametric chain's network (2.7
MB) and the matching sequence bundle (71 MB, used for sequence design
and refinement) load on demand~(dashed).\end{paperfigure}). Its cached
fragment-library subset keeps assets small enough for interactive
single-chain sampling in seconds to tens of seconds on a user's machine,
trading some designability for download size and speed
(Fig.~\hyperref[fig-compare]{3}e, f;
Appendix~\hyperref[app-fragment-libraries]{E.3}). On the main thread,
the interface streams backbones live in 3D as they denoise, supports
motif and topology-sketch conditioning, runs client-side sequence
design, and lets users inspect the retrieved fragments and energies
behind each~residue.

\subsection*{G. Motif scaffolding}\label{app-scaffold}
\addcontentsline{toc}{subsection}{G. Motif scaffolding}

\subsubsection*{G.1 Motif likelihood
conditioning}\label{app-scaffold-factor}
\addcontentsline{toc}{subsubsection}{G.1 Motif likelihood conditioning}

The motif multiplies each training chain's weight by the motif's
likelihood under that chain. Under the empirical denoiser, weight
\(w_j(\mathbf{x}_t)\) is the posterior probability of training chain
\(\mathbf{y}_j\) given the noisy chain \(\mathbf{x}_t\). Treating the
motif \(\mathbf{M}\) as an independent second observation with
likelihood \(\ell_j = p(\mathbf{M} \mid \mathbf{y}_j)\), Bayes' rule
gives the conditional posterior and~mean:

\[p_{\mathcal D}(\mathbf{y}_j \mid \mathbf{x}_t, \mathbf{M}) \;\propto\; w_j(\mathbf{x}_t)\, \ell_j, \qquad \mathbb{E}[\mathbf{x}_0 \mid \mathbf{x}_t, \mathbf{M}] = \frac{\sum_j w_j(\mathbf{x}_t)\, \ell_j\, \mathbf{y}_j}{\sum_{j'} w_{j'}(\mathbf{x}_t)\, \ell_{j'}} .\]

The motif likelihood is Gaussian in the motif-to-fragment distance, with
variance set by the fragment's measured error. Because the motif is
noiseless, we model the finished chain as a fragment plus an independent
Gaussian residual whose per-coordinate variance \(\tau^2\) is measured
on held-out natives: the detail omitted by the smooth template curve
\(\bar{\mathbf{y}}_j\) at the chain level, and the library's low-noise
resolution floor for local tokens. With the motif placed at residue
indices \(I\),

\[\ell_j \propto \exp\!\Big(-\frac{\mathrm{SSD}_j}{2 \tau^2}\Big),\]

where \(\mathrm{SSD}_j\) is the summed squared distance between
\(\mathbf{M}\) and the curve at \(I\) after optimal rigid-body
superposition {[}\hyperref[ref-151]{151}{]}, approximating the integral
over~poses.

The motif also enters the estimate directly. Because library fragments
match a motif only up to library resolution, once local tokens become
active the sampler replaces the estimate's motif residues with the
superposed motif. Both reweighting and replacement play distinct
roles~(Appendix~\hyperref[app-scaffold-ablations]{G.4}).

Before sampling, the motif's residue positions are chosen from their
marginal posterior over the template library. When a scaffolding problem
specifies length ranges for the scaffold segments around and between the
motif rather than fixed residue positions, the placement \(I\) carries a
prior \(p(I)\) over valid placements. Under a uniform prior over the
\(N\) training templates, the joint posterior of a placement \(I\) and
template \(\mathbf{y}_j\) given the motif \(\mathbf{M}\) is
\(p(I, j \mid \mathbf{M}) \propto p(I)\,\ell_j(I)\), where
\(\ell_j(I) = p(\mathbf{M} \mid \mathbf{y}_j, I)\) is the motif
likelihood at placement \(I\). Summing over templates gives the marginal
posterior over~placements,

\[p(I \mid \mathbf{M}) \;\propto\; p(I) \sum_{j=1}^{N} \ell_j(I),\]

which favors placements that many training templates closely
accommodate. Because the number of valid placements can be large, we
approximate this marginal by importance resampling before reverse
diffusion starts (Algorithm~\hyperref[alg-scaffold]{A3}). The proposal
\(p(I)\) cancels from the importance weight, leaving the total template
likelihood \(\sum_j \ell_j(I_k)\) for each candidate \(I_k\).

Algorithm~\hyperref[alg-scaffold]{A3} marks where the practical sampler
introduces approximations or heuristics: optimal superposition, a finite
sample of \(m\) placements, token-wise reweighting and direct motif
replacement. Appendix~\hyperref[app-tilt]{A.5} shows that multiplying
the empirical posterior weights by the motif likelihood is exact
guidance under the empirical~prior.

\subsubsection*{G.2 Scaffolding algorithm}\label{app-scaffold-algorithm}
\addcontentsline{toc}{subsubsection}{G.2 Scaffolding algorithm}

The motif-scaffolding models share the local tokens and differ at the
chain level. Appendix~\hyperref[app-models]{C.4} lists each model's
library, training set and chain~count.

The relaxed template adds placement sampling, fragment reweighting and
motif replacement to the unconditional sampler
(Algorithm~\hyperref[alg-scaffold]{A3};
Fig.~\hyperref[fig-scaffold-algorithm]{A31}\begin{paperfigure}[fig-scaffold-algorithm]{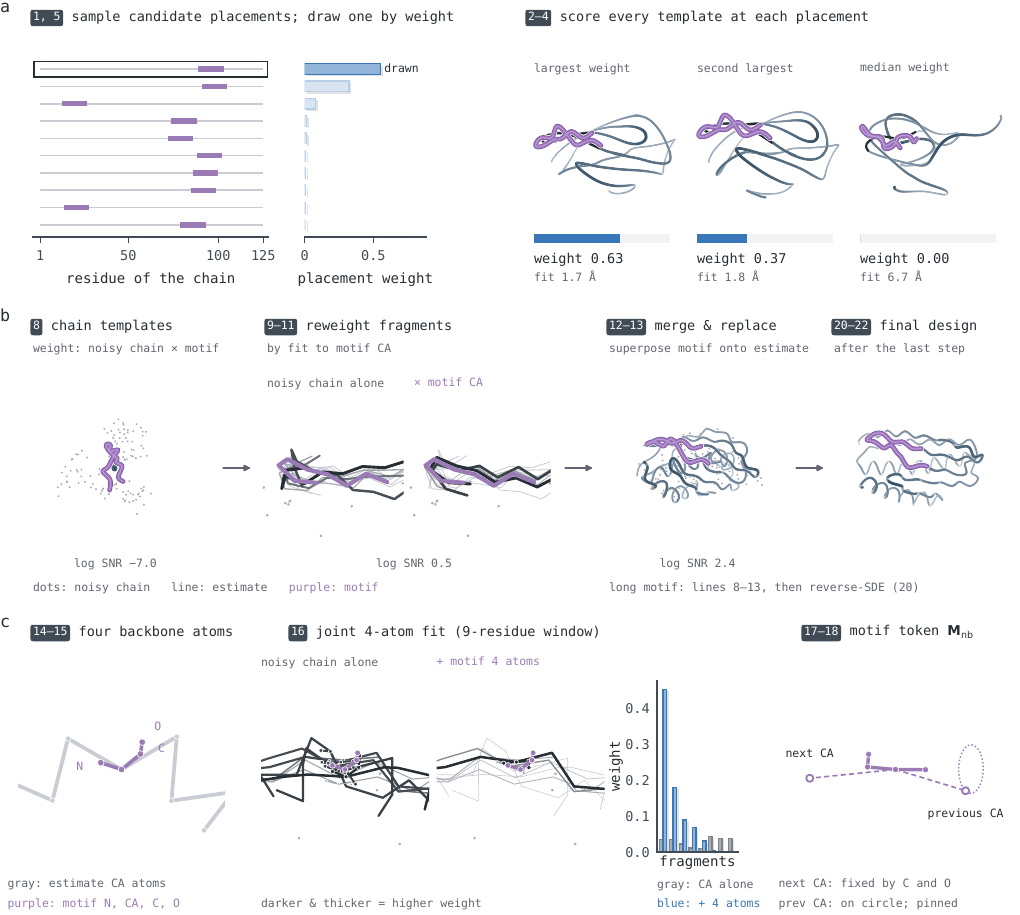}\textbf{Fig.
A31. Algorithm \hyperref[alg-scaffold]{A3} illustrated on recorded
runs.} Boxed numbers refer to lines of
Algorithm~\hyperref[alg-scaffold]{A3}. \textbf{a,} Before sampling
(lines 1--5): top 10 candidate placements ranked by marginal weight
\(p(I \mid \mathbf{M})\) and three templates scored at the drawn
placement with the motif (purple) superposed. \textbf{b,} Long-segment
motif step (lines 8--13, 20--22): template estimate, a window's
fragments before and after motif CA reweighting, merged estimate with
motif replacement, and final design. \textbf{c,} Short-segment
active-site motif step at log SNR −1.0 (lines 14--18): the residue's
four backbone atoms, a 9-residue window before and after joint four-atom
reweighting (darker and thicker = higher weight), and the exact motif
token \(\mathbf{M}_{\mathrm{nb}}\) entering
the~merge.\end{paperfigure}). For motifs with a long segment, comparison
uses CA atoms alone, which already fix local backbone orientation along
multi-residue~stretches.

Short-segment motifs are conditioned on all four backbone atoms
(Fig.~\hyperref[fig-scaffold-algorithm]{A31}c). When the longest segment
has at most 8 residues (as in active sites), single CA atoms do not
constrain side-chain orientation, which the benchmark scores via N, C
and O. The template mean's \(K\) smooth modes are Gaussian-conditioned
on the motif's CA atoms and fixed next-residue CA atoms, bending the
fold toward the motif before local windows start. Fragments covering a
motif residue are weighted by a joint rigid-body fit of CA atoms to the
noisy chain and the four backbone atoms at the motif residue to the
target motif posed in the chain's frame. The motif enters the Procrustes
merge as an exact token \(\mathbf{M}_{\mathrm{nb}}\) comprising its CA
atoms and the neighboring CA atoms implied by its backbone plane: the
next CA fixed by C and O, and the previous CA on its \(\phi\) circle
nearest the previous estimate. After geometry projections,
\(\mathbf{M}_{\mathrm{nb}}\) is reset so the design holds the motif's CA
atoms exactly (Algorithm~\hyperref[alg-scaffold]{A3}, lines~14--18).

Three empirical additions refine template selection and active-site
coverage (Fig.~\hyperref[fig-scaffold-parts]{A32}). Beyond the derived
smooth-curve fit, we add two template comparisons: per-segment
superposition of 9- to 39-residue stretches onto the template's CA atoms
(capturing secondary structure lost in the smooth curve), and
single-residue/pair comparison on four backbone atoms. When four atoms
are observed, the two shortest window lengths also run over every motif
residue from the first local-token~step.

\begin{algorithm}
\caption{Scaffolding a motif with one chain per design. Lines without a status are those of the unconditional sampler. Derived: follows from Bayes' rule. Approximation: a principled form on an inexact assumption. Heuristic: added by hand or by experiment. In \textsc{ConditionTemplates}, $\boldsymbol{\Lambda}_0$ is the prior mode-variance matrix, $\mathbf{U}_r$ restricts the $K$ smooth modes to observed indices $r$, $\mathbf{y}_r$ and $\bar{\mathbf{x}}_r$ are the posed motif and template mean at $r$, and $\varepsilon$ is the observation variance; in \textsc{ReweightFourAtom}, $\mathbf{M}$ and $\mathbf{Y}_f$ are centered $4m_f \times 3$ row matrices over covered motif residues.}
\label{alg-scaffold}
\begin{algorithmic}[1]
\Require motif $\mathbf{M}$, chain length $L$, scaffold-stretch ranges, fragment libraries $\mathcal{L}$
\State $I_1, \dots, I_m \gets$ \Call{SamplePlacements}{ranges} \Comment{approx.: draw placements}
\For{each placement $I_k$ and each template $j$}
\State $\ell_{jk} \gets$ \Call{MotifLikelihood}{$\mathbf{M}, j, I_k$} \Comment{approx.: likelihood under template}
\EndFor
\State $k \sim \mathrm{Cat}(\{p_r\}_{r=1}^m),\ p_r \propto \sum_j \ell_{jr}$;\ $I \gets I_k$;\ $\ell_j \gets \ell_{jk}$ for all $j$ \Comment{derived: sample with probability $\propto \sum_j \ell_j(I_k)$}
\State $\mathbf{x}_t \gets \mathbf{R}\mathbf{z}$ \Comment{correlated noise prior}
\For{$\lambda$ from low to high}
\State $w_j \gets w_j(\mathbf{x}_t)\,\ell_j$ \Comment{derived: weight template $j$ by motif likelihood}
\State $\mathcal{F} \gets$ \Call{RetrieveLocal}{$\mathbf{x}_t, \lambda, \mathcal{L}$} \Comment{retrieve the fragments of active local tokens}
\If{motif has a long segment}
\State $\mathcal{F} \gets$ \Call{ReweightLongMotif}{$\mathcal{F}, \mathbf{M}, I$} \Comment{approx.: multiply the weight by motif fit}
\State $\hat{\mathbf{x}}_0 \gets$ \Call{Merge}{templates, $\mathcal{F}$}
\State $\hat{\mathbf{x}}_0' \gets$ \Call{ReplaceMotif}{$\hat{\mathbf{x}}_0, \mathbf{M}, I, \lambda$} \Comment{approx.: superpose $\mathbf{M}$ in place of $\hat{\mathbf{x}}_0[I]$}
\Else \Comment{short motif: four backbone atoms (Fig.~\hyperref[fig-scaffold-algorithm]{A31}c)}
\State $\text{templates} \gets$ \Call{ConditionTemplates}{templates, $\mathbf{M}$} \Comment{approx.: condition template mean on motif CA and next CA}
\State $\mathcal{F} \gets$ \Call{ReweightFourAtom}{$\mathcal{F}, \mathbf{x}_t, \mathbf{M}, I$} \Comment{approx.: joint fit to noisy chain and four atoms}
\State $\hat{\mathbf{x}}_0 \gets$ \Call{Merge}{templates, $\mathcal{F}, \mathbf{M}_{\mathrm{nb}}$} \Comment{approx.: include $\mathbf{M}$ and neighboring CA atoms}
\State $\hat{\mathbf{x}}_0' \gets$ \Call{CorrectAndResetCA}{$\hat{\mathbf{x}}_0, \mathbf{M}_{\mathrm{nb}}, I$} \Comment{heuristic: apply corrections, reset motif CA}
\EndIf
\State $\mathbf{x}_t \gets$ \Call{ReverseSDE}{$\mathbf{x}_t, \hat{\mathbf{x}}_0', \lambda$} \Comment{reverse-SDE step}
\EndFor
\State \Return \Call{SelectFinal}{$\hat{\mathbf{x}}_0, \hat{\mathbf{x}}_0'$} \Comment{heuristic: $\hat{\mathbf{x}}_0$ if long motif, else $\hat{\mathbf{x}}_0'$}
\Function{MotifLikelihood}{$\mathbf{M}, j, I$}
\State compute smooth-curve Gaussian fit $\exp(-\mathrm{SSD}_j / 2\tau^2)$ at placement $I$ \Comment{Appendix~\hyperref[app-scaffold-factor]{G.1}}
\State multiply by per-segment CA fits (lengths 9–39) and 4-atom residue/pair fits
\State \Return $\ell_j(I)$
\EndFunction
\Function{ReweightLongMotif}{$\mathcal{F}, \mathbf{M}, I$}
\For{each fragment $f \in \mathcal{F}$ overlapping $I$}
\State $w_f \gets w_f \exp(-\mathrm{SSD}(f, \mathbf{M}) / 2\tau_f^2)$ \Comment{CA superposition; library floor $\tau_f^2$}
\EndFor
\State \Return $\mathcal{F}$
\EndFunction
\Function{ConditionTemplates}{$\text{templates}, \mathbf{M}$}
\State pose motif CA and C,O-fixed next CA onto template mean $\bar{\mathbf{x}}$ at observed indices $r$
\State $\Delta \mathbf{c} \gets \boldsymbol{\Lambda}_0 \mathbf{U}_r^\top (\mathbf{U}_r \boldsymbol{\Lambda}_0 \mathbf{U}_r^\top + \varepsilon\mathbf{I})^{-1} (\mathbf{y}_r - \bar{\mathbf{x}}_r)$ \Comment{Gaussian update on $K$ smooth modes}
\State \Return $\bar{\mathbf{x}} + \mathbf{U}\Delta \mathbf{c}$
\EndFunction
\Function{ReweightFourAtom}{$\mathcal{F}, \mathbf{x}_t, \mathbf{M}, I$}
\State pose motif N, CA, C, O in chain frame by superposing $\mathbf{M}_{\mathrm{CA}}$ onto previous estimate
\For{each fragment $f \in \mathcal{F}$ overlapping $I$}
\State add $\mathbf{Y}_f^\top \mathbf{M} / \tau_f^2$ to alignment matrix $\mathbf{F}_f = \mathbf{y}_f^\top \boldsymbol{\Lambda}\mathbf{P}_c$ in \Call{Retrieve}{} \Comment{joint fit of CA and 4 atoms}
\EndFor
\State \Return reweighted $\mathcal{F}$
\EndFunction
\Function{CorrectAndResetCA}{$\hat{\mathbf{x}}_0, \mathbf{M}_{\mathrm{nb}}, I$}
\State run excluded-volume, bond-length and 1–3 CA minimum-distance projections on $\hat{\mathbf{x}}_0$
\State reset $\mathbf{M}_{\mathrm{nb}}$ (motif CA and implied neighbor CA) to their exact positions
\State \Return $\hat{\mathbf{x}}_0$
\EndFunction
\end{algorithmic}
\end{algorithm}

In the parametric chain, the chain-level network is conditioned by
guidance or by training. In the guided variant, the motif likelihood is
evaluated at the network's estimate, averaged over valid placements, and
backpropagated to guide the smoothest modes; the twisted diffusion
sampler {[}\hyperref[ref-64]{64}{]} corrects this mean-estimate
approximation using 8 weighted chains per design. In the motif-trained
variant, the network takes the motif (all atoms and residue types) at
every step with a pre-sampled placement and generates one chain per
design without guidance. It is trained on one to three contiguous
segments of 8 to 40 residues sampled along training chains without
requiring spatial proximity, leaving single-residue active sites and
spatially clustered benchmark motifs outside its training distribution.
In both variants, local tokens condition on the motif as in the
relaxed~template.

In the template-free variants, motif placements are drawn uniformly over
the benchmark's valid scaffold-length ranges because no chain templates
are retrieved. The motif conditions every local token and \(L/2\) window
through the same likelihood reweighting and direct motif replacement as
in the relaxed template, using CA atoms for long-segment motifs and all
four backbone atoms for short-segment motifs. Template-free with
refinement (single-chain adaptive refinement, returning every started
chain) and template-free with selection (three-stage batch selection,
returning 1 of 16 started chains) use their unconditional settings and
energies (Appendix~\hyperref[app-template-free]{C.2}), without
MotifBench hyperparameter~tuning.

\subsubsection*{G.3 Benchmark protocol and
baselines}\label{app-scaffold-protocol}
\addcontentsline{toc}{subsubsection}{G.3 Benchmark protocol and
baselines}

All methods are scored by one shared evaluation script. MotifBench
{[}\hyperref[ref-65]{65}{]} comprises 30 cases grouped by motif segment
count, fixing total length while leaving motif placement to the method.
ProteinMPNN holds motif residue types fixed where required, and figures
report the lowest refold scRMSD among sequences passing the benchmark's
criteria (Appendix~\hyperref[app-metrics]{C.5}). For a common sequence
designer, all methods, including the three full-backbone baselines, are
evaluated with ProteinMPNN's CA-only weights on CA coordinates
(Appendix~\hyperref[app-metrics]{C.5}); each baseline's MotifBench score
is at least as high as with full-backbone
weights~(Table~\hyperref[tbl-scaffold-designers]{A23}).

\begingroup\fontsize{7}{8.4}\selectfont\ttfamily\setlength{\tabcolsep}{3pt}\renewcommand{\arraystretch}{1.02}\wholetable
\begin{longtable}[]{@{}
  >{\raggedright\arraybackslash}p{(\linewidth - 16\tabcolsep) * \real{0.1577}}
  >{\raggedright\arraybackslash}p{(\linewidth - 16\tabcolsep) * \real{0.1464}}
  >{\raggedright\arraybackslash}p{(\linewidth - 16\tabcolsep) * \real{0.0901}}
  >{\raggedright\arraybackslash}p{(\linewidth - 16\tabcolsep) * \real{0.1014}}
  >{\raggedright\arraybackslash}p{(\linewidth - 16\tabcolsep) * \real{0.0789}}
  >{\raggedright\arraybackslash}p{(\linewidth - 16\tabcolsep) * \real{0.1126}}
  >{\raggedright\arraybackslash}p{(\linewidth - 16\tabcolsep) * \real{0.0901}}
  >{\raggedright\arraybackslash}p{(\linewidth - 16\tabcolsep) * \real{0.1014}}
  >{\raggedright\arraybackslash}p{(\linewidth - 16\tabcolsep) * \real{0.1014}}@{}}
\caption{\tabletarget{tbl-scaffold-designers}Rows of Figs.
\hyperref[fig-motif-scaffolding]{4}c and
\hyperref[fig-scaffold-every-case]{A33}a under both ProteinMPNN weights
(Appendix \hyperref[app-metrics]{C.5}), on the same backbones with
separate sequence draws. Figures show CA-only rows; for the earlier
models, full-backbone weights use reconstructed N, C and O for
\OracleDiff{} and each baseline's own backbone atoms (template-free with
refinement and with selection are evaluated with CA-only weights
only).}\tabularnewline
\toprule\noalign{}
\begin{minipage}[b]{\linewidth}\raggedright
{\tblheadfont Method}
\end{minipage} & \begin{minipage}[b]{\linewidth}\raggedright
{\tblheadfont Designer}
\end{minipage} & \begin{minipage}[b]{\linewidth}\raggedright
{\tblheadfont Success rate, \%}
\end{minipage} & \begin{minipage}[b]{\linewidth}\raggedright
{\tblheadfont Distinct successes}
\end{minipage} & \begin{minipage}[b]{\linewidth}\raggedright
{\tblheadfont Cases solved}
\end{minipage} & \begin{minipage}[b]{\linewidth}\raggedright
{\tblheadfont MotifBench score}
\end{minipage} & \begin{minipage}[b]{\linewidth}\raggedright
{\tblheadfont Designs that refold}
\end{minipage} & \begin{minipage}[b]{\linewidth}\raggedright
{\tblheadfont New successes}
\end{minipage} & \begin{minipage}[b]{\linewidth}\raggedright
{\tblheadfont Distinct new successes}
\end{minipage} \\
\midrule\noalign{}
\endfirsthead
\toprule\noalign{}
\begin{minipage}[b]{\linewidth}\raggedright
{\tblheadfont Method}
\end{minipage} & \begin{minipage}[b]{\linewidth}\raggedright
{\tblheadfont Designer}
\end{minipage} & \begin{minipage}[b]{\linewidth}\raggedright
{\tblheadfont Success rate, \%}
\end{minipage} & \begin{minipage}[b]{\linewidth}\raggedright
{\tblheadfont Distinct successes}
\end{minipage} & \begin{minipage}[b]{\linewidth}\raggedright
{\tblheadfont Cases solved}
\end{minipage} & \begin{minipage}[b]{\linewidth}\raggedright
{\tblheadfont MotifBench score}
\end{minipage} & \begin{minipage}[b]{\linewidth}\raggedright
{\tblheadfont Designs that refold}
\end{minipage} & \begin{minipage}[b]{\linewidth}\raggedright
{\tblheadfont New successes}
\end{minipage} & \begin{minipage}[b]{\linewidth}\raggedright
{\tblheadfont Distinct new successes}
\end{minipage} \\
\midrule\noalign{}
\endhead
\bottomrule\noalign{}
\endlastfoot
Template-free + refinement, 1 chain & CA-only & 3.6 & 67 & 8 & 9.8 & 578
& 39 & 36 \\
\tblrowrule Template-free + selection, staged & CA-only & 4.4 & 99 & 10
& 12.5 & 845 & 44 & 44 \\
\tblrowrule Relaxed template, 1 chain & CA-only & 10.7 & 69 & 11 & 12.3
& 1,256 & 17 & 16 \\
\tblrowrule Relaxed template, 1 chain & full backbone & 10.1 & 58 & 10 &
10.7 & 1,054 & 14 & 14 \\
\tblrowrule Relaxed template, 8 chains & CA-only & 15.1 & 106 & 12 &
15.3 & 1,515 & 50 & 37 \\
\tblrowrule Relaxed template, 8 chains & full backbone & 13.3 & 88 & 12
& 14.1 & 1,300 & 37 & 30 \\
\tblrowrule Parametric chain, 8 chains & CA-only & 10.5 & 153 & 10 &
14.8 & 1,134 & 76 & 55 \\
\tblrowrule Parametric chain, 8 chains & full backbone & 8.5 & 135 & 8 &
12.4 & 874 & 48 & 37 \\
\tblrowrule Parametric chain, motif-trained & CA-only & 11.6 & 137 & 11
& 16.1 & 1,191 & 76 & 45 \\
\tblrowrule Parametric chain, motif-trained & full backbone & 10.5 & 129
& 10 & 14.5 & 952 & 60 & 39 \\
\tblrowrule Chroma & CA-only & 1.7 & 16 & 5 & 4.0 & 112 & 11 & 10 \\
\tblrowrule Chroma & full backbone & 1.3 & 8 & 5 & 2.6 & 71 & 3 & 3 \\
\tblrowrule FrameDiff, 8 chains & CA-only & 1.5 & 31 & 7 & 6.8 & 934 &
11 & 11 \\
\tblrowrule FrameDiff, 8 chains & full backbone & 1.0 & 20 & 6 & 5.0 &
661 & 4 & 4 \\
\tblrowrule RFdiffusion & CA-only & 19.3 & 229 & 16 & 23.0 & 2,309 & 184
& 140 \\
\tblrowrule RFdiffusion & full backbone & 18.4 & 234 & 16 & 22.9 & 2,128
& 167 & 138 \\
\end{longtable}
\endgroup

Source-protein relatives are excluded from each case's library. The
motif-scaffolding models (template-free with refinement, template-free
with selection, relaxed template {[}1- and 8-chain{]}, guided parametric
chain and motif-trained parametric chain;
Appendix~\hyperref[app-models]{C.4}) draw tokens from
\texttt{cath\_s40:random} (Table~\hyperref[tbl-data]{A11}) minus domains
from the motif's PDB entry or aligning to any source chain at \(\ge\)
30\% local sequence identity {[}\hyperref[ref-152]{152}{]}. This removes
at most 58 domains per case; more distant relatives can
remain~(Appendix~\hyperref[app-scaffold-results]{G.5}).

\textbf{Metrics, figure selection and confidence intervals.} Distinct
successes are structural clusters among a case's successes
(Appendix~\hyperref[app-metrics]{C.5}). A case's MotifBench score
averages \(110\,u / (5 + u)\) over random halves of its designs (\(u\)
distinct successes per half), and the benchmark score averages over
cases. Across all methods, a success is new if its TM-score to every
chain in our full training set (including excluded source relatives) is
below 0.6; baseline training sets do not exclude source relatives and
include chains absent from our training set.
Figs.~\hyperref[fig-motif-scaffolding]{4}b and
\hyperref[fig-scaffold-nearest-chains]{A34} plot each case's median
success by nearest-training-chain TM-score to avoid visual selection.
Error bars in Fig.~\hyperref[fig-motif-scaffolding]{4}c are 95\%
intervals over fresh designs of the same cases (binomial per case for
success rate, split variance for MotifBench score, exact Poisson for
distinct new successes), excluding retraining~variance.

Hyperparameters are tuned on 12 of the 30 cases. These 12 cases (4 per
segment group, excluding trivially solved cases and cases unsolved by an
initial run, RFdiffusion and the native scaffold) are fixed before
search (Appendix~\hyperref[app-agent-hillclimb]{D}) and evaluated with
full-backbone weights; two remaining cases share a motif with a tuning
case at a different length. Template-free with refinement and
template-free with selection are not tuned on these cases and run with
their unconditional~settings.

\textbf{Baseline runs.} Baselines run from their public releases listed
in Table~\hyperref[tbl-other-methods]{A15} under the same evaluation
script: RFdiffusion {[}\hyperref[ref-4]{4}{]} with uniformly sampled
placements (scoring 22.9 under full-backbone weights vs.~21.95 on the
leaderboard; the small-motif checkpoint is not used); Chroma
{[}\hyperref[ref-3]{3}{]} on the same placements; and FrameDiff with the
twisted diffusion sampler {[}\hyperref[ref-64]{64},
\hyperref[ref-66]{66}{]} returning 1 of 8 chains per design, using
uniformly sampled placements on 5 multi-segment motifs where enumerating
all placements is~intractable.

\subsubsection*{G.4 Ablations}\label{app-scaffold-ablations}
\addcontentsline{toc}{subsubsection}{G.4 Ablations}

Reweighting retrieval and replacing motif residues in the estimate play
distinct roles
(Fig.~\hyperref[fig-scaffold-parts]{A32}\begin{paperfigure}[fig-scaffold-parts]{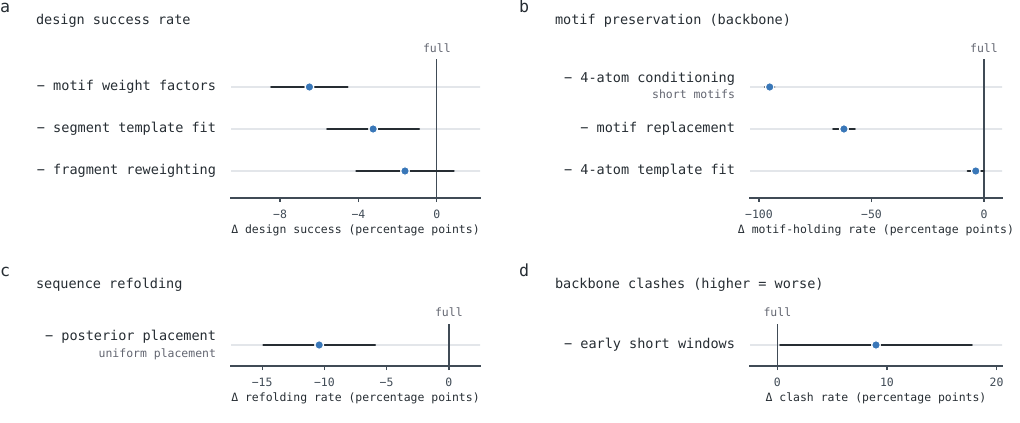}\textbf{Fig.
A32. Ablation of motif-scaffolding components.} Change when removing one
component relative to the full method (vertical line at 0;
two-proportion 95\% intervals), grouped by metric: \textbf{a,} design
success rate (\(n = 800\)); \textbf{b,} backbones preserving the motif
(\(n = 400\); \(n = 300\) for 4-atom template fit); \textbf{c,} designed
sequences that refold when sampling placements uniformly instead of from
their posterior (\(n = 480\)); \textbf{d,} clashing backbones (higher =
worse) when removing early short windows over motif residues
(\(n = 200\)). Rows come from separate runs on subsets of the 12 tuning
cases using full-backbone weights and are not directly comparable across
rows (the placement row predates later additions, and the 4-atom
comparison also differs in local-token
fragment~tolerance).\end{paperfigure}). Without motif replacement,
almost no sampled backbone preserves the motif; without weight factors,
few designs succeed, primarily because designed sequences fail to
refold. The empirical modifications of
Appendix~\hyperref[app-scaffold-algorithm]{G.2} each move their target
measures in the intended direction, with a modest gain from the third
template~comparison.

Conditioning the relaxed template on active-site side chains did not
improve performance. The relaxed template conditions on motif backbone
atoms only; several attempts to add side-chain conditioning improved
neither refolding rates nor the MotifBench score and are left to
future~work.

\subsubsection*{G.5 Detailed results}\label{app-scaffold-results}
\addcontentsline{toc}{subsubsection}{G.5 Detailed results}

Performance varies widely across cases, with OracleDiff's main gap
against RFdiffusion on two-segment motifs
(Fig.~\hyperref[fig-scaffold-every-case]{A33}\begin{paperfigure}[fig-scaffold-every-case]{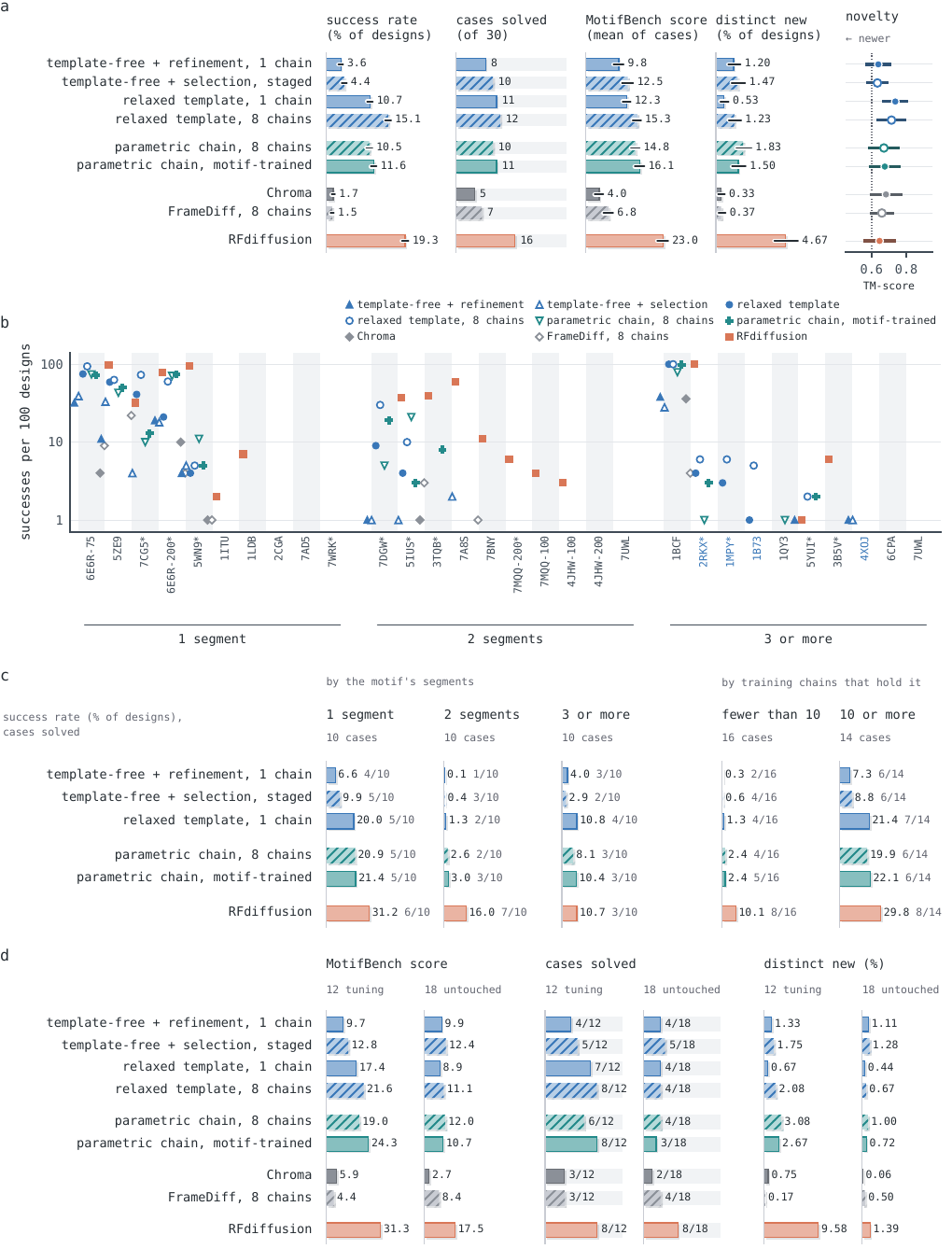}\textbf{Fig.
A33. Per-case results across all 30 MotifBench cases.} \textbf{a,} All
rows of Fig.~\hyperref[fig-motif-scaffolding]{4}c plus the 8-chain
relaxed template (Appendix~\hyperref[app-models]{C.4}), on the same
metrics. \textbf{b,} Successes per case grouped by segment count;
asterisks mark the 12 tuning cases, missing marks indicate zero
successes, and blue labels mark cases solved only by \OracleDiff{}.
\textbf{c,} Success rate and solved-case count for \OracleDiff{} chain
models and RFdiffusion, split by segment group (left) and by whether
fewer than ten training chains hold the motif (right;
Fig.~\hyperref[fig-scaffold-hosts]{A35}). \textbf{d,} All nine rows
(including template-free with refinement and with selection) split
between the 12 tuning and 18 untouched cases, showing MotifBench score,
cases solved and distinct new successes as a share of designs (tuning /
untouched counts: 25 / 12 for 8-chain relaxed template, 37 / 18 for
guided parametric chain, and 32 / 13 for motif-trained
parametric~chain).\end{paperfigure}). Across all methods, a small subset
of cases accounts for most successes while several cases go unsolved by
every method (Fig.~\hyperref[fig-scaffold-every-case]{A33}b). On
one-segment motifs, \OracleDiff{} solves nearly as many cases as
RFdiffusion; on two-segment motifs, RFdiffusion solves most cases while
\OracleDiff{} solves only a few
(Fig.~\hyperref[fig-scaffold-every-case]{A33}c). On motifs with three or
more segments, the relaxed template matches or exceeds RFdiffusion in
both cases solved and success rate---though nearly all successes come
from a single case (1BCF)---and \OracleDiff{} solves four cases that no
baseline solves (including one solved only by the template-free
variants). Performance also tracks whether training chains accommodate
the motif, dropping sharply across \OracleDiff{} models when few
training chains hold the motif
(Fig.~\hyperref[fig-scaffold-every-case]{A33}c, right). As a check on
hyperparameter tuning (Appendix~\hyperref[app-scaffold-protocol]{G.3}),
splitting MotifBench into the 12 tuning cases and the remaining
untouched cases lowers scores for RFdiffusion as well as the
template-based and parametric-chain models because most universally
unsolved cases lie in the untouched split
(Fig.~\hyperref[fig-scaffold-every-case]{A33}d). On the untouched split,
the untuned template-free variants maintain their scores (with
template-free with selection leading \OracleDiff{}), the relaxed
template still outperforms Chroma, and the guided parametric chain still
outperforms FrameDiff, whereas the motif-trained parametric chain falls
behind the guided~variant.

\begin{paperfigure}[fig-scaffold-nearest-chains]{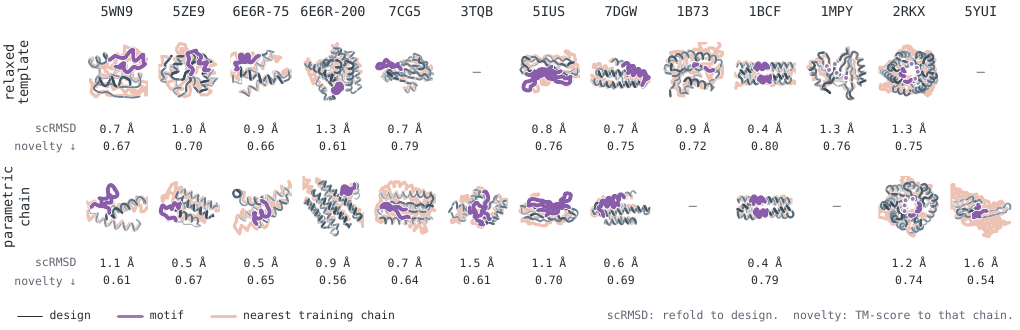}

\textbf{Fig. A34. Successes superposed on their nearest training
chains.} Median success for each solved case
(Appendix~\hyperref[app-scaffold-protocol]{G.3}) superposed on its
nearest training chain by TM-score (pale); dashes mark unsolved cases.
Parametric-chain designs shown are from the motif-trained variant.
scRMSD is refold distance to design, and novelty (↓) is max TM to
training chains (new when below 0.6). Across all successes, the maximum
training-chain TM-score is 0.90 for the relaxed template (321 successes)
and 0.85 for the parametric chain~(348).

\end{paperfigure}

Every case solved by the non-parametric \OracleDiff{} models has a
training chain already holding the motif
(Fig.~\hyperref[fig-scaffold-hosts]{A35}\begin{paperfigure}[fig-scaffold-hosts]{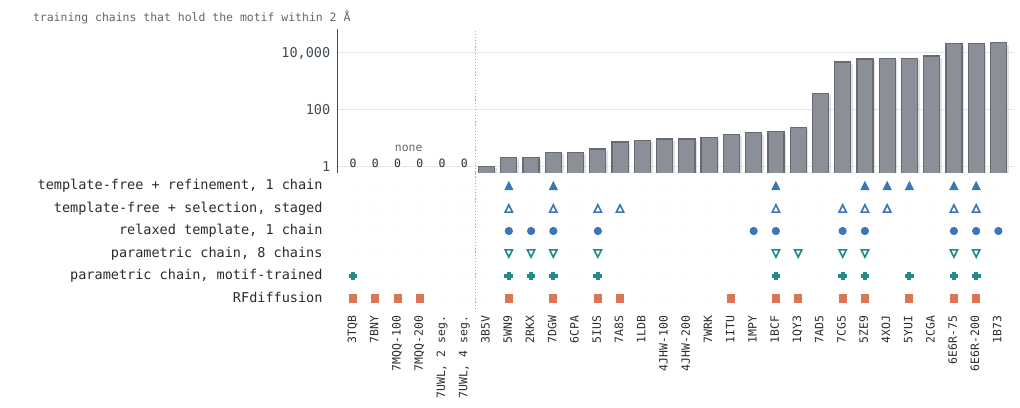}\textbf{Fig.
A35. Training chains holding each motif.} The 30 cases ordered by count
of training chains holding the motif within 2 Å (log scale; six cases
have none). Markers below show methods with at least one success among
100 designs per case (hollow marks, multi-chain selection or guidance).
RFdiffusion is a reference only because host chains are counted in our
training set rather than~RFdiffusion's.\end{paperfigure}). After
excluding source-protein relatives, a training chain holds a motif if it
matches every motif segment on consecutive residues in order within the
allowed ranges, with N, CA and C within 2 Å of the motif under one
superposition. Many cases with host chains still go unsolved. The guided
parametric chain also solves no case without a host chain, whereas the
motif-trained parametric chain solves~one.

\subsection*{H. Topology sketches}\label{app-sketches}
\addcontentsline{toc}{subsection}{H. Topology sketches}

\subsubsection*{H.1 Sketch conditioning at the chain
level}\label{app-sketches-chain-level}
\addcontentsline{toc}{subsubsection}{H.1 Sketch conditioning at the
chain level}

A sketch replaces training chains as the sole chain template
(Appendix~\hyperref[app-models]{C.4}). Each sketch in
Section~\hyperref[sec-sketch]{4.2} is built from a sequence-ordered list
of helices and strands specifying lengths, orientations and layer
positions (Fig.~\hyperref[fig-sketch]{5}a). Its \(K\) smoothest modes
fill the chain-level slot of the chain-template method up to the
hand-over, with all remaining slots unchanged
(Table~\hyperref[tbl-chain-slots]{A9};
Appendix~\hyperref[app-sampling-setup]{C.1}). The template posterior
integrates over rotations without reflections so every parallel-strand
crossover retains the sketch's handedness; local tokens build all fine
geometry from \texttt{cath\_s40:random}
(Table~\hyperref[tbl-data]{A11}).

\subsubsection*{H.2 New topologies from single-sheet
sketches}\label{app-sketches-single-sheet}
\addcontentsline{toc}{subsubsection}{H.2 New topologies from
single-sheet sketches}

A topology is counted as new when its graph edit distance to every
training chain exceeds 0.25. Because TM-score compares coordinates, a
sample can fall below 0.6 max TM while sharing a training chain's
secondary-structure arrangement. We therefore represent each CA trace as
an ordered topology graph (vertices for helices and paired strands in
sequence order; edges for strand pairings, orientations, crossover
handedness and inter-element packing, with borderline elements and
contacts treated as wildcards) and measure normalized graph edit
distance {[}\hyperref[ref-71]{71}{]}. The comparison includes training
chains of any length (plus the additional domains seen by the parametric
chain's network, Table~\hyperref[tbl-sketch-random]{A24}); the threshold
is set above the discretization noise between designable samples and
their refolds within 2 Å, and Fig.~\hyperref[fig-sketch-cutoffs]{A37}b
sweeps this tolerance across the full~range.

\textbf{Sketch selection (Fig.
\hyperref[fig-sketch-lot]{A36}\begin{paperfigure}[fig-sketch-lot]{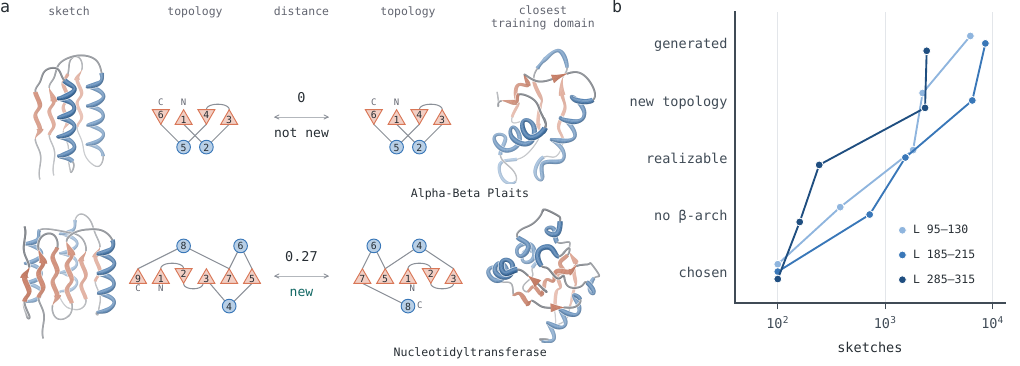}\textbf{Fig.
A36. Selection of the sketches in Fig. \hyperref[fig-sketch]{5}d.}
\textbf{a,} Two sketches and their closest training domains (outer),
topologies drawn as in Fig.~\hyperref[fig-sketch]{5}a (inner), and
topology distances (new \textgreater{} 0.25): top, the ferredoxin-like
sketch of Fig.~\hyperref[fig-leave-fold-out]{A39}a; bottom, a selected
\(L = 101\) sketch. \textbf{b,} Sketches retained after each filter at
the three length~ranges.\end{paperfigure}).} Sketches are filtered
before sampling for novel topology
(Fig.~\hyperref[fig-sketch-lot]{A36}a) and local library realizability
(adjacent elements and contacts matching library fragments). Sketches
with \(\beta\)-arches are excluded because pilot runs showed lower
designability per added arch, even though arches produce more novel
strand orders. From the remaining pool, 100 sketches per length range
are drawn at random across strand and helix counts and evaluated
(Fig.~\hyperref[fig-sketch]{5}d), whereas the three examples in
Fig.~\hyperref[fig-sketch]{5}b were hand-selected from early pilot runs
(showing each sketch's most novel designable~sample).

\textbf{Comparison with unconditional models.} Nearly all
sketch-conditioned samples match their input sketch's topology within
the 0.25 edit-distance tolerance and have \(\alpha\)/\(\beta\)
secondary-structure composition
(Fig.~\hyperref[fig-sketch-cutoffs]{A37}\begin{paperfigure}[fig-sketch-cutoffs]{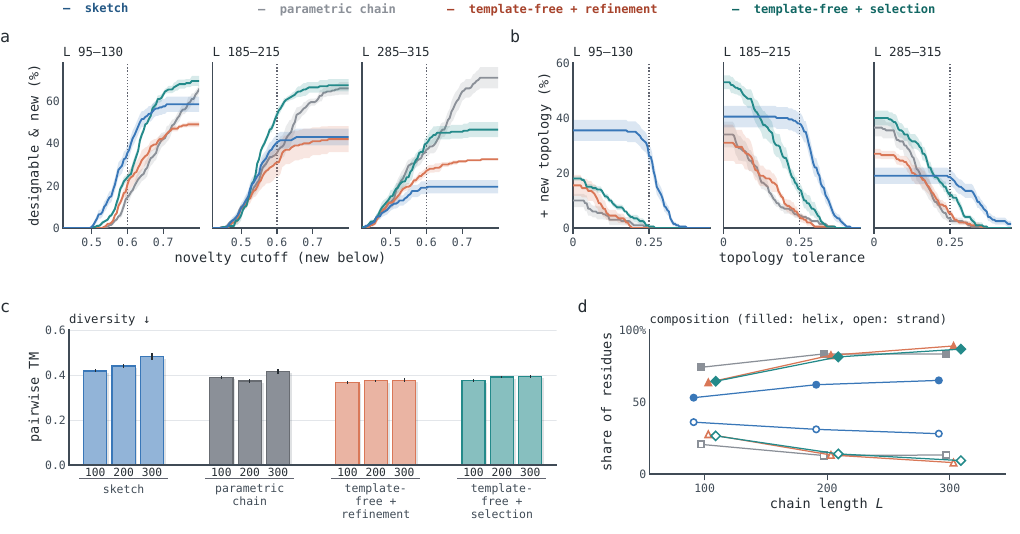}\textbf{Fig.
A37. Cutoff sensitivity, topology novelty, diversity and composition for
Fig. \hyperref[fig-sketch]{5}d.} Blue, sketch-conditioned (100 random
sketches per length range, 2 chains each); gray, parametric chain
(matched lengths near \(L = 100, 200\) and \(300\)); terracotta,
template-free with refinement; teal, template-free with selection (200
chains per sampler and length; 4 seeds, 50 chains per seed for
unconditional models); 1 CA-only ProteinMPNN sequence per chain.
\textbf{a,} Percent of chains that are designable and below each max-TM
cutoff (dotted, 0.6). \textbf{b,} Subset of a at the 0.6 max-TM cutoff
whose topology distance to every training chain exceeds the tolerance
(dotted, 0.25). \textbf{c,} Mean pairwise TM-score among designable
chains (diversity ↓; error bars, standard error over sketches or seeds).
\textbf{d,} Helix (filled) and strand (open) residue fractions. Bands,
standard error over sketches or~seeds.\end{paperfigure}d;
Table~\hyperref[tbl-sketch-random]{A24}). Across novelty cutoffs,
unconditional template-free with selection produces more designable, new
chains near \(L = 200\) and \(300\)
(Fig.~\hyperref[fig-sketch-cutoffs]{A37}a), while across topology
tolerances sketch conditioning yields more designable chains with new
topologies at every length than the parametric chain and both
template-free variants (Fig.~\hyperref[fig-sketch-cutoffs]{A37}b); by
contrast, the unconditional chain-template method rarely leaves training
topologies. Designable chains from the unconditional models are somewhat
more structurally diverse than those from single-sheet
\(\alpha\)/\(\beta\) sketches, especially near \(L = 300\)
(Fig.~\hyperref[fig-sketch-cutoffs]{A37}c).

\Needspace{166pt}\begingroup\fontsize{7}{8.4}\selectfont\ttfamily\setlength{\tabcolsep}{3pt}\renewcommand{\arraystretch}{1.02}
\begin{longtable}[]{@{}
  >{\raggedright\arraybackslash}p{(\linewidth - 16\tabcolsep) * \real{0.0726}}
  >{\raggedright\arraybackslash}p{(\linewidth - 16\tabcolsep) * \real{0.1724}}
  >{\raggedright\arraybackslash}p{(\linewidth - 16\tabcolsep) * \real{0.1180}}
  >{\raggedright\arraybackslash}p{(\linewidth - 16\tabcolsep) * \real{0.0998}}
  >{\raggedright\arraybackslash}p{(\linewidth - 16\tabcolsep) * \real{0.0907}}
  >{\raggedright\arraybackslash}p{(\linewidth - 16\tabcolsep) * \real{0.0998}}
  >{\raggedright\arraybackslash}p{(\linewidth - 16\tabcolsep) * \real{0.0907}}
  >{\raggedright\arraybackslash}p{(\linewidth - 16\tabcolsep) * \real{0.1180}}
  >{\raggedright\arraybackslash}p{(\linewidth - 16\tabcolsep) * \real{0.1180}}@{}}
\caption{\tabletarget{tbl-sketch-random}Values of Fig.
\hyperref[fig-sketch]{5}d under ProteinMPNN's CA-only (shown in figure)
and full-backbone weights (Appendix \hyperref[app-metrics]{C.5}) on the
same chains (200 chains per sampler and length). Designable, designable
and new, and designable, new (max TM \textless{} 0.6) with a new
topology (Fig. \hyperref[fig-sketch-cutoffs]{A37}b at 0.25): percent of
chains, mean ± standard error. Novelty and diversity: mean max TM and
mean pairwise TM-score of designable chains.}\tabularnewline
\toprule\noalign{}
\begin{minipage}[b]{\linewidth}\raggedright
{\tblheadfont Length}
\end{minipage} & \begin{minipage}[b]{\linewidth}\raggedright
{\tblheadfont Sampler}
\end{minipage} & \begin{minipage}[b]{\linewidth}\raggedright
{\tblheadfont Designer}
\end{minipage} & \begin{minipage}[b]{\linewidth}\raggedright
{\tblheadfont Designable, \%}
\end{minipage} & \begin{minipage}[b]{\linewidth}\raggedright
{\tblheadfont Designable and new, \%}
\end{minipage} & \begin{minipage}[b]{\linewidth}\raggedright
{\tblheadfont Designable, new and a new topology, \%}
\end{minipage} & \begin{minipage}[b]{\linewidth}\raggedright
{\tblheadfont Designable chains}
\end{minipage} & \begin{minipage}[b]{\linewidth}\raggedright
{\tblheadfont Novelty, TM-score}
\end{minipage} & \begin{minipage}[b]{\linewidth}\raggedright
{\tblheadfont Diversity, TM-score}
\end{minipage} \\
\midrule\noalign{}
\endfirsthead
\toprule\noalign{}
\begin{minipage}[b]{\linewidth}\raggedright
{\tblheadfont Length}
\end{minipage} & \begin{minipage}[b]{\linewidth}\raggedright
{\tblheadfont Sampler}
\end{minipage} & \begin{minipage}[b]{\linewidth}\raggedright
{\tblheadfont Designer}
\end{minipage} & \begin{minipage}[b]{\linewidth}\raggedright
{\tblheadfont Designable, \%}
\end{minipage} & \begin{minipage}[b]{\linewidth}\raggedright
{\tblheadfont Designable and new, \%}
\end{minipage} & \begin{minipage}[b]{\linewidth}\raggedright
{\tblheadfont Designable, new and a new topology, \%}
\end{minipage} & \begin{minipage}[b]{\linewidth}\raggedright
{\tblheadfont Designable chains}
\end{minipage} & \begin{minipage}[b]{\linewidth}\raggedright
{\tblheadfont Novelty, TM-score}
\end{minipage} & \begin{minipage}[b]{\linewidth}\raggedright
{\tblheadfont Diversity, TM-score}
\end{minipage} \\
\midrule\noalign{}
\endhead
\bottomrule\noalign{}
\endlastfoot
near 100 & sketch-conditioned & CA-only & 58.5 ± 3.6 & 35.5 ± 3.8 & 26.0
± 3.5 & 117 & 0.586 ± 0.006 & 0.418 ± 0.004 \\
\tblrowrule near 100 & sketch-conditioned & full backbone & 45.0 ± 3.9 &
25.5 ± 3.4 & 20.5 ± 3.3 & 90 & 0.589 ± 0.006 & 0.417 ± 0.004 \\
\tblrowrule near 100 & parametric chain & CA-only & 69.0 ± 2.5 & 14.5 ±
3.1 & 0.0 ± 0.0 & 138 & 0.678 ± 0.006 & 0.390 ± 0.003 \\
\tblrowrule near 100 & parametric chain & full backbone & 55.5 ± 1.9 &
13.5 ± 2.4 & 0.0 ± 0.0 & 111 & 0.677 ± 0.007 & 0.387 ± 0.006 \\
\tblrowrule near 100 & template-free + refinement & CA-only & 49.0 ± 1.3
& 20.5 ± 4.6 & 0.0 ± 0.0 & 98 & 0.624 ± 0.010 & 0.367 ± 0.002 \\
\tblrowrule near 100 & template-free + refinement & full backbone & 37.5
± 3.9 & 17.0 ± 1.9 & 0.0 ± 0.0 & 75 & 0.620 ± 0.005 & 0.362 ± 0.001 \\
\tblrowrule near 100 & template-free + selection & CA-only & 69.5 ± 2.4
& 24.0 ± 1.4 & 0.5 ± 0.5 & 139 & 0.625 ± 0.004 & 0.374 ± 0.004 \\
\tblrowrule near 100 & template-free + selection & full backbone & 55.5
± 2.6 & 12.5 ± 1.7 & 0.5 ± 0.5 & 111 & 0.637 ± 0.003 & 0.382 ± 0.004 \\
\tblrowrule near 200 & sketch-conditioned & CA-only & 43.0 ± 4.0 & 40.5
± 3.9 & 38.0 ± 4.0 & 86 & 0.537 ± 0.006 & 0.440 ± 0.006 \\
\tblrowrule near 200 & sketch-conditioned & full backbone & 35.5 ± 3.8 &
32.0 ± 3.7 & 28.5 ± 3.6 & 71 & 0.540 ± 0.008 & 0.442 ± 0.008 \\
\tblrowrule near 200 & parametric chain & CA-only & 66.0 ± 2.9 & 35.5 ±
5.1 & 4.5 ± 1.0 & 132 & 0.590 ± 0.007 & 0.373 ± 0.005 \\
\tblrowrule near 200 & parametric chain & full backbone & 43.5 ± 3.9 &
18.5 ± 3.3 & 1.0 ± 1.0 & 87 & 0.614 ± 0.004 & 0.386 ± 0.010 \\
\tblrowrule near 200 & template-free + refinement & CA-only & 42.0 ± 6.2
& 31.0 ± 6.6 & 4.0 ± 1.2 & 84 & 0.558 ± 0.006 & 0.374 ± 0.002 \\
\tblrowrule near 200 & template-free + refinement & full backbone & 22.5
± 2.1 & 16.0 ± 0.8 & 3.0 ± 0.6 & 45 & 0.569 ± 0.005 & 0.384 ± 0.004 \\
\tblrowrule near 200 & template-free + selection & CA-only & 67.5 ± 2.9
& 53.5 ± 2.1 & 14.0 ± 2.3 & 135 & 0.561 ± 0.002 & 0.391 ± 0.003 \\
\tblrowrule near 200 & template-free + selection & full backbone & 44.5
± 2.6 & 33.0 ± 3.3 & 8.5 ± 1.5 & 89 & 0.568 ± 0.005 & 0.395 ± 0.004 \\
\tblrowrule near 300 & sketch-conditioned & CA-only & 19.5 ± 3.1 & 19.0
± 3.0 & 18.5 ± 3.0 & 39 & 0.504 ± 0.010 & 0.482 ± 0.014 \\
\tblrowrule near 300 & sketch-conditioned & full backbone & 11.0 ± 2.6 &
10.5 ± 2.5 & 10.5 ± 2.5 & 22 & 0.522 ± 0.013 & 0.509 ± 0.023 \\
\tblrowrule near 300 & parametric chain & CA-only & 71.0 ± 5.0 & 37.0 ±
3.0 & 3.5 ± 1.5 & 142 & 0.591 ± 0.007 & 0.416 ± 0.007 \\
\tblrowrule near 300 & parametric chain & full backbone & 43.0 ± 2.4 &
14.0 ± 2.9 & 1.0 ± 0.6 & 86 & 0.624 ± 0.009 & 0.463 ± 0.017 \\
\tblrowrule near 300 & template-free + refinement & CA-only & 32.5 ± 0.5
& 27.0 ± 1.7 & 5.5 ± 1.0 & 65 & 0.538 ± 0.006 & 0.377 ± 0.007 \\
\tblrowrule near 300 & template-free + refinement & full backbone & 16.5
± 3.3 & 10.5 ± 1.7 & 3.0 ± 0.6 & 33 & 0.577 ± 0.009 & 0.420 ± 0.020 \\
\tblrowrule near 300 & template-free + selection & CA-only & 46.5 ± 3.6
& 40.0 ± 2.7 & 12.0 ± 1.4 & 93 & 0.537 ± 0.007 & 0.394 ± 0.003 \\
\tblrowrule near 300 & template-free + selection & full backbone & 25.0
± 3.1 & 19.5 ± 3.3 & 5.5 ± 0.5 & 50 & 0.563 ± 0.012 & 0.423 ± 0.018 \\
\end{longtable}
\endgroup

\textbf{Other layouts.} In preliminary runs on two-sheet layouts
(Fig.~\hyperref[fig-sketch-tm]{A38}\begin{paperfigure}[fig-sketch-tm]{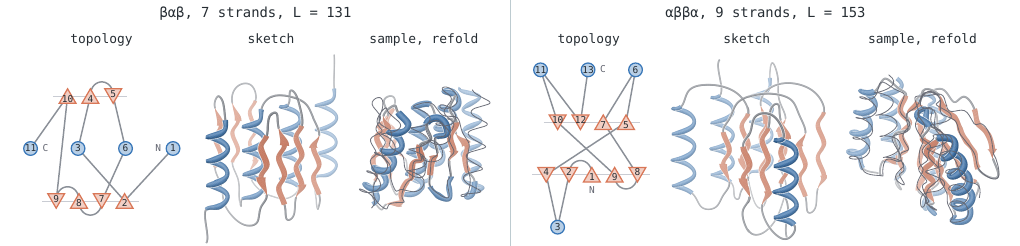}\textbf{Fig.
A38. Two-sheet layout examples.} Left, helices between two sheets;
right, two packed sheets with outer helices. Shown are topology, sketch,
and a designable, new sample with its refold (gray; max TM 0.50 and
0.45). Out of 128 chains per sketch, 13\% and 5\% are designable
(vs.~58\% and 42\% for the parametric chain at matching lengths; 1
sequence per chain from Chroma
Design,~{[}\hyperref[ref-3]{3}{]}).\end{paperfigure}), samples also
follow their sketches and are designable and new; flat layers cannot
represent \(\beta\)-barrels, which are not~tested.

\subsubsection*{H.3 Hand-drawn sketches}\label{app-sketches-by-hand}
\addcontentsline{toc}{subsubsection}{H.3 Hand-drawn sketches}

Hand-drawn sketches produce designable samples under the same settings.
The three animal outlines in Fig.~\hyperref[fig-sketch]{5}c are side
views of upright helices arranged in two layers
(Table~\hyperref[tbl-sketch-hand]{A25}). Few samples keep every helix
within 7.5 Å of the sketch at both ends, and traces with arbitrarily
angled or curved helices rarely produce designable~chains.

\begingroup\fontsize{7}{8.4}\selectfont\ttfamily\setlength{\tabcolsep}{3pt}\renewcommand{\arraystretch}{1.14}\wholetable
\begin{longtable}[]{@{}
  >{\raggedright\arraybackslash}p{(\linewidth - 10\tabcolsep) * \real{0.2800}}
  >{\raggedright\arraybackslash}p{(\linewidth - 10\tabcolsep) * \real{0.2022}}
  >{\raggedright\arraybackslash}p{(\linewidth - 10\tabcolsep) * \real{0.1556}}
  >{\raggedright\arraybackslash}p{(\linewidth - 10\tabcolsep) * \real{0.0933}}
  >{\raggedright\arraybackslash}p{(\linewidth - 10\tabcolsep) * \real{0.1244}}
  >{\raggedright\arraybackslash}p{(\linewidth - 10\tabcolsep) * \real{0.1244}}@{}}
\caption{\tabletarget{tbl-sketch-hand}Hand-drawn animals of Fig.
\hyperref[fig-sketch]{5}c under both ProteinMPNN weights (as in Table
\hyperref[tbl-sketch-random]{A24}; 64 chains per sketch): designable
chains, those with every helix within 7.5 Å at both ends, and the CA
RMSD to the sketch and scRMSD of the closest designable
sample.}\tabularnewline
\toprule\noalign{}
\begin{minipage}[b]{\linewidth}\raggedright
{\tblheadfont Sketch}
\end{minipage} & \begin{minipage}[b]{\linewidth}\raggedright
{\tblheadfont Designer}
\end{minipage} & \begin{minipage}[b]{\linewidth}\raggedright
{\tblheadfont Designable}
\end{minipage} & \begin{minipage}[b]{\linewidth}\raggedright
{\tblheadfont Every helix in place}
\end{minipage} & \begin{minipage}[b]{\linewidth}\raggedright
{\tblheadfont CA RMSD to sketch, Å}
\end{minipage} & \begin{minipage}[b]{\linewidth}\raggedright
{\tblheadfont scRMSD, Å}
\end{minipage} \\
\midrule\noalign{}
\endfirsthead
\toprule\noalign{}
\begin{minipage}[b]{\linewidth}\raggedright
{\tblheadfont Sketch}
\end{minipage} & \begin{minipage}[b]{\linewidth}\raggedright
{\tblheadfont Designer}
\end{minipage} & \begin{minipage}[b]{\linewidth}\raggedright
{\tblheadfont Designable}
\end{minipage} & \begin{minipage}[b]{\linewidth}\raggedright
{\tblheadfont Every helix in place}
\end{minipage} & \begin{minipage}[b]{\linewidth}\raggedright
{\tblheadfont CA RMSD to sketch, Å}
\end{minipage} & \begin{minipage}[b]{\linewidth}\raggedright
{\tblheadfont scRMSD, Å}
\end{minipage} \\
\midrule\noalign{}
\endhead
\bottomrule\noalign{}
\endlastfoot
Dog (\(L = 207\)) & CA-only & 40 & 0 & 5.53 & 1.79 \\
Dog (\(L = 207\)) & full backbone & 20 & 0 & 5.64 & 1.73 \\
Giraffe (\(L = 195\)) & CA-only & 35 & 5 & 4.83 & 1.94 \\
Giraffe (\(L = 195\)) & full backbone & 26 & 3 & 4.83 & 1.80 \\
Elephant (\(L = 214\)) & CA-only & 58 & 6 & 4.15 & 1.08 \\
Elephant (\(L = 214\)) & full backbone & 35 & 5 & 4.46 & 0.80 \\
\end{longtable}
\endgroup

\subsubsection*{H.4 Leave-fold-out
evaluation}\label{app-sketches-fold-left-out}
\addcontentsline{toc}{subsubsection}{H.4 Leave-fold-out evaluation}

A sketch reconstructs a fold after its domains and close neighbors are
removed from the library. For four folds (ferredoxin-like, Rossmann,
four-helix bundle and immunoglobulin-like), we remove every training
domain of the fold's CATH topology together with its structural
neighbors---all training domains in a Foldseek
{[}\hyperref[ref-145]{145}{]} TM-score \(\ge 0.5\) cluster with a fold
member or aligning to a member representative at TM-score \(\ge 0.5\)
normalized by the member (12--27\% of training domains)---rebuild all
libraries, and sample with a sketch. Nearly every sample lies closer to
the removed fold than to any remaining library domain, though every
sample still matches some remaining domain at TM-score \(\ge 0.5\)
(Fig.~\hyperref[fig-leave-fold-out]{A39}\begin{paperfigure}[fig-leave-fold-out]{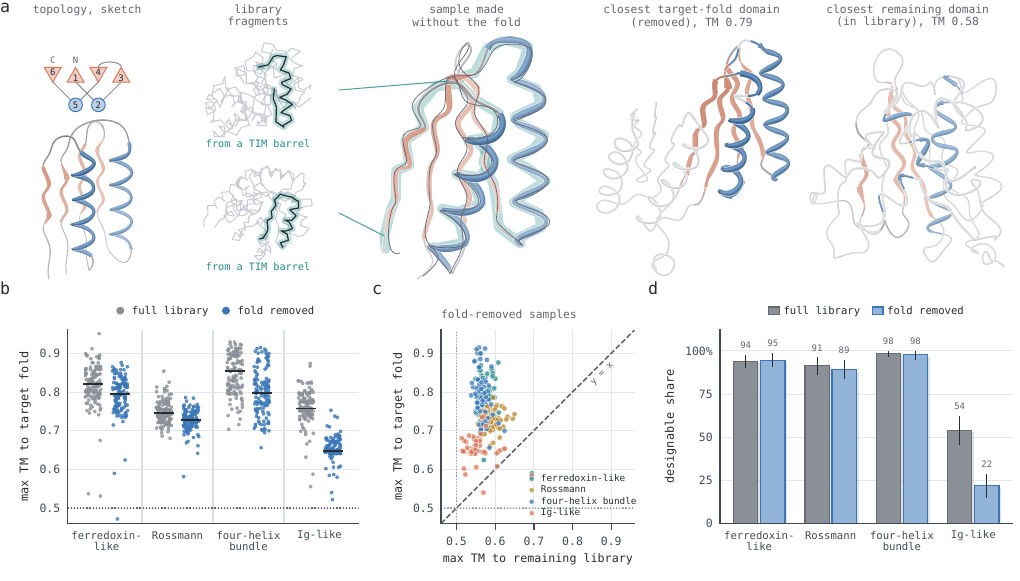}\textbf{Fig.
A39. Reconstructing a fold whose domains are removed from the library.}
\textbf{a,} Ferredoxin-like topology and sketch; two kept library
fragments drawn in their TIM-barrel source domains with lines to the
sample (teal); median sample (by TM-score to the fold) made without
ferredoxin-like domains, its refold (gray), and the closest removed
target-fold domain beside the closest domain remaining in the library
(matching regions as ribbons). \textbf{b,} Sample max TM to the target
fold with the full (gray) and fold-removed (blue) libraries (128 chains
per fold and library; bars, medians). \textbf{c,} Fold-removed samples'
max TM to the target fold versus to the nearest remaining library domain
(64 chains per fold; dashed line, \(y = x\)). \textbf{d,} Designable
share (128 chains per fold and library; 95\% intervals), evaluated as in
Fig.~\hyperref[fig-sketch]{5} (Appendix~\hyperref[app-metrics]{C.5}).
Removing 27\% of domains at random shifts no fraction by more
than~0.05.\end{paperfigure}a--c). Ferredoxin-like, Rossmann and
four-helix bundle sketches are designable as often as with the full
library, whereas immunoglobulin-like drops by more than half and drifts
further from the fold (Fig.~\hyperref[fig-leave-fold-out]{A39}b, d).
Removing 27\% of domains at random has little effect on
immunoglobulin-like designability, confirming that the drop comes from
losing fold-specific fragments rather than from smaller~libraries.

This fold dependence reflects how widely a fold's local building blocks
recur across the rest of the library. Helical packing and
\(\alpha\)/\(\beta\) sheet motifs appear in many unrelated folds,
whereas the immunoglobulin-like exclusion removes most two-sheet
\(\beta\)-sandwiches---including close structural neighbors such as
jelly rolls---depriving an already harder all-\(\beta\) fold of the
sandwich-specific strand, loop and inter-sheet packing fragments that
other folds rarely~supply.

\subsection*{I. Sequence, side chains and all atoms}\label{app-joint}
\addcontentsline{toc}{subsection}{I. Sequence, side chains and all
atoms}

This appendix details Section~\hyperref[sec-joint]{5}: the factorized
energy (Appendix~\hyperref[app-joint-energy]{I.1}), sampling
(Appendix~\hyperref[app-joint-sampling]{I.2}), the all-atom model
(Appendix~\hyperref[app-joint-all-atom]{I.3}), evaluation protocol
(Appendix~\hyperref[app-joint-protocol]{I.4}) and ablations
(Appendix~\hyperref[app-joint-parts]{I.5}). The backbone sampler uses
the relaxed template unless noted~otherwise.

\subsubsection*{I.1 Sequence and side-chain
energy}\label{app-joint-energy}
\addcontentsline{toc}{subsubsection}{I.1 Sequence and side-chain energy}

The factorized energy combines two library-count terms with a steric
overlap penalty and a composition offset. For a fixed backbone
\(\mathbf{x}\), assigning residue type \(s_i\) and side chain \(\chi_i\)
at each position defines
\(p(\mathbf{s}, \boldsymbol{\chi} \mid \mathbf{x}) \propto e^{-E}\):

\[E(\mathbf{s}, \boldsymbol{\chi} \mid \mathbf{x}) = -\sum_i \big[ \omega_g\, g_i(s_i) + \mu(s_i) \big] - \omega_J \sum_{(i,j)\ \text{in contact}} J_{ij}(s_i, s_j) + E_{\mathrm{ov}}(\boldsymbol{\chi} \mid \mathbf{x}).\]

The single-residue terms \(g_i\) and contact-pair terms \(J_{ij}\) form
a weighted product of experts with fixed scalar weights \(\omega_g\) and
\(\omega_J\) (Table~\hyperref[tbl-factorized-settings]{A26}). Both \(g\)
and \(J\) are log-odds scores comparing observed library counts against
background frequencies, as in a substitution matrix
{[}\hyperref[ref-89]{89}{]}, leaving global amino acid composition to
the per-type offset \(\mu\), while \(E_{\mathrm{ov}}\) penalizes steric
clashes. The two count terms alone,
\(E_{\mathrm{seq}}(\mathbf{s} \mid \mathbf{x}) = -\omega_g \sum_i g_i(s_i) - \omega_J \sum_{(i,j)\ \text{in contact}} J_{ij}(s_i, s_j)\),
are the sequence energy used for ranking and selection
(Appendices~\hyperref[app-likelihood]{J.1}
and~\hyperref[app-selection]{E.2}).

The surroundings term \(g\) scores a residue by nearest-neighbor counts
in a local geometric descriptor. In position \(i\)'s local backbone
frame, we collect all N, CA, C, O and idealized CB atoms of other
residues within 12 Å of its CB (plus its own O) as an unlabeled point
cloud, bin them by atom type, distance and direction, and project via
PCA to a 48-dimensional descriptor \(\mathbf{z}_i\)
(Fig.~\hyperref[fig-energy-counts]{A40}\begin{paperfigure}[fig-energy-counts]{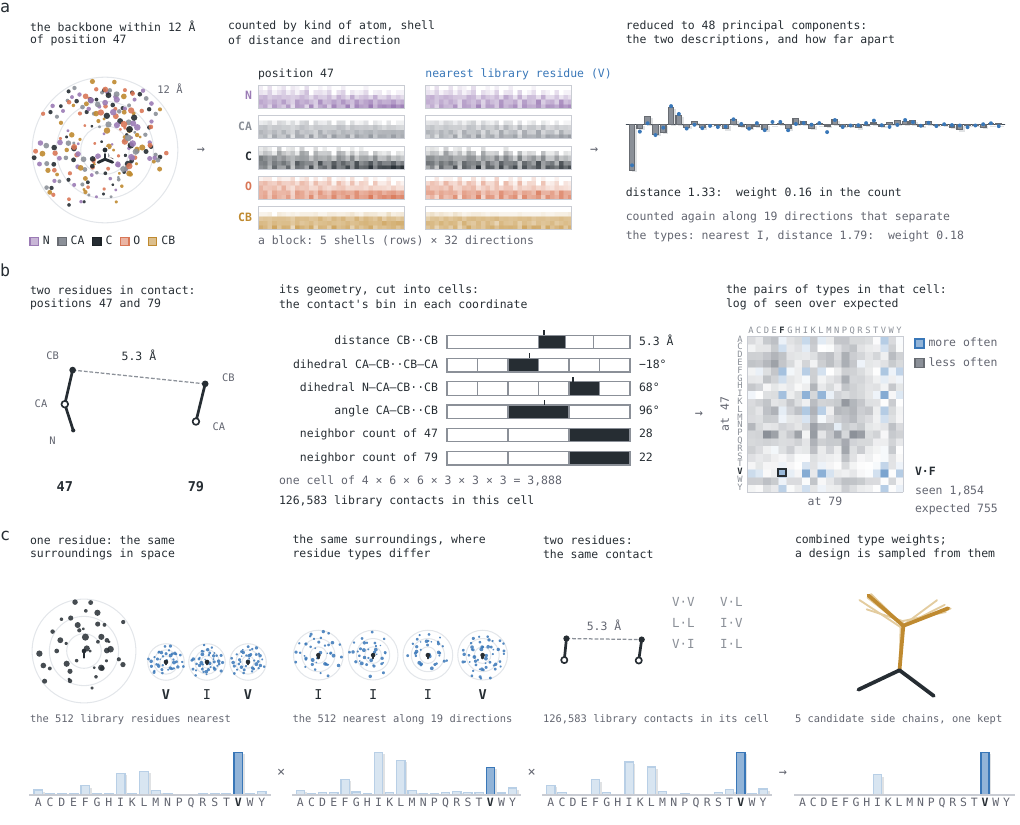}\textbf{Fig.
A40. Local descriptors and library counts at the buried position of Fig.
\hyperref[fig-joint]{6}b.} \textbf{a,} Target surroundings in its local
frame beside the nearest library residue (bars, target; dots, library
residue). \textbf{b,} One contact (filled, feature bins; boxed, designed
pair). \textbf{c,} Surroundings counts, summed pair term over designed
neighbors, and total energy weights by residue type (dark, chosen type;
bold, kept side~chain).\end{paperfigure}a;
Table~\hyperref[tbl-factorized-settings]{A26}). The 512 nearest library
residues \(r\) by Euclidean distance
\(d_{ir} = \lVert \mathbf{z}_i - \mathbf{z}_r \rVert\) contribute
Gaussian-weighted counts converted to a log-odds~score:

\[V_i(a) = \sum_{r\ \text{nearest},\ s_r = a} \exp\!\big(-d_{ir}^2 / 2\rho_i^2\big), \qquad \ell_i(a) = \ln \frac{V_i(a) + m\, b_a}{b_a\, \big(\sum_{a'} V_i(a') + m\big)},\]

where \(\rho_i\) is half the distance to the fourth nearest neighbor,
\(b_a\) is the library frequency of type \(a\), and \(m\) is a
pseudo-count. We repeat the same count in a 19-dimensional closed-form
linear discriminant analysis (LDA) space computed over 192 principal
components (Table~\hyperref[tbl-factorized-settings]{A26}), and sum both
scores: \(g_i(a) = \ell^{1}_i(a) + \ell^{2}_i(a)\).

The pair term \(J\) tabulates residue-type co-occurrence for contacts.
Two residues with sequence separation \(\ge 3\) and CB distance
\(\le 10\) Å form a contact described from each residue's frame by six
features: CB distance, three relative-orientation angles, and both
residues' CB neighbor counts (within 10 Å). Features are binned into
cells counted once over the
library~(Fig.~\hyperref[fig-energy-counts]{A40}b):

\[S_u(a, b) = \ln \frac{N_u(a, b) + m}{N_{0,u}(a, b) + m}, \qquad J_{ij}(a, b) = \tfrac{1}{2} \big[ S_{u_{ij}}(a, b) + S_{u_{ji}}(b, a) \big],\]

where \(N_u(a, b)\) is the count of type pair \((a, b)\) in cell \(u\),
\(N_{0,u}(a, b)\) is the count expected under random pairing within
neighbor-count classes, and \(u_{ij}, u_{ji}\) are the contact cells
viewed from \(i\) and \(j\).

Candidate side chains come from the nearest library residues, and
\(E_{\mathrm{ov}}\) penalizes atomic overlaps. At each position and
residue type, up to 5 nearest library residues from the first count
supply side-chain conformations superposed on N, CA and C. The overlap
term \(E_{\mathrm{ov}}\) penalizes inter-residue atom pairs closer than
their contact threshold~(Table~\hyperref[tbl-factorized-settings]{A26}).

\textbf{Closed-form construction and related models.} Pair counts, PCA
and LDA are computed once from the library in closed form (LDA uses
residue-type labels) with no gradient-based training; the feature
binning, widths, weights and heuristics (\(E_{\mathrm{ov}}\) and
\(\mu\), with \(\mu\) acting as a Lagrange multiplier against
residue-type overuse; Appendix~\hyperref[app-joint-parts]{I.5}) came
from the agent search (Appendix~\hyperref[app-agent-hillclimb]{D}).
Adding \(g\) and \(J\) double-counts shared evidence and truncates
interactions at pairs. This statistical potential
{[}\hyperref[ref-23]{23}, \hyperref[ref-24]{24}{]} is one of several
non-parametric ways to extract sequence energies from structures
(cf.~fragment-based sequence mining in Zhou et
al.~{[}\hyperref[ref-30]{30}{]}), and shares only its pairwise
functional form with Chroma's neural Potts
model~{[}\hyperref[ref-3]{3}{]}.

\subsubsection*{I.2 Sequence and side-chain
sampling}\label{app-joint-sampling}
\addcontentsline{toc}{subsubsection}{I.2 Sequence and side-chain
sampling}

Sequences and side chains are sampled jointly by simulated annealing
(Fig.~\hyperref[fig-design-search]{A41}\begin{paperfigure}[fig-design-search]{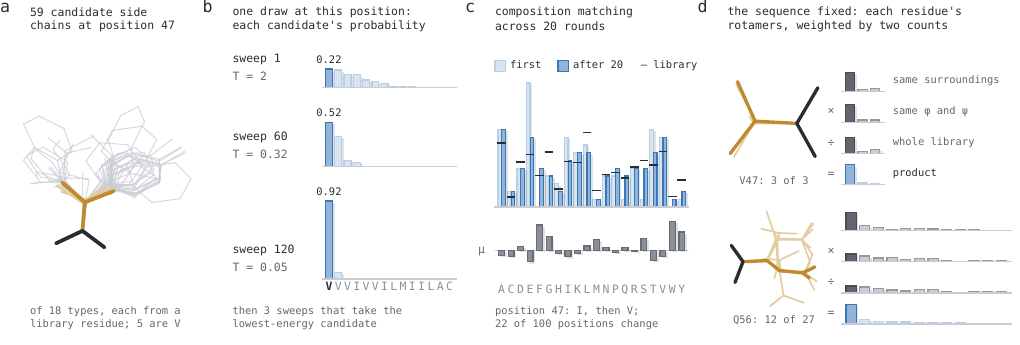}\textbf{Fig.
A41. Simulated annealing and rotamer repacking at the buried position of
Fig. \hyperref[fig-joint]{6}b.} \textbf{a,} Search candidates: 59
library side chains across 18 types (pale, 5 valines; bold, selected).
\textbf{b,} Single-site candidate probabilities at the first, middle and
final annealing sweeps (sorted by final energy). \textbf{c,} Sequence
composition after round 1 (pale) and the final round (dark) vs.~library
frequencies (lines), with final \(\mu\). \textbf{d,} Second-stage
rotamer probabilities \(p(r)\) from surroundings, \((\phi, \psi)\)
angles and library priors for this valine (3 rotamers) and a contacting
glutamine (top 12 of 27; bold,~chosen).\end{paperfigure}). From
\(p_T(\mathbf{s}, \boldsymbol{\chi} \mid \mathbf{x}) \propto e^{-E / T}\),
each candidate pairs a residue type with a library side chain so steric
clashes directly affect type selection. In random residue order, Gibbs
sweeps redraw each position's candidate \(c\) with probability
\(\propto e^{-E_c / T}\), \(E_c\) the energy with that candidate in
place, as \(T\) anneals down, followed by greedy sweeps; the
lowest-energy result across restarts is kept
(Table~\hyperref[tbl-factorized-settings]{A26}), analogous to annealing
in Chroma's Potts designer {[}\hyperref[ref-3]{3}{]} and Rosetta's
packer {[}\hyperref[ref-153]{153}{]}. Because energy weights are tuned
for annealed refolding, fixed-temperature sampling is not~evaluated.

Between annealing rounds, the composition offset \(\mu\) counters
residue-type excess. Over \(R\) rounds, after each search
\(\mu_a \gets \mu_a - \eta \ln \big[(f_a + \epsilon) / (b_a + \epsilon)\big]\),
comparing designed composition \(\mathbf{f}\) against library
frequencies \(\mathbf{b}\); the final round yields the
designed~sequence.

With the sequence fixed, side chains are repacked over a larger rotamer
set. Fixing one type per position allows considering its 12 most
probable rotamers (\(\chi\) angles in 120° bins, or 60° for the terminal
angle of Asp, Glu, Phe and Tyr), annealed under
\(-\sum_i \ln p(\chi_i) + E_{\mathrm{ov}}\). Each rotamer's probability
combines surroundings and backbone-angle evidence as
\(p(r) \propto p_{\mathrm{surroundings}}(r)\, p_{\mathrm{angles}}(r) / p_0(r)\)
(Fig.~\hyperref[fig-design-search]{A41}d), where \(p_0\) is the library
frequency, \(p_{\mathrm{surroundings}}\) comes from the first count of
\(g\), and \(p_{\mathrm{angles}}\) weights all library residues of that
type by \((\phi, \psi)\) proximity (analogous to backbone-dependent
rotamer libraries; {[}\hyperref[ref-154]{154}{]}). Coordinates are
copied from a matching library residue on a similar backbone via N, CA,
C superposition. This step produces all side chains of the factorized
approach, including~Fig.~\hyperref[fig-joint]{6}e.

\begingroup\fontsize{7}{8.4}\selectfont\ttfamily\setlength{\tabcolsep}{3pt}\renewcommand{\arraystretch}{1.02}\wholetable
\begin{longtable}[]{@{}
  >{\raggedright\arraybackslash}p{(\linewidth - 2\tabcolsep) * \real{0.2470}}
  >{\raggedright\arraybackslash}p{(\linewidth - 2\tabcolsep) * \real{0.7330}}@{}}
\caption{\tabletarget{tbl-factorized-settings}Settings of the factorized
approach. Sequence design takes about 0.08 s per residue on 4 CPU cores
(library loaded, excluding rotamer repacking).}\tabularnewline
\toprule\noalign{}
\begin{minipage}[b]{\linewidth}\raggedright
{\tblheadfont Setting}
\end{minipage} & \begin{minipage}[b]{\linewidth}\raggedright
{\tblheadfont Value}
\end{minipage} \\
\midrule\noalign{}
\endfirsthead
\toprule\noalign{}
\begin{minipage}[b]{\linewidth}\raggedright
{\tblheadfont Setting}
\end{minipage} & \begin{minipage}[b]{\linewidth}\raggedright
{\tblheadfont Value}
\end{minipage} \\
\midrule\noalign{}
\endhead
\bottomrule\noalign{}
\endlastfoot
\multicolumn{2}{@{}>{\columncolor{paperband}\raggedright\arraybackslash}p{\linewidth}@{}}{%
\rule{0pt}{7.6pt}\rule[-3.2pt]{0pt}{0pt}\hspace{3pt}{\tblgroupfont Energy}
{\sffamily\fontsize{5.9}{7.4}\selectfont\color{papermuted} (Appendix
\hyperref[app-joint-energy]{I.1})}} \\
\tblaftergroup Position surroundings & atoms within 12 Å of CB;
histogram over 5 atom types (N, CA, C, O, CB), 5 soft radial shells
centered at 2, 4, 6, 8 and 10 Å (ramping to 0 at 12 Å), 32 spherical
directions; 48 principal components \\
\tblrowrule Neighbors counted for \(g\) & 512 nearest per description;
\(\rho\) = half distance to 4th nearest \\
\tblrowrule Second description for \(g\) & 19 discriminant directions
(from 192 principal components) \\
\tblrowrule Pseudo-count \(m\) & 5 \\
\tblrowrule Weights \(\omega_g\), \(\omega_J\) & 2, 0.25 \\
\tblrowrule Contact cells & 4 distance bins (cuts 5, 6.5, 8 Å) × 6×6×3
angle bins (60°) × 3×3 neighbor classes = 3,888 \\
\tblrowrule Overlap penalty \(E_{\mathrm{ov}}\) & inter-residue atom
pairs (\(\ge 1\) side-chain atom): \(+10(0.82 - d/d_0)\) for
\(d < 0.82\,d_0\); \(d_0 =\) 3.8 Å (apolar-apolar), 3.3 Å
(apolar-polar), 2.9 Å (polar-polar) \\
\tblgroupgap\multicolumn{2}{@{}>{\columncolor{paperband}\raggedright\arraybackslash}p{\linewidth}@{}}{%
\rule{0pt}{7.6pt}\rule[-3.2pt]{0pt}{0pt}\hspace{3pt}{\tblgroupfont Search}} \\
\tblaftergroup Annealing & 120 Gibbs sweeps (\(T\): 2 → 0.05), then 3
greedy sweeps; lowest energy of 2 restarts \\
\tblrowrule Composition offset \(\mu\) & step \(\eta = 0.1\); \(R = 20\)
rounds; \(\epsilon = 0.5/L\); clamped to ±6 \\
\tblgroupgap\multicolumn{2}{@{}>{\columncolor{paperband}\raggedright\arraybackslash}p{\linewidth}@{}}{%
\rule{0pt}{7.6pt}\rule[-3.2pt]{0pt}{0pt}\hspace{3pt}{\tblgroupfont Side chains (sequence fixed)}} \\
\tblaftergroup Rotamers & top 12 per type; angle weight
\(\exp(32(\cos\Delta\phi + \cos\Delta\psi - 2))\); pseudo-count 3 toward
\(p_0\) \\
\end{longtable}
\endgroup

\subsubsection*{I.3 All-atom model}\label{app-joint-all-atom}
\addcontentsline{toc}{subsubsection}{I.3 All-atom model}

The all-atom model denoises all atoms in one trajectory using retrieved
fragments (Algorithm~\hyperref[alg-allatom-model]{A4}). Each residue has
14 atom slots (N, CA, C, O and up to 10 side-chain atoms); following Qu
et al.~{[}\hyperref[ref-10]{10}{]}, atoms absent from a residue type sit
at CA. At each step, the backbone sampler estimates CA coordinates from
noisy CA atoms alone (so side chains do not alter backbone retrieval),
while non-CA atoms are denoised toward all-atom residues carried by the
retrieved window fragments
(Fig.~\hyperref[fig-allatom-denoiser]{A42}\begin{paperfigure}[fig-allatom-denoiser]{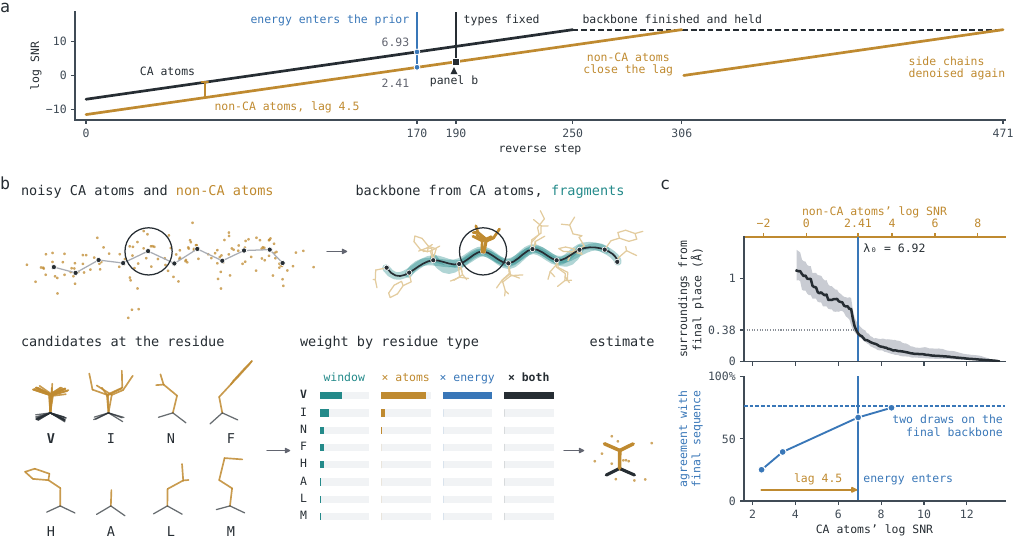}\textbf{Fig.
A42. Dual-schedule all-atom denoising.} \textbf{a,} CA and non-CA log
SNR across steps at \(L = 100\). \textbf{b,} One step at one residue
(triangle in a): noisy atoms, estimated backbone with three retrieved
fragments, candidate residues by type, type weights from windows alone,
atom likelihood, energy and both, and final estimate. \textbf{c,} Top,
displacement of 10 Å surroundings from final positions (median and
quartiles). Bottom, agreement between residue types scored on
intermediate vs.~final backbones (dashed, two draws on final backbones;
evaluated on isotropic backbone runs with an earlier
energy~version).\end{paperfigure}b). We use independent isotropic noise
across atoms, replacing correlated diffusion {[}\hyperref[ref-3]{3}{]},
so the noise likelihood factorizes per atom and each residue is weighted
independently (backbone chain models keep the same orthogonal
smooth-mode basis \(\mathbf{U}\) of
Appendix~\hyperref[app-correlated-modes]{A.2}, whose modes remain
independent under isotropic noise with equal variance \(c^2\)):

\[\mathbf{x}_\lambda = \alpha\,(\mathbf{x}_0 + \sigma\,\boldsymbol{\epsilon}), \qquad \sigma_{\mathrm{CA}} = \sigma_0\, e^{-\lambda/2}, \qquad \sigma_{\mathrm{other}} = \sigma_0\, e^{-(\lambda - \Delta)/2},\]

where \(\lambda\) is the CA log SNR,
\(\alpha = (1 + e^{-\lambda})^{-1/2}\), \(\sigma_0\) matches the
backbone sampler's mean per-residue noise, and \(\Delta\) is the
schedule~lag.

The schedule lag \(\Delta\) delays non-CA atoms until local backbone
surroundings settle (Fig.~\hyperref[fig-allatom-denoiser]{A42}a, c).
Non-CA atoms trail CA atoms at log SNR \(\lambda - \Delta\) and finish
while the completed backbone is held fixed
(Fig.~\hyperref[fig-joint]{6}a), interpolating between synchronous
diffusion (\(\Delta = 0\)) and the sequential factorized approach (large
\(\Delta\)). Because the sequence energy changes sharply on early
backbone estimates (Fig.~\hyperref[fig-allatom-denoiser]{A42}c), we set
\(\Delta(L) = \lambda_0(L) - 2 \ln(L / 30)\) so the energy activates at
the hand-over level once CA atoms pass a length-dependent settling
threshold \(\lambda_0(L)\) fitted to where 10 Å surroundings settle
within 0.38 Å of their final positions
(Table~\hyperref[tbl-allatom-settings]{A27}). Without this lag, few
designs refold at either length
(Fig.~\hyperref[fig-allatom-parts]{A44}). Unlike multi-noise-level
trained models {[}\hyperref[ref-155]{155}, \hyperref[ref-156]{156}{]},
analytical noise likelihoods allow arbitrary \(\Delta\) without
retraining; Geffner et al.~{[}\hyperref[ref-11]{11}{]} similarly report
gains from generating CA coordinates faster than sequence and non-CA
atom~latents.

Each candidate residue is weighted by retrieval weight, sequence energy
and non-CA noise likelihood (Fig.~\hyperref[fig-allatom-denoiser]{A42}b;
Algorithm~\hyperref[alg-allatom-model]{A4}, line 6). Candidate \(r\) for
position \(i\) carries non-CA atoms \(\mathbf{p}_r\)
(\(\mathbf{p}_{r,n}\) at atom slot \(n\); placed by fitting its window's
native CA onto \(\hat{\mathbf{x}}_{\mathrm{CA}}\) and translating onto
\(\hat{\mathbf{x}}_{\mathrm{CA},i}\)) and type \(a_r\). Its prior weight
\(\pi_i(r) \propto \sum_{p \ni i} w_{pi}\, u_{pr}\) pools the covering
windows \(p\) from the backbone step
(Algorithm~\hyperref[alg-denoise]{A1}), combining each window's
inverse-variance merge weight \(w_{pi} \propto 1/v_p[i]\) with candidate
\(r\)'s backbone retrieval weight \(u_{pr}\) within window \(p\). Each
candidate is then weighted by the product of \(\pi_i(r)\), energy prior
\(e^{-\beta(L) E_i(a_r)}\) with length-scaled energy-prior weight
\(\beta(L)\) (Table~\hyperref[tbl-allatom-settings]{A27}), and exact
independent-Gaussian noise likelihood over non-CA atoms. Because short
windows do not capture burial or long-range contacts, no sequence
refolds without \(E_i\) (Fig.~\hyperref[fig-allatom-parts]{A44}).
\(E_i\) uses the factorized surroundings (scaled by local burial), pair
(using neighbors' current most probable types) and composition terms,
recomputed periodically; steric overlap is omitted from \(E_i\) because
the atom likelihood already scores~geometry.

Residue types are committed jointly late in the trajectory, followed by
a rotamer-prior second side-chain diffusion pass. Once non-CA log SNR
reaches a length-dependent type-fixing level where backbone surroundings
have settled while rotamers remain open
(Table~\hyperref[tbl-allatom-settings]{A27}), residue types are
committed jointly rather than independently per site: we remove the
pre-commit energy tilt so the untilted non-CA atom likelihoods enter
alongside the full factorized energy (surroundings, pairwise contacts
and burial-class composition matching) in coupled annealed Gibbs
sampling. After committing types, each position restricts its candidates
to the chosen type (supplemented with extra library residues of that
type), turns off the energy prior and enables pairwise steric penalties.
Once the first trajectory finishes, a second, low-temperature side-chain
diffusion pass restarts side-chain atoms on the fixed backbone and
committed sequence over a frame library weighted and stratified by a
counted backbone-dependent rotamer prior, with rotamer-stratified steric
belief propagation to resolve steric clashes while remaining inside
side-chain diffusion. Table~\hyperref[tbl-allatom-settings]{A27} lists
the exact schedules, candidate counts and weights; aside from
\(\lambda_0(L)\) (fitted to Fig.~\hyperref[fig-allatom-denoiser]{A42}c),
these length formulas and heuristics came from the agent
search~(Appendix~\hyperref[app-agent-hillclimb]{D}).

\begingroup\fontsize{7}{8.4}\selectfont\ttfamily\setlength{\tabcolsep}{3pt}\renewcommand{\arraystretch}{1.02}\wholetable
\begin{longtable}[]{@{}
  >{\raggedright\arraybackslash}p{(\linewidth - 2\tabcolsep) * \real{0.2970}}
  >{\raggedright\arraybackslash}p{(\linewidth - 2\tabcolsep) * \real{0.6830}}@{}}
\caption{\tabletarget{tbl-allatom-settings}Settings of the all-atom
model (Algorithm \hyperref[alg-allatom-model]{A4}).}\tabularnewline
\toprule\noalign{}
\begin{minipage}[b]{\linewidth}\raggedright
{\tblheadfont Setting}
\end{minipage} & \begin{minipage}[b]{\linewidth}\raggedright
{\tblheadfont Value}
\end{minipage} \\
\midrule\noalign{}
\endfirsthead
\toprule\noalign{}
\begin{minipage}[b]{\linewidth}\raggedright
{\tblheadfont Setting}
\end{minipage} & \begin{minipage}[b]{\linewidth}\raggedright
{\tblheadfont Value}
\end{minipage} \\
\midrule\noalign{}
\endhead
\bottomrule\noalign{}
\endlastfoot
\multicolumn{2}{@{}>{\columncolor{paperband}\raggedright\arraybackslash}p{\linewidth}@{}}{%
\rule{0pt}{7.6pt}\rule[-3.2pt]{0pt}{0pt}\hspace{3pt}{\tblgroupfont Dual schedule \& pre-commit weighting}} \\
\tblaftergroup Backbone settling threshold \(\lambda_0(L)\) &
\(6.92 + 2.65\ln(L/100)\) (10 Å surroundings within 0.38 Å; Fig.
\hyperref[fig-allatom-denoiser]{A42}c) \\
\tblrowrule Schedule lag \(\Delta(L)\) & \(\lambda_0(L) - 2\ln(L/30)\)
(4.5 at \(L = 100\)) \\
\tblrowrule Energy-prior weight \(\beta(L)\) & \(4(L/100)^{3/2}\);
\(E_i\) recomputed every 4 steps \\
\tblgroupgap\multicolumn{2}{@{}>{\columncolor{paperband}\raggedright\arraybackslash}p{\linewidth}@{}}{%
\rule{0pt}{7.6pt}\rule[-3.2pt]{0pt}{0pt}\hspace{3pt}{\tblgroupfont Joint type commitment \& post-commit}} \\
\tblaftergroup Type-fixing non-CA log SNR & \(4 + 0.792\ln(L/100)\) \\
\tblrowrule Coupled annealed Gibbs & 15 outer burial-class
composition-matching rounds × (15 annealing sweeps, \(T\): 1.5 → 0.05, +
2 greedy sweeps); lowest energy of 2 restarts; untilted atom likelihood
weight \(1/\beta(L)\) \\
\tblrowrule Post-commit candidates & restricted to committed type + 64
library residues of that type (weight 0.1 relative to retrieved
candidates); energy prior off, pairwise steric penalties on \\
\tblgroupgap\multicolumn{2}{@{}>{\columncolor{paperband}\raggedright\arraybackslash}p{\linewidth}@{}}{%
\rule{0pt}{7.6pt}\rule[-3.2pt]{0pt}{0pt}\hspace{3pt}{\tblgroupfont Second side-chain diffusion pass}} \\
\tblaftergroup Restart \& frame library & low-temperature pass from log
SNR 0 on fixed backbone and sequence; 50,000-residue frame library
stratified by backbone-dependent rotamer prior (4 candidates per rotamer
well) \\
\tblrowrule Steric belief propagation & rotamer-stratified, 24
candidates (2 per rotamer well), overlap penalty 12 \\
\end{longtable}
\endgroup

\begin{algorithm}
\caption{The all-atom model: every atom in one trajectory. Derived: the noise likelihood, exact under independent noise. Design choices: independent noise on two schedules, the lag $\Delta$ between them, and estimating the backbone from CA atoms alone. Heuristics: the energy-prior weight $\beta(L)$, when residue types are fixed, the overlap penalty and the second denoising of side chains.}
\label{alg-allatom-model}
\begin{algorithmic}[1]
\Require length $L$, final log SNR $\lambda_{\max}$, fragment libraries $\mathcal{L}$, factorized energy $E$ of Appendix~\hyperref[app-joint-energy]{I.1} (burial-scaled surroundings, pair and composition)
\State $\mathbf{x} \gets$ \Call{InitDualNoise}{$L, \Delta$} \Comment{CA at log SNR $\lambda$, other atoms at $\lambda - \Delta$}
\For{$\lambda$ from low to high}
\State $\hat{\mathbf{x}}_{\mathrm{CA}} \gets$ \Call{BackboneDenoise}{$\mathbf{x}_{\mathrm{CA}}, \lambda, \mathcal{L}$} \Comment{backbone from CA alone}
\For{each residue $i$} \Comment{after \textsc{CommitTypesGibbs}: keep restricted $\mathcal{R}_i$, set $E_i = 0$, pass $w_i$ through steric BP}
\State $\mathcal{R}_i \gets$ \Call{WindowCandidates}{$i, \hat{\mathbf{x}}_{\mathrm{CA}}$} \Comment{pre-commit: all-atom window residues placed on $\hat{\mathbf{x}}_{\mathrm{CA}}$}
\State $w_i(r) \propto \pi_i(r)\, e^{-\beta(L) E_i(a_r)} \exp\!\big(-\sum_{n \neq \mathrm{CA}} \|\mathbf{x}_{in}/\alpha - \mathbf{p}_{r,n}\|^2 / 2\sigma_{\mathrm{other}}^2\big)$ \Comment{prior, energy, likelihood}
\State $\hat{\mathbf{x}}_{in} \gets \sum_r w_i(r)\, \mathbf{p}_{r,n}$;\ $P_i(a) \gets \sum_{r:\, a_r = a} w_i(r)$ \Comment{atom mean; type posterior}
\EndFor
\State $\mathbf{x} \gets$ \Call{ReverseStep}{$\mathbf{x}, \hat{\mathbf{x}}, \lambda, \Delta$} \Comment{reverse step on all atoms}
\If{$\lambda - \Delta$ reaches type-fixing level}
\State $\mathbf{s}, \mathcal{R} \gets$ \Call{CommitTypesGibbs}{$P, E, \mathcal{R}$} \Comment{annealed Gibbs; fix types, add clashes}
\EndIf
\EndFor
\State $\mathbf{x} \gets$ \Call{FinishNonCA}{$\mathbf{x}, \mathbf{s}$} \Comment{hold CA; finish non-CA, pick 1 per site}
\State $\mathbf{x} \gets$ \Call{RedenoiseSideChains}{$\mathbf{x}, \mathbf{s}$} \Comment{low-temperature side-chain pass (Table~\hyperref[tbl-allatom-settings]{A27})}
\State \Return $\mathbf{x}, \mathbf{s}$ \Comment{backbone, sequence, heavy atoms}
\Function{CommitTypesGibbs}{$P, E, \mathcal{R}$}
\State $m_i(a) \propto P_i(a)\, e^{\beta(L) E_i(a)}$ for all $i, a$ \Comment{un-tilt pre-commit energy}
\State $\mu_{c,a} \gets 0$ for each burial class $c$ and type $a$
\For{15 burial-class composition rounds} \Comment{best of 2 restarts per round}
\For{each $T$ in annealing + greedy schedule} \Comment{Table~\hyperref[tbl-allatom-settings]{A27}}
\State in random site order, $s_i \sim \mathrm{Cat}\!\big([m_i(a)^{1/\beta(L)} \exp(\omega_g g_i(a) + \omega_J \sum_{j \in \mathcal{N}(i)} J_{ij}(a, s_j) + \mu_{c_i, a})]^{1/T}\big)$
\EndFor
\State $\mu_{c,a} \gets \mathrm{clip}\big(\mu_{c,a} - \eta \ln\frac{f_{c,a} + \epsilon}{b_{c,a} + \epsilon},\, -6, 6\big)$ \Comment{match class frequencies $b_{c,a}$}
\EndFor
\State restrict $\mathcal{R}_i$ to type $s_i$ + 64 library residues of type $s_i$; turn $E_i$ off, steric belief propagation (BP) on
\State \Return $\mathbf{s}, \mathcal{R}$
\EndFunction
\Function{FinishNonCA}{$\mathbf{x}, \mathbf{s}$}
\For{non-CA log SNR from $\lambda_{\max} - \Delta$ to $\lambda_{\max}$} \Comment{hold $\hat{\mathbf{x}}_{\mathrm{CA}}$ fixed}
\State unary $w_i(r)$ (line 6, $E_i = 0$); steric BP marginals $B_i(r)$ of $p(\mathbf{r}) \propto \prod_i w_i(r_i) \prod_{i<j} e^{-\omega_{\mathrm{ov}} E_{\mathrm{ov},ij}(r_i, r_j)}$
\State $\hat{\mathbf{x}}_{in} \gets \sum_r B_i(r)\, \mathbf{p}_{r,n}$; low-temperature reverse step on non-CA slots only
\EndFor
\State \Return $\mathbf{x}$ after decoding by iterated conditional modes (ICM) from final beliefs $B_i$
\EndFunction
\Function{RedenoiseSideChains}{$\mathbf{x}, \mathbf{s}$}
\State hold backbone N, CA, C, O and sequence $\mathbf{s}$; restart side-chain atoms at log SNR 0
\State replace $\mathcal{R}_i$ with rotamer-prior frame library (Table~\hyperref[tbl-allatom-settings]{A27})
\For{log SNR from 0 to $\lambda_{\max}$}
\State unary $w_i(r)$ ($E_i = 0$); rotamer-stratified steric BP marginals $B_i(r)$
\State $\hat{\mathbf{x}}_{in} \gets \sum_r B_i(r)\, \mathbf{p}_{r,n}$; low-temperature reverse step on side-chain slots
\EndFor
\State \Return $\mathbf{x}$ after ICM decoding from final beliefs $B_i$
\EndFunction
\end{algorithmic}
\end{algorithm}

\subsubsection*{I.4 Protocol}\label{app-joint-protocol}
\addcontentsline{toc}{subsubsection}{I.4 Protocol}

One sequence is designed per backbone in Fig.~\hyperref[fig-joint]{6},
with refolding, designability and co-designability evaluated at 2 Å
(Appendix~\hyperref[app-metrics]{C.5}; data and models in
Appendices~\hyperref[app-data]{C.3} and~\hyperref[app-models]{C.4}).

\textbf{Native backbones (Fig. \hyperref[fig-joint]{6}d).} Sequence
design with the factorized approach
(Appendix~\hyperref[app-models]{C.4}) is compared with ProteinMPNN
(full-backbone weights; Table~\hyperref[tbl-other-methods]{A15}) on
\texttt{pdb\_mpnn:proteinmpnn} (58 chains of 80--120 residues and 70 of
160--240; Appendix~\hyperref[app-data]{C.3}), so both methods draw on
the same biological-assembly training~set.

\textbf{Side chains (Fig. \hyperref[fig-joint]{6}e).} Following
Widatalla et al.~{[}\hyperref[ref-100]{100}{]}, side chains are packed
on 99 CASP13--15 targets
{[}\hyperref[ref-72]{72}--\hyperref[ref-74]{74}{]} given crystal
backbones and native sequences, evaluated by side-chain atom distance
and \(\chi\)-angle accuracy within 20°. The factorized approach uses
\texttt{pdb\_mpnn:ligandmpnn} (excluding target relatives at
\(\ge 30\%\) identity; Appendix~\hyperref[app-data]{C.3}), whereas
LigandMPNN's training set includes 60 of the targets or close~relatives.

\textbf{Whole designs (Fig. \hyperref[fig-joint]{6}f).} Each row
evaluates 256 chains per length, pairing the factorized approach and the
same all-atom model (Appendix~\hyperref[app-joint-all-atom]{I.3}) with
all four chain models (template-free with refinement, template-free with
selection, relaxed template and parametric chain) using
\texttt{cath\_s40:random} libraries (no designed sequence exceeds 40\%
sequence identity to any library sequence;
Appendix~\hyperref[app-models]{C.4}). All four all-atom variants use
independent isotropic noise across all atoms including CA (with the
parametric-chain network retrained under isotropic noise, and the
relaxed template using stronger strand hold and 2-chain selection at log
SNR 4; Appendices~\hyperref[app-sampling-setup]{C.1} and
\hyperref[app-models]{C.4}); for the all-atom template-free variants,
the backbone passes run bare-CA under isotropic noise before the final
joint all-atom diffusion pass (with staged end selection performed
strictly before energy onset in template-free with selection).
Designability follows Table~\hyperref[tbl-metrics]{A16}; full values are
in~Table~\hyperref[tbl-joint-values-designs]{A29}.

\begingroup\fontsize{7}{8.4}\selectfont\ttfamily\setlength{\tabcolsep}{3pt}\renewcommand{\arraystretch}{1.14}\wholetable
\begin{longtable}[]{@{}
  >{\raggedright\arraybackslash}p{(\linewidth - 8\tabcolsep) * \real{0.4174}}
  >{\raggedright\arraybackslash}p{(\linewidth - 8\tabcolsep) * \real{0.1543}}
  >{\raggedright\arraybackslash}p{(\linewidth - 8\tabcolsep) * \real{0.1543}}
  >{\raggedright\arraybackslash}p{(\linewidth - 8\tabcolsep) * \real{0.0998}}
  >{\raggedright\arraybackslash}p{(\linewidth - 8\tabcolsep) * \real{0.1543}}@{}}
\caption{\tabletarget{tbl-joint-values-natives}Values of Fig.
\hyperref[fig-joint]{6}d, e. Brackets, 95\% intervals; ±, 1 standard
deviation across proteins.}\tabularnewline
\toprule\noalign{}
\begin{minipage}[b]{\linewidth}\raggedright
{\tblheadfont Measure}
\end{minipage} & \begin{minipage}[b]{\linewidth}\raggedright
{\tblheadfont native sequence}
\end{minipage} & \begin{minipage}[b]{\linewidth}\raggedright
{\tblheadfont ProteinMPNN}
\end{minipage} & \begin{minipage}[b]{\linewidth}\raggedright
{\tblheadfont LigandMPNN}
\end{minipage} & \begin{minipage}[b]{\linewidth}\raggedright
{\tblheadfont factorized}
\end{minipage} \\
\midrule\noalign{}
\endfirsthead
\toprule\noalign{}
\begin{minipage}[b]{\linewidth}\raggedright
{\tblheadfont Measure}
\end{minipage} & \begin{minipage}[b]{\linewidth}\raggedright
{\tblheadfont native sequence}
\end{minipage} & \begin{minipage}[b]{\linewidth}\raggedright
{\tblheadfont ProteinMPNN}
\end{minipage} & \begin{minipage}[b]{\linewidth}\raggedright
{\tblheadfont LigandMPNN}
\end{minipage} & \begin{minipage}[b]{\linewidth}\raggedright
{\tblheadfont factorized}
\end{minipage} \\
\midrule\noalign{}
\endhead
\bottomrule\noalign{}
\endlastfoot
\multicolumn{5}{@{}>{\columncolor{paperband}\raggedright\arraybackslash}p{\linewidth}@{}}{%
\rule{0pt}{7.6pt}\rule[-3.2pt]{0pt}{0pt}\hspace{3pt}{\tblgroupfont Sequence on native backbones (panel d)}} \\
\tblaftergroup Refolds, 80 to 120 residues (58 backbones), \% & 75.9
{[}63.5, 85.0{]} & 77.6 {[}65.3, 86.4{]} & - & 58.6 {[}45.8, 70.4{]} \\
Refolds, 160 to 240 residues (70 backbones), \% & 67.1 {[}55.5, 77.0{]}
& 72.9 {[}61.5, 81.9{]} & - & 38.6 {[}28.0, 50.3{]} \\
Sequence recovery, 80 to 120 residues, \% & - & 45.2 ± 7.7 & - & 32.8 ±
6.6 \\
Sequence recovery, 160 to 240 residues, \% & - & 46.6 ± 6.0 & - & 33.2 ±
4.9 \\
\tblgroupgap\multicolumn{5}{@{}>{\columncolor{paperband}\raggedright\arraybackslash}p{\linewidth}@{}}{%
\rule{0pt}{7.6pt}\rule[-3.2pt]{0pt}{0pt}\hspace{3pt}{\tblgroupfont Side chains on native backbones (panel e), 99
targets}} \\
\tblaftergroup Distance to crystal, all residues, Å & - & - & 0.78 ±
0.24 & 0.97 ± 0.22 \\
Distance to crystal, core, Å & - & - & 0.48 ± 0.23 & 0.66 ± 0.31 \\
Distance to crystal, surface, Å & - & - & 0.88 ± 0.29 & 1.07 ± 0.27 \\
χ1 within 20°, \% & - & - & 80.1 ± 11.1 & 69.5 ± 11.3 \\
χ2 within 20°, \% & - & - & 70.4 ± 11.7 & 60.6 ± 9.6 \\
χ3 within 20°, \% & - & - & 50.0 ± 11.2 & 38.7 ± 9.6 \\
χ4 within 20°, \% & - & - & 50.3 ± 15.3 & 43.3 ± 15.3 \\
\end{longtable}
\endgroup

\clearpage
\begingroup\fontsize{7}{8.4}\selectfont\ttfamily\setlength{\tabcolsep}{3pt}\renewcommand{\arraystretch}{1.02}\wholetable
\begin{longtable}[]{@{}
  >{\raggedright\arraybackslash}p{(\linewidth - 18\tabcolsep) * \real{0.0872}}
  >{\raggedright\arraybackslash}p{(\linewidth - 18\tabcolsep) * \real{0.1111}}
  >{\raggedright\arraybackslash}p{(\linewidth - 18\tabcolsep) * \real{0.0873}}
  >{\raggedright\arraybackslash}p{(\linewidth - 18\tabcolsep) * \real{0.1017}}
  >{\raggedright\arraybackslash}p{(\linewidth - 18\tabcolsep) * \real{0.1031}}
  >{\raggedright\arraybackslash}p{(\linewidth - 18\tabcolsep) * \real{0.1031}}
  >{\raggedright\arraybackslash}p{(\linewidth - 18\tabcolsep) * \real{0.1031}}
  >{\raggedright\arraybackslash}p{(\linewidth - 18\tabcolsep) * \real{0.1017}}
  >{\raggedright\arraybackslash}p{(\linewidth - 18\tabcolsep) * \real{0.1017}}
  >{\raggedright\arraybackslash}p{(\linewidth - 18\tabcolsep) * \real{0.0799}}@{}}
\caption{\tabletarget{tbl-joint-values-designs}Values of Fig.
\hyperref[fig-joint]{6}f (256 chains per row). Designable is reported
under ProteinMPNN's CA-only weights (as plotted) and full-backbone
weights (using the all-atom model's N, CA, C, O or atoms reconstructed
from CA for factorized rows; Fig. \hyperref[fig-rebuild]{A16}).
Brackets, 95\% intervals (leave-one-out for diversity); ±, 1 standard
deviation across co-designable designs.}\tabularnewline
\toprule\noalign{}
\begin{minipage}[b]{\linewidth}\raggedright
{\tblheadfont Length}
\end{minipage} & \begin{minipage}[b]{\linewidth}\raggedright
{\tblheadfont Chain model}
\end{minipage} & \begin{minipage}[b]{\linewidth}\raggedright
{\tblheadfont Approach}
\end{minipage} & \begin{minipage}[b]{\linewidth}\raggedright
{\tblheadfont Designable, CA-only weights, \%}
\end{minipage} & \begin{minipage}[b]{\linewidth}\raggedright
{\tblheadfont Designable, full-backbone weights, \%}
\end{minipage} & \begin{minipage}[b]{\linewidth}\raggedright
{\tblheadfont Co-designable (CA), \%}
\end{minipage} & \begin{minipage}[b]{\linewidth}\raggedright
{\tblheadfont Co-designable (every atom), \%}
\end{minipage} & \begin{minipage}[b]{\linewidth}\raggedright
{\tblheadfont Helix / strand / loop, \%}
\end{minipage} & \begin{minipage}[b]{\linewidth}\raggedright
{\tblheadfont Diversity, TM-score}
\end{minipage} & \begin{minipage}[b]{\linewidth}\raggedright
{\tblheadfont Novelty, TM-score}
\end{minipage} \\
\midrule\noalign{}
\endfirsthead
\toprule\noalign{}
\begin{minipage}[b]{\linewidth}\raggedright
{\tblheadfont Length}
\end{minipage} & \begin{minipage}[b]{\linewidth}\raggedright
{\tblheadfont Chain model}
\end{minipage} & \begin{minipage}[b]{\linewidth}\raggedright
{\tblheadfont Approach}
\end{minipage} & \begin{minipage}[b]{\linewidth}\raggedright
{\tblheadfont Designable, CA-only weights, \%}
\end{minipage} & \begin{minipage}[b]{\linewidth}\raggedright
{\tblheadfont Designable, full-backbone weights, \%}
\end{minipage} & \begin{minipage}[b]{\linewidth}\raggedright
{\tblheadfont Co-designable (CA), \%}
\end{minipage} & \begin{minipage}[b]{\linewidth}\raggedright
{\tblheadfont Co-designable (every atom), \%}
\end{minipage} & \begin{minipage}[b]{\linewidth}\raggedright
{\tblheadfont Helix / strand / loop, \%}
\end{minipage} & \begin{minipage}[b]{\linewidth}\raggedright
{\tblheadfont Diversity, TM-score}
\end{minipage} & \begin{minipage}[b]{\linewidth}\raggedright
{\tblheadfont Novelty, TM-score}
\end{minipage} \\
\midrule\noalign{}
\endhead
\bottomrule\noalign{}
\endlastfoot
100 residues & template-free + refinement & factorized & 48.0 {[}42.0,
54.2{]} & 36.3 {[}30.7, 42.4{]} & 17.6 {[}13.4, 22.7{]} & 7.4 & 63.3 /
27.8 / 8.9 & 0.372 {[}0.362, 0.381{]} & 0.63 ± 0.05 \\
\tblrowrule 100 residues & template-free + refinement & all-atom & 43.8
{[}37.8, 49.9{]} & 31.3 {[}25.9, 37.2{]} & 14.5 {[}10.7, 19.3{]} & 7.8 &
70.2 / 22.2 / 7.7 & 0.367 {[}0.359, 0.374{]} & 0.61 ± 0.05 \\
\tblrowrule 100 residues & template-free + selection & factorized & 69.9
{[}64.0, 75.2{]} & 56.6 {[}50.5, 62.6{]} & 35.5 {[}29.9, 41.6{]} & 18.4
& 63.6 / 27.1 / 9.3 & 0.383 {[}0.373, 0.392{]} & 0.64 ± 0.06 \\
\tblrowrule 100 residues & template-free + selection & all-atom & 65.2
{[}59.2, 70.8{]} & 53.5 {[}47.4, 59.5{]} & 27.0 {[}21.9, 32.7{]} & 14.8
& 70.2 / 21.4 / 8.4 & 0.384 {[}0.376, 0.393{]} & 0.63 ± 0.06 \\
\tblrowrule 100 residues & relaxed template & factorized & 70.3 {[}64.4,
75.6{]} & 61.7 {[}55.6, 67.5{]} & 46.9 {[}40.9, 53.0{]} & 28.1 & 61.9 /
27.9 / 10.3 & 0.377 {[}0.368, 0.387{]} & 0.71 ± 0.07 \\
\tblrowrule 100 residues & relaxed template & all-atom & 75.0 {[}69.4,
79.9{]} & 68.4 {[}62.4, 73.7{]} & 41.0 {[}35.2, 47.1{]} & 22.7 & 50.7 /
36.1 / 13.1 & 0.371 {[}0.357, 0.386{]} & 0.76 ± 0.08 \\
\tblrowrule 100 residues & parametric chain & factorized & 72.3 {[}66.5,
77.4{]} & 59.0 {[}52.9, 64.8{]} & 46.1 {[}40.1, 52.2{]} & 30.5 & 68.3 /
23.9 / 7.9 & 0.405 {[}0.392, 0.418{]} & 0.71 ± 0.07 \\
\tblrowrule 100 residues & parametric chain & all-atom & 75.4 {[}69.8,
80.3{]} & 66.0 {[}60.0, 71.5{]} & 37.1 {[}31.4, 43.2{]} & 21.1 & 47.4 /
40.0 / 12.6 & 0.399 {[}0.378, 0.420{]} & 0.72 ± 0.09 \\
\tblrowrule 200 residues & template-free + refinement & factorized &
42.2 {[}36.3, 48.3{]} & 23.4 {[}18.7, 29.0{]} & 20.3 {[}15.8, 25.7{]} &
7.8 & 82.0 / 13.6 / 4.4 & 0.373 {[}0.359, 0.386{]} & 0.55 ± 0.05 \\
\tblrowrule 200 residues & template-free + refinement & all-atom & 36.7
{[}31.1, 42.8{]} & 22.3 {[}17.6, 27.8{]} & 6.6 {[}4.2, 10.4{]} & 2.7 &
76.5 / 17.1 / 6.4 & 0.378 {[}0.349, 0.406{]} & 0.56 ± 0.06 \\
\tblrowrule 200 residues & template-free + selection & factorized & 69.5
{[}63.6, 74.8{]} & 46.1 {[}40.1, 52.2{]} & 34.0 {[}28.5, 40.0{]} & 16.0
& 81.7 / 13.6 / 4.6 & 0.402 {[}0.391, 0.412{]} & 0.57 ± 0.05 \\
\tblrowrule 200 residues & template-free + selection & all-atom & 60.9
{[}54.8, 66.7{]} & 43.0 {[}37.1, 49.1{]} & 15.2 {[}11.3, 20.1{]} & 3.1 &
76.2 / 17.1 / 6.7 & 0.370 {[}0.358, 0.381{]} & 0.55 ± 0.06 \\
\tblrowrule 200 residues & relaxed template & factorized & 77.0 {[}71.4,
81.7{]} & 51.6 {[}45.5, 57.6{]} & 41.0 {[}35.2, 47.1{]} & 16.8 & 79.1 /
15.8 / 5.1 & 0.399 {[}0.383, 0.415{]} & 0.68 ± 0.07 \\
\tblrowrule 200 residues & relaxed template & all-atom & 63.7 {[}57.6,
69.3{]} & 53.5 {[}47.4, 59.5{]} & 25.4 {[}20.4, 31.1{]} & 4.7 & 67.4 /
24.5 / 8.1 & 0.387 {[}0.362, 0.411{]} & 0.75 ± 0.08 \\
\tblrowrule 200 residues & parametric chain & factorized & 76.2 {[}70.6,
81.0{]} & 50.4 {[}44.3, 56.5{]} & 47.7 {[}41.6, 53.8{]} & 19.9 & 84.5 /
12.0 / 3.5 & 0.377 {[}0.368, 0.386{]} & 0.61 ± 0.08 \\
\tblrowrule 200 residues & parametric chain & all-atom & 62.9 {[}56.8,
68.6{]} & 49.2 {[}43.2, 55.3{]} & 24.2 {[}19.4, 29.8{]} & 7.4 & 67.2 /
26.1 / 6.7 & 0.487 {[}0.448, 0.525{]} & 0.65 ± 0.07 \\
\end{longtable}
\endgroup
\clearpage

\subsubsection*{I.5 Ablations}\label{app-joint-parts}
\addcontentsline{toc}{subsubsection}{I.5 Ablations}

\textbf{Factorized energy (Fig.
\hyperref[fig-factorized-parts]{A43}\begin{paperfigure}[fig-factorized-parts]{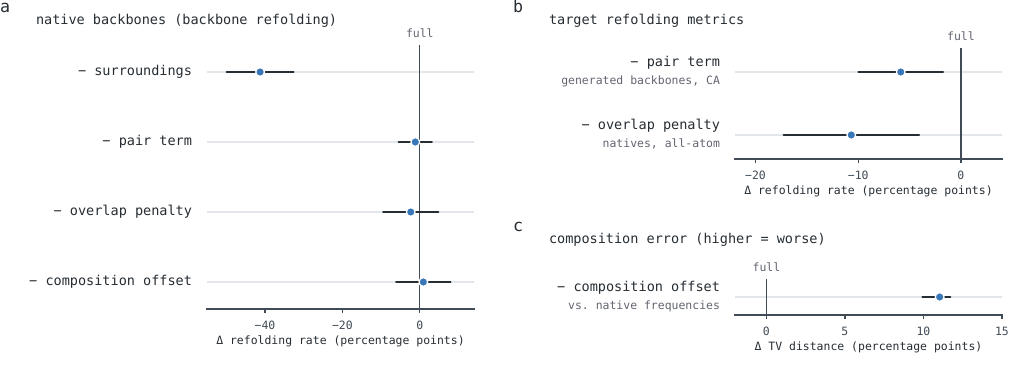}\textbf{Fig.
A43. Ablation of factorized energy terms.} Change relative to the full
energy (vertical line at 0), with 95\% intervals. \textbf{a,} Backbone
refolding rate (percentage points) when removing one term at a time on
112 validation natives. \textbf{b,} Secondary refolding terms on their
target metrics: removing the pair term on the 512 relaxed-template
backbones of Fig.~\hyperref[fig-joint]{6}f (256 each at \(L = 100\) and
\(200\), using \texttt{cath\_s40:random}; backbone refolding) and
removing the overlap penalty on 112 validation natives (all-atom
refolding). \textbf{c,} Removing the composition offset increases
total-variation (TV) distance between designed and native amino acid
frequencies (percentage points; higher = worse; bootstrapped
95\%~interval).\end{paperfigure}).} Ablating each term on 112
ProteinMPNN validation natives shows that the surroundings term is
essential for backbone refolding
(Fig.~\hyperref[fig-factorized-parts]{A43}a). For the other three terms,
95\% intervals on native refolding span zero, while each improves a
distinct target metric: the pair term increases backbone refolding on
the relaxed-template backbones of Fig.~\hyperref[fig-joint]{6}f, the
overlap penalty improves all-atom refolding
(Fig.~\hyperref[fig-factorized-parts]{A43}b), and the composition offset
reduces deviation from native amino acid
frequencies~(Fig.~\hyperref[fig-factorized-parts]{A43}c).

\textbf{All-atom model (Fig.
\hyperref[fig-allatom-parts]{A44}\begin{paperfigure}[fig-allatom-parts]{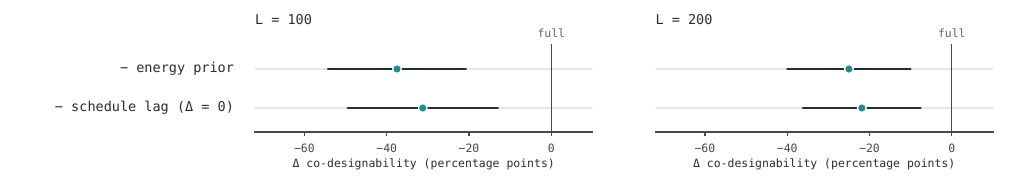}\textbf{Fig.
A44. Ablation of all-atom components.} Change in co-designability
(percentage points, paired 95\% intervals) relative to the full model on
32 matched backbones per length at \(L = 100\) (left) and \(L = 200\)
(right) when removing the energy prior or setting \(\Delta = 0\) (no
schedule~lag).\end{paperfigure}).} On 32 chains per length of the
relaxed-template all-atom model, both the energy prior and the schedule
lag are necessary: without the energy prior no sequence refolds (0 of 32
at both lengths), and without the lag few refold at either length (2 of
32 at 100 residues and 1 of 32 at~200).

\subsection*{J. Interpretability}\label{app-interpretability}
\addcontentsline{toc}{subsection}{J. Interpretability}

\subsubsection*{J.1 The likelihood and shared evaluation
protocol}\label{app-likelihood}
\addcontentsline{toc}{subsubsection}{J.1 The likelihood and shared
evaluation protocol}

\textbf{The integral with its constants.} In whitened coordinates of the
centered chain (\(d = 3(L - 1)\) dimensions), with rescaled noisy sample
\(\tilde{\mathbf{x}}_{\lambda_1} = \mathbf{x} + e^{-\lambda_1/2}\mathbf{R}\mathbf{z}\)
and denoising error
\(\mathrm{mmse}(\mathbf{x}, \lambda) = \mathbb{E}_{\mathbf{z}}\,\|\mathbf{x} - \hat{\mathbf{x}}_0(\mathbf{x}_\lambda)\|^2_{\boldsymbol{\Sigma}^{-1}}\)
truncated at \(\lambda_1\), the identity of Kong et
al.~{[}\hyperref[ref-78]{78}{]}, derived from the I-MMSE relation of Guo
et al.~{[}\hyperref[ref-76]{76}{]},~is

\[\mathbb{E}_{\mathbf{z}}\big[-\ln p_{\lambda_1}(\tilde{\mathbf{x}}_{\lambda_1})\big] = \tfrac d2 \ln\big(2\pi e\,(1 + e^{-\lambda_1})\big) + \tfrac12\int_{-\infty}^{\lambda_1} e^{\lambda}\Big[\mathrm{mmse}(\mathbf{x}, \lambda) - \frac{d}{1 + e^{\lambda}}\Big]\,d\lambda,\]

where \(d / (1 + e^{\lambda})\) is the error of a Gaussian with the
noise covariance. This gives the cross-entropy of the model marginal at
\(\lambda_1\), approaching \(-\ln p(\mathbf{x})\) as
\(\lambda_1 \to \infty\). Above log SNR \(\approx 8\), the denoiser
returns library fragments (Fig.~\hyperref[fig-denoiser]{1}a;
Fig.~\hyperref[fig-oracle-curves]{A3}a, b) and the integrand measures
only distance to the~library.

The merged estimate is approximately a posterior mean. Ideal window and
edge estimates are posterior means under their libraries, while
candidate retrieval, merging, neighborhoods and chain-model
modifications introduce approximations
(Section~\hyperref[sec-motifs]{3.1}). Any exact posterior mean has a
symmetric Jacobian
\(e^{\lambda}\,\mathrm{Cov}(\mathbf{x}_0 \mid \tilde{\mathbf{x}})\,\boldsymbol{\Sigma}^{-1}\)
in the noise metric. Single windows and the chain level satisfy this
symmetry exactly, whereas a full call of the chain-template denoiser
does so only approximately
(Fig.~\hyperref[fig-symmetry]{A45}\begin{paperfigure}[fig-symmetry]{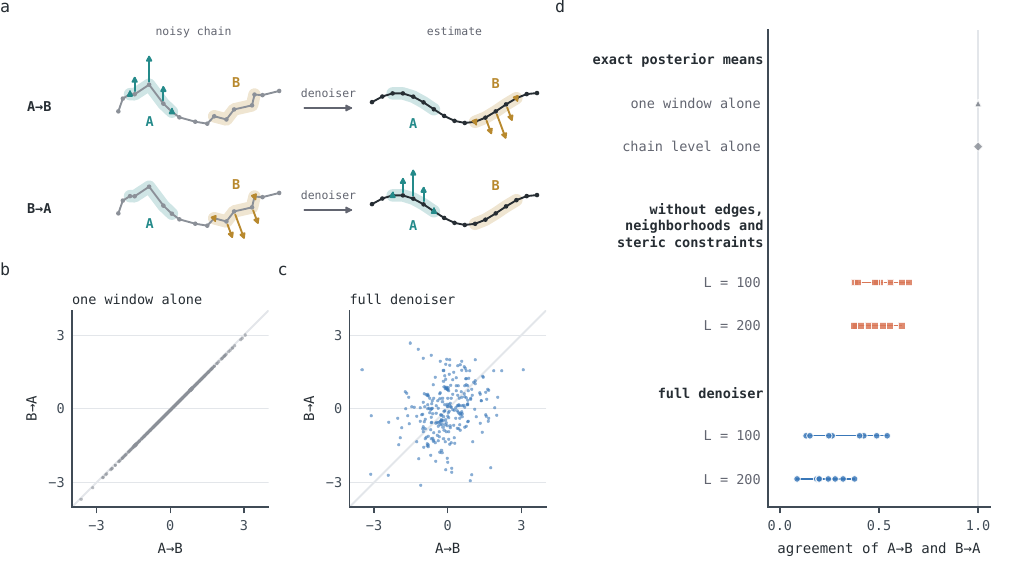}\textbf{Fig.
A45. A full denoiser call responds only approximately as a posterior
mean.} \textbf{a,} Symmetry test: for two small noise perturbations
\(A\) and \(B\), an exact posterior mean satisfies \(A \to B = B \to A\)
(response along \(B\) to a perturbation along \(A\) equals the reverse).
\textbf{b,} Single 9-residue window (each point is a perturbation pair).
\textbf{c,} Full call of the chain-template denoiser with retrieved
fragments held fixed. \textbf{d,} Symmetry agreement
\(2\sum xy / \sum (x^2 + y^2)\) (1 = exact, gray line; 0 =
uncorrelated). b, c: 4 held-out natives, \(L = 100\), log SNR 4; d:
median over 32 chains per length from log SNR \(-1\)
to~7.75.\end{paperfigure}), as is generally true when combining
intermediate diffusion scores in a product of experts
{[}\hyperref[ref-118]{118}{]}; symmetry is necessary rather than
sufficient, and deviations are not converted to~nats.

\textbf{Terms per residue.} Unlike probability-flow ODE likelihoods,
which require sequential integration and Jacobian trace estimation
{[}\hyperref[ref-35]{35}{]}, the denoising-error integral above needs
neither ODE solves nor derivatives through discrete retrieval, and
because the noise-metric error is local, it decomposes additively over
residues and noise scales {[}\hyperref[ref-79]{79}{]}. Moreover, whereas
a trained neural denoiser outputs only a score and must integrate over
time or \(\lambda\) to recover a scalar log density, each single-token
empirical denoiser in \OracleDiff{} is an explicit finite Gaussian
mixture over library fragments whose log marginal density at noise level
\(\lambda\) equals the log normalizer of its retrieval weights,
\(e_k = \ln \sum_j \exp(\ell_j)\) (with position and orientation
integrated out, up to a query-independent constant). Evaluating this
token-level library evidence therefore requires only a single retrieval
pass at fixed \(\lambda\) rather than integrating across noise levels,
and a residue's evidence averages over the windows or edges covering~it.

\textbf{Shared energies and homolog masking.} Unless noted otherwise,
all scoring evaluations below use the fragment libraries of
\texttt{cath\_s40:random} (Table~\hyperref[tbl-data]{A11};
Appendix~\hyperref[app-models]{C.4}) with all domains at \(\ge 40\%\)
sequence identity to the query excluded (homolog masking), reporting
mean Spearman rank correlations across proteins or assays with 95\%
bootstrap intervals. The sequence energy \(E_{\mathrm{seq}}\) retains
the two count-based terms of Appendix~\hyperref[app-joint-energy]{I.1}
at their default weights, omitting the side-chain overlap penalty
\(E_{\mathrm{ov}}\) and composition offset \(\mu\):

\[E_{\mathrm{seq}}(\mathbf{s} \mid \mathbf{x}) = -\omega_g \sum_i g_i(s_i) - \omega_J \sum_{(i,j)\ \text{in contact}} J_{ij}(s_i, s_j).\]

Where fold removal is tested, libraries additionally exclude all domains
at TM-score \(\ge 0.5\) to the query and all domains sharing its CATH
topologies (removing a median of 25\% of the library for decoys and 53\%
for stability assays; matching random-removal controls also drop a
median of 56\% of fold domains on~assays).

\subsubsection*{J.2 Structure scoring: Rosetta decoys and CASP15
models}\label{app-decoys-mutants}
\addcontentsline{toc}{subsubsection}{J.2 Structure scoring: Rosetta
decoys and CASP15 models}

\textbf{Rosetta decoys.} We evaluate on the Rosetta decoys of Park et
al.~{[}\hyperref[ref-80]{80}{]} using the split of Roney et
al.~{[}\hyperref[ref-81]{81}{]}: 67 test proteins with 20 decoys per
protein (every fifth of 100), scored by rank correlation with decoy
TM-score to native. The backbone energy
\(E_{\mathrm{bb}} = -\sum_k \omega_k e_k\) combines library evidence
\(e_k\) across 8 token kinds (windows of 9 to 39 residues and edges at
log SNR 6; chain at log SNR 8), with weights \(\omega_k\) fitted on the
66 validation proteins from the native-to-decoy gap and held fixed under
fold removal (the selection of
Appendix~\hyperref[app-template-free]{C.2} uses the same form with equal
weights over its 5 local token kinds). Individually, token evidence
ranks decoys more accurately at larger spatial scales: 0.12, 0.22, 0.22,
0.32 and 0.44 for 9- to 39-residue windows, 0.45 and 0.49 for 7- and
9-residue edges, and 0.53 for the chain. Compactness is radius of
gyration (\(E_{\mathrm{cmp}} = R_g\)). Because \(E_{\mathrm{seq}}\)
omits the backbone-dependent normalizer \(Z(\mathbf{x})\) of
\(p(\mathbf{s} \mid \mathbf{x})\), combined energies are not exact
posteriors; each term is standardized per protein and summed with equal
weight. Rosetta and ProteinEBM use published scores on the same~decoys.

Removing the fold reduces the backbone energy's contribution on decoys.
\(E_{\mathrm{bb}}\) drops sharply under fold removal but changes little
under matched random removal, while \(E_{\mathrm{seq}}\) drops less and
the three-term sum no longer improves on
\(E_{\mathrm{seq}} + E_{\mathrm{cmp}}\)
(Table~\hyperref[tbl-fold-removed]{A30}; stability rows are discussed
in~Appendix~\hyperref[app-sidechain-ddg]{J.3}).

\begingroup\fontsize{7}{8.4}\selectfont\ttfamily\setlength{\tabcolsep}{3pt}\renewcommand{\arraystretch}{1.14}\wholetable
\begin{longtable}[]{@{}
  >{\raggedright\arraybackslash}p{(\linewidth - 6\tabcolsep) * \real{0.4994}}
  >{\raggedright\arraybackslash}p{(\linewidth - 6\tabcolsep) * \real{0.1602}}
  >{\raggedright\arraybackslash}p{(\linewidth - 6\tabcolsep) * \real{0.1602}}
  >{\raggedright\arraybackslash}p{(\linewidth - 6\tabcolsep) * \real{0.1602}}@{}}
\caption{\tabletarget{tbl-fold-removed}Mean Spearman rank correlations
with decoy TM-score to native or measured stability, with 95\% bootstrap
intervals in brackets. Columns use the library without relatives, with
additional fold removal, or with additional random removal matched in
size to fold removal. Between sites, correlations are over site means of
\(\Delta E_{\mathrm{seq}}\) and measured stability; within a site,
correlations are over substitutions, averaged over sites. Both use sites
with at least 10 measured single substitutions and are averaged over
assays.}\tabularnewline
\toprule\noalign{}
\begin{minipage}[b]{\linewidth}\raggedright
{\tblheadfont Energy}
\end{minipage} & \begin{minipage}[b]{\linewidth}\raggedright
{\tblheadfont Relatives removed}
\end{minipage} & \begin{minipage}[b]{\linewidth}\raggedright
{\tblheadfont Fold removed}
\end{minipage} & \begin{minipage}[b]{\linewidth}\raggedright
{\tblheadfont Random removal}
\end{minipage} \\
\midrule\noalign{}
\endfirsthead
\toprule\noalign{}
\begin{minipage}[b]{\linewidth}\raggedright
{\tblheadfont Energy}
\end{minipage} & \begin{minipage}[b]{\linewidth}\raggedright
{\tblheadfont Relatives removed}
\end{minipage} & \begin{minipage}[b]{\linewidth}\raggedright
{\tblheadfont Fold removed}
\end{minipage} & \begin{minipage}[b]{\linewidth}\raggedright
{\tblheadfont Random removal}
\end{minipage} \\
\midrule\noalign{}
\endhead
\bottomrule\noalign{}
\endlastfoot
\multicolumn{4}{@{}>{\columncolor{paperband}\raggedright\arraybackslash}p{\linewidth}@{}}{%
\rule{0pt}{7.6pt}\rule[-3.2pt]{0pt}{0pt}\hspace{3pt}{\tblgroupfont Decoys (67 proteins)}} \\
\tblaftergroup \(E_{\mathrm{bb}}\) & 0.62 {[}0.54, 0.69{]} & 0.29
{[}0.20, 0.38{]} & 0.60 {[}0.52, 0.68{]} \\
\(E_{\mathrm{seq}}\) & 0.75 {[}0.71, 0.78{]} & 0.70 {[}0.66, 0.74{]} &
0.73 {[}0.69, 0.77{]} \\
\(E_{\mathrm{seq}} + E_{\mathrm{cmp}}\) & 0.78 {[}0.74, 0.81{]} & 0.75
{[}0.71, 0.79{]} & 0.77 {[}0.73, 0.81{]} \\
\(E_{\mathrm{bb}} + E_{\mathrm{seq}} + E_{\mathrm{cmp}}\) & 0.82
{[}0.78, 0.85{]} & 0.72 {[}0.68, 0.77{]} & 0.81 {[}0.76, 0.84{]} \\
\tblgroupgap\multicolumn{4}{@{}>{\columncolor{paperband}\raggedright\arraybackslash}p{\linewidth}@{}}{%
\rule{0pt}{7.6pt}\rule[-3.2pt]{0pt}{0pt}\hspace{3pt}{\tblgroupfont Stability (64 assays)}} \\
\tblaftergroup \(\Delta E_{\mathrm{seq}}\) & 0.47 {[}0.45, 0.49{]} &
0.45 {[}0.43, 0.47{]} & 0.46 {[}0.44, 0.49{]} \\
\(\Delta E_{\mathrm{seq}}\), between sites & 0.51 {[}0.48, 0.54{]} &
0.48 {[}0.45, 0.51{]} & 0.49 {[}0.46, 0.53{]} \\
\(\Delta E_{\mathrm{seq}}\), within a site & 0.33 {[}0.31, 0.36{]} &
0.34 {[}0.31, 0.36{]} & 0.34 {[}0.32, 0.36{]} \\
\(\Delta E_{\mathrm{seq}}\) + burial & 0.60 {[}0.58, 0.62{]} & 0.60
{[}0.58, 0.62{]} & 0.60 {[}0.58, 0.62{]} \\
\end{longtable}
\endgroup

\textbf{Out-of-distribution scale behavior on CASP15 server models.}
Evaluating the same backbone and sequence energies on 24 single-chain
CASP15 targets ({[}\hyperref[ref-74]{74}{]}; 600 neural and physics
server models, masking two targets with identical sequences in CATH S40;
12 targets are subunits from three multi-subunit complexes---8 from
T1137, 2 from T1106 and 2 from T1157) tests scale behavior on uniformly
compact predictions. Whereas Rosetta decoy ranking improves
monotonically with token length, on compact CASP15 models compactness
(\(E_{\mathrm{cmp}}\)) drops to 0.00, chain evidence
\(e_{\mathrm{chain}}\) falls to \(-0.06\) (\(-0.32\) on 10 hard targets)
and frozen Rosetta-fitted \(E_{\mathrm{bb}}\) weights fail out of
distribution (\(-0.12\)). By contrast, short 9-residue windows
(\(+0.28\)) outperform long 39-residue windows by \(+0.215\) (95\%
interval strictly above zero both across all 24 targets and when
clustered into 15 independent complexes), and \(E_{\mathrm{seq}}\) stays
positive (\(+0.33\), vs.~\(+0.46\) for ProteinMPNN
{[}\hyperref[ref-7]{7}{]} and \(+0.45\) for ESM-IF1
{[}\hyperref[ref-8]{8}{]}). At per-residue resolution across the 600
models, backbone geometric tokens track per-residue lDDT
(\(e_{\mathrm{edge}}\) 0.332 on covered residues, 0.268 filled over all
residues; \(e_9\) 0.244) and separate local 9-residue distortion
(\(e_9\) 0.459 vs.~global CA placement error 0.051) from global CA
placement error (\(e_{\mathrm{edge}}\) 0.252), whereas like-for-like
per-residue \(E_{\mathrm{seq}}(i)\) (0.086) trails ProteinMPNN (0.111),
ESM-IF1 (0.134) and model self-reported pLDDT~(0.405).

\subsubsection*{J.3 Mutational stability, antisymmetry and
binding}\label{app-sidechain-ddg}
\addcontentsline{toc}{subsubsection}{J.3 Mutational stability,
antisymmetry and binding}

\textbf{Single-substitution stability.} We evaluate on the single
substitutions of the 64 Tsuboyama et al.~{[}\hyperref[ref-83]{83}{]}
stability assays in ProteinGym {[}\hyperref[ref-84]{84}{]} (64 of
ProteinGym's 66 stability assays) using AlphaFold2
{[}\hyperref[ref-12]{12}{]} backbones, scoring each substitution by
\(\Delta E_{\mathrm{seq}}\) between mutant and wild type. Alone,
\(\Delta E_{\mathrm{seq}}\) achieves mean rank correlation 0.470
(vs.~0.44 for burial alone): it nearly matches trained inverse-folding
models within each site (0.334, and 0.336 with the fold removed,
vs.~0.357 for ProteinMPNN, 0.353 for ESM-IF1 and 0.302 for Chroma Design
at clean backbone \(t = 0\); {[}\hyperref[ref-3]{3}{]}) but trails them
between sites (0.510 vs.~0.747, 0.738 and 0.674), and changes little
under fold removal (Table~\hyperref[tbl-fold-removed]{A30}). Burial is
the count of neighboring CB atoms within 10 Å
{[}\hyperref[ref-157]{157}{]}. Standardizing and summing
\(\Delta E_{\mathrm{seq}}\) and burial with equal weight lifts
correlation to 0.603 (vs.~0.588 for Chroma Design at \(t = 0\) and 0.590
at \(t = 0.5\), 0.65 for ProteinMPNN, 0.64 for ESM-IF1 and 0.70 for
ProteinEBM-x); this combination was devised after evaluating the
benchmark and is not applied to baselines. BLOSUM62
{[}\hyperref[ref-89]{89}{]} uses sequence alone; Chroma Design (Potts
pseudolikelihood from backbone coordinates alone), ProteinMPNN (taking
the higher of two scoring variants) and ESM-IF1 are run by us, and other
baselines use published scores. Evaluating the first count of \(g\)
alone shows that a 6--8 Å geometric descriptor ranks substitutions as
accurately as the 12 Å default, while accuracy improves with retrieved
library count up to a few hundred~residues.

\textbf{Full ProteinGym v1.3 panorama.} Across all 217 ProteinGym v1.3
substitution assays ({[}\hyperref[ref-84]{84}{]}; 66 stability, 18
expression, 43 activity, 13 binding and 77 organismal fitness;
Fig.~\hyperref[fig-proteingym-activesites]{A47}a),
\(\Delta E_{\mathrm{seq}}\) alone averages 0.299---below 10 Å
neighbor-count burial alone (0.340) and published models (0.434 for
ESM-IF1, 0.447 for GEMME {[}\hyperref[ref-158]{158}{]} and 0.474 for
RSALOR {[}\hyperref[ref-159]{159}{]})---and rises to 0.417 when combined
with burial. By assay type, \(\Delta E_{\mathrm{seq}}\) tracks stability
(0.461 across all 66 assays, 0.599 with burial) distinctly above binding
(0.306), expression (0.256), activity (0.226) and organismal fitness
(0.210). Across 11 proteins with paired abundance and functional assays,
\(\Delta E_{\mathrm{seq}}\) favors expression over function in 10 of 11
proteins; among loss-of-function variants, \(\Delta E_{\mathrm{seq}}\)
alone (AUROC 0.661) is not resolved from burial alone (0.642), whereas
\(\Delta E_{\mathrm{seq}}\) with burial reaches~0.692.

\textbf{Non-parametric side-chain packing across stability, antisymmetry
and binding.} OracleDiff's three-term side-chain contact energy
\(E_{\mathrm{sc}}(\boldsymbol{\chi}) = \omega_{\mathrm{rep}} E_{\mathrm{ov}} - \omega_c E_{\mathrm{apolar}} - \omega_p E_{\mathrm{polar}}\)
pairs the linear clash penalty \(E_{\mathrm{ov}}\)
(Table~\hyperref[tbl-factorized-settings]{A26}) with triangular
attractive contact rewards over \([0.82 d_0, 1.4 d_0]\) (apolar) and
\([0.82 d_0, 1.2 d_0]\) (polar), peaking at \(d = d_0\). Here we
evaluate it at the library packer's default weights
(\(\omega_{\mathrm{rep}} = 1\), apolar \(\omega_c = 0.1\), polar
\(\omega_p = 0.3\); an earlier sequence-decoder preset used
\((1, 0.05, 0)\), while the current factorized sequence decoder uses
clash-only \((1, 0, 0)\)) and read neighbor side-chain coordinates
(AlphaFold2 wild-type side chains on Tsuboyama; crystal side chains on
S669, Ssym and SKEMPI), unlike the backbone-only baselines. Adding
\(E_{\mathrm{sc}}\) recovers part of the between-site stability gap
without fitting, preserves thermodynamic antisymmetry and resolves the
interface-binding failure of backbone-only \(E_{\mathrm{seq}}\)
(Fig.~\hyperref[fig-sidechain-ddg]{A46}\begin{paperfigure}[fig-sidechain-ddg]{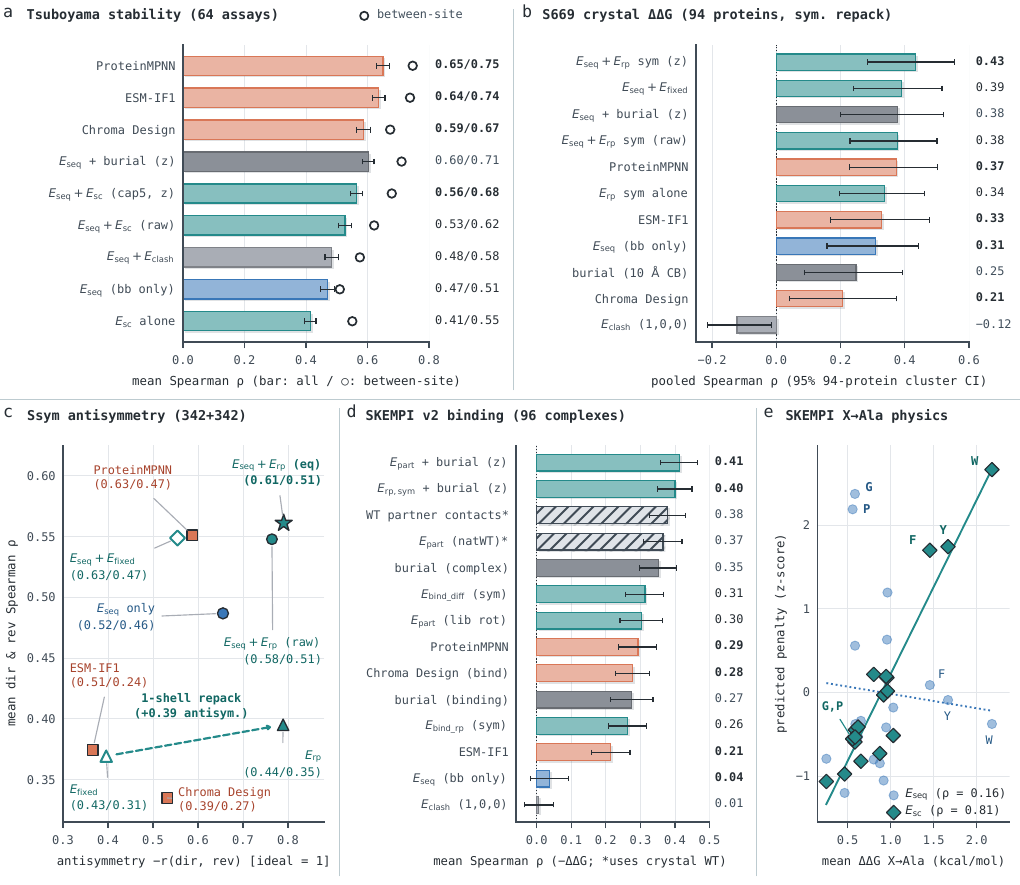}\textbf{Fig.
A46. Non-parametric side-chain contact energy
\(E_{\mathrm{sc}}(\boldsymbol{\chi})\) across mutational stability,
antisymmetry and interface binding.} Libraries exclude \(\ge 40\%\)
sequence-identity relatives, and \(E_{\mathrm{sc}}\) reads neighbor
side-chain atoms. Variants evaluate \(E_{\mathrm{sc}}\) with fixed
(\(E_{\mathrm{fixed}}\)) or 1-shell repacked (\(E_{\mathrm{rp}}\); sym
repacks wild type and mutant) neighbors, clash-only weights
(\(E_{\mathrm{clash}}\)), partner contacts (\(E_{\mathrm{part}}\)), or
bound-minus-unbound differences without (\(E_{\mathrm{bind\_diff}}\)) or
with repacking (\(E_{\mathrm{bind\_rp}}\)). \textbf{a,}
Single-substitution Spearman across 64 Tsuboyama stability assays (bars,
all singles with 95\% intervals; open circles, between-site).
\textbf{b,} Independent S669 crystal \(\Delta\Delta G\) benchmark (94
proteins, 1-shell repacking with no native crystal side chain at the
mutated site; 94-protein cluster 95\% intervals). \textbf{c,}
Thermodynamic antisymmetry (\(-r_{\mathrm{dir,rev}}\), ideal \(= 1\))
versus mean direct and reverse Spearman on Ssym (342 direct and 342
reverse crystal pairs; same repacking protocol). \textbf{d,} SKEMPI v2
binding affinity ranking across 96 complexes (3,550 substitutions),
showing symmetric library-rotamer cycles (teal) rescuing binding
correlation over backbone-only \(E_{\mathrm{seq}}\) beside hatched
controls using crystal wild-type side chains. \textbf{e,} Mean
alanine-scanning \(\Delta\Delta G\) across 18 wild-type amino acids
(\(\ge 10\) mutations; 2,062 substitutions) versus standardized
destabilization~penalty.\end{paperfigure}). Across the 64 Tsuboyama et
al.~{[}\hyperref[ref-83]{83}{]} stability assays, single-substitution
Spearman is 0.470 without \(E_{\mathrm{sc}}\) and 0.483 with clash-only
weights \((1, 0, 0)\). Of 10 tested cap and standardization variants,
capping clashes at 5 with per-assay z-standardization performs best
(between-site 0.510 to~0.679).

On the independent S669 crystal stability benchmark
({[}\hyperref[ref-160]{160}{]}; 94 diverse proteins, 667 mutations), we
evaluate 1-shell neighbor repacking with zero native crystal side-chain
coordinates injected at the mutated site; shell neighbors keep their
crystal conformer alongside library rotamers identically for wild-type
and mutant evaluations, and non-shell crystal side chains remain fixed.
At packer default weights \((1, 0.1, 0.3)\), adding \(E_{\mathrm{sc}}\)
improves on \(E_{\mathrm{seq}}\) alone (0.309;
Fig.~\hyperref[fig-sidechain-ddg]{A46}b), with paired differences from
16-order ProteinMPNN of \(-0.021\) \([-0.115, +0.064]\) raw and
\(-0.003\) \([-0.101, +0.093]\) z-standardized; neither result is
resolved from ProteinMPNN or ESM-IF1 (0.327). Chroma Design scores 0.206
at \(t = 0\) (0.258 at \(t = 0.5\); per-protein \(\ge 5\) unweighted
0.311). The best of 6 tested weight and standardization variants uses
soft clash weights \((0.25, 0.1, 0.3)\) with z-standardization
(94-protein cluster 95\% interval 0.283 to 0.556; paired vs.~ProteinMPNN
\(+0.061\) \([-0.065, +0.182]\), not resolved). On the 27 proteins with
\(\ge 5\) mutations, unweighted per-protein mean Spearman is 0.383 (soft
weights, z-standardized) and 0.389 (default weights, z-standardized)
vs.~0.366 for ProteinMPNN and 0.401 for ESM-IF1, while mutation-weighted
means are 0.468 and 0.445 vs.~0.486 and~0.496.

On Ssym ({[}\hyperref[ref-161]{161}{]}; 342 direct and 342 reverse
crystal mutations, 71.6\% T4 and human lysozyme), backbone-only
\(E_{\mathrm{seq}}\) already shows stronger antisymmetry (the
correlation \(r_{\mathrm{dir,rev}}\) between the predicted changes of a
direct mutation and of its reverse, ideal \(-1\): \(-0.655\); direct
0.516, reverse 0.457) than ProteinMPNN (\(-0.588\)), Chroma Design at
\(t = 0\) (\(-0.532\); direct 0.395, reverse 0.275; at its robust-design
noise level \(t = 0.5\), antisymmetry reaches \(-0.800\) with direct
0.376, reverse 0.297) and ESM-IF1 (\(-0.366\)). Under the same 1-shell
neighbor repacking with zero native side-chain candidate at the mutated
site, packer default weights \((1, 0.1, 0.3)\) give
\(r_{\mathrm{dir,rev}} = -0.694\) raw (direct 0.591, reverse 0.496) and
\(-0.613\) for the equal-weight sum of z-standardized terms (equal-z;
direct 0.621, reverse 0.508), and decoder weights \((1, 0.05, 0)\) give
\(-0.685\) raw. Soft weights \((0.25, 0.1, 0.3)\) raise standalone
\(E_{\mathrm{sc}}\) antisymmetry from \(-0.396\) (fixed neighbors) to
\(-0.789\), reaching \(r_{\mathrm{dir,rev}} = -0.790\) equal-z (direct
0.613, reverse 0.510) and \(-0.764\) raw (direct 0.583, reverse~0.513).

Finally, on 96 SKEMPI v2 protein--protein complexes
({[}\hyperref[ref-85]{85}{]}; 3,550 single substitutions), backbone-only
\(E_{\mathrm{seq}}\) scores only 0.038 because it penalizes backbone
turns (G, P) rather than partner-contacting aromatic side chains.
Strictly symmetric library-rotamer thermodynamic cycles at soft weights
(\(\Delta\Delta E_{\mathrm{sc}}^{\mathrm{bind}}\), bound minus unbound,
the highest of 15 fixed-neighbor symmetric variants; symmetric 1-shell
repacking gives 0.264) recover binding correlation to 0.313, matching
ProteinMPNN (0.293) and Chroma Design's binding-cycle Potts score
(0.277; complex alone 0.223; binding cycle with burial 0.429), exceeding
ESM-IF1 (0.214) and remaining unresolved from complex burial alone
(0.352; paired \(-0.039\) \([-0.112, +0.033]\)). Combining symmetric
\(E_{\mathrm{sc}}\) with complex burial reaches 0.400--0.413 (matching
ProteinMPNN + burial at 0.414) and restores aromatic interface ranking
across the 18 wild-type amino acids with \(\ge 10\) alanine-scanning
mutations (2,062 of 2,068 substitutions; amino-acid correlation 0.16 to
0.81), whereas mutant-blind crystal wild-type partner contacts (0.379)
still beat asymmetric native-wild-type scoring~(0.365).

\subsubsection*{J.4 Query-time library edits: active sites and
transmembrane proteins}\label{app-membrane-surgery}
\addcontentsline{toc}{subsubsection}{J.4 Query-time library edits:
active sites and transmembrane proteins}

\textbf{Fold-specific active-site contrast on M-CSA enzymes.}
Subtracting a pass that excludes the top retrieved structural relatives
from OracleDiff's surroundings term \(g\) isolates fold-specific
structural conservation at catalytic active sites
(Fig.~\hyperref[fig-proteingym-activesites]{A47}\begin{paperfigure}[fig-proteingym-activesites]{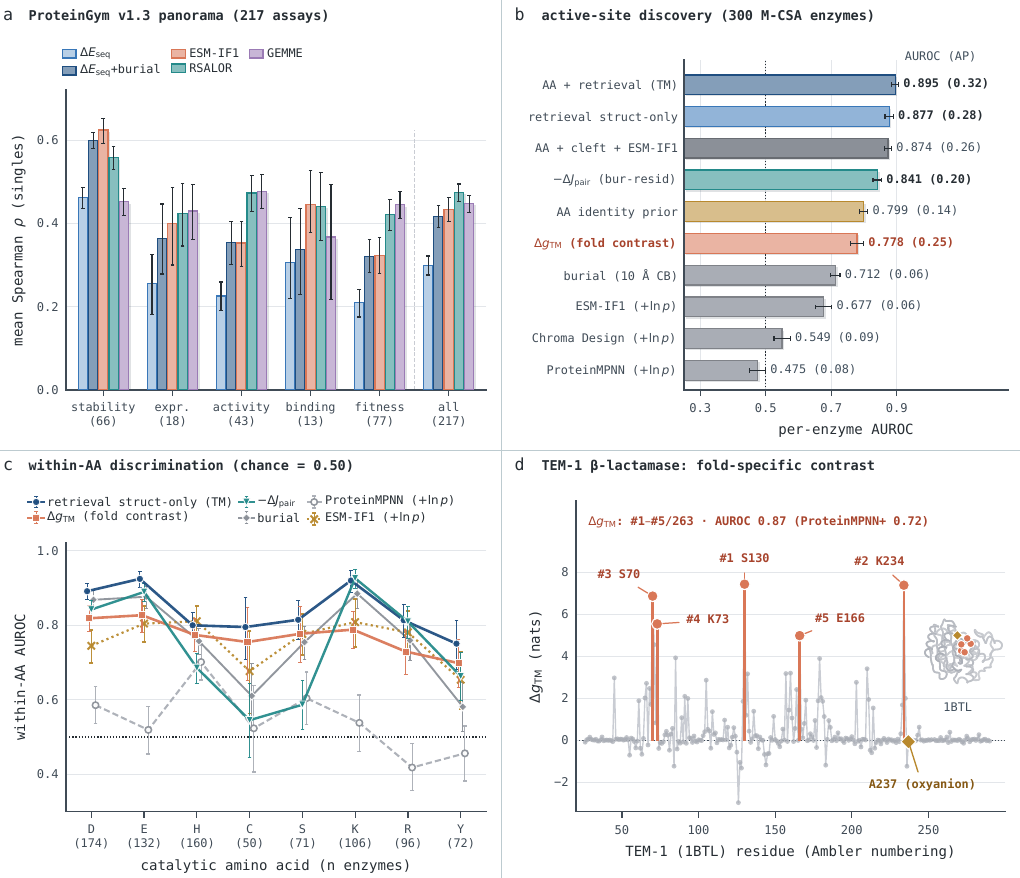}\textbf{Fig.
A47. ProteinGym predictions and fold-specific conservation at active
sites (\(\ge 40\%\) sequence-identity relatives removed).} \textbf{a,}
Mean single-substitution Spearman across all 217 ProteinGym v1.3 assays
by coarse category and overall for \(\Delta E_{\mathrm{seq}}\),
\(\Delta E_{\mathrm{seq}}\) + burial, and published ESM-IF1, RSALOR and
GEMME scores (95\% bootstrap intervals;
Appendix~\hyperref[app-sidechain-ddg]{J.3}). \textbf{b,} Per-enzyme
AUROC and AUPRC across 300 M-CSA enzymes comparing post-hoc
fold-specific conservation \(\Delta g_{\mathrm{TM}}\) (terracotta),
burial-residualized pairwise coupling (\(-\Delta J_{\mathrm{pair}}\)),
and 10-fold cross-validated 5-feature structure-only and full models
against burial, leave-one-out amino-acid prior and inverse-folding
likelihoods. \textbf{c,} Within-amino-acid AUROC (catalytic
vs.~non-catalytic residues of the same type; chance \(= 0.50\)) across
the 8 major catalytic amino acids. \textbf{d,} Upper-tail example of
\(\Delta g_{\mathrm{TM}}\) along TEM-1 \(\beta\)-lactamase (1BTL, 263
residues; 69 domains excluded by TM-score \(\ge 0.5\) and 12 by
\(\ge 40\%\) identity; 6th of 300 by AUPRC; 1 of 4 enzymes with 5 of 5
catalytic sites in the top 5, whereas 101 of 300 have 0), ranking all 5
side-chain catalytic residues \#1--\#5 (S130, K234, S70, K73, E166;
versus \#1--\#145 for ProteinMPNN and \#16--\#38 for ESM-IF1 under
\(+\ln p\)) while leaving the backbone-amide oxyanion hole (A237) near
zero; inset shows the catalytic cluster on~1BTL.\end{paperfigure}b--d).
On 300 non-redundant enzymes from the Mechanism and Catalytic Site Atlas
(M-CSA; {[}\hyperref[ref-86]{86}{]}; 1,601 catalytic sites, 1,475
side-chain, \(< 40\%\) pairwise identity), five pre-registered
local-frustration scores (\(-\ln p\) / strain measures) all fail near
chance (AUROC 0.53--0.57). Formulated post hoc in the opposite
direction,
\(\Delta g_{\mathrm{TM}} = g_{\mathrm{seqid}<40\%}(\mathrm{WT}) - g_{\mathrm{TM}<0.5}(\mathrm{WT})\)
measures fold-specific structural conservation---the extra support a
wild-type residue receives from remote structural relatives (\(< 40\%\)
sequence identity, TM-score \(\ge 0.5\)) beyond the remaining
library---using an iterative TM-align pass capped at 450 alignments per
enzyme (zero CATH labels; 53 of 300 enzymes converge below the cap,
excluding a median of 62 additional domains vs.~2,541 for full
CATH-topology removal). Because cross-fold hydrophobic core packing
cancels between the two passes, \(\Delta g_{\mathrm{TM}}\) reaches AUROC
0.778, AUPRC 0.246, top-5 precision 24.1\% (vs.~1.7\% base rate) and
within-amino-acid AUROC 0.757, remaining stable across TM-score
thresholds 0.45 to 0.55; full CATH-topology removal gives AUROC 0.755
and nearly identical AUPRC (0.244). We do not compare against
multiple-sequence-alignment conservation baselines (such as ConSurf or
column~entropy).

Leave-one-out amino-acid identity alone reaches higher AUROC (0.799)
solely from residue rarity, while staying at chance within amino acid
(0.500) and achieving roughly half the AUPRC (0.136, top-5 precision
11.9\%). Against same-sign (\(+\ln p\)) structural baselines, Chroma
Design (\(+\ln p\): AUROC 0.549, AUPRC 0.086, top-5 8.5\%), ProteinMPNN
(\(+\ln p\): AUROC 0.475, AUPRC 0.084, top-5 8.1\%), ESM-IF1
(\(+\ln p\): AUROC 0.677, AUPRC 0.063, top-5 1.0\%) and 10 Å burial
(AUROC 0.712, AUPRC 0.064, top-5 3.5\%) all conflate core packing with
functional conservation: regressing out quadratic burial leaves
\(\Delta g_{\mathrm{TM}}\) intact (AUPRC 0.241, top-5 24.2\%; linear
residualization gives 0.241 / 24.2\%) while collapsing same-sign Chroma
Design, ProteinMPNN and ESM-IF1 to AUPRC 0.025, 0.022 and 0.032 (top-5
\(\le 0.3\%\)). Combining 5 structure-only features via 10-fold
cross-validation without an amino-acid lookup table (burial,
\(\text{burial}^2\), \(-\Delta J_{\mathrm{pair}}\),
\(F_{\mathrm{full}}\) and \(\Delta g_{\mathrm{TM}}\)) reaches AUROC
0.877 (AUPRC 0.284) and per-enzyme within-amino-acid AUROC 0.833
(vs.~0.762 for~burial).

\textbf{Counterfactual library surgery on transmembrane proteins.}
Swapping only the fragment library from soluble domains
(\texttt{cath\_s40:random}) to non-redundant transmembrane chains from
PDBTM ({[}\hyperref[ref-87]{87}{]}; 1,668 chains at \(< 30\%\) sequence
identity, 205,223 transmembrane residues) flips amino-acid preferences
on lipid-facing surfaces and produces a \(2 \times 2\) double
dissociation across 96 ProteinGym {[}\hyperref[ref-84]{84}{]} assays
without retraining
(Fig.~\hyperref[fig-membrane-surgery]{A48}\begin{paperfigure}[fig-membrane-surgery]{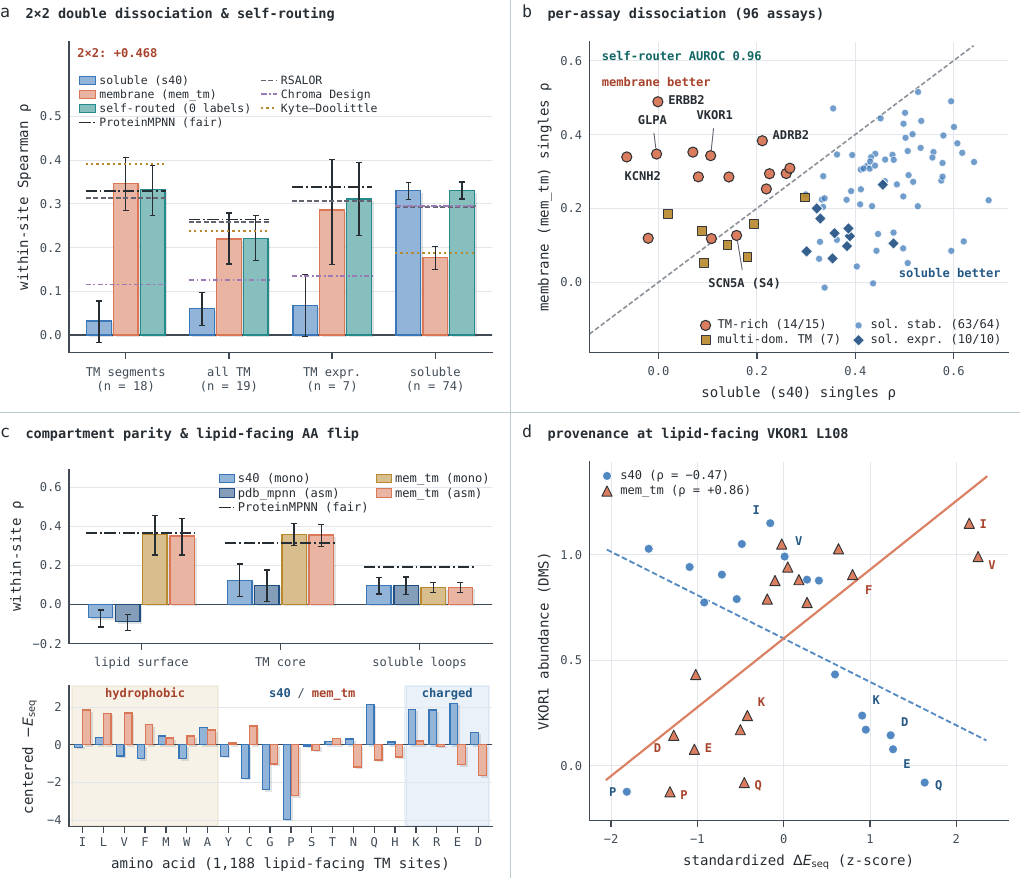}\textbf{Fig.
A48. Environment library swap between soluble and transmembrane fragment
libraries (\(\ge 40\%\) sequence-identity relatives removed).}
\textbf{a,} Mean within-site Spearman across transmembrane-segment
assays (18 with \(\ge 10\)-substitution transmembrane sites), all
transmembrane assays (19), transmembrane expression assays (7) and
soluble controls (74) for the soluble library, membrane library and
zero-annotation wild-type Bayes-factor self-routing, alongside
site-conditional ProteinMPNN, published RSALOR, Chroma Design (Potts at
\(t = 0\)) and Kyte--Doolittle hydropathy (95\% bootstrap intervals).
\textbf{b,} Per-assay single-substitution Spearman under soluble
vs.~membrane libraries across all 96 assays (14 of 15 transmembrane-rich
assays above the diagonal, with SCN5A's charged S4 voltage sensor as a
biophysical exception; 73 of 74 soluble controls below). \textbf{c,}
Top: compartment within-site correlation for monomer-only and
assembly-context libraries versus ProteinMPNN. Bottom: centered
amino-acid preference (\(-E_{\mathrm{seq}}\)) across 1,188 lipid-facing
transmembrane surface sites, showing a hydrophobic-versus-charged sign
reversal. \textbf{d,} High-contrast lipid-facing site VKOR1 L108:
standardized \(\Delta E_{\mathrm{seq}}\) versus cellular abundance flips
from \(\rho = -0.47\) (soluble library) to \(\rho = +0.86\) (membrane
library; \(+0.82\) after TM-score \(\ge 0.5\) fold removal;
Kyte--Doolittle reaches \(+0.81\)).\end{paperfigure}). Both libraries
use the identical sequence energy \(E_{\mathrm{seq}}\)
(Appendix~\hyperref[app-likelihood]{J.1}) with strict \(< 40\%\)
sequence-identity masking against every query protein. Within-site
Spearman correlation inside transmembrane segments rises from 0.032
under the soluble library to 0.347 under the membrane library (paired
gain \(+0.315\), 17 of 18 assays), while soluble controls (64 stability
assays of Tsuboyama et al.~{[}\hyperref[ref-83]{83}{]} plus 10
non-transmembrane expression assays) drop from 0.330 to 0.177
(\(2 \times 2\) interaction \(+0.468\)). Inside the transmembrane
proteins themselves, extramembrane loops show no soluble-library
advantage (0.096 for the soluble library vs.~0.086 for the membrane
library, paired \(-0.010\) \([-0.058, +0.045]\)), so the \(2 \times 2\)
interaction compares transmembrane segments against the 74 separate
soluble protein~assays.

Four additional controls separate the lipid-bilayer environment from
library-size, secondary-structure, assembly and fold confounds under a
single registered lipid-facing definition (transmembrane residues with
fewer than the median transmembrane 10 Å CB neighbors). Matching
monomer-only and assembly-context libraries preserves identical
interactions (\(+0.466\) monomer vs.~monomer; \(+0.470\) assembly
vs.~assembly; lipid-facing \(-0.069\) to \(+0.357\) and \(-0.089\) to
\(+0.350\)). Size-matched soluble Mainly-Alpha controls of 1,668 domains
stay near zero on transmembrane segments (0.048 all residues; 0.044
using 100\% \(\alpha\)-helical residues; lipid-facing \(-0.048\) and
\(-0.049\)) while retaining soluble accuracy (0.309 / 0.260). Strict
sequence masking (\(< 20\%\) identity, 0.355) and membrane-library fold
removal (all chains at TM-score \(\ge 0.5\), up to 389 chains / 23\% of
PDBTM, median 221 chains; 0.352--0.355 within sites and \(+0.355\) on
lipid-facing surfaces) leave transmembrane accuracy~unchanged.

This swap demonstrates zero-retraining responsiveness to library
environment rather than state-of-the-art transmembrane mutation
prediction. Inside transmembrane segments, structure-free
Kyte--Doolittle hydropathy change reaches 0.391 (95\% interval 0.328 to
0.451; lipid-facing 0.413; soluble 0.188; \(2 \times 2\) interaction
vs.~the soluble library \(+0.501\)), exceeding the membrane library
(0.347) in 13 of 18 assays, and the 20-number global library composition
ratio \(\ln(p_{\mathrm{mem}} / p_{\mathrm{sol}})\) reaches 0.366
(lipid-facing 0.401; soluble 0.200; \(2 \times 2\) \(+0.464\)).
Likewise, the membrane library only modestly exceeds BLOSUM62 within
sites (0.347 vs.~0.292) and matches it across all single substitutions
(0.291 vs.~0.296, comparable to site-conditional ProteinMPNN at 0.330 /
0.303 and published ESM-IF1 at 0.319 / 0.269, whereas Chroma Design
drops from 0.296 on soluble controls to 0.116 / 0.148 inside
transmembrane segments). A 19-residue sliding window of the wild-type
likelihood ratio between the two libraries detects transmembrane
segments at AUROC 0.963 (2.1\% soluble false-positive rate) without
UniProt annotations {[}\hyperref[ref-162]{162}{]}, whereas a 19-residue
Kyte--Doolittle window already reaches 0.947; at the high-contrast site
VKOR1 L108 (selected by largest library flip, \(-0.47\) to \(+0.86\)),
raw hydrophobicity alone correlates at \(+0.81\) and the 20-amino-acid
composition ratio at \(+0.82\).

\subsubsection*{J.5 Backbone energy landscapes: conformational paths and
interfaces}\label{app-conformational-paths}
\addcontentsline{toc}{subsubsection}{J.5 Backbone energy landscapes:
conformational paths and interfaces}

\textbf{Conformational paths and fold-switching landscapes.} At a fixed
noise level, fragment-library evidence defines a differentiable 3D
energy landscape over backbone coordinates. Summing the negative
per-residue evidence across 9- to 39-residue windows and 7- and
9-residue contact edges (plus quadratic CA bond and clash terms) yields
an explicit conformational energy \(E_{\mathrm{conf}}(\mathbf{x})\)
whose Tweedie gradient {[}\hyperref[ref-132]{132}{]} pulls each residue
toward its retrieved fragment consensus in the noise metric, matching
central finite differences to \(\sim 10^{-8}\)--\(10^{-7}\) with fixed
candidate lists. We evaluate three fold-switching proteins
{[}\hyperref[ref-163]{163}{]}---RfaH CTD (\(\alpha\)-hairpin to
\(\beta\)-barrel; {[}\hyperref[ref-164]{164}{]}), GA88/GB88 (\(3\alpha\)
to \(4\beta+\alpha\); {[}\hyperref[ref-165]{165},
\hyperref[ref-166]{166}{]}) and KaiB (ground-state to fold-switched;
{[}\hyperref[ref-167]{167}, \hyperref[ref-168]{168}{]})---plus adenylate
kinase (open-to-closed hinge; {[}\hyperref[ref-169]{169}{]}) as a
control, excluding all \texttt{cath\_s40:random} domains at \(\ge 40\%\)
sequence identity to either endpoint from every window, edge and
sequence~library.

Minimum-energy paths bypass steric clashes through stepwise conversion,
showing that fold-switching barriers live in cooperative long-range
packing rather than local strain
(Fig.~\hyperref[fig-conformational-paths]{A49}\begin{paperfigure}[fig-conformational-paths]{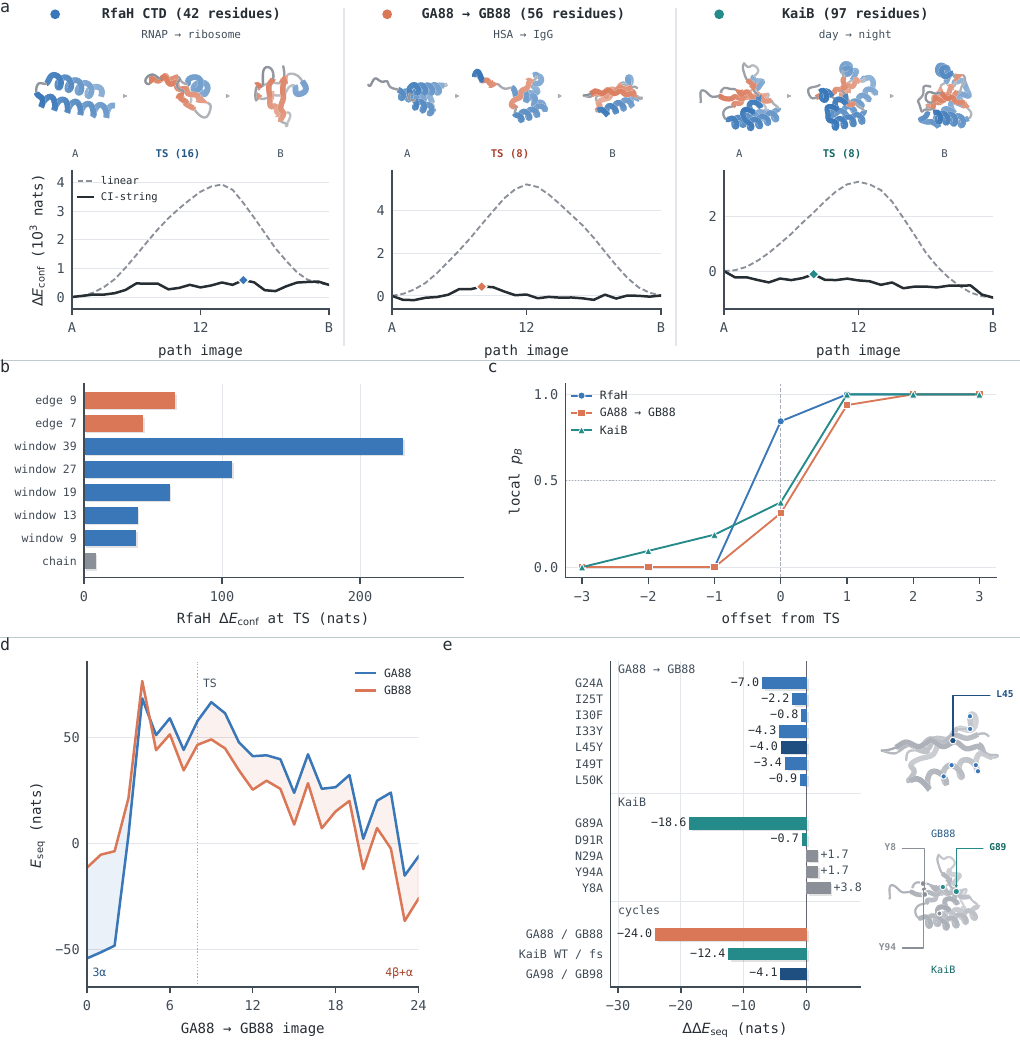}\textbf{Fig.
A49. Continuous conformational paths and sequence-energy tilting on
fold-switching proteins with sequence relatives at \(\ge 40\%\) identity
removed.} \textbf{a,} Minimum-energy paths at log SNR 3 for RfaH CTD,
GA88 \(\to\) GB88 and KaiB: backbone cartoons at the relaxed start (A),
climbing-image transition state (TS, image index in parentheses) and end
(B) (helix blue, strand terracotta, coil gray), above each system's
conformational energy \(\Delta E_{\mathrm{conf}}\) along the
climbing-image string vs.~linear interpolation (diamond, TS).
\textbf{b,} Additive decomposition of the RfaH CTD transition-state
barrier across bond/clash (\texttt{chain}), window and edge scales.
\textbf{c,} Local committor \(p_B\) from 32 quenched Langevin
trajectories per image around each climbing image. \textbf{d,}
Homolog-masked sequence energy \(E_{\mathrm{seq}}\)
(Appendix~\hyperref[app-likelihood]{J.1}) of GA88 and GB88 evaluated
along the GA88 \(\to\) GB88 backbone path; dotted line marks the
climbing image. \textbf{e,} Per-mutation
\(\Delta\Delta E_{\mathrm{seq}}\) contributions for all 7 GA88 \(\to\)
GB88 substitutions (top) and the 5 KaiB substitutions (middle; monomeric
hinge G89A/D91R in teal vs.~tetramer-interface/N-terminal Y8A, Y94A,
N29A in gray), above exact thermodynamic cycles on deposited structures
(bottom), with mutation sites shown on GB88 and KaiB at right. Negative
values favor state B over state~A.\end{paperfigure}a--c). Optimizing
25-image paths at log SNR 3 with the simplified string method
{[}\hyperref[ref-170]{170}{]} and a bracketed climbing image
{[}\hyperref[ref-171]{171}{]} in the noise metric
\(e^{-\lambda}\boldsymbol{\Sigma}\) produces smooth pathways under
homolog masking (with positive barriers from both relaxed ends in RfaH
and GA88/GB88, whereas KaiB runs downhill from its relaxed ground state
with the climbing image 115 nats below state A, an 855-nat barrier from
state B to the climbing image and a 970-nat total climb from state B to
state A), and the homolog-masked I-MMSE likelihood of the full denoiser
(Appendix~\hyperref[app-likelihood]{J.1}) independently peaks inside
each path. At the RfaH transition state, local bonds and 9-residue
windows stay library-typical while 27- to 39-residue windows and contact
edges carry over 75\% of the barrier
(Fig.~\hyperref[fig-conformational-paths]{A49}b); by contrast,
rigid-body hinge closure in adenylate kinase faces a linear barrier of
only 33 nats. Quenched Langevin shooting around each climbing image
shows the local committor \(p_B\) crossing monotonically from 0 to 1
across the local saddle in all three single-domain fold
switchers~(Fig.~\hyperref[fig-conformational-paths]{A49}c).

The pathways recover domain-localized, stepwise mechanisms consistent
with NMR and biophysical studies. In GA88/GB88, the \(\alpha\)-helix of
GB88 (residues 23--36), which lies where GA88 has its second helix and
is the only secondary-structure element the two folds share
{[}\hyperref[ref-166]{166}{]}, stays 99\% helical across the entire path
as a structural pivot while the termini unravel and re-pack into
\(\beta\)-hairpins. In KaiB, where the N-terminal half keeps its fold
and only the C-terminal half switches {[}\hyperref[ref-167]{167},
\hyperref[ref-168]{168}{]}, a string path without homolog masking
concentrates 3.3 times more barrier energy per residue, measured from
the fold-switched end, in the switching C-terminal half (residues
51--97). In RfaH CTD, the C-terminal helix converts first into a
\(\beta\)-hairpin---passing through a hybrid \(\alpha/\beta\)
intermediate---before the N-terminal helix melts across the transition
state to close the \(\beta\)-barrel.

Evaluating the homolog-masked sequence energy \(E_{\mathrm{seq}}\)
(Appendix~\hyperref[app-likelihood]{J.1}) along the same paths separates
backbone prevalence from sequence-encoded fold preference and matches
mutational genetics (Fig.~\hyperref[fig-conformational-paths]{A49}d, e).
On RfaH CTD, \(E_{\mathrm{seq}}\) reverses the \(\alpha\)-helical
backbone bias to favor the native isolated \(\beta\)-barrel, matching
spontaneous refolding in solution {[}\hyperref[ref-164]{164}{]}. Along
the GA88-to-GB88 path, the two sequences produce opposing energy funnels
that cross near the transition state
(Fig.~\hyperref[fig-conformational-paths]{A49}d); in the exact
thermodynamic cycle \(\Delta\Delta E_{\mathrm{seq}}\) (where backbone
density and the sequence normalizer \(Z(\mathbf{x})\) cancel), all 7
GA88-to-GB88 substitutions individually favor GB88, and the single
substitution L45Y shifts the cycle toward GB98 by \(-4.1\) nats on
deposited structures (\(-6.9\) nats on relaxed endpoints) in the
98\%-identical GA98/GB98 switch ({[}\hyperref[ref-172]{172}{]};
Fig.~\hyperref[fig-conformational-paths]{A49}e), although both sequences
retain the same absolute sign of \(\Delta E_{\mathrm{seq}}\) before
backbone-offset cancellation. In KaiB, single-chain \(E_{\mathrm{seq}}\)
separates the five mutations of the fold-switched NMR construct
{[}\hyperref[ref-168]{168}{]} by biological role: it assigns the switch
to the intrinsic monomeric hinge mutation G89A (with D91R minor), while
giving no monomeric stabilization to Y8A and Y94A, which instead disrupt
the ground-state homotetramer
interface~(Fig.~\hyperref[fig-conformational-paths]{A49}e).

\textbf{Partner and oligomeric interfaces.} Single-domain
\(E_{\mathrm{seq}}\) generalizes to partner and oligomeric interfaces
with zero new parameters, reversing fold preference in RfaH and XCL1 and
stabilizing the KaiB ground state
(Fig.~\hyperref[fig-conformational-interfaces]{A50}\begin{paperfigure}[fig-conformational-interfaces]{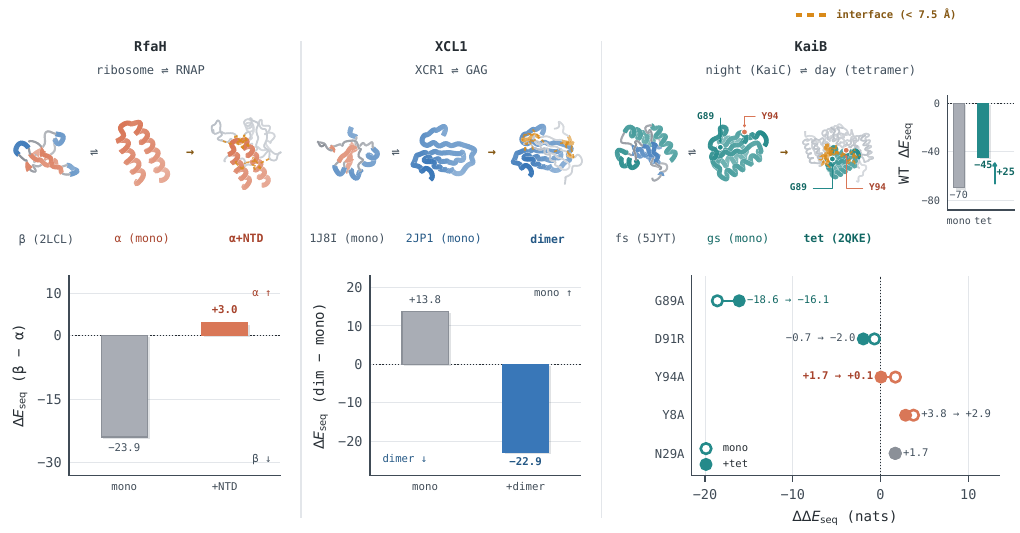}\textbf{Fig.
A50. Partner interfaces (sequence relatives at \(\ge 40\%\) identity
removed).} Three biologically regulated switches evaluated with
single-domain \(E_{\mathrm{seq}}\), zero new parameters and inter-chain
pair-coupling weight 1.0. Top rows show each apo fold beside the
bound-fold subunit pulled out in the same orientation and inside its
complex (amber dashes and partner segments mark inter-chain contacts
\(< 7.5\) Å); bottom rows show
\(\Delta E_{\mathrm{seq}} = E_{\mathrm{seq}}(\text{state } B) - E_{\mathrm{seq}}(\text{state } A)\)
(positive favors state A) for RfaH (\(\pm\)NTD), XCL1 (monomer
vs.~dimer) and KaiB (monomer vs.~homotetramer, wild-type \(+25\) nats
inset and 5 single-mutation shifts, including interface Y94A and distal
N29A, which is unchanged by~construction).\end{paperfigure}).
Multi-chain complexes are evaluated by placing 6 far-away dummy spacer
residues between chains so inter-chain contacts enter purely as
non-local 3D spatial neighbors in the single-domain
\texttt{cath\_s40:random} library (inter-chain pair-coupling weight 1.0,
with 0.5 as a check). Including the N-terminal domain reverses RfaH CTD
from its isolated \(\beta\)-barrel preference to the autoinhibited
\(\alpha\)-hairpin by a small margin; including the partner chain in the
metamorphic chemokine XCL1 {[}\hyperref[ref-173]{173}{]} reverses the
preference from the monomeric chemokine fold to the \(\beta\)-sheet
dimer; and assembling the KaiB homotetramer stabilizes the wild-type
ground state (\(+25\) nats in
\(\Delta E_{\mathrm{seq}} = E_{\mathrm{seq}}(B) - E_{\mathrm{seq}}(A)\),
where positive favors state A), shifts the interface substitution Y94A
(5.5 Å from the partner chain) toward fold-switching and shifts Y8A. The
distal substitution N29A (15.8 Å away) is unchanged by construction,
checking the locality of the calculation. Across all three complexes,
83\%--86\% of the interface stabilization comes from the 3D surroundings
term \(g\) recognizing partner-buried interface residues as core-like
packing, and 14\%--17\% comes from inter-chain contact pair couplings
\(J\).

Composition-preserving sequence-shuffle controls distinguish the native
response from a generic burial effect: across 500 random permutations of
each target chain, adding the partner raises the bound fold's energy on
average for shuffled sequences (empirical \(p \le 0.002\) in all three
systems), and explicitly normalizing out the exact per-residue partition
function \(\ln Z_g(\mathbf{x})\) of the surroundings term at unit weight
(\(\omega_g = 1\), without \(J\)) preserves both sign reversals and KaiB
tetramer stabilization, whereas at the default weight (\(\omega_g = 2\))
the partner-binding shifts retain the same stabilizing directions
without reversing the absolute sign of RfaH or~XCL1.

Fixed-log-SNR backbone landscapes carry two important limitations:
\(E_{\mathrm{conf}}(\mathbf{x})\) omits conformational entropy and a
physical temperature scale (barriers scale roughly as \(e^{\lambda}\)),
and \(E_{\mathrm{seq}}\) is scored post hoc along backbone paths rather
than differentiated inside the string force; weighting fragment
retrieval directly by BLOSUM62 similarity moves RfaH CTD only weakly and
misses the KaiB cycle sign, confirming that 3D microenvironments and
pair couplings carry the sequence~signal.

\FloatBarrier

\section*{Additional references for the
appendix}\label{additional-references-for-the-appendix}
\addcontentsline{toc}{section}{Additional references for the appendix}

\begin{paperreferences}

\begin{enumerate}
\def\labelenumi{\arabic{enumi}.}
\setcounter{enumi}{130}
\item
  \phantomsection\label{ref-131}Robbins, H. (1956). An empirical Bayes
  approach to statistics. \emph{Proceedings of the Third Berkeley
  Symposium on Mathematical Statistics and Probability}~1,~157--163.
  \href{https://doi.org/10.1525/9780520313880-015}{doi:10.1525/9780520313880-015}
\item
  \phantomsection\label{ref-132}Efron, B. (2011). Tweedie's formula and
  selection bias. \emph{Journal of the American Statistical
  Association}~106,~1602--1614.
  \href{https://doi.org/10.1198/jasa.2011.tm11181}{doi:10.1198/jasa.2011.tm11181}
\item
  \phantomsection\label{ref-133}Khatri, C. G. \& Mardia, K. V. (1977).
  The von Mises--Fisher matrix distribution in orientation statistics.
  \emph{Journal of the Royal Statistical Society: Series B
  (Methodological)}~39,~95--106.
  \href{https://doi.org/10.1111/j.2517-6161.1977.tb01610.x}{doi:10.1111/j.2517-6161.1977.tb01610.x}
\item
  \phantomsection\label{ref-134}Lee, T. (2018). Bayesian attitude
  estimation with the matrix Fisher distribution on SO(3). \emph{IEEE
  Transactions on Automatic Control}~63,~3377--3392.
  \href{https://doi.org/10.1109/tac.2018.2797162}{doi:10.1109/tac.2018.2797162}
\item
  \phantomsection\label{ref-135}Daigavane, A., Xie, Y., Vani, B. P.,
  Saremi, S., Kleinhenz, J. \& Smidt, T. (2025). Matching the optimal
  denoiser in point cloud diffusion with (improved) rotational
  alignment. \href{https://arxiv.org/abs/2510.03335}{arXiv:2510.03335}
\item
  \phantomsection\label{ref-136}Hoogeboom, E. \& Salimans, T. (2023).
  Blurring diffusion models. \emph{International Conference on Learning
  Representations (ICLR)}.
  \href{https://arxiv.org/abs/2209.05557}{arXiv:2209.05557}
\item
  \phantomsection\label{ref-137}Rissanen, S., Heinonen, M. \& Solin, A.
  (2023). Generative modelling with inverse heat dissipation.
  \emph{International Conference on Learning Representations (ICLR)}.
  \href{https://arxiv.org/abs/2206.13397}{arXiv:2206.13397}
\item
  \phantomsection\label{ref-138}Dieleman, S. (2024). Diffusion is
  spectral autoregression. Blog post.
  \url{https://sander.ai/2024/09/02/spectral-autoregression.html}
\item
  \phantomsection\label{ref-139}Wiener, N. (1949). \emph{Extrapolation,
  Interpolation, and Smoothing of Stationary Time Series}. MIT Press.
  \href{https://doi.org/10.7551/mitpress/2946.001.0001}{doi:10.7551/mitpress/2946.001.0001}
\item
  \phantomsection\label{ref-140}Dhariwal, P. \& Nichol, A. (2021).
  Diffusion models beat GANs on image synthesis. \emph{Advances in
  Neural Information Processing Systems (NeurIPS)}~34,~8780--8794.
  \href{https://arxiv.org/abs/2105.05233}{arXiv:2105.05233}
\item
  \phantomsection\label{ref-141}Corso, G., Xu, Y., De Bortoli, V.,
  Barzilay, R. \& Jaakkola, T. (2024). Particle guidance: non-I.I.D.
  diverse sampling with diffusion models. \emph{International Conference
  on Learning Representations (ICLR)}.
  \href{https://arxiv.org/abs/2310.13102}{arXiv:2310.13102}
\item
  \phantomsection\label{ref-142}Liu, Z., Luo, P., Wang, X. \& Tang, X.
  (2015). Deep learning face attributes in the wild. \emph{IEEE
  International Conference on Computer Vision (ICCV)}, 3730--3738.
  \href{https://doi.org/10.1109/iccv.2015.425}{doi:10.1109/iccv.2015.425}
\item
  \phantomsection\label{ref-143}Raya, G. \& Ambrogioni, L. (2023).
  Spontaneous symmetry breaking in generative diffusion models.
  \emph{Advances in Neural Information Processing Systems
  (NeurIPS)}~36,~66377--66389.
  \href{https://doi.org/10.52202/075280-2897}{doi:10.52202/075280-2897}
\item
  \phantomsection\label{ref-144}Sclocchi, A., Favero, A. \& Wyart, M.
  (2025). A phase transition in diffusion models reveals the
  hierarchical nature of data. \emph{Proceedings of the National Academy
  of Sciences}~122,~e2408799121.
  \href{https://doi.org/10.1073/pnas.2408799121}{doi:10.1073/pnas.2408799121}
\item
  \phantomsection\label{ref-145}van Kempen, M., Kim, S. S., Tumescheit,
  C., et al.~(2024). Fast and accurate protein structure search with
  Foldseek. \emph{Nature Biotechnology}~42,~243--246.
  \href{https://doi.org/10.1038/s41587-023-01773-0}{doi:10.1038/s41587-023-01773-0}
\item
  \phantomsection\label{ref-146}Barrio-Hernandez, I., Yeo, J., Jänes,
  J., et al.~(2023). Clustering predicted structures at the scale of the
  known protein universe. \emph{Nature}~622,~637--645.
  \href{https://doi.org/10.1038/s41586-023-06510-w}{doi:10.1038/s41586-023-06510-w}
\item
  \phantomsection\label{ref-147}Hayes, T., Rao, R., Akin, H., et
  al.~(2025). Simulating 500 million years of evolution with a language
  model. \emph{Science}~387,~850--858.
  \href{https://doi.org/10.1126/science.ads0018}{doi:10.1126/science.ads0018}
\item
  \phantomsection\label{ref-148}Wang, C., Qu, Y., Peng, Z., Wang, Y.,
  Zhu, H., Chen, D. \& Cao, L. (2024). Proteus: exploring protein
  structure generation for enhanced designability and efficiency.
  \emph{International Conference on Machine Learning (ICML)},
  51376--51395. \url{https://proceedings.mlr.press/v235/wang24bi.html}
\item
  \phantomsection\label{ref-149}Gonzalez, T. F. (1985). Clustering to
  minimize the maximum intercluster distance. \emph{Theoretical Computer
  Science}~38,~293--306.
  \href{https://doi.org/10.1016/0304-3975\%2885\%2990224-5}{doi:10.1016/0304-3975(85)90224-5}
\item
  \phantomsection\label{ref-150}Jégou, H., Douze, M. \& Schmid, C.
  (2011). Product quantization for nearest neighbor search. \emph{IEEE
  Transactions on Pattern Analysis and Machine
  Intelligence}~33,~117--128.
  \href{https://doi.org/10.1109/tpami.2010.57}{doi:10.1109/tpami.2010.57}
\item
  \phantomsection\label{ref-151}Kabsch, W. (1976). A solution for the
  best rotation to relate two sets of vectors. \emph{Acta
  Crystallographica A}~32,~922--923.
  \href{https://doi.org/10.1107/s0567739476001873}{doi:10.1107/s0567739476001873}
\item
  \phantomsection\label{ref-152}Smith, T. F. \& Waterman, M. S. (1981).
  Identification of common molecular subsequences. \emph{Journal of
  Molecular Biology}~147,~195--197.
  \href{https://doi.org/10.1016/0022-2836\%2881\%2990087-5}{doi:10.1016/0022-2836(81)90087-5}
\item
  \phantomsection\label{ref-153}Leaver-Fay, A., Tyka, M., Lewis, S. M.,
  et al.~(2011). Rosetta3: an object-oriented software suite for the
  simulation and design of macromolecules. \emph{Methods in
  Enzymology}~487,~545--574.
  \href{https://doi.org/10.1016/B978-0-12-381270-4.00019-6}{doi:10.1016/B978-0-12-381270-4.00019-6}
\item
  \phantomsection\label{ref-154}Shapovalov, M. V. \& Dunbrack, R. L.,
  Jr.~(2011). A smoothed backbone-dependent rotamer library for proteins
  derived from adaptive kernel density estimates and regressions.
  \emph{Structure}~19,~844--858.
  \href{https://doi.org/10.1016/j.str.2011.03.019}{doi:10.1016/j.str.2011.03.019}
\item
  \phantomsection\label{ref-155}Bao, F., Nie, S., Xue, K., et
  al.~(2023). One transformer fits all distributions in multi-modal
  diffusion at scale. \emph{International Conference on Machine Learning
  (ICML)}, 1692--1717.
  \url{https://proceedings.mlr.press/v202/bao23a.html}
\item
  \phantomsection\label{ref-156}Campbell, A., Yim, J., Barzilay, R.,
  Rainforth, T. \& Jaakkola, T. (2024). Generative flows on discrete
  state-spaces: enabling multimodal flows with applications to protein
  co-design. \emph{International Conference on Machine Learning (ICML)},
  5453--5512. \url{https://proceedings.mlr.press/v235/campbell24a.html}
\item
  \phantomsection\label{ref-157}Rohl, C. A., Strauss, C. E. M., Misura,
  K. M. S. \& Baker, D. (2004). Protein structure prediction using
  Rosetta. \emph{Methods in Enzymology}~383,~66--93.
  \href{https://doi.org/10.1016/s0076-6879\%2804\%2983004-0}{doi:10.1016/s0076-6879(04)83004-0}
\item
  \phantomsection\label{ref-158}Laine, E., Karami, Y. \& Carbone, A.
  (2019). GEMME: a simple and fast global epistatic model predicting
  mutational effects. \emph{Molecular Biology and
  Evolution}~36,~2604--2619.
  \href{https://doi.org/10.1093/molbev/msz179}{doi:10.1093/molbev/msz179}
\item
  \phantomsection\label{ref-159}Tsishyn, M., Hermans, P., Rooman, M. \&
  Pucci, F. (2025). Residue conservation and solvent accessibility are
  (almost) all you need for predicting mutational effects in proteins.
  \emph{Bioinformatics}~41,~btaf322.
  \href{https://doi.org/10.1093/bioinformatics/btaf322}{doi:10.1093/bioinformatics/btaf322}
\item
  \phantomsection\label{ref-160}Pancotti, C., Benevenuta, S., Birolo,
  G., et al.~(2022). Predicting protein stability changes upon
  single-point mutation: a thorough comparison of the available tools on
  a new dataset. \emph{Briefings in Bioinformatics}~23,~bbab555.
  \href{https://doi.org/10.1093/bib/bbab555}{doi:10.1093/bib/bbab555}
\item
  \phantomsection\label{ref-161}Pucci, F., Bernaerts, K. V., Kwasigroch,
  J. M. \& Rooman, M. (2018). Quantification of biases in predictions of
  protein stability changes upon mutations.
  \emph{Bioinformatics}~34,~3659--3665.
  \href{https://doi.org/10.1093/bioinformatics/bty348}{doi:10.1093/bioinformatics/bty348}
\item
  \phantomsection\label{ref-162}The UniProt Consortium (2025). UniProt:
  the Universal Protein Knowledgebase in 2025. \emph{Nucleic Acids
  Research}~53,~D609--D617.
  \href{https://doi.org/10.1093/nar/gkae1010}{doi:10.1093/nar/gkae1010}
\item
  \phantomsection\label{ref-163}Porter, L. L. \& Looger, L. L. (2018).
  Extant fold-switching proteins are widespread. \emph{Proceedings of
  the National Academy of Sciences}~115,~5968--5973.
  \href{https://doi.org/10.1073/pnas.1800168115}{doi:10.1073/pnas.1800168115}
\item
  \phantomsection\label{ref-164}Burmann, B. M., Knauer, S. H.,
  Sevostyanova, A., et al.~(2012). An α-helix to β-barrel domain switch
  transforms the transcription factor RfaH into a translation factor.
  \emph{Cell}~150,~291--303.
  \href{https://doi.org/10.1016/j.cell.2012.05.042}{doi:10.1016/j.cell.2012.05.042}
\item
  \phantomsection\label{ref-165}Alexander, P. A., He, Y., Chen, Y.,
  Orban, J. \& Bryan, P. N. (2007). The design and characterization of
  two proteins with 88\% sequence identity but different structure and
  function. \emph{Proceedings of the National Academy of
  Sciences}~104,~11963--11968.
  \href{https://doi.org/10.1073/pnas.0700922104}{doi:10.1073/pnas.0700922104}
\item
  \phantomsection\label{ref-166}He, Y., Chen, Y., Alexander, P., Bryan,
  P. N. \& Orban, J. (2008). NMR structures of two designed proteins
  with high sequence identity but different fold and function.
  \emph{Proceedings of the National Academy of
  Sciences}~105,~14412--14417.
  \href{https://doi.org/10.1073/pnas.0805857105}{doi:10.1073/pnas.0805857105}
\item
  \phantomsection\label{ref-167}Chang, Y.-G., Cohen, S. E., Phong, C.,
  et al.~(2015). A protein fold switch joins the circadian oscillator to
  clock output in cyanobacteria. \emph{Science}~349,~324--328.
  \href{https://doi.org/10.1126/science.1260031}{doi:10.1126/science.1260031}
\item
  \phantomsection\label{ref-168}Tseng, R., Goularte, N. F., Chavan, A.,
  et al.~(2017). Structural basis of the day-night transition in a
  bacterial circadian clock. \emph{Science}~355,~1174--1180.
  \href{https://doi.org/10.1126/science.aag2516}{doi:10.1126/science.aag2516}
\item
  \phantomsection\label{ref-169}Müller, C. W., Schlauderer, G. J.,
  Reinstein, J. \& Schulz, G. E. (1996). Adenylate kinase motions during
  catalysis: an energetic counterweight balancing substrate binding.
  \emph{Structure}~4,~147--156.
  \href{https://doi.org/10.1016/s0969-2126\%2896\%2900018-4}{doi:10.1016/s0969-2126(96)00018-4}
\item
  \phantomsection\label{ref-170}E, W., Ren, W. \& Vanden-Eijnden, E.
  (2007). Simplified and improved string method for computing the
  minimum energy paths in barrier-crossing events. \emph{Journal of
  Chemical Physics}~126,~164103.
  \href{https://doi.org/10.1063/1.2720838}{doi:10.1063/1.2720838}
\item
  \phantomsection\label{ref-171}Henkelman, G., Uberuaga, B. P. \&
  Jónsson, H. (2000). A climbing image nudged elastic band method for
  finding saddle points and minimum energy paths. \emph{Journal of
  Chemical Physics}~113,~9901--9904.
  \href{https://doi.org/10.1063/1.1329672}{doi:10.1063/1.1329672}
\item
  \phantomsection\label{ref-172}Alexander, P. A., He, Y., Chen, Y.,
  Orban, J. \& Bryan, P. N. (2009). A minimal sequence code for
  switching protein structure and function. \emph{Proceedings of the
  National Academy of Sciences}~106,~21149--21154.
  \href{https://doi.org/10.1073/pnas.0906408106}{doi:10.1073/pnas.0906408106}
\item
  \phantomsection\label{ref-173}Tuinstra, R. L., Peterson, F. C.,
  Kutlesa, S., Elgin, E. S., Kron, M. A. \& Volkman, B. F. (2008).
  Interconversion between two unrelated protein folds in the
  lymphotactin native state. \emph{Proceedings of the National Academy
  of Sciences}~105,~5057--5062.
  \href{https://doi.org/10.1073/pnas.0709518105}{doi:10.1073/pnas.0709518105}
\end{enumerate}

\end{paperreferences}

\end{document}